\documentclass[11pt]{article}
\usepackage[a4paper,margin=2.5cm]{geometry}
\usepackage[T1]{fontenc}
\usepackage{lmodern,microtype,amsmath,amssymb,amsthm,booktabs,graphicx,xcolor,enumitem,caption}
\usepackage[authoryear,round]{natbib}
\usepackage[section]{placeins}
\usepackage[colorlinks,linkcolor=blue!50!black,citecolor=blue!50!black,urlcolor=blue!50!black]{hyperref}
\graphicspath{{figures/}}
\newcommand{\REigOne}{3.71}
\newcommand{\REigTwo}{1.97}

\newcommand{\REigVarTwo}{63}
\newcommand{\RNCellsAll}{462}
\newcommand{\RRhoCompCMI}{0.06}
\newcommand{\RRhoRepMIA}{0.31}
\newcommand{\RNDatasets}{22}
\newcommand{\RCNNnative}{33}

\newcommand{\RNAlgos}{21}

\newcommand{\RNzero}{200}
\newcommand{\RSSDraws}{128}

\newcommand{\RWorstOverall}{C-1NN}
\newcommand{\RBestNonPrivate}{NB}
\newcommand{\RSecondNonPrivate}{LDA}
\newcommand{\RRhoStabRep}{0.69}

\newcommand{\RRhoSEbAcc}{0.73}

\newcommand{\RRhoCOMPSTAB}{0.28}
\newcommand{\RMedTightness}{2.5}
\newcommand{\RCompBoundMedian}{0.90}
\newcommand{\RFracCompNonvacuousAll}{7}
\newcommand{\RDropInfSixteen}{1.5}
\newcommand{\RDropRndSixteen}{0.6}

\newcommand{\RFracCMIleqComp}{100}
\newcommand{\RSeedDisDPone}{0.49}
\newcommand{\RRepDisDPone}{0.01}
\newcommand{\RRhoCMIMEM}{0.92}
\newcommand{\RRhoCMIMIA}{0.78}
\newcommand{\RRhoSTABCMI}{0.54}
\newcommand{\RRhoCOMPCMI}{-0.10}
\newcommand{\RRhoLBLNMEM}{0.43}

\newcommand{\REpsLbDPone}{0.00}
\newcommand{\REpsLbDPeight}{0.12}
\newcommand{\REpsLbMaxNonDP}{6.35}

\newcommand{\RLiraOverThrAUC}{0.035}
\newcommand{\RLiraBeatsThr}{76}
\newcommand{\RRhoLiraThr}{0.88}
\newcommand{\RETLiraTPR}{80}
\newcommand{\RFracCMINonvacuous}{92}

\newcommand{\RLTRhoAccMem}{0.68}
\newcommand{\RLTPAccMem}{0.001}
\newcommand{\RMedRhoAccMemNonDP}{0.07}

\newcommand{\RClusterFourMin}{0.50}
\newcommand{\RClusterFourMax}{0.92}
\newcommand{\RRhoSEbMIA}{-0.50}
\newcommand{\RRhoSECOMP}{0.34}
\newcommand{\RRhoSEbCOMP}{0.47}

\newcommand{\RFragMaxAbs}{0.16}
\newcommand{\RVDPLRoneSE}{18.0}

\newcommand{\RVDPLReightSE}{12.2}

\newcommand{\RVNBSE}{7.2}

\newcommand{\RVNBCMI}{6.0}

\newcommand{\RVNBMEM}{5.5}

\newcommand{\RVNBACC}{15.6}

\newcommand{\RVLDASE}{6.8}

\newcommand{\RVLDACMI}{7.6}

\newcommand{\RVLDAMEM}{7.8}

\newcommand{\RVLDAACC}{11.7}

\newcommand{\RVLRSE}{7.2}

\newcommand{\RVSGDMLPoverall}{9.9}

\newcommand{\RVSVMSTAB}{6.5}

\newcommand{\RVSVMCOMP}{5.6}

\newcommand{\RVSVMMIA}{16.6}

\newcommand{\RVSVMACC}{6.2}

\newcommand{\RVDPMLPoneSE}{17.3}

\newcommand{\RVDPMLPeightSE}{13.0}

\newcommand{\RVAdaBoostSTAB}{18.1}

\newcommand{\RVETACC}{4.1}

\newcommand{\RVRFSTAB}{13.3}
\newcommand{\RVRFREP}{8.9}

\newcommand{\RVRFMIA}{20.0}

\newcommand{\RVGBTSTAB}{17.3}

\newcommand{\RVMLPACC}{5.7}
\newcommand{\RVMLPoverall}{13.6}

\newcommand{\RVCARTSTAB}{17.4}
\newcommand{\RVCARTREP}{17.6}

\newcommand{\RVCARTMIA}{12.9}

\newcommand{\RVConeNNREP}{19.1}

\newcommand{\RVConeNNMEM}{20.4}

\newcommand{\RFragNcellsLeFour}{41}
\newcommand{\RNCellsTwo}{462}
\newcommand{\ROrderRhoBound}{0.99}

\newcommand{\RTunedDraws}{64}

\newcommand{\RTauREP}{0.78}

\newcommand{\RTauCMI}{0.76}
\newcommand{\RTauMIA}{0.81}
\newcommand{\RTauMEM}{0.86}

\newcommand{\RTauoverall}{0.85}
\newcommand{\RTauMin}{0.36}
\newcommand{\RTauMinAxis}{FRAG}
\newcommand{\RTauMax}{0.87}
\newcommand{\RTauMaxAxis}{SE}

\newcommand{\RBestTunedNonPrivate}{NB}
\newcommand{\RSecondTunedNonPrivate}{LDA}

\newcommand{\RBiggestMove}{-2.0}
\newcommand{\RTuneAccGain}{0.2}
\newcommand{\RTuneAccSmallGain}{0.5}
\newcommand{\RTuneFlipUp}{92}

\newcommand{\RNTunePairs}{60}
\newcommand{\RBudLoDBest}{SVM}
\newcommand{\RBudLoDSecond}{kNN}
\newcommand{\RBudHiDBest}{ET}
\newcommand{\RBudHiDSecond}{RF}

\newcommand{\RBudRhoD}{-0.20}
\newcommand{\RBudLoTBest}{DP-LR($\varepsilon{=}8$)}
\newcommand{\RBudLoTSecond}{DP-LR($\varepsilon{=}1$)}
\newcommand{\RBudHiTBest}{ET}

\newcommand{\RBudLo}{0.01}
\newcommand{\RBudHi}{30}

\newcommand{\RTuneCostRatio}{13}
\newcommand{\RSlopeMin}{-0.27}

\newcommand{\RSlopeMax}{1.04}
\newcommand{\RSlopeMaxAlgo}{DP-MLP($\varepsilon{=}1$)}
\newcommand{\RSlopeMed}{0.61}
\newcommand{\RNMaxScaling}{400}
\newcommand{\RFracCMINonvacNmax}{96}
\newcommand{\RFracCMINonvacNmin}{82}
\newcommand{\RNMinScaling}{50}
\newcommand{\RTightNmin}{2.2}
\newcommand{\RTightNmax}{2.3}
\newcommand{\RMarginNmaxMin}{0.92}
\newcommand{\RMarginNmaxMinAlgo}{DP-LR($\varepsilon{=}8$)}
\newcommand{\RMarginNzeroMin}{1.38}

\newcommand{\RCondRhoMin}{0.09}
\newcommand{\RCondRhoMax}{0.57}
\newcommand{\RCondRhoMed}{0.28}
\newcommand{\RCondRhoMinPair}{Imbalance--Irrelevant feat.}
\newcommand{\RCondRhoMaxPair}{Label noise--Missing values}

\newcommand{\RCondWorst}{C-1NN}
\newcommand{\RCondBestNonPriv}{GBT}

\newcommand{\RCondRhoMEMlabelnoise}{0.46}

\newcommand{\RCondDroplabelnoise}{4.9}

\newcommand{\RCondDropimbalance}{2.9}

\newcommand{\RCondRhoMEMirrelevant}{0.04}

\newcommand{\RCondDropirrelevant}{2.5}

\newcommand{\RCondDropmissing}{2.0}

\newcommand{\RCondRhoMEMselection}{0.08}

\newcommand{\RCondDropselection}{1.0}
\newcommand{\RCompRhoSTAB}{0.05}

\newcommand{\RCompRhoCMI}{0.30}
\newcommand{\RCompRhoMEM}{0.28}
\newcommand{\RCompRhoMIA}{0.32}
\newcommand{\RCompRhoSE}{-0.36}

\newcommand{\RRelfCMITau}{0.91}

\newcommand{\RRelLiRAadvTau}{0.94}

\newcommand{\RRelMemorisationTau}{0.90}

\newcommand{\RRelMemorisationTauMin}{0.81}

\newcommand{\RRelGengapICC}{0.96}

\newcommand{\RRelNSS}{4}
\newcommand{\RRelNDS}{4}
\newcommand{\RRelBoundNonvac}{94}
\newcommand{\RRelBoundCovers}{97}
\newcommand{\RDPMLPoneEps}{0.02}
\newcommand{\RDPMLPeightEps}{0.55}
\newcommand{\RSGDMLPEps}{3.38}
\newcommand{\RMLPEps}{4.19}

\newcommand{\RDPMLPeightAcc}{90.9}
\newcommand{\RDPMLPeightAuc}{0.562}

\newcommand{\RDPMLPeightSE}{13.0}
\newcommand{\RSGDMLPAcc}{91.7}
\newcommand{\RSGDMLPAuc}{0.587}

\newcommand{\RSGDMLPSE}{10.6}
\newcommand{\RMLPAcc}{93.3}
\newcommand{\RMLPAuc}{0.692}

\newcommand{\RAlphaRhoSE}{0.48}

\newcommand{\RAlphaRMSEMed}{0.8}
\newcommand{\RAlphaNonMono}{16}
\newcommand{\RAlphaBoundary}{11}

\newcommand{\RAlphaMinAlgo}{DP-LR($\varepsilon{=}1$)}
\newcommand{\RAlphaMin}{0.15}
\newcommand{\RAlphaNB}{1.17}

\newcommand{\RAlphaLDA}{0.75}

\newcommand{\RBSSECOMPLo}{0.20}
\newcommand{\RBSSECOMPHi}{0.47}

\newcommand{\RBSNexcl}{12}
\newcommand{\RBSNpairs}{15}

\newcommand{\RTauESLDropMin}{0.16}
\newcommand{\RTauESLDropMax}{0.68}
\newcommand{\RDriftMed}{4.9}
\newcommand{\RDriftMedairlines}{5.7}
\newcommand{\RDriftMedcovtype}{12.4}
\newcommand{\RDriftMedelec}{1.1}
\newcommand{\RDriftBest}{DP-LR($\varepsilon{=}1$)}
\newcommand{\RDriftWorst}{DP-RF($\varepsilon{=}8$)}
\newcommand{\RDriftBestDrop}{+1.7}
\newcommand{\RDriftWorstDrop}{+10.7}
\newcommand{\RDriftGrowsWithN}{90}
\newcommand{\RDriftRhoselection}{0.16}
\newcommand{\RDriftRholabelnoise}{0.48}

\newcommand{\RDriftRhoSTAB}{0.34}
\newcommand{\RDriftRhoACC}{-0.60}

\newcommand{\RDriftNcells}{63}

\newcommand{\RDropCompRhoCMI}{0.34}
\newcommand{\RDropCompRhoMEM}{0.39}

\newcommand{\RDropCompRhoSE}{-0.06}

\newcommand{\RDropBest}{NB}

\newcommand{\RRSGainHiSmall}{-0.1}

\newcommand{\RRSWorseDefaultSmall}{55}

\newcommand{\RTauAccRShiSmall}{0.55}

\newcommand{\RRSGainHiLarge}{+0.2}
\newcommand{\RRSGainLoLarge}{+0.1}
\newcommand{\RGridGainLarge}{+0.2}
\newcommand{\RRSBeatsGridLarge}{42}

\newcommand{\RTauAccRShiLarge}{0.76}

\newcommand{\RRSTopGainAlgo}{NB}
\newcommand{\RRSTopGain}{+2.1}

\newcommand{\RRSCfgMinAlgo}{AdaBoost}
\newcommand{\RRSCfgMin}{5}
\newcommand{\RRSCfgMaxAlgo}{CART}
\newcommand{\RRSCfgMax}{200}
\newcommand{\RRSNoneLearners}{5}
\newcommand{\RRecentairlines}{+1.9}
\newcommand{\RRecentHelpsairlines}{83}
\newcommand{\RRecentcovtype}{-2.3}
\newcommand{\RRecentHelpscovtype}{36}
\newcommand{\RRecentelec}{-10.7}
\newcommand{\RRecentHelpselec}{2}

\newcommand{\RMCTauoverall}{0.71}
\newcommand{\RMCTauMin}{0.03}
\newcommand{\RMCTauMinAxis}{FRAG}
\newcommand{\RMCTauMax}{0.90}
\newcommand{\RMCTauMaxAxis}{STAB}
\newcommand{\RMCNLearners}{13}
\newcommand{\RMCNDatasets}{4}
\newcommand{\RMCBest}{LDA}
\newcommand{\RMCWorst}{CART}
\newcommand{\RMCBestBin}{LDA}
\newcommand{\RMCWorstBin}{C-1NN}

\newcommand{\RMCSECOMP}{0.58}

\newcommand{\RMCSESTAB}{0.40}

\newcommand{\RMCSECMI}{0.38}

\newcommand{\RMCSEREP}{0.80}

\newcommand{\RMCSEMEM}{0.50}

\newcommand{\RMCNPairs}{12}
\newcommand{\RMCFracCMINonvac}{90}
\newcommand{\RMCMedTight}{2.3}

\newcommand{\RAncallSESTAB}{-0.03}

\newcommand{\RAncallSECMI}{-0.18}

\newcommand{\RAncnonDPSESTAB}{0.13}

\newcommand{\RAncnonDPSEREP}{0.44}
\newcommand{\RAncnonDPSEREPLo}{0.30}
\newcommand{\RAncnonDPSEREPHi}{0.58}
\newcommand{\RAncnonDPSECMI}{0.27}
\newcommand{\RAncnonDPSECMILo}{0.12}
\newcommand{\RAncnonDPSECMIHi}{0.43}
\newcommand{\RAncnonDPSEMEM}{0.32}

\newcommand{\RAncnonDPSEbCMI}{0.00}

\newcommand{\RAncnonDPSEbMIA}{-0.32}

\newcommand{\RAncAlphaREP}{0.29}

\newcommand{\RAncAlphaMEM}{0.29}

\newcommand{\RFlipUpGrid}{92}

\newcommand{\RFlipUpRSn}{92}

\newcommand{\RFlipUpRSt}{67}

\newcommand{\RFlipMedDef}{0.006}
\newcommand{\RFlipMedGrid}{0.018}
\newcommand{\RFlipMedRSn}{0.022}
\newcommand{\RFlipMedRSt}{0.017}

\newcommand{\RSeedMedDef}{0.002}
\newcommand{\RSeedMedGrid}{0.022}
\newcommand{\RSeedMedRSn}{0.031}

\newcommand{\RDisMedDef}{0.084}
\newcommand{\RDisMedGrid}{0.082}
\newcommand{\RDisMedRSn}{0.085}

\newcommand{\RRerunPosRSt}{1}

\newcommand{\RRerunN}{24}
\newcommand{\RRerunMaxRSt}{0.030}
\newcommand{\RRerunMaxAlgo}{GBT}

\newcommand{\RRetrainGainMed}{+11.9}
\newcommand{\RRetrainHelps}{97}
\newcommand{\RRetrainGainairlines}{+4.0}
\newcommand{\RRetrainGaincovtype}{+27.3}
\newcommand{\RRetrainGainelec}{+12.6}

\newcommand{\RStreamARFvsRetrainairlines}{-0.3}

\newcommand{\RStreamARFvsRetraincovtype}{-6.6}
\newcommand{\RStreamBestRetraincovtype}{RF}

\newcommand{\RStreamBestRetrainAccelec}{79.6}
\newcommand{\RStreamARFAccelec}{87.0}
\newcommand{\RRetrainRhoACC}{0.25}

\newcommand{\RMCAallSEREP}{0.24}
\newcommand{\RMCAallSEMEM}{-0.35}

\newcommand{\RMCAallSESTAB}{0.04}

\newcommand{\RMCAnonDPSEREP}{0.80}
\newcommand{\RMCAnonDPSEMEM}{0.50}

\newcommand{\RMCAnonDPSESTAB}{0.40}

\newcommand{\RMCVDPMLPoneSE}{18.0}

\newcommand{\RMCVDPMLPeightSE}{12.8}

\newcommand{\RMCVDPMLPeightMIA}{9.2}

\newcommand{\RMCVDPLRoneSE}{20.2}

\newcommand{\RMCVDPLRoneMIA}{1.8}
\newcommand{\RMCVDPLReightSE}{19.0}

\newcommand{\RMCDPMLPeightEps}{0.86}
\newcommand{\RMCSGDMLPEps}{3.29}

\newcommand{\RMCNAlgosAll}{21}

\newcommand{\RNOrd}{13}
\newcommand{\RNDP}{6}
\newcommand{\RNNoise}{2}
\newcommand{\RSetOrdSEREP}{0.44}
\newcommand{\RSetOrdSEREPLo}{0.30}
\newcommand{\RSetOrdSEREPHi}{0.56}
\newcommand{\RSetOrdSEMEM}{0.32}

\newcommand{\RSetOrdSECMI}{0.27}

\newcommand{\RSetOrdDPSEMEM}{-0.10}

\newcommand{\RSetOrdDPSECMI}{-0.16}

\newcommand{\RSetOrdNoiseSEMEM}{0.24}

\newcommand{\RSetAllSEMEM}{-0.11}

\newcommand{\RSetAllSECMI}{-0.18}

\newcommand{\RWNoisyMLPSE}{8.2}
\newcommand{\RWNoisyMLPMEM}{14.5}

\newcommand{\RWRRLRSE}{14.5}
\newcommand{\RWRRLRMEM}{8.0}

\newcommand{\RWRRLRSTAB}{17.6}

\newcommand{\RDPAllEpsMax}{0.55}
\newcommand{\RNoisyMLPEps}{3.34}

\newcommand{\RDialDepthNninety}{-0.52}

\newcommand{\RDialEpsNninety}{1.00}
\newcommand{\RDialEpsmemmean}{-0.92}
\newcommand{\RDialEpsfcmimean}{-0.12}
\newcommand{\RDialEpsflip}{-0.88}

\newcommand{\RDialNDatasets}{22}
\newcommand{\RDialEpsNlo}{1919}
\newcommand{\RDialEpsNhi}{198}
\newcommand{\RDialEpsMemlo}{0.001}
\newcommand{\RDialEpsMemhi}{0.025}
\newcommand{\RDialDepNlo}{60}
\newcommand{\RDialDepNhi}{531}
\newcommand{\RDialDepMemlo}{0.027}
\newcommand{\RDialDepMemhi}{0.175}

\newcommand{\RNkSignAgree}{13}
\newcommand{\RNkNPairs}{16}
\newcommand{\RNkDatasets}{3}
\newcommand{\RNkFracNonvac}{95}
\newcommand{\RNkTight}{2.8}
\newcommand{\RNkTauProfile}{0.72}
\newcommand{\RIndepCMIMEM}{0.93}
\newcommand{\RSameCMIMEM}{0.94}
\newcommand{\RMIBiasMax}{0.076}
\newcommand{\RMIFloorKthirtytwo}{0.030}
\newcommand{\RMIBiasNullBin}{0.012}
\newcommand{\REMIBiasMax}{0.012}

\newcommand{\RRawOrdSEREP}{0.50}
\newcommand{\RRawOrdSEMEM}{0.35}

\newcommand{\RRawAllSEMEM}{-0.03}

\newcommand{\RLOFOSEREPMin}{0.36}
\newcommand{\RLOFOSEREPMax}{0.49}
\newcommand{\RLOFOSTABREPMin}{0.44}
\newcommand{\RLOFOSTABREPMax}{0.60}
\newcommand{\RLOFONFam}{8}

\newcommand{\RNswOrdSEMEMtwozerozero}{0.42}

\newcommand{\RNswAllSEMEMtwozerozero}{-0.01}
\newcommand{\RNswAllSEMEMtwozerozeroLo}{-0.17}
\newcommand{\RNswAllSEMEMtwozerozeroHi}{0.14}
\newcommand{\RNswAllSECMItwozerozero}{0.20}

\newcommand{\RNswAllSEMIAtwozerozero}{-0.29}

\newcommand{\RNswOrdSEMEMtwozerozerozero}{0.46}

\newcommand{\RNswAllSEMEMtwozerozerozero}{0.13}
\newcommand{\RNswAllSEMEMtwozerozerozeroLo}{-0.06}
\newcommand{\RNswAllSEMEMtwozerozerozeroHi}{0.30}
\newcommand{\RNswAllSECMItwozerozerozero}{0.35}

\newcommand{\RNswAllSEMIAtwozerozerozero}{-0.20}

\newcommand{\RNswNDatasets}{14}
\newcommand{\RNDialNninety}{0.77}
\newcommand{\RNDialmemmean}{-0.94}

\newcommand{\RNDialflip}{0.89}
\newcommand{\RNDialliraadv}{-0.94}

\newcommand{\RNDialNninetyzero}{405}

\newcommand{\RNDialNSRtwofivesix}{50.3}
\newcommand{\RNDialNninetytwofivesix}{1574}

\newcommand{\RNSRDPMLPone}{69.0}
\newcommand{\RNSRDPMLPeight}{16.0}
\newcommand{\RNSRNoisyMLP}{4.8}

\newcommand{\RNSRrhoNninety}{0.74}
\newcommand{\RNSRrhomemmean}{-0.66}
\newcommand{\RNDialNDatasets}{21}
\newcommand{\RMCecmiRho}{0.99}
\newcommand{\RMCecmiNDatasets}{4}
\newcommand{\RMCecmiNonvac}{92}

\newcommand{\REffDpNninety}{1091}
\newcommand{\REffDpMem}{0.019}
\newcommand{\REffDpAcc}{83.0}

\newcommand{\REffOrdinaryNninety}{430}
\newcommand{\REffOrdinaryMem}{0.063}
\newcommand{\REffOrdinaryAcc}{90.4}

\newcommand{\RRatioMEMtwozerozero}{0.22}

\newcommand{\RRatioMIAtwozerozero}{0.04}

\newcommand{\RRatioMEMtwozerozerozero}{0.19}

\newcommand{\RRatioMIAtwozerozerozero}{0.05}
\newcommand{\RDPLRnsrRhoNninety}{0.99}
\newcommand{\RDPLRnsrRhomemmean}{-0.90}
\newcommand{\RDPLRnsrone}{6.62}
\newcommand{\RDPLRnsreight}{0.83}

\newcommand{\RRRflip}{0.27}
\newcommand{\RRRpredFactor}{4.7}
\newcommand{\RRRobsFactor}{4.4}
\newcommand{\RRRobsFactorQone}{1.2}
\newcommand{\RRRobsFactorQthree}{7.7}
\newcommand{\RDriftNStreams}{12}
\newcommand{\RDriftLossreal}{4.7}

\newcommand{\RDriftLossshift}{2.4}

\newcommand{\RDriftLosssynthetic}{3.3}

\newcommand{\RDriftRhoAccAll}{0.46}
\newcommand{\RDriftRhoAccPos}{9}
\newcommand{\RRecentGainreal}{-1.7}
\newcommand{\RRecentGainshift}{+0.8}
\newcommand{\RRecentGainsynthetic}{-6.3}

\newcommand{\RRetrainAllGain}{+7.8}
\newcommand{\RRetrainAllHelps}{94}
\newcommand{\RRiverBeatsRetrain}{1}

\newcommand{\RDepDriftLossRho}{-0.00}
\newcommand{\RDepRetrainGainRho}{-0.11}

\newcommand{\RTuneNDatasets}{8}
\newcommand{\RTuneNLearners}{12}
\newcommand{\RTuneFlipDef}{0.008}

\newcommand{\RTuneSeedDisDef}{0.000}
\newcommand{\RTuneFlipGrid}{0.018}

\newcommand{\RTuneSeedDisGrid}{0.025}
\newcommand{\RTuneFlipUpGrid}{86}
\newcommand{\RTuneFlipPGrid}{3\times10^{-12}}

\newcommand{\RTuneNPairsGrid}{96}
\newcommand{\RTuneFlipRSn}{0.021}

\newcommand{\RTuneSeedDisRSn}{0.034}

\newcommand{\RTuneFlipRSb}{0.018}

\newcommand{\RGainNDatasets}{9}
\newcommand{\RGainGridonetwoeight}{-0.0}
\newcommand{\RWorseGridonetwoeight}{52}
\newcommand{\RGainGridonezerotwofour}{+0.2}

\newcommand{\RGainRSbigonetwoeight}{-0.0}
\newcommand{\RWorseRSbigonetwoeight}{50}
\newcommand{\RGainRSbigonezerotwofour}{+0.3}

\newcommand{\RInflFullBiasGrad}{+2.3}

\newcommand{\RInflFullBiasRR}{-1.1}

\newcommand{\RInflFullBiasOut}{+0.4}
\newcommand{\RInflFullRhoOut}{0.80}

\newcommand{\RInflNPoints}{306}
\newcommand{\RInflCensored}{27}
\newcommand{\RInflMemRho}{-0.57}
\newcommand{\RInflMemN}{306}

\newcommand{\RInflOutEtwo}{$\varepsilon=2$: 21$\times$ predicted, 19$\times$ observed}

\newcommand{\RRawRankRhoMin}{0.80}
\newcommand{\RRawRankRhoMed}{0.98}
\newcommand{\RRawRankTauOverall}{0.88}

\newcommand{\RRawSpreadSE}{5}
\newcommand{\RRawSpreadSTAB}{14}
\newcommand{\RRawSpreadREP}{19}

\newcommand{\RRawSpreadLBLN}{2}

\newcommand{\RRawSpreadMIA}{85}
\newcommand{\RRawSpreadMEM}{20}

\newcommand{\RTTwoMemUp}{27}
\newcommand{\RTTwoMemMed}{-0.007}

\newcommand{\RTTwoMIAUp}{5}
\newcommand{\RTTwoMIAMed}{-0.042}
\newcommand{\RTTwoNPairs}{56}
\newcommand{\RTTwoNDatasets}{8}
\newcommand{\RLBMemErr}{0.024}
\newcommand{\RLBEcmiErr}{0.041}
\newcommand{\RLBInterpTwo}{0.347}

\newcommand{\RUnlNDatasets}{22}
\newcommand{\RUnlNLearners}{21}
\newcommand{\RUnlRhoSTAB}{0.56}
\newcommand{\RUnlRhoREP}{0.57}

\newcommand{\RUnlRhoCMI}{0.41}
\newcommand{\RUnlRhoMIA}{0.18}
\newcommand{\RUnlRhoMEM}{0.46}
\newcommand{\RUnlRhoFRAG}{0.12}
\newcommand{\RUnlSEOrd}{0.23}
\newcommand{\RUnlSEOrdLo}{0.09}
\newcommand{\RUnlSEOrdHi}{0.35}

\newcommand{\RUnlSEAll}{0.09}

\newcommand{\RUnlFreeComp}{0.25}
\newcommand{\RUnlForgetMem}{40}
\newcommand{\RUnlForgetRand}{0}
\newcommand{\RUnlMemOverRand}{1.2}
\newcommand{\RUnlSeedRatio}{0.89}
\newcommand{\RUnlDPLRSeedDis}{49}
\newcommand{\RUnlDPMLPone}{35}
\newcommand{\RUnlRRLR}{23}

\newcommand{\RUnlCART}{4.33}
\newcommand{\RUnlCARTFree}{70}

\newcommand{\RUnlDPLR}{0.06}

\newcommand{\RExUnlCART}{2.4}
\newcommand{\RExForgetCART}{100}
\newcommand{\RExUnlLR}{1.2}
\newcommand{\RExForgetLR}{50}
\newcommand{\RExUnlDPLR}{0.0}
\newcommand{\RExForgetDPLR}{0}

\newcommand{\RUnlDialEps}{-0.88}
\newcommand{\RUnlDialEpsNninety}{0.99}
\newcommand{\RUnlDialNoise}{1.00}

\newcommand{\RNNNDatasets}{8}
\newcommand{\RNNWidthNninety}{0.10}
\newcommand{\RNNWidthMem}{0.75}
\newcommand{\RNNWidthCMI}{0.90}
\newcommand{\RNNWidthMIA}{0.70}
\newcommand{\RNNWidthFlip}{-0.70}

\newcommand{\RNNDropNninety}{-0.90}
\newcommand{\RNNDropMem}{-1.00}
\newcommand{\RNNDropCMI}{-1.00}
\newcommand{\RNNDropMIA}{-1.00}
\newcommand{\RNNDropFlip}{0.65}

\newcommand{\RNNDropUnl}{0.99}

\newcommand{\RNNDropzeroponeNSR}{0.47}

\newcommand{\RNNDropzeropsevenfiveNSR}{2.10}
\newcommand{\RNNWdMemDown}{95}
\newcommand{\RNNWdNDown}{78}

\newcommand{\RRgNDatasets}{13}
\newcommand{\RRgNAlgos}{20}
\newcommand{\RRgNOrd}{12}
\newcommand{\RRgNDP}{6}
\newcommand{\RRgNNoise}{2}

\newcommand{\RRgWorstOrd}{CART}

\newcommand{\RRgRawRankRhoMed}{0.97}

\newcommand{\RRgSpreadSE}{32}

\newcommand{\RRgSpreadREP}{49}

\newcommand{\RRgSpreadMIA}{85}
\newcommand{\RRgSpreadMEM}{26}

\newcommand{\RRgClusterFourMin}{0.24}
\newcommand{\RRgClusterFourMax}{0.74}
\newcommand{\RRgRhoCMIMIA}{0.89}
\newcommand{\RRgRhoRepMIA}{0.23}
\newcommand{\RRgRhoCOMPCMI}{-0.02}

\newcommand{\RRgFragMaxAbs}{0.20}
\newcommand{\RRgUnlRhoSTAB}{0.67}
\newcommand{\RRgUnlRhoREP}{0.51}

\newcommand{\RRgEigVarTwo}{65}
\newcommand{\RRgSetOrdSEREP}{0.41}

\newcommand{\RRgSetOrdSEMEM}{0.48}
\newcommand{\RRgSetOrdSEMEMLo}{0.33}
\newcommand{\RRgSetOrdSEMEMHi}{0.61}
\newcommand{\RRgSetOrdSECMI}{0.33}

\newcommand{\RRgSetOrdDPSEMEM}{-0.14}

\newcommand{\RRgSetOrdDPSECMI}{-0.27}

\newcommand{\RRgSetOrdDPSEMIA}{-0.49}

\newcommand{\RRgSetOrdNoiseSEREP}{0.51}

\newcommand{\RRgSetAllSEMEM}{-0.18}

\newcommand{\RRgSetAllSECMI}{-0.33}

\newcommand{\RRgEffDpNninety}{1071}
\newcommand{\RRgEffDpMem}{3.0}

\newcommand{\RRgEffOrdNninety}{144}
\newcommand{\RRgEffOrdMem}{10.2}

\newcommand{\RRgDialNDatasets}{8}

\newcommand{\RRgDialDropMem}{-1.00}

\newcommand{\RRgDialDropUnl}{0.95}
\newcommand{\RRgDialEpsNninety}{1.00}

\newcommand{\RRgDialEpsMIA}{-0.72}

\newcommand{\RRgDialNoiseCMI}{-0.97}
\newcommand{\RRgDialNoiseMIA}{-0.86}
\newcommand{\RRgDialNoiseFlip}{1.00}
\newcommand{\RRgDialNoiseUnl}{1.00}
\newcommand{\RRgDialWidthNninety}{-0.25}
\newcommand{\RRgDialWidthMem}{-0.90}

\newcommand{\RRgDialWidthMIA}{-0.90}

\newcommand{\RRgDialEpsNlo}{2044}
\newcommand{\RRgDialEpsNhi}{36}

\newcommand{\RRgDialDepNlo}{60}
\newcommand{\RRgDialDepNhi}{294}
\newcommand{\RRgDialDepMemlo}{3.2}
\newcommand{\RRgDialDepMemhi}{27.4}
\newcommand{\RRgWdMemDown}{97}
\newcommand{\RRgWdNDown}{83}

\newcommand{\RRgNSRRhoEps}{0.99}

\newcommand{\RRgInflRho}{0.87}

\newcommand{\RRgInflBiasLab}{+0.9}
\newcommand{\RRgInflBiasOut}{+0.0}

\newcommand{\RRgNswOrdSEMEMtwozerozero}{0.44}

\newcommand{\RRgNswAllSEMEMtwozerozero}{-0.21}

\newcommand{\RRgNswOrdSEMEMtwozerozerozero}{0.52}

\newcommand{\RRgNswAllSEMEMtwozerozerozero}{-0.11}

\newcommand{\RRgNswRatioMemtwozerozerozero}{0.32}
\newcommand{\RRgNswNDatasets}{8}
\newcommand{\RRgDPAllEpsMax}{0.23}
\newcommand{\RRgFracBoundNonvac}{90}
\newcommand{\RRgBoundTight}{2.2}
\newcommand{\RRgBoundOrderRho}{0.93}
\newcommand{\RRgBoundHolds}{100}

\newcommand{\RRgLBFloor}{0.92}
\newcommand{\RRgLBOutMin}{0.97}
\newcommand{\RRgLBInterpMemMin}{1.02}

\newcommand{\RRgUnlBest}{DP-RF($\varepsilon{=}1$)}
\newcommand{\RRgUnlWorst}{LapLabel-Ridge}

\newcommand{\RRgUnlForgetMem}{80}
\newcommand{\RRgUnlSeedRatio}{0.55}

\newcommand{\RRgTuneSeedDisDef}{3.91}

\newcommand{\RRgTuneFlipUpGrid}{60}
\newcommand{\RRgTuneFlipPGrid}{1\times10^{-1}}

\newcommand{\RRgTuneSeedDisRSn}{14.98}
\newcommand{\RRgTuneFlipUpRSn}{75}
\newcommand{\RRgTuneFlipPRSn}{3\times10^{-3}}
\newcommand{\RRgGainGridonetwoeight}{+0.3}

\newcommand{\RRgGainGridonezerotwofour}{+0.2}

\newcommand{\RRgTTwoMemUp}{34}
\newcommand{\RRgTTwoMIAUp}{47}

\newcommand{\RRgDriftNStreams}{10}

\newcommand{\RRgRecentGainreal}{-6.4}

\newcommand{\RRgRetrainHelps}{89}
\newcommand{\RRgRetrainGain}{+11.2}
\newcommand{\RRgRiverBeats}{0}
\newcommand{\RRgRetrainHelpsreal}{92}
\newcommand{\RRgRetrainGainreal}{+20.4}
\newcommand{\RRgDriftNreal}{4}

\newcommand{\RRgBestWinreal}{4096}

\newcommand{\RRgDepDriftRho}{0.25}
\newcommand{\RRgCondRhoMed}{0.21}

\newcommand{\RRgBudRho}{0.15}

\newcommand{\RRgClsTauOverall}{0.77}
\newcommand{\RRgClsTauMed}{0.59}
\newcommand{\RRgClsNPairs}{18}

\newcommand{\RRgExRidgeFlip}{0.9}
\newcommand{\RRgExRidgeMem}{4.4}

\newcommand{\RRgExCARTFlip}{18.9}
\newcommand{\RRgExCARTMem}{67.6}
\newcommand{\RRgExCARTMIA}{49.9}

\newcommand{\RRgExDPSSPFlip}{0.5}
\newcommand{\RRgExDPSSPMem}{2.7}

\newcommand{\RSeedNDatasets}{8}

\newcommand{\RSeedTauOverall}{0.91}
\newcommand{\RSeedTauAxisMin}{0.25}
\newcommand{\RSeedTauAxisMed}{0.84}

\newcommand{\RSeedOrdSEMEMMin}{0.43}
\newcommand{\RSeedOrdSEMEMMax}{0.56}

\newcommand{\RSeedAllSEMEMMin}{-0.12}
\newcommand{\RSeedAllSEMEMMax}{-0.03}

\newcommand{\RSeedSignAgree}{17}
\newcommand{\RSeedNCorr}{18}
\newcommand{\RSeedRouteGapMin}{0.56}
\newcommand{\RSeedRgNDatasets}{8}

\newcommand{\RSeedRgTauOverall}{0.95}
\newcommand{\RSeedRgTauAxisMin}{0.58}
\newcommand{\RSeedRgTauAxisMed}{0.90}

\newcommand{\RSeedRgOrdSEMEMMin}{0.39}
\newcommand{\RSeedRgOrdSEMEMMax}{0.43}

\newcommand{\RSeedRgAllSEMEMMin}{-0.27}
\newcommand{\RSeedRgAllSEMEMMax}{-0.21}

\newcommand{\RSeedRgSignAgree}{18}
\newcommand{\RSeedRgNCorr}{18}
\newcommand{\RSeedRgRouteGapMin}{0.62}

\newcommand{\RSvmNDatasets}{22}
\newcommand{\RSvmBoundedMem}{0.17}
\newcommand{\RSvmBoundedTop}{66}
\newcommand{\RSvmBoundedUnl}{0.54}
\newcommand{\RSvmBoundedSelf}{31}
\newcommand{\RSvmBoundedShare}{21}
\newcommand{\RSvmMarginMem}{0.02}
\newcommand{\RSvmMarginTop}{11}
\newcommand{\RSvmMarginUnl}{0.15}
\newcommand{\RSvmMarginSelf}{0}
\newcommand{\RSvmMarginShare}{25}
\newcommand{\RSvmMisMem}{0.11}
\newcommand{\RSvmMisTop}{14}
\newcommand{\RSvmMisUnl}{0.37}
\newcommand{\RSvmMisSelf}{0}
\newcommand{\RSvmMisShare}{9}
\newcommand{\RSvmNonMem}{0.00}
\newcommand{\RSvmNonTop}{9}
\newcommand{\RSvmNonUnl}{0.01}
\newcommand{\RSvmNonSelf}{0}
\newcommand{\RSvmNonShare}{45}

\newcommand{\RCfNSettings}{13}
\newcommand{\RCfWidthNninetyRho}{0.40}
\newcommand{\RCfWidthNninetyLo}{1342}
\newcommand{\RCfWidthNninetyHi}{1442}

\newcommand{\RCfWidthMemLo}{20.2}
\newcommand{\RCfWidthMemHi}{40.2}

\newcommand{\RCfWidthMIALo}{17.2}
\newcommand{\RCfWidthMIAHi}{32.1}

\newcommand{\RCfWidthAccLo}{36.0}
\newcommand{\RCfWidthAccHi}{40.5}

\newcommand{\RCfDropNninetyLo}{1278}
\newcommand{\RCfDropNninetyHi}{1121}

\newcommand{\RCfDropMemLo}{36.4}
\newcommand{\RCfDropMemHi}{22.3}

\newcommand{\RCfDropMIALo}{29.7}
\newcommand{\RCfDropMIAHi}{21.9}

\newcommand{\RCfWdMemDown}{4}
\newcommand{\RCfWdNDown}{4}
\newcommand{\RCfWdPairs}{4}
\newcommand{\RCfInfldpeight}{2.9}

\newcommand{\RCfInfldpone}{16}

\newcommand{\RCfUnlRatioMin}{0.16}
\newcommand{\RCfUnlRatioMax}{1.12}
\newcommand{\RCfUnlRatioMed}{0.90}

\newcommand{\RCfwonesixclipmemmean}{6.1}

\newcommand{\RCfwonesixcliptestacc}{27.7}

\newcommand{\RCfwonesixdponememmean}{1.1}

\newcommand{\RCfwonesixdponesigma}{13.85}

\newcommand{\RCfwonesixdpeightmemmean}{5.4}

\newcommand{\RCfwonesixdpeightsigma}{2.12}

\newcommand{\RCfwonesixmemmean}{28.3}

\newcommand{\RCfwonesixtestacc}{38.1}

\newcommand{\ExLRN}{211}
\newcommand{\ExLRFlip}{0.4}
\newcommand{\ExLRDis}{10.9}
\newcommand{\ExLRMem}{7.3}

\newcommand{\ExLRMIA}{13.5}

\newcommand{\ExCARTN}{730}
\newcommand{\ExCARTFlip}{8.0}
\newcommand{\ExCARTDis}{21.3}
\newcommand{\ExCARTMem}{17.2}

\newcommand{\ExCARTMIA}{14.2}

\newcommand{\ExDPLRN}{1733}
\newcommand{\ExDPLRFlip}{0.0}
\newcommand{\ExDPLRDis}{1.2}
\newcommand{\ExDPLRMem}{0.7}

\newcommand{\ExDPLRMIA}{0.0}

\newcommand{\ExCARTMemRatio}{2.4}
\newcommand{\ExCARTNRatio}{3.5}
\newcommand{\ExDPLRMemFactor}{11}
\newcommand{\ExDPLRNRatio}{8.2}

\newcommand{\Sref}[1]{Supplementary Material, Sect.~\ref{S-#1}}
\newcommand{\Stab}[1]{Supplementary Table~\ref{S-#1}}
\newcommand{\Sfig}[1]{Supplementary Fig.~\ref{S-#1}}
\newcommand{\ours}{$^\dagger$}
\newcommand{\repourl}{\url{https://github.com/nnikolaou/learning_algorithms_data_dependence_profiles}}
\newtheorem{proposition}{Proposition}
\newtheorem{corollary}{Corollary}
\newtheorem{definition}{Definition}
\theoremstyle{remark}
\newtheorem*{example}{Running example}
\setlist{itemsep=1pt,topsep=2pt}
\title{Data-dependency profiles of learning algorithms\\ and two ways to forget your training set}
\author{Nikolaos Nikolaou\\\small Department of Physics \& Astronomy, University College London, London, UK\\\small \texttt{n.nikolaou@ucl.ac.uk}}
\date{}

\begin{document}
\maketitle

\begin{abstract}
Learning theory offers many ways of saying that an algorithm ``does not depend much on its training sample'': stability, replicability, differential privacy (DP), conditional mutual information (CMI), compression, memorisation, robustness to dropping data and the cost of unlearning an example. Do these data-dependency notions agree in practice for commonly used learning algorithms, and does depending little on the data always mean needing fewer data? We measure these notions side-by-side, picking one CPU-cheap proxy for each, for classification (\RNAlgos{} learners on \RNDatasets{} binary and \RMCNDatasets{} multi-class tabular datasets) and regression (20 learners, 13 datasets), and summarise each learner by a \emph{data-dependency profile}. Stability, replicability, CMI and memorisation form one cluster; compression and drop-robustness are separate axes. The main finding is that there are \emph{two routes to low data dependency}. Reducing capacity lowers dependency and makes learning saturate sooner. Injecting noise also lowers dependency but slows learning, in proportion to the noise-to-signal ratio of training, whether or not the noise carries a privacy guarantee. Pooling learners that took different routes therefore hides the relation between dependency and sample efficiency. Within-family dials (one hyperparameter turned at a time), including in a convolutional network on CIFAR-10 images, support this. Unlearning cost belongs to the stability cluster, yet it divides the noise route: with output perturbation, deleting an example is nearly free; with per-example noise, as in noisy gradient descent, it costs as much as re-seeding. Privacy audits require a new random seed for every model, and CMI bounds are informative, unlike compression bounds.
\end{abstract}

\noindent\textbf{Code and results:} {\small\urlstyle{same}\repourl}


% =====================================================================================================
\section{Introduction}\label{sec:intro}
Suppose we train a spam filter on 200 labelled emails. A colleague then trains the same algorithm on 200 \emph{different} emails from the same mailbox. How different will the two filters be? Would the filter change if a single email in our training set were replaced by another? Could someone who has access to the filter tell whether a particular email was used to train it? If a user asks for their email to be deleted, how much would the filter change were we to retrain it without that email? And would the filter have been much worse had we only had 100 emails, or much better had we had 2000? All of these questions ask, in one way or another, how much a learning algorithm \emph{depends} on the particular sample it is trained on.

Learning theory has given each of these questions a precise form, and each precise form has its own literature. \emph{Algorithmic stability} asks how much the learned hypothesis changes when one training example is replaced \citep{bousquet2002stability,kutin2002almost}. \emph{Replicability} asks whether two runs on independent samples return the same hypothesis when they share their internal randomness (e.g. the same random seed) \citep{impagliazzo2022reproducibility}. \emph{Differential privacy} bounds the influence any one example can have on the distribution of the output. \emph{Conditional mutual information} (CMI) measures how much the output reveals about which examples were used for training \citep{steinke2020cmi,harutyunyan2021fcmi}. \emph{Sample compression} asks whether a few examples suffice to determine the hypothesis \citep{littlestone1986relating,moran2016sample}. \emph{Memorisation} measures how much more often a model classifies an example correctly when that example is in its training set than when it is not \citep{feldman2020does,feldman2020neural}, \emph{finite-sample robustness} asks whether dropping a handful of examples overturns a conclusion, such as the sign of an estimated effect \citep{broderick2020automatic}, and \emph{machine unlearning} asks how to make a trained model behave as if an example had never been seen \citep{cao2015towards,ginart2019making,bourtoule2021machine}. Several of these notions are known to be related---replicability, DP and global stability are deeply connected \citep{bun2023stability}, CMI is bounded for compression schemes and for DP algorithms \citep{steinke2020cmi}, and private learnability is equivalent to online learnability \citep{alon2019private,bun2020equivalence}---but almost all of these connections are worst-case statements about idealised algorithms.

Practitioners, on the other hand, meet these notions one at a time, and usually through a single model family: memorisation in deep networks \citep{feldman2020neural}, privacy audits of DP-SGD \citep{jagielski2020auditing,carlini2022lira}, learning curves of classical learners \citep{mohr2022lcdb,viering2022shape}. So for the algorithms that are actually used, we do not know (a) whether the different notions of dependency agree with each other, (b) whether depending little on the training data goes together with needing little of it, and (c) which of the theoretical bounds are informative at realistic sample sizes. In this work we address all three by measuring every notion on the same learners and datasets.

Our main message is that \emph{there are two routes to low data dependency}, and that they have opposite consequences for sample efficiency. In other words, there are two ways for a learner to ``forget'' its training set. A learner can depend little on its data because it has little capacity---it cannot represent much of what it sees, whether because its hypothesis class is small or because explicit regularisation such as weight decay restricts it---in which case its learning curve also saturates quickly. Or it can depend little on its data because noise has been injected into its training---as differential privacy requires, but also as label randomisation or noisy gradients do without any guarantee---in which case it needs \emph{more} data to reach a given accuracy. Put simply, the first kind of learner is cheap in data and the second is expensive. A study that pools both kinds can therefore find no relation at all between dependency and sample efficiency, even though a clear relation holds within each kind.

\paragraph{What is known and what is new.} Parts of this picture are well known, so it is worth stating them clearly. That privacy noise costs accuracy, and hence samples, is the privacy--utility trade-off, made precise by excess-risk bounds and matching lower bounds for private learning and estimation \citep{chaudhuri2011dperm,bassily2014private,karwa2018finite}. That a smaller hypothesis class both depends less on its sample and needs fewer samples is classical capacity theory \citep{anthony1999neural,steinke2020cmi}, and that accurate learning on long-tailed data requires memorising rare examples was shown by \citet{feldman2020does}. Each of these results, however, concerns one notion of dependency and one kind of learner at a time. What they leave open is how the many notions relate to each other and to sample efficiency across commonly used learners, and therefore what a comparison of different learners should expect to find. This gap is what our contributions, listed below, address.

\begin{example}
We will use the spam filter as a running example throughout the paper (it is the \emph{spambase} task of our benchmark, Sect.~\ref{sec:design}), comparing three learners trained on $n=200$ emails: logistic regression (LR), a fully grown decision tree (CART) and an $\varepsilon$-differentially private logistic regression with $\varepsilon = 1$ (DP-LR), which adds calibrated noise to the trained weights. The tree is the high-capacity learner, DP-LR the noisy one, and LR sits in between. We will see that CART and DP-LR depend on their data in very different degrees, and that they also need very different amounts of it (Box~1 in Sect.~\ref{sec:profiles} gives their profiles and shows how to read them).
\end{example}

\begin{table}[!tb]\centering\scriptsize
\caption{Summary of findings. Checks: B = supported by the 95\% dataset-bootstrap interval (for claims that two notions belong to the same cluster, it excludes zero; for claims that two notions belong to separate clusters, it contains zero and the correlation is small); A = holds without the DP and noise learners; M = holds on multi-class tasks; N = holds at larger training sizes; R = stable across independent supersamples; S = holds on two further train/test splits (Sect.~\ref{sec:res-robust}); D = reproduced by a within-family dial, i.e.\ one hyperparameter of one learner turned step by step with all else fixed (Sect.~\ref{sec:res-routes}); G = holds for regression (Sect.~\ref{sec:regression}). N@90: training size at which a learner reaches 90\% of its own plateau accuracy gain (Table~\ref{tab:taxonomy}). \ours{} marks results proposed in this paper.}\label{tab:summary}
\begin{tabular}{@{}p{6.0cm}p{6.0cm}l@{}}\toprule
Claim & Key evidence & Checks\\\midrule
Stability, replicability, f-CMI and memorisation form one cluster; membership leakage joins partly & pairwise $\rho$ \RClusterFourMin--\RClusterFourMax; CMI--MIA \RRhoCMIMIA, REP--MIA \RRhoRepMIA & B, A, M, N, R, S, G\\
Compression size and drop-robustness are separate axes & COMP--CMI $\rho=\RRhoCOMPCMI$; $|\rho(\text{FRAG},\cdot)|\le\RFragMaxAbs$ & B, M, G\\
Ordinary learners: sample efficiency goes with low dependency & SE--REP $\rho=\RSetOrdSEREP$, SE--MEM \RSetOrdSEMEM{} & B, M, N, D, S, G\\
Noise lowers dependency but slows learning, hiding the relation when pooled, from $n_0=200$ to $2000$\ours & all learners SE--MEM \RNswAllSEMEMtwozerozero{} ($n_0=200$), \RNswAllSEMEMtwozerozerozero{} ($n_0=2000$); DP-LR $\varepsilon$ dial & B, M, N, D, S, G\\
The noise route is governed by the noise-to-signal ratio, not by privacy\ours & $\rho(\log\text{NSR},\text{N@90})=\RNSRrhoNninety$ (gradient noise), \RDPLRnsrRhoNninety{} (output perturbation); MEM vs.\ observed sample cost $\rho=\RInflMemRho$ across mechanisms & D\\
Interpolation forces dependency on rare examples; DP caps it\ours & Proposition~\ref{prop:single}; measured MEM within \RLBMemErr{} of theory & --\\
Inside a neural family, weight decay follows the capacity route; width adds information-type dependency without sample cost; dropout lowers it at little sample cost but raises unlearning cost\ours & weight decay: MEM down in \RNNWdMemDown\%; $\rho(H,\text{MEM})=\RNNWidthMem$, $\rho(H,\text{N@90})=\RNNWidthNninety$; $\rho(p,\text{MEM})=\RNNDropMem$, $\rho(p,\text{UNL})=\RNNDropUnl$ & D\\
The same holds in a convolutional network on CIFAR-10 images, where DP-SGD pays for its low dependency with training images\ours & weight decay: MEM and N@90 down at \RCfWdMemDown{} of \RCfWdPairs{} widths; MEM rises monotonically with width $c$; DP-SGD at $\varepsilon=8$ needs $\RCfInfldpeight\times$ the images of its twin & D\\
Unlearning cost joins the stability cluster; output perturbation makes deletion nearly free, per-example noise makes it as costly as re-seeding\ours & UNL--STAB $\rho=\RUnlRhoSTAB$, UNL--REP \RUnlRhoREP; UNL/seed-only disagreement $\approx$\RUnlSeedRatio{} for per-example noise & D, G\\
Compression size tracks sample efficiency & SE--COMP $\rho=\RRhoSECOMP$ [\RBSSECOMPLo, \RBSSECOMPHi] & B, A, M, G\\
DP guarantees survive a likelihood-ratio audit only with fresh randomness & max $\hat\varepsilon_{\mathrm{lb}}$ of \RNDP{} DP learners \RDPAllEpsMax; 1.96 at $\varepsilon=1$ with a fixed seed & M, G\\
f-CMI bounds are informative; compression and margin bounds are vacuous & non-vacuous in \RFracCMINonvacuous\% of cells, $\approx$\RMedTightness$\times$ gap & M, N, R, G\\
\bottomrule
\end{tabular}
\end{table}

\paragraph{Contributions.} Our contributions are the following.
\begin{enumerate}
\item A CPU-only measurement framework that estimates one empirical proxy for each of nine notions of sample dependency (five of them new or adapted here: compression size, label-noise robustness, drop-robustness, unlearning cost, and a multi-class correction of the CMI estimator), and summarises each learner as a rank-based and an effect-size \emph{data-dependency profile} (Sect.~\ref{sec:framework}). The accompanying code (\repourl) reproduces every number in the paper.
\item An empirical map of \RNAlgos{} learners on \RNDatasets{} binary and \RMCNDatasets{} multi-class tasks, showing which notions agree (one stability/information cluster) and which do not (compression, drop-robustness) (Sect.~\ref{sec:res-structure}).
\item The two-routes finding: capacity and noise push sample efficiency in \emph{opposite} directions, so that pooling learners of both kinds can hide the relation completely---a Simpson-type effect that explains why studies of dependency vs.\ sample efficiency can disagree and that, as far as we know, has not been documented empirically before. We show it with and without DP and non-DP noise learners, on multi-class tasks, across training sizes from 200 to 2000, and within single model families through \emph{dials}---one knob of one learner, such as a tree's depth or a privacy level, turned step by step with everything else fixed, i.e.\ a controlled one-hyperparameter sweep---for capacity, privacy, noise scale, width, weight decay and dropout, and inside a convolutional network on CIFAR-10 images; together with a deliberately simple formal account that assembles known sample-complexity lower bounds (the privacy bound has the known order for private mean estimation \citep{karwa2018finite} and is proved only to keep the paper self-contained) and adds exact dependency values on rare examples, which we also use to check our estimators (Sects.~\ref{sec:formal} and \ref{sec:res-routes}).
\item The finding that the noise route is governed by the \emph{noise-to-signal ratio} of training rather than by privacy (label randomisation and non-private gradient noise behave like DP learners of similar ratio), and a common scale for different noise mechanisms: their noise-to-signal ratios, converted into the sample-size inflation they predict and compared with the inflation observed on learning curves (Sect.~\ref{sec:res-routes}).
\item An \emph{unlearning-cost} axis: how much a model would have to change to honour a deletion request, for random and for the most memorised examples. It shows that the noise route splits according to how the noise is drawn, and connects the profiles to machine unlearning (Sects.~\ref{sec:res-unlearning} and \ref{sec:discussion}).
\item A complete replication for regression, with regression analogues of every proxy defined here (prediction distances in place of flips, $R^2$ in place of accuracy, and a thresholded loss-based CMI), on \RRgNDatasets{} tasks and \RRgNAlgos{} learners, under every scenario of the classification study (Sect.~\ref{sec:regression}).
\item Practical checks of the theory: privacy audits need fresh randomness, and CMI bounds are informative while compression and margin bounds are not (Sect.~\ref{sec:res-theory}).
\end{enumerate}
Table~\ref{tab:summary} lists all findings and the robustness checks each one passes. In tables and figures, \ours{} marks methods and results proposed in this paper.

The paper is structured as follows. In Sect.~\ref{sec:background} we introduce the notions of sample dependency we study, their known theoretical connections and related empirical work. Sect.~\ref{sec:framework} turns each notion into a measurable proxy and explains how proxies are combined into profiles. Sect.~\ref{sec:formal} gives a formal account of the two routes. Sect.~\ref{sec:design} describes the experimental design, and Sect.~\ref{sec:results} presents the results for classification. Sect.~\ref{sec:regression} repeats the whole study for regression. Sect.~\ref{sec:discussion} discusses what the results mean for theory and practice, and their limitations, and Sect.~\ref{sec:conclusion} concludes. Studies of the procedure around a learner---tuning, matched compute, imperfect data and retraining under drift, including four real regression streams---are less central to our story; we summarise them in Sect.~\ref{sec:res-procedure} and report them in full in the Supplementary Material, which also contains the full methods and all additional results.

% =====================================================================================================
\section{Background}\label{sec:background}
In the current section we introduce the notions of sample dependency that the rest of the paper is about, the theory that connects them, and the empirical work closest to ours. We keep the presentation informal where possible, and give the precise version of each notion as it is measured in Sect.~\ref{sec:framework}.

\subsection{Setting and notation}\label{sec:notation}
Throughout most of this work we will be focusing on supervised classification, for ease of exposition; Sect.~\ref{sec:regression} shows how everything carries over to regression. A learning algorithm $A$ receives a training sample $S=(z_1,\dots,z_n)$ of $n$ examples $z_i=(x_i,y_i)$ drawn i.i.d.\ from an unknown distribution $\mathcal D$, together with some internal randomness $R$ (a random seed, which controls e.g.\ bootstrap samples or weight initialisation), and returns a hypothesis\footnote{A.k.a.\ ``model'' or ``classifier''. We use ``learner'' for the algorithm $A$ and ``model'' for its output $f$.} $f=A(S,R)$. The hypothesis maps inputs to labels; its \emph{test error} is its error rate on new examples from $\mathcal D$, and its \emph{generalisation gap} is the difference between test and training error.

Many of the notions below compare the outputs of $A$ on two \emph{neighbouring} samples, i.e.\ samples that differ in a single example. Others use a \emph{supersample}: $2n$ examples arranged in $n$ pairs, from which the training set is formed by picking one example of each pair at random. We write $U_i\in\{0,1\}$ for the choice made in pair $i$ (the selection variables) and $\tilde Z$ for the supersample. In plain terms, a supersample pairs every example with another example that could have been in the training set instead, which lets us ask how much the model tells us about which example of each pair it was trained on.

\subsection{Notions of sample dependency}\label{sec:notions}
Let us now briefly introduce the main notions of sample dependency. For each one we give the definition, then the same idea in plain terms, and then what it would mean for the spam filter of our running example.

\paragraph{Stability.} An algorithm is (hypothesis-) stable if replacing one training example changes its predictions little, on average over examples and test points \citep{bousquet2002stability,kutin2002almost}. In other words, a stable learner does not ``notice'' any single training example much. For the spam filter, stability asks: if one of the 200 training emails were swapped for another, how many future emails would be classified differently?

\paragraph{Replicability.} An algorithm is replicable if, run twice on two \emph{independent} samples with the same internal randomness, it returns the same hypothesis with high probability \citep{impagliazzo2022reproducibility}. Unlike stability, which perturbs one example, replicability replaces the whole sample. For the spam filter, it asks whether our filter and our colleague's filter---trained on different emails, but with the same seed---agree.

\paragraph{Differential privacy.} An algorithm is $\varepsilon$-differentially private if, for any two neighbouring samples, the probability of any output changes by at most a factor $e^\varepsilon$. Put simply, the output distribution barely depends on whether any one example was used. Unlike stability, DP is a property of the whole \emph{distribution} of outputs, so it can only hold for randomised algorithms. For the spam filter, DP guarantees that the filter does not reveal (beyond a factor $e^\varepsilon$) whether a particular email was in its training set.

\paragraph{Conditional mutual information.} The CMI of an algorithm is the mutual information between its output and the selection variables $U$ of a supersample, given the supersample \citep{steinke2020cmi}. Its functional version (f-CMI) uses the predictions of the model on the supersample instead of the model itself \citep{harutyunyan2021fcmi}, and its loss-based version uses only the losses \citep{hellstrom2022ecmi}. In plain terms, CMI counts how many bits the trained model leaks about \emph{which} examples it was trained on. A key point, which will play a major role later, is that CMI also bounds the generalisation gap: a model that reveals little about its training set cannot have overfitted it much.

\paragraph{Membership inference.} A membership-inference attack (MIA) tries to tell, from a model's output on an example, whether that example was in the training set \citep{shokri2017membership,carlini2022lira}. Its success is usually summarised by the \emph{membership advantage} of \citet{yeom2018privacy}: the attack's true-positive rate minus its false-positive rate. Membership advantage is an empirical counterpart of DP and CMI: an $\varepsilon$-DP algorithm has membership advantage at most $e^\varepsilon-1$ \citep{yeom2018privacy}, and CMI is closely related to it. As our proxy we use the strongest standard attack, the likelihood-ratio attack (LiRA) of \citet{carlini2022lira},\footnote{We use LiRA in its online form, with the models of the supersample experiment (Sect.~\ref{sec:proxies}) as shadow models. For each example and each trained model, the attack fits a Gaussian to the logit of the model's confidence in the example's true label over the other models that were trained \emph{with} the example, and another over those trained \emph{without} it, and scores membership by the log-likelihood ratio of the two. In regression, $\exp(-\text{squared error})$ takes the place of the confidence (Sect.~\ref{sec:reg-proxies}).} and summarise it over all decision thresholds rather than at a single one. We call the result the \emph{LiRA advantage}: the attack's area under the ROC curve, averaged over the trained models, minus $0.5$. In plain terms, both advantages are 0 when the attack does no better than random guessing; the LiRA advantage reaches 0.5, and the membership advantage 1, when the attack tells members from non-members perfectly. Membership inference is also how DP guarantees are \emph{audited} in practice \citep{jagielski2020auditing}: a strong attack yields a lower bound $\hat\varepsilon_{\mathrm{lb}}$ on the true privacy level.

\paragraph{Sample compression.} An algorithm admits a compression scheme of size $k$ if its hypothesis can be reconstructed from only $k$ of its training examples \citep{littlestone1986relating,moran2016sample}. Small compression sets imply generalisation, because the remaining examples act as a test set\footnote{They do so implicitly: no examples are actually set aside. Since the hypothesis is determined by the $k$ kept examples alone, it does not depend on the other $n - k$ training examples, so its error on them is an unbiased estimate of its true error, just as on an independent test set. Because the compression set is not known in advance, the bound pays for this with a union bound over all $n \choose k$ possible choices of the $k$ kept examples, which is why it is informative only when $k \ll n$.} \citep{graepel2005pac}. For the spam filter, compression asks how few of the 200 emails we would need to keep to rebuild (nearly) the same filter.

\paragraph{Memorisation.} The memorisation score of an example is the difference between the probability that the model classifies it correctly when it is in the training set and when it is not \citep{feldman2020does}. In other words, an example is memorised if the model gets it right only because it has seen it. \citet{feldman2020does} showed that on long-tailed data, where many sub-populations are seen only once, accurate learners \emph{must} memorise. For the spam filter, a memorised email would be an unusual email (say, a rare scam template) that the filter classifies correctly only when it was in its training set.

\paragraph{Robustness to dropping data.} Finally, \citet{broderick2020automatic} ask whether dropping a small fraction of the training data can overturn a conclusion, such as the sign or significance of an estimated effect. For a classifier, the natural analogue is predictive performance: we ask how much accuracy is lost when the most influential examples are dropped \citep{koh2017understanding}.

\paragraph{Unlearning cost.} Machine unlearning asks how to make a trained model behave as if a given example had never been in its training set \citep{cao2015towards,ginart2019making}. The gold standard is exact unlearning: retraining from scratch without the example. Approximate methods try to get close to this more cheaply, and \emph{certified} unlearning requires the result to be nearly indistinguishable, in distribution, from the retrained model \citep{guo2020certified,sekhari2021remember}---a condition that has the same form as differential privacy. In plain terms, the more a model depends on an example, the more work it takes to make it forget that example. For the spam filter, the unlearning cost asks: if a user asks for their email to be deleted, how much would the filter change were we to retrain it without that email?

\paragraph{Sample efficiency.} The last notion is not a dependency notion, but the one we will relate all others to. A learner is sample-efficient if its learning curve---test accuracy as a function of $n$---rises quickly towards its plateau \citep{viering2022shape}; we then say that learning \emph{saturates} quickly. We measure this with N@90, the training size at which a learner reaches 90\% of its own plateau gain in accuracy (Sect.~\ref{sec:proxies}), an empirical, learner-specific analogue of the sample complexity $n_\eta$ of learning theory, read off a learning curve as in learning-curve benchmarks \citep{mohr2022lcdb}. For the spam filter, it asks how many emails we need before the filter is nearly as good as it will ever get.

\subsection{What theory says about how these notions relate}\label{sec:theory-links}
The notions above are not independent. Stability implies generalisation \citep{bousquet2002stability}, and stability, not uniform convergence, characterises learnability in general settings \citep{shalev2010learnability}; \citet{elisseeff2005randomized} extend stability to randomised algorithms such as bagging. Replicability, DP and global stability are equivalent in the sense that a class is learnable under one if and only if it is learnable under the others \citep{bun2023stability}, and private learnability is equivalent to online learnability \citep{alon2019private,bun2020equivalence}. CMI unifies several of these: it is small for algorithms with small compression schemes, for DP algorithms, and for empirical risk minimisation over classes of small VC dimension \citep{steinke2020cmi}, and it bounds the generalisation gap \citep{xu2017information,harutyunyan2021fcmi}. Memorisation, finally, is necessary for accuracy on long-tailed data \citep{feldman2020does}.

Two features of these results are worth stressing, because they motivate our study. First, most are statements about the \emph{existence} of an algorithm with a property, or about worst-case bounds; they say little about the \emph{degree} to which the learners we actually use have each property. Second, they are mostly silent on sample efficiency: knowing that a learner is stable or private does not tell us whether it needs more or fewer examples than another learner.

\subsection{Related empirical work}\label{sec:related}
Empirically, \citet{feldman2020neural} estimate memorisation and influence for deep networks, and privacy audits lower-bound $\varepsilon$ through membership inference \citep{jagielski2020auditing,carlini2022lira}. Learning-curve databases study sample efficiency \citep{mohr2022lcdb,viering2022shape}, and tabular benchmarks compare accuracy across learner families \citep{fernandez2014hundreds,grinsztajn2022tree,mcelfresh2023neural}; \citet{ng2001discriminative} is a classical precursor on the sample efficiency of generative and discriminative classifiers. Model selection is known to add variance, \citet{dehghani2022efficiency} warn that efficiency comparisons depend on the cost metric, and streaming learners address drift by adapting continuously \citep{montiel2021river}. Closest in spirit are large-scale empirical studies of \emph{generalisation measures}, which correlate many complexity measures with the generalisation gap of deep networks \citep{jiang2020fantastic,dziugaite2020search}, and work linking overfitting to membership inference \citep{shokri2017membership,yeom2018privacy}. These studies relate one or two notions to generalisation; to the best of our knowledge, none measures the full range of dependency notions above on the same learners, relates them to each other and to sample efficiency across learner families, or studies how the procedure around a learner changes them.

% =====================================================================================================
\section{From notions to measurements}\label{sec:framework}
In the last section, we introduced the notions of sample dependency informally. We will now turn each of them into a quantity that can be estimated cheaply on a CPU, and explain how the resulting numbers are combined into a profile for each learner.

\subsection{Proxies}\label{sec:proxies}
For each notion we estimate one headline \emph{proxy}, oriented so that lower values mean less data-dependent (Table~\ref{tab:taxonomy}). The proxies come in two tiers, which differ in cost.
\begin{itemize}
\item \emph{Tier-1 proxies} (SE, STAB, REP, COMP, LBLN) need only repeated training on subsamples. They are computed at a training size of $n_0=\RNzero$, except for SE, which comes from a full learning curve.
\item \emph{Tier-2 proxies} (CMI, MIA, MEM, FRAG, and UNL, which reuses their memorisation scores) all come from a single supersample experiment per (dataset, learner) pair: $2n_0$ examples in $n_0$ pairs, $K=\RSSDraws$ random selections of one example per pair, and one model trained per selection. Crucially, every model is trained with \emph{fresh} internal randomness; we will see in Sect.~\ref{sec:res-theory} why this matters. The number of selections, $K=\RSSDraws$, trades cost, which grows linearly with $K$, against precision. In plain terms, each example is then in about 64 of the trained models and out of about 64, which is enough to estimate its memorisation and to build the likelihood-ratio attack \citep{carlini2022lira}, and the bias floor of the CMI estimator is already small at $K\ge64$ (\Sref{sec:mival}). The conclusions do not hinge on this choice: learner rankings from independent supersamples with $K=64$ agree with those of the main runs (median Kendall $\tau\ge\RRelMemorisationTau$; Sect.~\ref{sec:res-robust}), and the regression study ($K=64$) and the sample-size sweep ($K=32$) reproduce them.
\end{itemize}
In plain terms, the supersample experiment trains the same learner \RSSDraws{} times on overlapping halves of a fixed pool, so that every example is in some training sets and out of others. Comparing how the models treat an example when it is ``in'' and when it is ``out'' gives memorisation, membership inference and CMI all at once. Full estimator details are in \Sref{sec:setup}. Two remarks on the proxies help to relate them to the standard notions. First, REP relaxes replicability: instead of asking whether two runs return the identical hypothesis \citep{impagliazzo2022reproducibility}, it measures the fraction of test predictions on which runs on independent samples (with a shared seed) disagree, which is zero for a replicable learner and small for a nearly replicable one. Likewise, COMP relaxes exact reconstruction: it asks for the smallest retrained subset that reproduces 95\% of the model’s training predictions, rather than all of them. Second, LBLN concerns noise in the \emph{data} (flipped labels), and should not be confused with the noise that some learners \emph{inject} into their own training, which is the subject of the noise route.

\begin{table}[!htbp]\centering\small
\caption{Notions and headline proxies (lower = less data-dependent). LBLN stands for label-noise robustness; its effective sample loss compares a learner trained on $n$ examples with 20\% of labels flipped to the same learner on clean data, where $n_{\text{clean}}$ clean examples give the same accuracy. \ours{} marks estimators proposed in this paper.}\label{tab:taxonomy}
\resizebox{\textwidth}{!}{\begin{tabular}{@{}lll@{}}\toprule
Key & Notion & Headline proxy\\\midrule
SE & sample efficiency & N@90: $n$ to reach 90\% of own plateau gain over the majority class (log-interpolated)\\
STAB & hypothesis stability & replace-one test-prediction flip rate (30 probes)\\
REP & replicability & disagreement across 10 independent samples, shared seed\\
COMP & sample compression & $k^*/n$ of a retrained subset reproducing 95\% of training predictions\ours\\
LBLN & label-noise robustness & effective sample loss $1-n_{\text{clean}}/n$ under 20\% label noise\ours\\
CMI & functional CMI & per-pair $I(f(\tilde Z_{i,0}),f(\tilde Z_{i,1});U_i)$, bias-corrected plug-in (permutation-corrected for $>2$ classes\ours)\\
MIA & privacy & LiRA advantage: likelihood-ratio attack AUC $-\,0.5$\\
MEM & memorisation & mean of $\Pr[\text{correct}_j\mid j\in S]-\Pr[\text{correct}_j\mid j\notin S]$\\
FRAG & dropping data & mean accuracy loss when dropping the most influential 0.5--32\%\ours\\
UNL & unlearning cost & test disagreement between $f_S$ and $f_{S\setminus\{j\}}$, 10 most memorised $j$, shared seed\ours\\\bottomrule
\end{tabular}}
\end{table}

\subsection{Profiles}\label{sec:profiles}
Proxies come in different units---a number of examples (e.g. SE), a rate (e.g. STAB, REP), a fraction of the training set (e.g. COMP), a number of nats (e.g. CMI)---so they cannot be averaged directly. We therefore summarise learners in two complementary ways.

\begin{definition}[Rank profile]
Within each dataset, learners are ranked on every proxy (1 = least dependent; ties averaged). A learner's rank profile is its vector of mean ranks over datasets.
\end{definition}
\noindent In other words, the rank profile says where a learner usually stands among the learners compared, axis by axis. We draw it as a radar chart with score $(M-\bar r)/(M-1)$, where $M$ is the number of learners, so that the outer ring is the least dependent. Ranks remove scale differences, but they are relative to the set of learners compared and they discard magnitudes. We therefore also use:

\begin{definition}[Effect-size profile]
For each proxy, a learner's effect size is the median over datasets of $\log_2(v/\tilde v)$, where $v$ is its proxy value and $\tilde v$ the value of the dataset's median learner (small resolution floors are added to both).
\end{definition}
\noindent Put simply, an effect size of $+1$ means ``twice as dependent as the typical learner'' and $-1$ ``half as dependent''. We will see in Sect.~\ref{sec:res-profiles} that the two profiles order learners almost identically, but that only the effect sizes reveal how unequal the axes are. Box~1 shows how to read a profile, using our running example.

\begin{figure}[!tbp]\noindent\fbox{\begin{minipage}{\dimexpr\textwidth-2\fboxsep-2\fboxrule\relax}\small
\textbf{Box 1: How to read a data-dependency profile.}\enspace
Every proxy is oriented so that \emph{lower = less data-dependent} (in radar charts: outer ring = less dependent). The proxies group into a few practical axes, as Sect.~\ref{sec:res-structure} will show: the \emph{stability/information cluster} (STAB, REP, CMI, MIA, MEM and the unlearning cost UNL), \emph{compression} (COMP) and \emph{drop-robustness} (FRAG); the profile also records sample efficiency (SE, via N@90) and robustness to label noise (LBLN, for label-noise robustness). Here is the profile of our running example, the spam filter at $n=200$, in raw units:

\smallskip\centering
\begin{tabular}{lrrrrrr}\toprule
Learner & N@90 & flip (\%) & disagr.\ (\%) & MEM (\%) & MIA (\%) & UNL (\%)\\\midrule
LR & \ExLRN & \ExLRFlip & \ExLRDis & \ExLRMem & \ExLRMIA & \RExUnlLR\\
CART (full depth) & \ExCARTN & \ExCARTFlip & \ExCARTDis & \ExCARTMem & \ExCARTMIA & \RExUnlCART\\
DP-LR ($\varepsilon{=}1$) & \ExDPLRN & \ExDPLRFlip & \ExDPLRDis & \ExDPLRMem & \ExDPLRMIA & \RExUnlDPLR\\\bottomrule
\end{tabular}

\smallskip\raggedright
\emph{Reading it in three steps.} (1)~\emph{How dependent?} Look at the cluster axes first: they usually move together. CART is the most dependent learner on all of them, DP-LR the least, and LR lies in between. (2)~\emph{Why?} Look at SE next. Low dependency together with a small N@90 points to the capacity route; low dependency together with a large N@90 points to the noise route. DP-LR depends least but needs the most data (\ExDPLRN{} emails): it took the noise route. CART needs more data than LR because it has more capacity. (3)~\emph{Compare like with like}: within a group, or with and without the noisy learners, because pooling the two routes can hide the relation (Corollary~\ref{cor:pooling}).
\end{minipage}}
\end{figure}

\subsection{Learner groups}\label{sec:groups}
Our central question is how the \emph{reason} for low dependency matters, so we distinguish three groups of learners. \emph{Ordinary} learners (\RNOrd{} of them; Sect.~\ref{sec:design}) are standard library implementations. \emph{DP learners} (\RNDP) carry a formal privacy guarantee: output-perturbation logistic regression \citep{chaudhuri2011dperm}, an MLP trained with DP-SGD \citep{abadi2016dpsgd} and DP random decision forests in the spirit of \citet{jagannathan2012dprf}, each at $\varepsilon\in\{1,8\}$. \emph{Noise learners} (\RNNoise) inject noise without a full guarantee: logistic regression on labels privatised, i.e. randomised to protect their privacy, by randomised response (RR-LR; this protects labels only) and an MLP trained with unclipped Gaussian gradient noise (Noisy-MLP; no guarantee at all). The noise learners let us ask whether effects attributed to privacy are really effects of noise. Finally, for most noisy learners we also train a \emph{noise-free twin}: the same learner with the same preprocessing, clipping and schedule, but without the injected noise (SGD-MLP for DP-MLP, LR for RR-LR, and the noise-free versions of DP-LR and the noisy MLP). Comparing a noisy learner with its twin isolates the effect of the noise, and in particular its cost in samples.

% =====================================================================================================
\section{Two routes to low data dependency: a formal account}\label{sec:formal}
Before turning to experiments, let us make the two-routes idea of Sect.~\ref{sec:intro} precise. In this section we first compare the standard \emph{upper} bounds along each route (Sect.~\ref{sec:routes-upper}), then show that the sample-complexity side of both routes has matching \emph{lower} bounds (Sect.~\ref{sec:routes-lower}), and finally give exact values and lower bounds for the dependency side on a class of examples where dependency is unavoidable (Sect.~\ref{sec:routes-single}).

\subsection{The two routes at the level of upper bounds}\label{sec:routes-upper}
Recall from Sect.~\ref{sec:theory-links} that CMI bounds the generalisation gap and is itself bounded for both low-capacity and DP algorithms. Let $\mathrm{dep}(A)$ stand for any of the dependency quantities bounded by CMI (CMI itself, the generalisation gap, membership advantage), and let $n_\eta(A)$ be the sample size at which the excess risk of $A$ is guaranteed to fall below $\eta$.

\begin{proposition}[Two routes]\label{prop:routes}
\emph{(i) Capacity route.} For empirical risk minimisation over nested classes $\mathcal H_1\subset\mathcal H_2\subset\cdots$ with VC dimensions $d_1<d_2<\cdots$, both the CMI upper bound $O(d_k\log n)$ \citep{steinke2020cmi} and the agnostic sample-complexity bound $n_\eta=O((d_k+\log(1/\delta))/\eta^2)$ increase with $d_k$.
\emph{(ii) Noise route.} For $d$-dimensional\footnote{Here $d$ is the input dimension, whereas in (i) and in Proposition~\ref{prop:lower}(i) $d$ denotes a VC dimension. For the homogeneous linear classifiers of (ii) (logistic regression without intercept on $\mathbb R^d$) the two coincide, since such classifiers have VC dimension exactly $d$.} $L_2$-regularised logistic regression released with $\varepsilon$-DP output perturbation, the CMI upper bound implied by $\varepsilon$-DP decreases as $\varepsilon\to0$ \citep{steinke2020cmi}, while the perturbation $b$ added to the regularised solution $\hat w$ has $\mathbb E\|b\|=2d/(n\lambda\varepsilon)$ \citep{chaudhuri2011dperm}, so that the sample size at which its contribution to the excess risk of a 1-Lipschitz loss on unit-norm inputs falls below $\eta$ is of order $d/(\lambda\varepsilon\eta)$, which increases as $\varepsilon\to0$.
\end{proposition}
\noindent\emph{Proof sketch.} (i) restates the cited bounds. For (ii), the release is $\hat w+b$, where $\hat w$ minimises the regularised empirical risk and $b$ has a uniformly random direction and norm $\|b\|\sim\mathrm{Gamma}(d,2/(n\lambda\varepsilon))$. For a 1-Lipschitz loss and $\|x\|\le1$ the loss changes by at most $\|b\|$ per example, and Jensen's inequality gives the stated order; the DP-to-CMI implication is monotone in $\varepsilon$. \qed

\smallskip
In plain terms, along the capacity route the dependency bound and the sample-complexity bound move \emph{together}: a smaller class depends less on its data and also needs less of it. Along the noise route they move in \emph{opposite} directions: more noise means less dependency but more data. This has a direct consequence for any study that compares many learners at once.

\begin{corollary}[Pooling]\label{cor:pooling}
For a population of learners that varies along both routes, the rank correlation between dependency and sample efficiency is a mixture of a positive (capacity) and a negative (noise) within-route association. It can take either sign, and is zero for suitable mixtures.
\end{corollary}
\noindent This is a Simpson-type effect. In our running example, LR and CART differ mainly in capacity, so between them the more dependent learner (CART) is also the slower one (N@90 of \ExCARTN{} vs.\ \ExLRN{} emails). LR and DP-LR differ mainly in noise, so between them the \emph{less} dependent learner (DP-LR) is the slower one (N@90 of \ExDPLRN). A study that looked at all three would see a confusing picture.

\subsection{Matching lower bounds on sample complexity}\label{sec:routes-lower}
Proposition~\ref{prop:routes} compares upper bounds, which may be loose. On the sample-complexity side, however, both routes are tight: the agnostic VC rate has a matching lower bound, and privacy provably costs samples even in the simplest estimation problem.

\begin{proposition}[Sample-complexity lower bounds]\label{prop:lower}
\emph{(i) Capacity.} For every class of VC dimension $d$ and every learner, there are distributions on which reaching excess risk $\eta$ with probability $1-\delta$ needs $n=\Omega\big((d+\log(1/\delta))/\eta^2\big)$ samples \citep{anthony1999neural}.
\emph{(ii) Noise.} Let $0<\alpha\le1/40$. If an $\varepsilon$-DP algorithm estimates the mean of every Bernoulli$(p)$ distribution with $\mathbb E|\hat p-p|\le\alpha$, then $n\ge\ln 4/(40\,\varepsilon\alpha)$.
\end{proposition}
\noindent The proof of (ii), a coupling and group-privacy argument, is in Appendix~\ref{app:proof}. The condition $\alpha\le1/40$ only ensures that the alternative distribution used in the proof, Bernoulli$(1/2+20\alpha)$, is a valid distribution; other choices of the constants give the same order $1/(\varepsilon\alpha)$, and the bound is of interest only for small $\alpha$ anyway. In other words, an $\varepsilon$-DP estimator needs at least of the order of $1/(\varepsilon\alpha)$ samples, on top of the $1/\alpha^2$ that any estimator needs; the privacy cost therefore dominates once $\varepsilon<\alpha$. For fixed $\varepsilon$ this cost shrinks as $1/n$, so one may expect the pooling effect of Corollary~\ref{cor:pooling} to fade as $n$ grows. Whether it does is an empirical question, which we test in Sect.~\ref{sec:res-routes}.

\subsection{Lower bounds on dependency: rare examples}\label{sec:routes-single}
On the dependency side, upper bounds are not enough either: a bound may be loose for learners used in practice. Let us therefore look at a class of examples on which dependency can be computed exactly. Recall from Sect.~\ref{sec:notions} that accurate learners must memorise rare examples on long-tailed data \citep{feldman2020does}. We formalise the extreme case.

\begin{definition}[Singleton pair]
A supersample pair is a \emph{singleton pair} if both of its labels are uniform on $K_c$ classes and independent of each other, of all features and of all other examples.
\end{definition}
\noindent In plain terms, a singleton is an example that nothing else in the data can help predict---like the rare scam template of our running example, seen once and never again. For a point $z_j$ of a singleton pair, let $a_j=\Pr[f_S(x_j)=y_j\mid z_j\in S]$ be the probability that it is fitted when it is trained on, and let $q=1-1/K_c$.

\begin{proposition}[Dependency on singleton examples]\label{prop:single}
For every learner and every singleton pair $(z_{j_0},z_{j_1})$:
\emph{(i)} $\mathbb E[\mathrm{mem}_j]=a_j-1/K_c$, and the pair's loss-based CMI satisfies $I(U;\ell_0,\ell_1\mid\tilde Z)\ge\psi_{K_c}(a_{j_0},a_{j_1})$, where $\psi_{K_c}$ is the Jensen--Shannon divergence between $\mathrm{Bern}(1-a_{j_0})\otimes\mathrm{Bern}(q)$ and $\mathrm{Bern}(q)\otimes\mathrm{Bern}(1-a_{j_1})$; f-CMI is at least as large.
\emph{(ii) Capacity.} A learner that interpolates its sample\footnote{A learner interpolates its training sample if it fits every training example exactly: in classification it classifies all datapoints correctly (zero training error), and in regression its predictions on them equal their targets. Fully grown decision trees, random forests and extra trees, 1-nearest neighbour and sufficiently large neural networks trained to zero training loss are typical interpolating learners.} ($a_j=1$) has $\mathbb E[\mathrm{mem}_j]=1-1/K_c$ and pair CMI at least $(1-1/K_c)\ln2$. If a fraction $\tau$ of the pairs are singleton pairs, its mean f-CMI is at least $\tau(1-1/K_c)\ln 2$.
\emph{(iii) Noise.} An $\varepsilon$-DP learner has $a_j\le\min(1,e^\varepsilon/K_c)$, hence $\mathbb E[\mathrm{mem}_j]\le(e^\varepsilon-1)/K_c$; for $\varepsilon<\ln K_c$ it cannot interpolate singletons.
\end{proposition}
\noindent The proof is in Appendix~\ref{app:proof}. Let us restate the three parts in plain terms. Part (i) says that, on singletons, memorisation is simply ``how well the learner fits what it has seen'' minus chance, and CMI is a known, increasing function of the same quantity. Part (ii) is a lower bound for the capacity route: a learner rich enough to fit arbitrary labels on rare examples \emph{must} depend on its sample, in proportion to how many such examples there are, whatever its architecture. Part (iii) is the matching cap for the noise route: privacy noise limits how well a rare example can be fitted, which is exactly what costs accuracy, and therefore samples \citep{feldman2020does}.

We checked Proposition~\ref{prop:single} numerically on synthetic singleton data (labels independent of features; \Stab{tab:lb}). For all 13 learners tested, measured memorisation agrees with $a-1/K_c$ to within \RLBMemErr, and measured loss-based CMI lies at or slightly above $\psi_{K_c}(a)$ (by at most \RLBEcmiErr, the estimator's floor). Every interpolating learner---full-depth CART, extra trees, random forest, MLP and gradient-boosted trees---reaches the bound $(1-1/K_c)\ln 2$ (\RLBInterpTwo{} nats for $K_c=2$).

To summarise this section: Propositions~\ref{prop:routes}--\ref{prop:single} make the two routes precise and show that both ends of each route are tight in at least some cases. They motivate, but do not prove, the empirical findings that follow, because practical data mixes singleton-type examples with learnable structure. Sect.~\ref{sec:res-routes} tests the two routes directly.

% =====================================================================================================
\section{Experimental design}\label{sec:design}
In the current section we describe the data, the learners and the scenarios under which we compare them. We made the design choice that the whole study be reproducible on a CPU.

\paragraph{Data.} We use \RNDatasets{} binary tasks: seventeen tasks from PMLB \citep{olson2017pmlb}, including the spambase task of our running example and MNIST pixels recoded as odd vs.\ even digits; the WDBC breast-cancer data; a synthetic long-tailed task in the spirit of \citet{feldman2020does}; and three time-ordered stream benchmarks (electricity prices, airline delays, forest cover). Four PMLB multi-class tasks (3--10 classes) are used for replication. The streams used only in the drift study are described in \Sref{sec:procedure}. Each dataset has a fixed stratified test set (1000 points or 30\%), and training pools are capped at 6000 points. Dataset details are in \Sref{sec:setup}.

\paragraph{Learners.} The \RNOrd{} ordinary learners are Gaussian naive Bayes (NB), shrinkage LDA, logistic regression (LR), $k$-nearest neighbours ($k$NN), condensed 1-NN (C-1NN; \citealp{hart1968condensed}), an RBF support vector machine (SVM), a decision tree (CART), random forest (RF), extra trees (ET), gradient-boosted trees (GBT), AdaBoost, a multi-layer perceptron (MLP) and a small clipped-SGD MLP (SGD-MLP). The DP and noise learners were introduced in Sect.~\ref{sec:groups}. Private learners use public feature statistics, i.e.\ standardisation and quantile maps fitted on the whole training pool.

\paragraph{Scenarios.} Unless stated otherwise, learners use library defaults (the \emph{main analysis}). We also study:
\begin{itemize}
\item within-family \emph{dials}: CART depth from 1 to unlimited (capacity), DP-LR privacy level $\varepsilon\in[0.25,64]$ plus a noise-free version (privacy), Noisy-MLP gradient-noise scale $s\in\{0,\dots,256\}$ (noise without privacy), and, for a one-hidden-layer MLP, the width $H\in\{2,\dots,512\}$ with and without weight decay (capacity) and the dropout rate $p\in\{0,\dots,0.75\}$ (per-example noise);
\item a \emph{convolutional network on images}: the same width, weight-decay and dropout dials, plus DP-SGD, for a small CNN on CIFAR-10 (Sect.~\ref{sec:res-routes}, Appendix~\ref{app:nn-cifar} and \Sref{sec:cifar});
\item larger \emph{training sizes}: tier-2 proxies at $n_0\in\{200,500,1000,2000\}$ on \RNswNDatasets{} datasets, and tier-1 proxies at $n_0=1000$ on \RNkDatasets;
\item the \emph{procedure around a learner}: per-sample tuning by grid search or budgeted random search (with the validation data counted against $n$), matched compute, five synthetic data conditions, and drift, where frozen models, periodically retrained models and streaming learners (which update their model after every new example; Hoeffding trees and an adaptive random forest from River \citep{montiel2021river}) are compared (Sect.~\ref{sec:res-procedure} and \Sref{sec:procedure}).
\end{itemize}

\paragraph{Statistics.} Relations between proxies are Spearman correlations of within-dataset ranks over (dataset, learner) cells, with 95\% intervals from resampling datasets. Every number in the text is generated from the result files in our code repository.

% =====================================================================================================
\section{Results}\label{sec:results}
We now present the results, in the order of the three questions of Sect.~\ref{sec:intro}. Sect.~\ref{sec:res-profiles} shows the profiles of individual learners, and Sect.~\ref{sec:res-structure} asks which notions agree. Sect.~\ref{sec:res-routes} relates dependency to sample efficiency and tests the two routes, and Sect.~\ref{sec:res-unlearning} asks how costly it is to make a learner forget one example. Sect.~\ref{sec:res-theory} checks which theoretical results transfer to practice, Sect.~\ref{sec:res-procedure} briefly summarises how the procedure around a learner changes the picture, and Sect.~\ref{sec:res-robust} collects the robustness checks.

\subsection{Profiles of individual learners}\label{sec:res-profiles}
\begin{figure}[!htbp]\centering
\includegraphics[width=\textwidth,height=0.82\textheight,keepaspectratio]{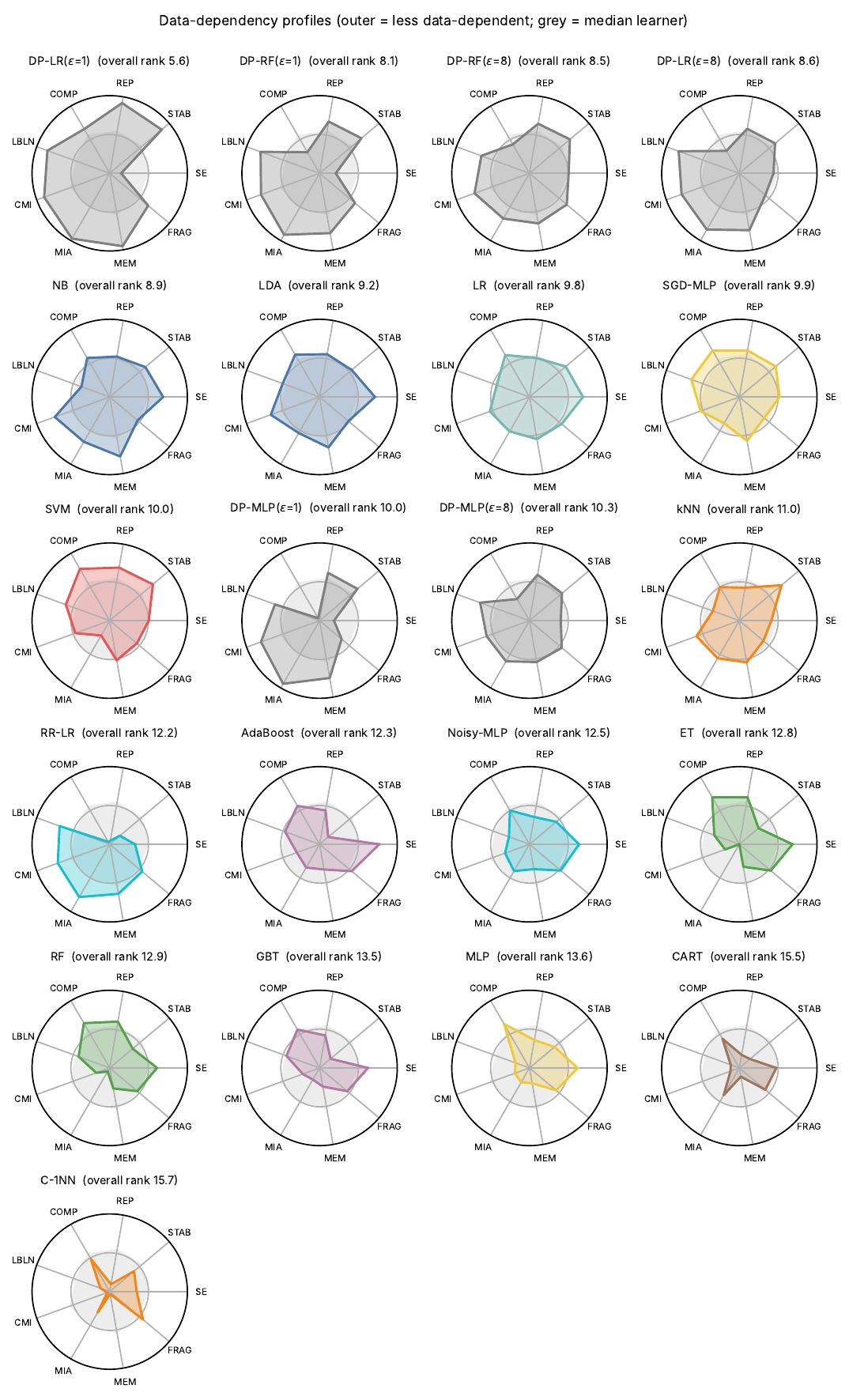}
\caption{Rank profiles over \RNDatasets{} binary datasets (outer = less data-dependent; grey = median learner).}\label{fig:radar}
\end{figure}

Let us first look at the learners one at a time. Figure~\ref{fig:radar} shows the rank profiles. Among ordinary learners, \RBestNonPrivate{} is the least data-dependent and \RWorstOverall{} the most. The generative models, Gaussian naive Bayes (NB) and shrinkage LDA, lie in the outer ring (less data-dependent) on the \emph{information-type} axes---CMI, memorisation and membership leakage, which measure how much a trained model reveals about which examples it was trained on, as opposed to the \emph{stability-type} axes STAB and REP, which measure how much its predictions change when the sample changes. SVM combines high accuracy with stability and the smallest compression sets. This is what one would expect from the way an SVM is built: its decision function depends only on the \emph{support vectors}, the training examples on or inside the margin \citep{cortes1995support}. Retraining on the support vectors alone returns the same classifier, so they form a natural sample-compression set \citep{littlestone1986relating,luxburg2004compression}; and removing or replacing any other example leaves the model unchanged, unless the new example itself becomes a support vector. In other words, an SVM ignores most of its training sample by design, which makes it both compressible and stable. Tree ensembles and the MLP are accurate, but carry much information about their sample. A small compression set does not imply stability: C-1NN keeps only \RCNNnative\% of its points as prototypes, yet it is among the least replicable learners.

Table~\ref{tab:headline} gives the same information in raw units, which is what we recommend for a headline table: the values show how large the differences are, and each learner's mean rank in brackets keeps the comparison across learners. Recall from Sect.~\ref{sec:profiles} that ranks discard magnitudes. Indeed, ranks and effect sizes order learners almost identically (median per-axis $\rho=\RRawRankRhoMed$, lowest \RRawRankRhoMin{} for FRAG; overall Kendall $\tau=\RRawRankTauOverall$), but the effect sizes show how unequal the axes are. Between the least and the most dependent learner, membership-attack advantage varies \RRawSpreadMIA-fold, memorisation \RRawSpreadMEM-fold, replicability \RRawSpreadREP-fold and stability \RRawSpreadSTAB-fold---but sample efficiency only \RRawSpreadSE-fold and robustness to label noise only \RRawSpreadLBLN-fold. In other words, learners differ far more in how much they depend on their data than in how much data they need. The full effect-size profiles are in \Sref{sec:effect}.

\begin{table}[!htbp]\centering\scriptsize
\caption{Headline profile: medians over \RNDatasets{} binary datasets in raw units, with mean within-dataset rank (1 = least dependent of \RNAlgos) in brackets. Learners are ordered by overall mean rank. Best value per column in bold (highest accuracy; lowest otherwise), together with the corresponding learner.}\label{tab:headline}
\resizebox{\textwidth}{!}{\begin{tabular}{lrrrrrrr}\toprule
Learner & acc.\ (\%) & N@90 & flip (\%) & disagr.\ (\%) & f-CMI (mnat) & MEM (\%) & MIA (\%)\\\midrule
\textbf{DP-LR($\varepsilon{=}1$)}& 77.4 & 1686 (18) & \textbf{0.1 (4)} & \textbf{1.5 (3)} & \textbf{4 (3)} & \textbf{0.4 (2)} & \textbf{0.0 (2)} \\
DP-RF($\varepsilon{=}1$) & 80.9 & 1101 (17) & 0.4 (7) & 8.0 (7) & 5 (5) & 1.9 (5) & 0.6 (3)\\
DP-RF($\varepsilon{=}8$) & 83.8 & 376 (11) & 0.5 (7) & 7.7 (8) & 8 (6) & 3.3 (8) & 4.6 (8)\\
DP-LR($\varepsilon{=}8$) & 81.2 & 527 (12) & 0.5 (9) & 7.7 (9) & 5 (5) & 2.1 (6) & 1.1 (4)\\
NB & 83.7 & 236 (7) & 0.4 (9) & 9.3 (10) & 6 (6) & 1.4 (5) & 3.9 (8)\\
\textbf{LDA}& 86.2 & \textbf{164 (7)} & 0.5 (10) & 7.9 (10) & 9 (8) & 2.6 (8) & 6.7 (10)\\
LR & 85.2 & 212 (7) & 0.4 (9) & 8.4 (11) & 14 (10) & 3.2 (10) & 7.0 (11)\\
SGD-MLP & 91.7 & 609 (11) & 0.3 (9) & 7.6 (9) & 14 (10) & 3.4 (10) & 8.7 (13)\\
SVM & 93.8 & 477 (11) & 0.3 (6) & 6.7 (7) & 21 (12) & 4.1 (11) & 21.7 (17)\\
DP-MLP($\varepsilon{=}1$) & 83.0 & 1552 (17) & 0.5 (8) & 7.2 (8) & 5 (5) & 2.0 (6) & 0.4 (2)\\
DP-MLP($\varepsilon{=}8$) & 90.9 & 717 (13) & 0.6 (10) & 8.1 (9) & 10 (9) & 3.6 (10) & 6.2 (9)\\
kNN & 91.4 & 840 (13) & 0.4 (7) & 9.4 (12) & 16 (9) & 4.4 (10) & 6.1 (10)\\
RR-LR & 82.7 & 983 (14) & 2.0 (18) & 31.8 (20) & 7 (7) & 2.6 (8) & 1.4 (5)\\
AdaBoost & 90.8 & 245 (6) & 2.7 (18) & 11.5 (12) & 60 (15) & 9.9 (14) & 15.5 (14)\\
Noisy-MLP & 90.3 & 320 (8) & 0.7 (12) & 11.7 (14) & 34 (14) & 6.4 (14) & 11.1 (13)\\
ET & 93.8 & 437 (7) & 1.3 (15) & 6.1 (9) & 100 (17) & 9.4 (15) & 49.3 (21)\\
\textbf{RF}& \textbf{94.2} & 418 (9) & 1.2 (13) & 6.6 (9) & 102 (17) & 10.5 (16) & 36.9 (20)\\
GBT & 93.7 & 370 (9) & 2.2 (17) & 11.2 (12) & 111 (16) & 11.8 (16) & 25.5 (18)\\
MLP & 93.3 & 489 (9) & 0.7 (13) & 10.5 (14) & 82 (17) & 8.9 (17) & 19.2 (17)\\
CART & 88.4 & 703 (12) & 3.0 (17) & 20.3 (18) & 148 (19) & 17.2 (19) & 14.3 (13)\\
C-1NN & 87.2 & 1159 (14) & 1.0 (13) & 25.2 (19) & 156 (20) & 19.5 (20) & 15.1 (15)\\
\bottomrule\end{tabular}
}
\end{table}

\subsection{Which notions agree?}\label{sec:res-structure}
\begin{figure}[!htbp]\centering
\includegraphics[width=0.55\textwidth]{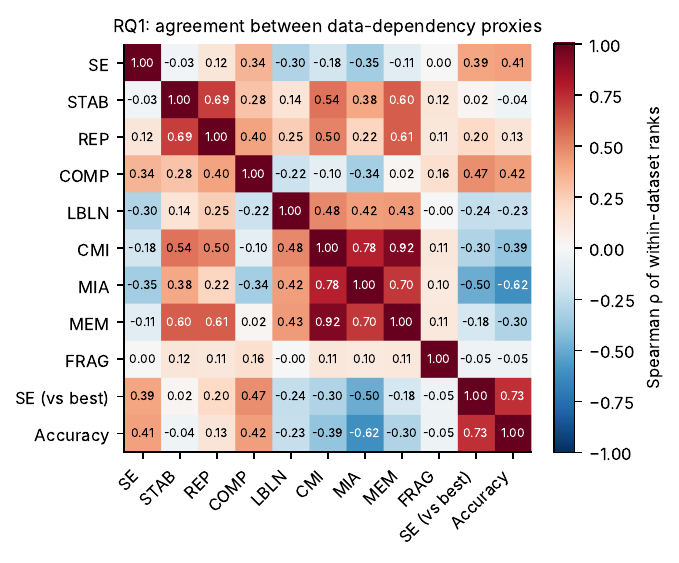}
\caption{Spearman correlation of within-dataset ranks between proxies.}\label{fig:rq1}
\end{figure}

Having seen the learners one at a time, let us now ask whether the different notions of dependency rank them in the same way. Stability, replicability, f-CMI and memorisation are strongly correlated (pairwise $\rho$ \RClusterFourMin--\RClusterFourMax; Fig.~\ref{fig:rq1}). Membership leakage tracks the information-type proxies (CMI--MIA \RRhoCMIMIA), but only weakly replicability (\RRhoRepMIA). Compression size is weakly related to the cluster (COMP--STAB \RRhoCOMPSTAB) and drop-robustness to nothing ($|\rho|\le\RFragMaxAbs$). Two eigen-directions explain \REigVarTwo\% of the variance. Put simply, the many notions of theory collapse into a few practical axes: one large ``stability/information'' axis, plus compression and drop-robustness.

One may worry that CMI and memorisation agree only because they are estimated from the same supersample. Estimated from \emph{independent} supersamples they still correlate at $\rho=\RIndepCMIMEM$ (vs.\ \RSameCMIMEM{} from the same one), so the agreement is real.

Noise splits the cluster in one respect: it lowers the information-type proxies, but not necessarily stability. With a shared seed, output perturbation adds the \emph{same} noise draw for neighbouring samples, so DP-LR becomes more stable as $\varepsilon$ falls (within-dataset $\rho$ between noise level and flip rate \RDialEpsflip). Gradient noise and label randomisation, in contrast, change the training trajectory or the labels whenever one example is replaced, so the noisy MLP becomes \emph{less} stable as its noise grows ($\rho=\RNDialflip$), and RR-LR is among the least stable learners (STAB rank \RWRRLRSTAB).

\subsection{Two routes to low data dependency}\label{sec:res-routes}
We now come to the central question: does depending little on the data go together with needing little of it? Recall from Corollary~\ref{cor:pooling} that the answer should depend on \emph{why} a learner depends little on its data. We test this in five steps: by comparing learner groups, with within-family dials (including dials inside neural networks), by varying the noise scale, by putting different noise mechanisms on a common scale, and by varying the training size.

\paragraph{Learner groups.} Table~\ref{tab:anchorsets} relates sample efficiency to the dependency proxies for four sets of learners. In raw terms the groups differ substantially: the median DP learner needs N@90\,$=$\,\REffDpNninety{} training points and has mean memorisation \REffDpMem, against \REffOrdinaryNninety{} and \REffOrdinaryMem{} for the median ordinary learner (plateau accuracy \REffDpAcc\% vs.\ \REffOrdinaryAcc\%).
\begin{itemize}
\item \emph{Ordinary learners} that saturate quickly are also more replicable (SE--REP $\rho=\RSetOrdSEREP$ [\RSetOrdSEREPLo, \RSetOrdSEREPHi]), memorise less (SE--MEM \RSetOrdSEMEM) and carry less information (SE--CMI \RSetOrdSECMI). This is the capacity route at work.
\item \emph{Adding the DP learners} weakens or reverses these relations (SE--MEM \RSetOrdDPSEMEM, SE--CMI \RSetOrdDPSECMI). The DP learners are among the most stable, least memorising and least sample-efficient learners: the noise route.
\item \emph{Adding only the non-private noise learners} has a smaller effect (SE--MEM \RSetOrdNoiseSEMEM). Label randomisation behaves like a DP learner: it memorises relatively little (MEM rank \RWRRLRMEM) and saturates slowly (SE rank \RWRRLRSE). The noisy MLP is neither slow (SE rank \RWNoisyMLPSE) nor low in dependency (MEM rank \RWNoisyMLPMEM; audited $\hat\varepsilon_{\mathrm{lb}}=\RNoisyMLPEps$), because its noise is small relative to its gradients---a point we return to below.
\item \emph{Pooling everything} gives SE--MEM \RSetAllSEMEM{} and SE--CMI \RSetAllSECMI. A naive analysis would conclude that dependency and sample efficiency are unrelated.
\end{itemize}

\begin{table}[!htbp]\centering\scriptsize
\caption{Rank correlations between sample efficiency and dependency proxies (95\% dataset-bootstrap intervals) for four learner sets: ordinary learners, plus DP learners, plus non-private noise learners, and all.}\label{tab:anchorsets}
\resizebox{\textwidth}{!}{\begin{tabular}{lrrrr}\toprule
Pair & ordinary (13) & + DP (19) & + non-DP noise (15) & all (21)\\\midrule
SE--REP & +0.44 [+0.30, +0.56] & +0.09 [-0.04, +0.20] & +0.47 [+0.35, +0.58] & +0.12 [+0.01, +0.23]\\
SE--MEM & +0.32 [+0.17, +0.46] & -0.10 [-0.24, +0.05] & +0.24 [+0.08, +0.38] & -0.11 [-0.25, +0.04]\\
SE--CMI & +0.27 [+0.11, +0.40] & -0.16 [-0.30, +0.01] & +0.15 [+0.01, +0.30] & -0.18 [-0.33, -0.01]\\
SE--STAB & +0.13 [-0.04, +0.28] & -0.07 [-0.22, +0.05] & +0.18 [+0.04, +0.33] & -0.03 [-0.17, +0.09]\\
SE--COMP & +0.25 [+0.07, +0.41] & +0.33 [+0.19, +0.46] & +0.30 [+0.14, +0.45] & +0.34 [+0.20, +0.47]\\
STAB--REP & +0.51 [+0.37, +0.61] & +0.68 [+0.60, +0.74] & +0.53 [+0.41, +0.63] & +0.69 [+0.62, +0.75]\\
CMI--MEM & +0.93 [+0.88, +0.96] & +0.92 [+0.88, +0.96] & +0.93 [+0.89, +0.96] & +0.92 [+0.88, +0.95]\\
CMI--MIA & +0.60 [+0.47, +0.70] & +0.77 [+0.71, +0.83] & +0.65 [+0.53, +0.75] & +0.78 [+0.72, +0.84]\\
\bottomrule\end{tabular}
}
\end{table}

\begin{figure}[!htbp]\centering
\includegraphics[width=\textwidth]{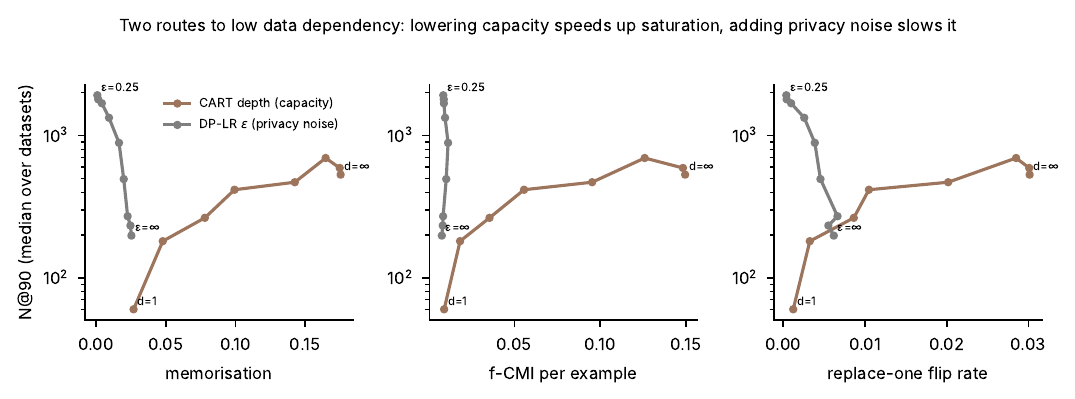}
\caption{Capacity dial (CART depth) and privacy dial (DP-LR $\varepsilon$): medians over \RDialNDatasets{} datasets. Both dials reduce dependency; only reducing capacity also speeds up saturation.}\label{fig:dials}
\end{figure}

\paragraph{Within-family dials.} The group comparison mixes many differences between learners. A cleaner test turns a single ``dial'' within one model family (Fig.~\ref{fig:dials}; \RDialNDatasets{} datasets). In plain terms, a dial is one knob of one learner---the depth of a tree, the privacy level of a private learner---that we turn step by step while keeping everything else fixed, re-measuring dependency and sample efficiency at every setting. Unlike a comparison between different learners, which changes many things at once, a dial lets us attribute any change to the knob alone; it is the experimental version of ``all else being equal''. Lowering CART's depth lowers memorisation (median \RDialDepMemhi{} at full depth to \RDialDepMemlo{} at depth 1) \emph{and} speeds up saturation (median N@90 from \RDialDepNhi{} to \RDialDepNlo). Lowering DP-LR's $\varepsilon$ also lowers memorisation (\RDialEpsMemhi{} without noise to \RDialEpsMemlo{} at $\varepsilon=0.25$), but \emph{slows} saturation (N@90 from \RDialEpsNhi{} to \RDialEpsNlo). Within datasets, the median rank correlation between moving towards less dependency and N@90 is \RDialDepthNninety{} for depth and \RDialEpsNninety{} for $\varepsilon$, exactly as Proposition~\ref{prop:routes} predicts. (Along the $\varepsilon$ dial f-CMI barely moves, $\rho=\RDialEpsfcmimean$, because the CMI of logistic regression at $n_0=\RNzero$ is already close to the estimator's floor; memorisation, which is measured on held-out points, does fall, $\rho=\RDialEpsmemmean$.)

\begin{figure}[!htbp]\centering
\includegraphics[width=0.85\textwidth]{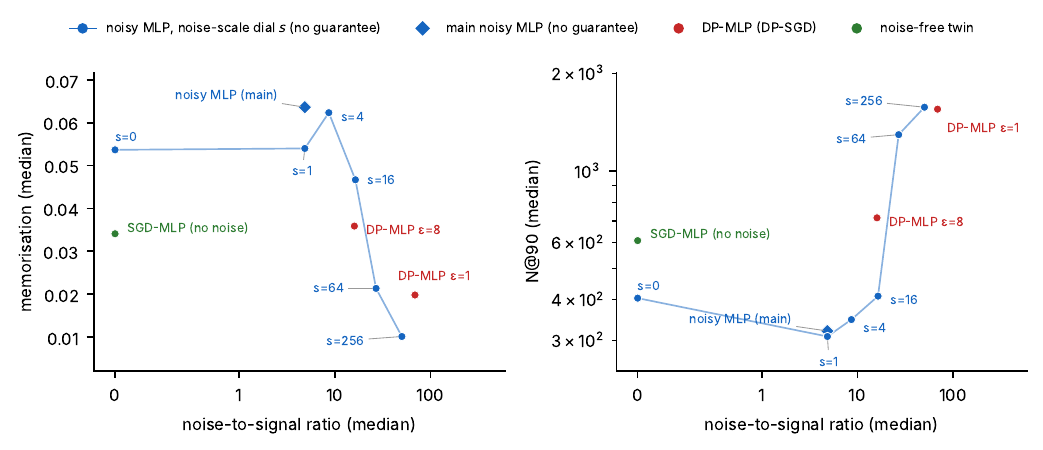}
\caption{Memorisation (left) and N@90 (right) of SGD-trained MLPs against their noise-to-signal ratio (medians over \RNDialNDatasets{} datasets). Colours mark the kind of noise: \emph{blue}, the noisy MLP, whose Gaussian gradient noise carries no privacy guarantee---circles joined by a line are the noise-scale dial ($s=0,\dots,256$) and the diamond is the main noisy MLP of the learner set; \emph{red}, DP-MLP trained with DP-SGD at $\varepsilon=8$ and $\varepsilon=1$; \emph{green}, the noise-free twin (SGD-MLP, same clipping and schedule, no noise). Learners without noise are plotted at a ratio of 0. Memorisation falls and N@90 rises with the noise-to-signal ratio, whether or not the noise carries a privacy guarantee.}\label{fig:noisedial}
\end{figure}

\paragraph{Noise vs. privacy.} Is the second route really about privacy, or about noise? To find out, we need a measure of how much noise a learner receives relative to what it learns. For SGD-trained MLPs, let $g_t$ denote the sum of the (clipped) per-example gradients of the minibatch used at training step $t=1,\dots,T$, and $\xi_t\sim\mathcal N(0,\sigma^2I_P)$ the Gaussian noise added to it, where $P$ is the number of parameters and $\sigma$ is the noise scale ($\sigma=s$ for the noisy MLP, and the noise multiplier times the clipping norm for DP-SGD). We define the \emph{noise-to-signal ratio} (NSR) of training as\footnote{Here $\mathbb E$ denotes expectation over the noise draws, $\mathbb E\|\xi_t\|\approx\sigma\sqrt P$, and both numerator and denominator are averaged over the $T$ training steps; the NSR of a learner on a dataset is the median over three training runs.}\[\mathrm{NSR}=\frac{\frac1T\sum_{t=1}^T\mathbb E\|\xi_t\|}{\frac1T\sum_{t=1}^T\|g_t\|}=\frac{\sum_{t=1}^T\mathbb E\|\xi_t\|}{\sum_{t=1}^T\|g_t\|},\]the ratio between the average norm of the injected gradient noise and the average norm of the summed gradient it is added to (the first form shows the definition as a ratio of averages over training steps; the factors $1/T$ cancel). In plain terms, an NSR of 10 means that each update is dominated tenfold by noise. The main noisy MLP has median NSR \RNSRNoisyMLP, below DP-MLP at $\varepsilon=8$ (\RNSRDPMLPeight) and at $\varepsilon=1$ (\RNSRDPMLPone)---which explains why it behaved like an ordinary learner above. Raising its noise scale $s$ from 0 to 256 (\RNDialNDatasets{} datasets; no privacy guarantee at any $s$) raises NSR from 0 to \RNDialNSRtwofivesix, lowers memorisation (within-dataset $\rho(s,\text{MEM})=\RNDialmemmean$) and membership leakage ($\rho=\RNDialliraadv$), and slows saturation ($\rho(s,\text{N@90})=\RNDialNninety$; median N@90 from \RNDialNninetyzero{} to \RNDialNninetytwofivesix). Across all SGD-trained MLPs, private or not, N@90 rises with NSR ($\rho=\RNSRrhoNninety$) and memorisation falls ($\rho=\RNSRrhomemmean$; Fig.~\ref{fig:noisedial}). The second route is therefore a \emph{noise} route; the privacy guarantee is incidental to it.

The same picture holds for the other two noise mechanisms, each with its natural NSR. For output perturbation, recall from Proposition~\ref{prop:routes}(ii) that DP-LR releases $\hat w+b$, where $\hat w$ is the (non-private) regularised logistic-regression solution and $b$ the random noise vector added to it; its NSR is $\|b\|/\|\hat w\|$, averaged over training runs, i.e.\ the size of the added noise relative to the weights (median \RDPLRnsrone{} at $\varepsilon=1$, \RDPLRnsreight{} at $\varepsilon=8$); along the $\varepsilon$ dial N@90 rises with it (median within-dataset $\rho=\RDPLRnsrRhoNninety$) and memorisation falls ($\rho=\RDPLRnsrRhomemmean$). Binary randomised response flips each label with probability $p_{\mathrm{flip}}=\RRRflip$, which shrinks the label signal by a factor $1-2p_{\mathrm{flip}}$ and the effective sample size by $(1-2p_{\mathrm{flip}})^2$; this predicts a $\times$\RRRpredFactor{} increase in N@90, and we observe a median of $\times$\RRRobsFactor{} (inter-quartile range \RRRobsFactorQone--\RRRobsFactorQthree).

\paragraph{Neural dials, on tables and on images.} Do the two routes also appear inside a neural network? We turned the same kind of dials on a one-hidden-layer MLP on \RNNNDatasets{} tabular datasets, and on a small convolutional network trained on CIFAR-10 images \citep{krizhevsky2009learning}; Appendix~\ref{app:neural} gives the details and figures. The picture is the same in both:
\begin{itemize}
\item \emph{Weight decay} follows the capacity route: it lowers memorisation and makes learning saturate no later (MLP: lower memorisation in \RNNWdMemDown\% of (dataset, width) pairs; CNN: lower memorisation and N@90 at \RCfWdMemDown{} of \RCfWdPairs{} widths).
\item \emph{Width} adds information-type dependency without sample cost: wider networks memorise more and leak more (MLP: $\rho(H,\text{MEM})=\RNNWidthMem$; CNN: memorisation from \RCfWidthMemLo\% to \RCfWidthMemHi\%), but they are not slower to saturate (MLP: $\rho(H,\text{N@90})=\RNNWidthNninety$). Past a modest width, the number of parameters is a poor measure of effective capacity.
\item \emph{Dropout} lowers dependency at little sample cost (MLP: $\rho(p,\text{MEM})=\RNNDropMem$ and $\rho(p,\text{N@90})=\RNNDropNninety$; CNN: memorisation from \RCfDropMemLo\% to \RCfDropMemHi\%), because its noise-to-signal ratio stays small.
\item \emph{DP-SGD} on images takes the noise route: memorisation falls to \RCfwonesixdpeightmemmean\% at $\varepsilon=8$, but the noise-free twin reaches the same accuracy with $\RCfInfldpeight\times$ fewer images.
\end{itemize}
Put simply, weight decay is a clean capacity dial, width adds dependency without sample cost, dropout is gentle noise, and DP-SGD pays for low dependency with data. (On CIFAR-10 the training sets are small---at most 2000 images, with about 40\% test accuracy---so this is a check in the sample-size regime of this paper, not of deep learning at scale.)

\paragraph{A common scale for noise mechanisms.} The three NSRs above live on different scales: a gradient-noise NSR of 10 and an output-perturbation NSR of 10 do not mean the same thing. Let us therefore convert each into the quantity we actually care about---how many more samples the noise costs. We call this the \emph{predicted sample-size inflation}, and compare it with the \emph{observed} inflation at $n=1024$: the factor by which the noise-free twin needs fewer examples to reach the noisy learner's accuracy (\RInflNPoints{} learner--dataset points; \RInflCensored\% are censored at the largest observable factor, 64). The \emph{variance-based} prediction treats the injected noise as extra estimation noise:
\begin{itemize}
\item for output perturbation, $1+\mathbb E\|b\|^2/\mathrm{tr}\,\mathrm{Cov}(\hat w)$, i.e.\ noise variance relative to the variance with which the weights are estimated;
\item for gradient noise, $1+V_{\text{inj}}/V_{\text{samp}}$, i.e.\ injected variance relative to the sampling variance of the summed minibatch gradient;
\item for randomised response, $(1-2p_{\mathrm{flip}})^{-2}$, as above.
\end{itemize}
It predicts output perturbation well (median $\log_2$ error \RInflFullBiasOut, $\rho=\RInflFullRhoOut$; e.g.\ \RInflOutEtwo) and randomised response within a factor of about two (\RInflFullBiasRR), but overstates the cost of gradient noise by about $2^{\RInflFullBiasGrad}$, because most of the injected noise falls in directions that do not affect the loss. A \emph{risk-weighted} variant, which weights the noise by the empirical Fisher information, understates it instead (Table~\ref{tab:inflation}). So the predictions work for mechanisms with a closed-form estimator, but neither is accurate for SGD; finding a predictor for gradient noise is left for future work (Sect. \ref{sec:conclusion}). What does work across all three mechanisms is the \emph{observed} inflation itself: the more samples a noise mechanism costs, the more it lowers memorisation relative to its noise-free twin, whichever mechanism it is ($\rho=\RInflMemRho$ over \RInflMemN{} points; \Sfig{fig:inflation}). In other words, the sample cost is the common currency of the noise route.

\begin{table}[!htbp]\centering\scriptsize
\caption{Noise-to-signal ratio (at $n_0=\RNzero$), predicted sample-size inflation (at $n=1024$) and observed inflation (medians over datasets); for randomised response the noise is described by the flip probability rather than a noise-to-signal ratio (--). In each row, the predictor closer to the observed inflation is in bold. \ours{} marks predictors proposed in this paper.}\label{tab:inflation}
\begin{tabular}{llrrrrr}\toprule
Mechanism & Learner & NSR & \multicolumn{2}{c}{predicted inflation} & observed & censored\\
\cmidrule(lr){4-5} & & & variance$^\dagger$ & risk-weighted$^\dagger$ & inflation & \\\midrule
gradient noise & Noisy-MLP & 2.41 & 6.8 & \textbf{1.0} & 1.7 & 6\%\\
gradient noise & Noisy-MLP(s=1) & 2.41 & 6.8 & \textbf{1.0} & 1.5 & 6\%\\
gradient noise & Noisy-MLP(s=4) & 8.65 & 72.1 & \textbf{1.2} & 9.2 & 6\%\\
gradient noise & Noisy-MLP(s=256) & 43.54 & \textbf{934.9} & 1.3 & 64.0 & 89\%\\
gradient noise & Noisy-MLP(s=64) & 24.23 & \textbf{422.5} & 1.4 & 64.0 & 67\%\\
gradient noise & Noisy-MLP(s=16) & 16.00 & \textbf{233.4} & 1.7 & 36.5 & 28\%\\
gradient noise & DP-MLP($\varepsilon{=}8$) & 10.06 & 104.4 & \textbf{1.7} & 1.6 & 0\%\\
gradient noise & DP-MLP($\varepsilon{=}1$) & 43.06 & 2100.8 & \textbf{19.4} & 31.5 & 11\%\\
label RR & RR-LR & -- & \textbf{4.7} & \textbf{4.7} & 12.1 & 11\%\\
output perturbation & DP-LR($\varepsilon{=}64$) & 0.02 & \textbf{1.0} & \textbf{1.0} & 1.0 & 0\%\\
output perturbation & DP-LR($\varepsilon{=}16$) & 0.07 & \textbf{1.3} & \textbf{1.3} & 1.4 & 0\%\\
output perturbation & DP-LR($\varepsilon{=}8$) & 0.14 & \textbf{2.2} & \textbf{2.2} & 3.3 & 0\%\\
output perturbation & DP-LR($\varepsilon{=}4$) & 0.28 & \textbf{6.0} & 5.6 & 7.7 & 6\%\\
output perturbation & DP-LR($\varepsilon{=}2$) & 0.56 & 20.9 & \textbf{19.5} & 18.7 & 11\%\\
output perturbation & DP-LR($\varepsilon{=}1$) & 1.12 & 80.6 & \textbf{75.1} & 57.4 & 44\%\\
output perturbation & DP-LR($\varepsilon{=}0.5$) & 2.24 & 319.4 & \textbf{297.2} & 64.0 & 83\%\\
output perturbation & DP-LR($\varepsilon{=}0.25$) & 4.49 & 1274.7 & \textbf{1186.0} & 64.0 & 100\%\\
\bottomrule\end{tabular}

\end{table}

\paragraph{Training size.} Recall from Proposition~\ref{prop:lower}(ii) that the absolute cost of privacy noise shrinks with $n$. Does the pooling effect of Corollary~\ref{cor:pooling} shrink too? We recomputed the tier-2 proxies of all learners at $n_0\in\{200,500,1000,2000\}$, with the same number of selections ($K=32$) at every size, on \RNswNDatasets{} datasets (\Sfig{fig:nsweep}). For ordinary learners, the relations stay positive at every size (SE--MEM \RNswOrdSEMEMtwozerozero{} at $n_0=200$, \RNswOrdSEMEMtwozerozerozero{} at 2000). Pooled over all learners, SE--MEM stays near zero (\RNswAllSEMEMtwozerozero{} [\RNswAllSEMEMtwozerozeroLo, \RNswAllSEMEMtwozerozeroHi] to \RNswAllSEMEMtwozerozerozero{} [\RNswAllSEMEMtwozerozerozeroLo, \RNswAllSEMEMtwozerozerozeroHi]) and SE--MIA stays negative (\RNswAllSEMIAtwozerozero{} to \RNswAllSEMIAtwozerozerozero). The reason is that the DP learners remain far less exposed at every size: per dataset, their median memorisation is about \RRatioMEMtwozerozerozero{} and their median LiRA advantage about \RRatioMIAtwozerozerozero{} of the ordinary learners' at $n_0=2000$, essentially as at $n_0=200$ (\RRatioMEMtwozerozero{} and \RRatioMIAtwozerozero; \Sref{sec:nsweep}). Put simply, the cost of noise shrinks, but the noisy learners keep their extreme ranks, so the pooling effect is not a small-sample artefact in our range. (f-CMI is a partial exception, with pooled SE--CMI rising from \RNswAllSECMItwozerozero{} to \RNswAllSECMItwozerozerozero; but at $K=32$ the plug-in estimator has a floor of about \RMIFloorKthirtytwo{} nats---\Sref{sec:mival}---that compresses differences between near-zero learners. We therefore base this conclusion on memorisation and leakage, which have no such floor.)

\paragraph{Replications.} On multi-class data the ordinary learners show the same positive relations (SE--REP \RMCAnonDPSEREP, SE--MEM \RMCAnonDPSEMEM), and adding the multi-class DP learners reduces them to \RMCAallSEREP{} and \RMCAallSEMEM{} (\Sref{sec:mc}). A tier-1 replication at $n_0=1000$ (\RNkDatasets{} datasets) keeps the sign of \RNkSignAgree{} of \RNkNPairs{} correlations, including those involving STAB, REP and COMP (\Sref{sec:n1000}). Finally, compression size is the one proxy that tracks sample efficiency in every learner set (SE--COMP $\rho=\RRhoSECOMP$), in line with compression-based sample-complexity bounds.

\begin{example}
The spam filter illustrates both routes. Moving from LR to the full-depth tree (more capacity) multiplies memorisation by \ExCARTMemRatio{} and N@90 by \ExCARTNRatio: both get worse together. Moving from LR to DP-LR (more noise) divides memorisation by about \ExDPLRMemFactor{} (\ExLRMem\% to \ExDPLRMem\%) but multiplies N@90 by \ExDPLRNRatio: dependency falls, and sample cost rises.
\end{example}

\subsection{Unlearning cost: forgetting on request}\label{sec:res-unlearning}
In the previous section we saw two ways in which a learner can come to depend little on its training set. Let us now ask a closely related, practical question: how costly is it to make a learner forget \emph{one} example on request? Recall from Sect.~\ref{sec:notions} that exact unlearning retrains the model without the example. We define the unlearning cost of a learner as the fraction of test predictions that change when one training example is deleted and the model is retrained with the same internal randomness (UNL). UNL is thus a form of \emph{prediction churn}, the disagreement between two models' predictions \citep{milanifard2016launch}, here between the original model and the exactly retrained one. In plain terms, UNL measures how much a model would have to change to honour a deletion request exactly; a learner with UNL $=0$ can forget for free. Because the hardest requests concern unusual examples, the headline UNL deletes the 10 most memorised training examples (their memorisation scores come from the supersample experiment of Sect.~\ref{sec:proxies}); we also report UNL for 10 random deletions, the fraction of random deletions that change nothing at all (\emph{free deletions}), and how often the deleted example's own prediction changes (\emph{forgotten}). Table~\ref{tab:unlearning} gives the results for all \RUnlNLearners{} learners on \RUnlNDatasets{} datasets.

\begin{example}
Deleting one of the most memorised emails from the spam filter's training set and retraining changes \RExUnlCART\% of the tree's test predictions, against \RExUnlLR\% for LR and \RExUnlDPLR\% for DP-LR. The deleted email's own prediction changes in \RExForgetCART\% of cases for the tree, \RExForgetLR\% for LR and \RExForgetDPLR\% for DP-LR: the tree had memorised these emails, so forgetting them changes how it treats them, whereas DP-LR had never relied on them.
\end{example}

\paragraph{Where unlearning cost sits among the notions.} UNL belongs to the stability cluster of Sect.~\ref{sec:res-structure}: it correlates with replace-one stability ($\rho=\RUnlRhoSTAB$), replicability (\RUnlRhoREP), memorisation (\RUnlRhoMEM) and f-CMI (\RUnlRhoCMI), much less with membership leakage (\RUnlRhoMIA) and not with drop-robustness (\RUnlRhoFRAG). Deleting a memorised example costs more than deleting a random one (median ratio \RUnlMemOverRand), and memorised examples are forgotten in \RUnlForgetMem\% of deletions against \RUnlForgetRand\% for random ones---as Proposition~\ref{prop:single} predicts, it is the rare, fitted examples whose removal must change the model.\footnote{In a soft-margin SVM only the support vectors determine the model, so deleting any other example leaves it essentially unchanged. Over \RSvmNDatasets{} datasets, the misclassified support vectors are memorised to some extent (mean memorisation \RSvmMisMem, against \RSvmNonMem{} for non-support vectors) and deleting one changes \RSvmMisUnl\% of test predictions, but never its own prediction. The most memorised examples are mostly correctly classified support vectors with dual weight $\alpha_j=C$ (\RSvmBoundedTop\% of the ten most memorised), whose deletion flips their own prediction in \RSvmBoundedSelf\% of cases (\Sref{sec:svmcheck}).} A full-depth tree illustrates this well: most random deletions are free (\RUnlCARTFree\%), but deleting a memorised example changes \RUnlCART\% of its test predictions.

\begin{figure}[!htbp]\centering
\includegraphics[width=0.95\textwidth]{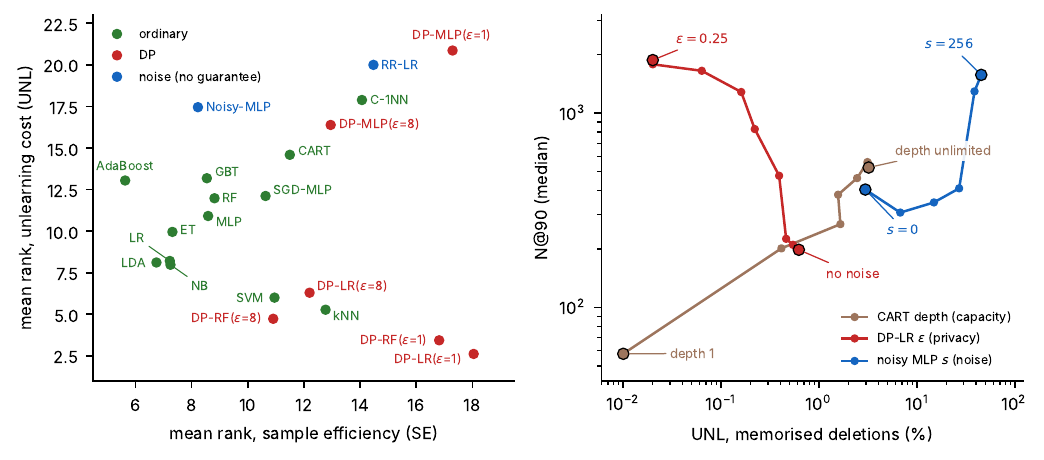}
\caption{Left: mean within-dataset ranks of unlearning cost against sample efficiency, one point per learner (lower = cheaper to forget / faster to learn); green, ordinary learners; red, DP learners; blue, noise learners without a privacy guarantee. Right: unlearning cost against N@90 along the three dials (medians over datasets): \emph{brown}, CART depth from 1 to unlimited (capacity); \emph{red}, DP-LR from $\varepsilon=0.25$ to no noise (privacy); \emph{blue}, noisy-MLP gradient-noise scale from $s=0$ to $s=256$ (noise without privacy). The two ends of each dial are drawn with a black outline and labelled in the dial's colour, with a leader line to the point. Lowering capacity reduces both costs; output perturbation reduces UNL but raises N@90; gradient noise raises both.}\label{fig:unlearning}
\end{figure}

\paragraph{Two routes, again---with a twist.} Fig.~\ref{fig:unlearning} shows how unlearning cost relates to sample efficiency, across learners (left) and along the three dials (right). Along the capacity route, low dependency comes with low cost on both counts: a lower-capacity learner needs fewer examples \emph{and} changes less when one is deleted. Lowering CART's depth lowers UNL (within-dataset $\rho = -0.88$) while speeding up saturation ($\rho = -0.50$). Along the noise route the picture depends on \emph{how} the noise is injected. Output perturbation adds one noise draw at the end, which is fixed by the seed and does not depend on the data, so lowering DP-LR's $\varepsilon$ makes deletion nearly free ($\rho=\RUnlDialEps$; median UNL \RUnlDPLR\% at $\varepsilon=1$), at the usual cost in data ($\rho=\RUnlDialEpsNninety$). Gradient noise and label randomisation, on the other hand, consume their randomness example by example (through minibatch sampling and per-example label flips), so deleting one example re-draws the randomness for many others. For these learners the retrained model differs from the original almost as much as a model trained with a new seed (UNL is \RUnlSeedRatio{} times the \emph{seed-only disagreement}, i.e.\ the fraction of test predictions that change when the same sample is retrained with a different seed), UNL \emph{rises} with the noise scale ($\rho=\RUnlDialNoise$), and the most extreme cases are DP-MLP at $\varepsilon=1$ (\RUnlDPMLPone\%) and RR-LR (\RUnlRRLR\%). Dropout, which also draws its randomness example by example, shows the same effect inside a standard MLP: its unlearning cost rises with the dropout rate ($\rho=\RNNDropUnl$; Appendix~\ref{app:nn-mlp}). On CIFAR-10, mini-batch SGD alone has the same effect: deleting one image reshuffles every later mini-batch, so an exact retrain differs from the original about as much as a re-seeded one (median ratio \RCfUnlRatioMed; Appendix~\ref{app:nn-cifar}). Note that this is a statement about exact unlearning against a single retrained model; certified unlearning is defined in distribution, and in distribution these learners change little (Sect.~\ref{sec:discussion}). Finally, compression and free deletions are only weakly related ($\rho=\RUnlFreeComp$), and sample efficiency relates to UNL as it does to the other cluster members: positively for ordinary learners (SE--UNL $\rho=\RUnlSEOrd$ [\RUnlSEOrdLo, \RUnlSEOrdHi]) and weakly once DP and noise learners are pooled (\RUnlSEAll; Fig.~\ref{fig:unlearning}, left).

\begin{table}[!htbp]\centering\scriptsize
\caption{Unlearning cost (medians over \RUnlNDatasets{} datasets): test predictions changed by exact deletion of one of the 10 most memorised or of 10 random training examples (UNL), share of random deletions that change nothing (free), share of memorised deletions after which the deleted example's own prediction changes (forgotten), and mean within-dataset rank of UNL. Best value per column in bold (lowest UNL and rank, most free deletions), together with the corresponding learner. \ours{} marks the proxy proposed in this paper.}\label{tab:unlearning}
\begin{tabular}{lrrrrr}\toprule
Learner & UNL$^\dagger$, memorised (\%) & UNL, random (\%) & free deletions (\%) & forgotten (\%) & mean rank\\\midrule
\textbf{DP-LR($\varepsilon{=}1$)}& \textbf{0.06} & \textbf{0.05} & 60 & 0 & \textbf{2.6} \\
DP-RF($\varepsilon{=}1$) & 0.19 & 0.15 & 55 & 0 & 3.4\\
DP-RF($\varepsilon{=}8$) & 0.26 & 0.17 & 35 & 5 & 4.7\\
kNN & 0.45 & 0.16 & 35 & 15 & 5.3\\
SVM & 0.52 & 0.18 & 50 & 50 & 6.0\\
DP-LR($\varepsilon{=}8$) & 0.48 & 0.24 & 15 & 0 & 6.3\\
NB & 0.73 & 0.17 & 40 & 20 & 8.0\\
LDA & 0.77 & 0.31 & 20 & 20 & 8.1\\
LR & 0.80 & 0.29 & 40 & 30 & 8.2\\
ET & 1.46 & 1.00 & 0 & 90 & 10.0\\
MLP & 1.33 & 0.53 & 0 & 80 & 10.9\\
RF & 2.32 & 2.36 & 0 & 100 & 12.0\\
SGD-MLP & 2.07 & 1.93 & 0 & 30 & 12.1\\
AdaBoost & 2.71 & 1.80 & 0 & 60 & 13.0\\
GBT & 3.05 & 2.27 & 0 & 90 & 13.2\\
\textbf{CART}& 4.33 & 1.10 & \textbf{70} & 85 & 14.6\\
DP-MLP($\varepsilon{=}8$) & 6.02 & 6.45 & 0 & 30 & 16.4\\
Noisy-MLP & 7.07 & 6.76 & 0 & 55 & 17.5\\
C-1NN & 8.54 & 7.75 & 0 & 80 & 17.9\\
RR-LR & 22.73 & 16.52 & 0 & 40 & 20.0\\
DP-MLP($\varepsilon{=}1$) & 35.35 & 35.27 & 0 & 40 & 20.9\\
\bottomrule\end{tabular}

\end{table}

\subsection{What transfers from theory}\label{sec:res-theory}
In this section we check two kinds of theoretical results in practice: privacy guarantees, through membership-inference audits, and generalisation bounds.

\paragraph{Privacy audits.} Recall from Sect.~\ref{sec:notions} that a membership-inference attack gives a lower bound $\hat\varepsilon_{\mathrm{lb}}$ on a model's true privacy level. A likelihood-ratio audit \citep{carlini2022lira} built from the supersample's own models respects all DP guarantees: the largest $\hat\varepsilon_{\mathrm{lb}}$ over the \RNDP{} DP learners is \RDPAllEpsMax{} for nominal $\varepsilon\in\{1,8\}$. The noise-free SGD twin is audited at \RSGDMLPEps{} and the non-private noisy MLP at \RNoisyMLPEps. This holds, however, only with fresh randomness in every training run. With a fixed seed, output perturbation is deterministic---the same noise is added to every model---and the audit found $\hat\varepsilon_{\mathrm{lb}}=1.96$ for nominal $\varepsilon=1$. Replicability, conversely, \emph{requires} shared randomness: DP-LR($\varepsilon{=}1$) is the most replicable learner with a shared seed, yet its predictions differ on \RSeedDisDPone{} of test points across seeds. In plain terms, privacy needs the randomness to be secret and fresh, and replicability needs it to be shared, which is why the two cannot be measured with the same protocol.

\paragraph{Bounds.} The f-CMI bound \citep{harutyunyan2021fcmi} is non-vacuous in \RFracCMINonvacuous\% of (dataset, learner) cells at $n_0=\RNzero$ and is about \RMedTightness{} times the observed generalisation gap. It orders learners like the gap ($\rho=\ROrderRhoBound$), keeps this ratio from $n=\RNMinScaling$ to $n=\RNMaxScaling$, and remains informative at $n_0=1000$ (non-vacuous in \RNkFracNonvac\%, about \RNkTight{} times the gap). Compression bounds (median \RCompBoundMedian) and Rademacher margin bounds (best \RMarginNmaxMin{} at the largest $n$) are vacuous (Table~\ref{tab:bounds}). The estimators behind these numbers were validated by simulation (\Sref{sec:mival}): the binary estimator is accurate, and so is the loss-based CMI of \citet{hellstrom2022ecmi} for multi-class tasks (error at most \REMIBiasMax), whereas our permutation-corrected multi-class f-CMI under-estimates large values by up to \RMIBiasMax{} nats. On the multi-class tasks the two rank learners alike (median $\rho=\RMCecmiRho$).

\begin{table}[!htbp]\centering\scriptsize
\caption{Bound families (medians over datasets; values $\ge0.5$ are vacuous for binary classification). Tightest (lowest) value per column in bold.}\label{tab:bounds}
\resizebox{\textwidth}{!}{\begin{tabular}{lrrrrrrr}\toprule
 & \multicolumn{5}{c}{$n=200$} & \multicolumn{2}{c}{$n=n_{\max}$}\\\cmidrule(lr){2-6}\cmidrule(lr){7-8}
Learner & gap & f-CMI bd. & test err. & compr. bd. & margin bd. & test err. & margin bd.\\\midrule
NB & 0.014 & 0.060 & 0.275 & 0.917 & -- & 0.253 & --\\
LDA & 0.031 & 0.067 & 0.161 & 0.762 & \textbf{1.38} & 0.142 & 1.12\\
LR & 0.033 & 0.091 & 0.157 & 0.718 & \textbf{1.38} & 0.154 & 1.12\\
kNN & 0.044 & 0.112 & 0.146 & 0.866 & -- & 0.083 & --\\
C-1NN & 0.193 & 0.497 & 0.194 & 0.879 & -- & 0.136 & --\\
SVM & 0.047 & 0.115 & 0.110 & 0.737 & -- & 0.068 & --\\
CART & 0.160 & 0.448 & 0.166 & 0.988 & -- & 0.121 & --\\
RF & 0.094 & 0.271 & 0.100 & 0.723 & -- & \textbf{0.060} & --\\
ET & 0.077 & 0.238 & \textbf{0.087} & \textbf{0.693} & -- & 0.063 & --\\
GBT & 0.113 & 0.308 & 0.112 & 0.836 & -- & 0.071 & --\\
AdaBoost & 0.094 & 0.243 & 0.114 & 0.780 & 2.30 & 0.089 & 1.45\\
MLP & 0.090 & 0.257 & 0.114 & 0.734 & -- & 0.077 & --\\
DP-LR($\varepsilon{=}1$) & \textbf{0.004} & \textbf{0.050} & 0.459 & 0.925 & \textbf{1.38} & 0.238 & 1.07\\
DP-LR($\varepsilon{=}8$) & 0.020 & 0.063 & 0.282 & 1.000 & \textbf{1.38} & 0.189 & \textbf{0.92} \\
SGD-MLP & 0.036 & 0.094 & 0.145 & 0.730 & -- & 0.085 & --\\
DP-MLP($\varepsilon{=}1$) & 0.021 & 0.061 & 0.316 & 1.000 & -- & 0.179 & --\\
DP-MLP($\varepsilon{=}8$) & 0.036 & 0.092 & 0.155 & 0.999 & -- & 0.096 & --\\
DP-RF($\varepsilon{=}1$) & 0.021 & 0.063 & 0.302 & 1.000 & -- & 0.178 & --\\
DP-RF($\varepsilon{=}8$) & 0.031 & 0.087 & 0.216 & 1.000 & -- & 0.161 & --\\
RR-LR & 0.028 & 0.080 & 0.299 & 1.000 & -- & 0.194 & --\\
Noisy-MLP & 0.071 & 0.172 & 0.147 & 0.810 & -- & 0.098 & --\\
\bottomrule\end{tabular}
}
\end{table}

\subsection{The procedure around a learner}\label{sec:res-procedure}
So far we have studied learners with their default settings, trained once on i.i.d.\ data. In practice a learner is usually tuned, run under a compute budget and deployed on data that change over time. These parts of the procedure are not needed for the two-routes story, so let us only summarise them here; full results are in \Sref{sec:procedure}. Per-sample tuning, with the validation data counted against $n$, makes learners less stable (the replace-one flip rate rises in \RTuneFlipUpGrid\% of (dataset, learner) pairs with grid search) and more seed-dependent, but, because it tends to select more regularised configurations, it rarely raises memorisation (in \RTTwoMemUp\% of pairs) and buys little accuracy at these sizes (median gain \RGainGridonezerotwofour{} points at $n=1024$); rank profiles are robust to it (Kendall $\tau=\RTauoverall$). Under matched CPU budgets the accuracy ranking reshuffles ($\rho=\RBudRhoD$), and robustness to imperfect data is multi-dimensional (median pairwise $\rho=\RCondRhoMed$). Under drift (\RDriftNStreams{} streams), periodic retraining helps in \RRetrainAllHelps\% of (stream, learner) cases, streaming learners beat the best retrained batch learner on only \RRiverBeatsRetrain{} of \RDriftNStreams{} streams, and a learner's dependency profile is unrelated to its drift loss ($\rho=\RDepDriftLossRho$). Put simply, under drift it matters much more \emph{how often} a model is refreshed than \emph{which} model it is.

\subsection{How robust are these conclusions?}\label{sec:res-robust}
To close the results, let us collect the checks that the conclusions above passed; Appendix~\ref{app:robust} gives the numbers. The headline correlations are supported by dataset-bootstrap intervals (\RBSNexcl{} of \RBSNpairs{} exclude zero, and the ``separate axis'' pairs contain it). They are unchanged on effect sizes and raw scales, and when any one ordinary learner family is left out. Learner rankings agree across independent supersamples (median Kendall $\tau\ge\RRelMemorisationTau$) and across two further train/test splits, on which \RSeedSignAgree{} of \RSeedNCorr{} classification correlations keep their sign. Finally, our mutual-information estimators are accurate in simulations with known mutual information. Table~\ref{tab:summary} records which of these checks each finding passes.

% =====================================================================================================
\section{Does the picture hold for regression?}\label{sec:regression}
So far we have studied classification. Many of the notions of Sect.~\ref{sec:notions}, however, are defined for any loss, and practitioners face the same questions when they predict a number rather than a class. In this section we therefore repeat the \emph{entire} study for regression. We first explain how each proxy carries over (Sect.~\ref{sec:reg-proxies}), then revisit, in turn, the profiles (Sect.~\ref{sec:reg-profiles}), the two routes (Sect.~\ref{sec:reg-routes}), and the checks of theory, unlearning and procedure (Sect.~\ref{sec:reg-rest}). Sect.~\ref{sec:reg-summary} summarises what carries over. Full tables are in \Sref{sec:regsupp}.

\subsection{From classification to regression}\label{sec:reg-proxies}
The main difficulty is that several proxies were defined through 0-1 quantities---a prediction either flips or it does not, an example is either classified correctly or not. For regression we replace each of them by its natural continuous counterpart, measured in units of the target's standard deviation $\sigma_y$ (targets are standardised with public pool statistics, so that $\sigma_y=1$). \Stab{tab:regproxies} lists the correspondence. In plain terms: a flip becomes ``how far the prediction moves'', a disagreement becomes ``how far apart two models' predictions are'', accuracy becomes $R^2$, and ``classified correctly'' becomes ``small squared error''. Two technical choices deserve a word. First, squared errors are capped at $4\sigma_y^2$ (i.e.\ errors beyond $2\sigma_y$ count as $2\sigma_y$), so that a few wild predictions of a very noisy learner cannot dominate a mean; $R^2$ is computed with the same capped loss. Second, mutual information needs discrete quantities, so for CMI we threshold the squared error at its median in each supersample experiment and use the loss-based CMI of the thresholded loss \citep{hellstrom2022ecmi}, which still bounds the generalisation gap of that (bounded) loss.

\paragraph{Data and learners.} We use \RRgNDatasets{} regression tasks: twelve PMLB tasks \citep{olson2017pmlb} (CPU activity, pole telecommunications, 2D planes, house prices in two versions, robot-arm kinematics, satellite images, synthetic multivariate and Friedman targets, wind speed, pollen) and a long-tailed synthetic task, the regression version of the one in Sect.~\ref{sec:design}. The \RRgNOrd{} ordinary learners are the regression versions of the classification learners: ordinary least squares, ridge regression, Bayesian ridge (standing in for the generative models), $k$NN, an RBF support-vector regressor, CART, RF, ET, GBT, AdaBoost, an MLP and a small SGD-trained MLP. The \RRgNDP{} DP learners are ridge regression with $(\varepsilon,\delta)$-DP sufficient-statistics perturbation (DP-SSP; noise added to $X^\top X$ and $X^\top y$), an MLP trained with DP-SGD and a DP random regression forest, each at $\varepsilon\in\{1,8\}$. The \RRgNNoise{} noise learners are ridge regression on Laplace-privatised targets (the analogue of label randomisation) and the noisy MLP. All scenarios of the classification study are repeated (\Sref{sec:regsupp}); for the drift study we also use four real time-ordered streams \citep{fanaee2014event,liang2015assessing,harries1999splice} and the King County (Washington) house-sales records\footnote{House Sales in King County, USA (Kaggle dataset): \url{https://www.kaggle.com/datasets/harlfoxem/housesalesprediction}}.

\begin{example}
For regression we switch to a second running example: predicting the median house value of a district (the California housing task) from 200 districts. We compare the same kinds of learners as for the spam filter: ridge regression, a fully grown regression tree and ridge regression with DP-SSP at $\varepsilon=1$.
\end{example}

\subsection{Profiles and agreement between notions}\label{sec:reg-profiles}
Let us first look at the profiles (\Stab{tab:reg-headline}; radar charts in \Sref{sec:regsupp}). As in classification, the generative-style linear model (Bayesian ridge) is the least data-dependent ordinary learner and the single tree, \RRgWorstOrd, the most. The axes are again very unequal: between the least and the most dependent learner, LiRA advantage varies \RRgSpreadMIA-fold, replicability \RRgSpreadREP-fold and memorisation \RRgSpreadMEM-fold. Unlike in classification, sample efficiency also varies a lot (\RRgSpreadSE-fold), because the noisy learners saturate much later: their N@90 is far larger than that of the ordinary learners, although they converge to a lower $R^2$. Stability, replicability, CMI and memorisation again form one cluster (pairwise $\rho$ \RRgClusterFourMin--\RRgClusterFourMax), membership leakage tracks CMI (\RRgRhoCMIMIA) but hardly replicability (\RRgRhoRepMIA), and compression size (COMP--CMI $\rho=\RRgRhoCOMPCMI$) and drop-robustness ($|\rho|\le\RRgFragMaxAbs$) are again separate axes. Two eigen-directions explain \RRgEigVarTwo\% of the variance. Rank and effect-size profiles agree (median per-axis $\rho=\RRgRawRankRhoMed$).

\begin{example}
For house prices, replacing one of the 200 training districts moves the tree's predictions by \RRgExCARTFlip\% of $\sigma_y$ on average, against \RRgExRidgeFlip\% for ridge and \RRgExDPSSPFlip\% for DP-SSP. The tree's mean memorisation is \RRgExCARTMem\% of $\sigma_y^2$, against \RRgExRidgeMem\% for ridge and \RRgExDPSSPMem\% for DP-SSP; a membership attack gains \RRgExCARTMIA\% over chance on the tree and nothing on DP-SSP. As for the spam filter, the tree depends most on its sample and the private learner least.
\end{example}

\subsection{Two routes to low data dependency in regression}\label{sec:reg-routes}
We now repeat the central test of Sect.~\ref{sec:res-routes}. Recall that, according to Corollary~\ref{cor:pooling}, learners with low capacity and learners with injected noise should pull the relation between dependency and sample efficiency in opposite directions.

\paragraph{Learner groups.} This is exactly what we find (Table~\ref{tab:reg-sets}). Among ordinary learners, those that saturate quickly memorise less (SE--MEM $\rho=\RRgSetOrdSEMEM$ [\RRgSetOrdSEMEMLo, \RRgSetOrdSEMEMHi]), are more replicable (SE--REP \RRgSetOrdSEREP) and carry less information (SE--CMI \RRgSetOrdSECMI). Adding the DP learners turns these relations negative (SE--MEM \RRgSetOrdDPSEMEM, SE--CMI \RRgSetOrdDPSECMI, SE--MIA \RRgSetOrdDPSEMIA), and pooling all learners gives SE--MEM \RRgSetAllSEMEM{} and SE--CMI \RRgSetAllSECMI. In raw terms, the median DP learner needs N@90\,$=$\,\RRgEffDpNninety{} examples against \RRgEffOrdNninety{} for the median ordinary learner, with mean memorisation \RRgEffDpMem{} against \RRgEffOrdMem{} ($10^{-2}\sigma_y^2$). The two noise learners again differ: Laplace-privatised targets behave like a DP learner, whereas the noisy MLP does not, so that adding only the noise learners keeps the ordinary-learner relations (SE--REP \RRgSetOrdNoiseSEREP).

\begin{table}[!htbp]\centering\scriptsize
\caption{Regression: rank correlations between sample efficiency and dependency proxies (95\% dataset-bootstrap intervals) for four learner sets.}\label{tab:reg-sets}
\resizebox{\textwidth}{!}{\begin{tabular}{lrrrr}\toprule
Pair & ordinary & + DP & + noise & all\\\midrule
SE--REP & +0.41 [+0.15, +0.62] & -0.00 [-0.19, +0.15] & +0.51 [+0.31, +0.67] & +0.13 [-0.03, +0.26]\\
SE--MEM & +0.48 [+0.33, +0.61] & -0.14 [-0.27, -0.01] & +0.30 [+0.16, +0.41] & -0.18 [-0.30, -0.05]\\
SE--CMI & +0.33 [+0.17, +0.46] & -0.27 [-0.43, -0.12] & +0.10 [-0.05, +0.23] & -0.33 [-0.47, -0.20]\\
SE--STAB & +0.11 [-0.12, +0.31] & -0.14 [-0.27, -0.04] & +0.25 [+0.08, +0.41] & +0.00 [-0.11, +0.09]\\
SE--COMP & +0.22 [-0.01, +0.40] & +0.26 [+0.18, +0.34] & +0.39 [+0.22, +0.53] & +0.32 [+0.25, +0.40]\\
SE--MIA & +0.23 [+0.04, +0.38] & -0.49 [-0.61, -0.39] & -0.04 [-0.20, +0.09] & -0.54 [-0.66, -0.45]\\
SE--UNL & +0.10 [-0.00, +0.21] & -0.09 [-0.15, -0.03] & +0.33 [+0.27, +0.39] & +0.07 [+0.02, +0.13]\\
\bottomrule\end{tabular}
}
\end{table}

\begin{figure}[!htbp]\centering
\includegraphics[width=0.95\textwidth]{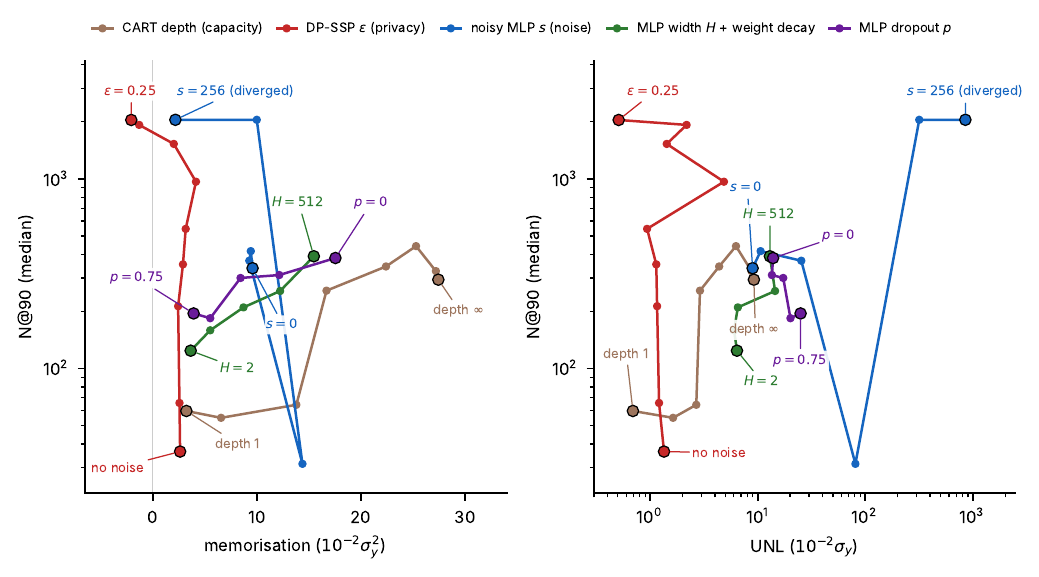}
\caption{Regression dials (medians over datasets): memorisation (left) and unlearning cost (right) against N@90. \emph{Brown}, CART depth from 1 to unlimited ($\infty$; capacity); \emph{red}, DP-SSP from $\varepsilon=0.25$ to no noise (privacy); \emph{blue}, noisy-MLP gradient-noise scale from $s=0$ to $s=256$ (noise without privacy; from $s=64$ on the network no longer learns and N@90 is censored at the largest training size); \emph{green}, MLP width $H$ from 2 to 512 with weight decay; \emph{purple}, dropout rate $p$ from 0 to 0.75. The two ends of each dial are drawn with a black outline and labelled in the dial's colour, with a leader line to the point (in the right panel the ends $H=512$ and $p=0$ nearly coincide). Memorisation can be negative for very noisy learners, so its axis is linear.}\label{fig:reg-dials}
\end{figure}

\paragraph{Dials.} The dials tell the same story within single families (Fig.~\ref{fig:reg-dials}; \RRgDialNDatasets{} datasets). Lowering a regression tree's depth lowers memorisation (median \RRgDialDepMemhi{} at full depth to \RRgDialDepMemlo{} at depth~1, $10^{-2}\sigma_y^2$) and makes it saturate sooner (N@90 from \RRgDialDepNhi{} to \RRgDialDepNlo). Lowering DP-SSP's $\varepsilon$ lowers membership leakage (within-dataset $\rho=\RRgDialEpsMIA$ between moving towards less dependency and MIA) but slows saturation dramatically (N@90 from \RRgDialEpsNhi{} without noise to \RRgDialEpsNlo{} at $\varepsilon=0.25$; $\rho=\RRgDialEpsNninety$). Inside the neural family, weight decay again lowers memorisation at a given width (in \RRgWdMemDown\% of cases) without slowing learning (in \RRgWdNDown\% of cases N@90 is no larger); wider networks again memorise and leak more (within-dataset $\rho$ between narrowing the network and memorisation \RRgDialWidthMem, and leakage \RRgDialWidthMIA) with little effect on N@90 (\RRgDialWidthNninety); and dropout lowers memorisation, CMI and leakage almost perfectly monotonically ($\rho=\RRgDialDropMem$) while raising the unlearning cost ($\rho=\RRgDialDropUnl$), exactly as in classification. The gradient-noise dial is where regression differs most: beyond a moderate noise scale the noisy MLP does not merely learn more slowly, it stops learning altogether ($R^2<0$ at $s\ge64$), so that N@90 relative to its own plateau is no longer meaningful; up to that point CMI and leakage fall with the noise ($\rho=\RRgDialNoiseCMI$ and \RRgDialNoiseMIA) while stability and unlearning cost get worse ($\rho=\RRgDialNoiseFlip$ and \RRgDialNoiseUnl).

\paragraph{Noise scale and sample cost.} Recall that we converted each noise mechanism's noise-to-signal ratio into the sample-size inflation it predicts (Sect.~\ref{sec:res-routes}). For DP-SSP the natural NSR is the size of the change in the weights caused by the noise, relative to the weights; along the $\varepsilon$ dial, N@90 rises with it (median within-dataset $\rho=\RRgNSRRhoEps$). The variance-based prediction of the sample cost is almost exact for output perturbation (median $\log_2$ error \RRgInflBiasOut) and within a factor of about two for label noise (\RRgInflBiasLab), and pooled over mechanisms predicted and observed inflation agree in rank ($\rho=\RRgInflRho$). For gradient noise most points are censored, for the reason given above.

\paragraph{Training size.} Repeating the sample-size sweep of Sect.~\ref{sec:res-routes} (\RRgNswNDatasets{} datasets, $K=32$ at every size), the ordinary-learner relation stays positive (SE--MEM \RRgNswOrdSEMEMtwozerozero{} at $n_0=200$, \RRgNswOrdSEMEMtwozerozerozero{} at 2000) and the pooled relation stays masked (\RRgNswAllSEMEMtwozerozero{} and \RRgNswAllSEMEMtwozerozerozero), because the DP learners keep their extreme ranks (their median memorisation is \RRgNswRatioMemtwozerozerozero{} of the ordinary learners' at $n_0=2000$; full table in \Sref{sec:regsupp}).

\subsection{Theory and unlearning}\label{sec:reg-rest}
In this section we check, for regression, the remaining results of Sects.~\ref{sec:res-unlearning} and \ref{sec:res-theory}.

\paragraph{Privacy audits and bounds.} With fresh randomness in every run, the likelihood-ratio audit again respects every DP guarantee (largest $\hat\varepsilon_{\mathrm{lb}}$ over the \RRgNDP{} DP learners: \RRgDPAllEpsMax). The loss-based CMI bound on the thresholded loss holds in \RRgBoundHolds\% of cells, is non-vacuous in \RRgFracBoundNonvac\%, is about \RRgBoundTight{} times the observed gap, and orders learners like the gap ($\rho=\RRgBoundOrderRho$).

\paragraph{Rare examples.} Proposition~\ref{prop:single} has a simple regression counterpart. If an example's target is independent of everything else, with variance $\sigma_y^2$, no learner that has not seen it can predict it better than by its mean, so its expected (capped) out-of-sample squared error is at least $\mathbb E[\min(y^2,4)]$ (\RRgLBFloor{} for Gaussian targets); a learner that interpolates its training data therefore memorises such an example by at least that much. On synthetic singleton data all learners respect the floor (smallest out-of-sample loss \RRgLBOutMin), and the interpolating ones memorise at least \RRgLBInterpMemMin{} (\Sref{sec:regsupp}).

\paragraph{Unlearning cost.} Recall that UNL measures how much a model would have to change to honour
a deletion request exactly. In regression it again belongs to the stability cluster (UNL--STAB $\rho=\RRgUnlRhoSTAB$, UNL--REP \RRgUnlRhoREP), and memorised examples are forgotten in \RRgUnlForgetMem\% of deletions. The noise route splits as before: noise drawn once on aggregate statistics (DP-SSP), the regression counterpart of output perturbation, leaves deletion about as cheap as for non-private ridge regression, and the DP random forest makes it cheapest of all (\RRgUnlBest), whereas learners whose noise is consumed example by example make it expensive (UNL is \RRgUnlSeedRatio{} times their seed-only disagreement), with Laplace-privatised targets the most extreme case (\RRgUnlWorst).

\paragraph{Procedure.} Results on tuning, drift, data conditions and compute are again reported in \Sref{sec:procedure}. Two points are worth noting. The effects of tuning on dependency are weaker than in classification. And on the four real streams, three of which are strongly seasonal, training on the most recent 1024 points is \emph{worse} than training on a random past sample (median \RRgRecentGainreal{} $R^2$ points), while periodic retraining with the longest window helps most: on real data, ``recent'' must still be long enough to cover the cycles of the process.

\subsection{What carries over}\label{sec:reg-summary}
To summarise this section: every qualitative conclusion of the classification study about the notions themselves---the cluster, the two routes, the pooling effect, the bounds, the audits and the unlearning cost---carries over to regression, and so do the procedural conclusions about drift, data conditions and compute (only the effect of tuning on dependency is weaker). The learners themselves are also ranked similarly on most axes: over the \RRgClsNPairs{} learners with a direct counterpart (e.g.\ logistic and ridge regression, DP-LR and DP-SSP), the Kendall $\tau$ between the classification and regression rank profiles is \RRgClsTauOverall{} overall (median per-axis \RRgClsTauMed; Table~\ref{tab:reg-vs-cls}). The main difference is quantitative: in regression, too much gradient noise stops learning altogether rather than slowing it, so the noise route there is best studied through calibrated mechanisms (output perturbation, label noise) and moderate noise scales.

\begin{table}[!htbp]\centering\scriptsize
\caption{Agreement between the classification and regression rank profiles of corresponding learners (Kendall $\tau$ per axis).}\label{tab:reg-vs-cls}
\begin{tabular}{lrrrrrrrrr}\toprule
 & SE & STAB & REP & COMP & LBLN & CMI & MIA & MEM & FRAG\\\midrule
Kendall $\tau$ & +0.70 & +0.59 & +0.45 & +0.33 & +0.57 & +0.76 & +0.76 & +0.74 & +0.22\\
\bottomrule\end{tabular}

\end{table}

% =====================================================================================================
\section{Discussion}\label{sec:discussion}
In this section we step back and ask what the results mean for theory, for practice and for empirical methodology, and where their limits lie.

\paragraph{For theory.} The empirical structure agrees with theory where theory is specific: DP implies low CMI and low leakage, f-CMI bounds track generalisation, and compression size relates to sample complexity. It also shows what worst-case results do not say: the \emph{degrees} of replicability and privacy are only weakly related across practical learners, even though the two properties are equivalent in existence \citep{bun2023stability}. The two-routes picture suggests a refinement: dependency bounds should separate how \emph{capacity} and how \emph{noise} enter them, because the two push sample complexity in opposite directions (Sect.~\ref{sec:formal}). It also raises three open questions. First, a \emph{frontier}: for a target level of dependency, what is the smallest sample cost that any algorithm can achieve, and which route attains it? A lower bound showing that reducing capacity is cheaper in samples than adding noise whenever the target lies in a smaller class would turn the two routes from an empirical regularity into a theorem. Second, a theory of the sample cost of noise in terms of its \emph{effective} size: our variance-based prediction overstates the cost of gradient noise, because most of that noise falls in directions that do not affect the loss, while weighting the noise by the empirical Fisher information understates it (Sect.~\ref{sec:res-routes}). The right measure of how much noise a learner receives thus lies between its total size and its curvature-weighted size, and it is not $\varepsilon$. Third, a notion of \emph{deletion stability under shared randomness}: algorithms whose randomness is independent of the data (output perturbation) can forget cheaply, whereas those whose randomness is consumed example by example cannot (Sect.~\ref{sec:res-unlearning}). Neither classical stability nor DP captures this distinction, and it suggests noisy algorithms whose randomness is keyed to the identity of each example rather than to its position in the data, for instance mini-batches drawn by hashing example identifiers, so that a deletion does not reshuffle the randomness used for all other examples.

\paragraph{For practice.} If a learner that depends little on its data is wanted---for privacy, for reproducibility or for robustness---the cheapest route is capacity control: it costs accuracy at the plateau, but not samples. Noise injection costs samples, and the cost is set by the noise-to-signal ratio, not by the privacy guarantee. Finally, the procedure around a learner matters too: tuning adds instability and seed dependence, and under drift refreshing a model matters more than choosing a stable one (Sect.~\ref{sec:res-procedure}).

\paragraph{Connection to machine unlearning.} The title of this paper speaks of forgetting, and the connection to machine unlearning \citep{cao2015towards,ginart2019making,bourtoule2021machine} is more than a metaphor. Let us spell it out in five points.
\begin{enumerate}
\item \emph{Low dependency makes unlearning cheap.} Certified unlearning asks for the unlearned model to be nearly indistinguishable from one retrained without the deleted example \citep{guo2020certified,sekhari2021remember}, a condition of the same form as differential privacy. A learner that is stable or private already nearly meets it, so the proxies of the stability cluster---and UNL, which joins it (Sect.~\ref{sec:res-unlearning})---estimate how much ``forgetting work'' each learner leaves to an unlearning method.
\item \emph{The two routes are two unlearning strategies.} A low-capacity learner memorises little, so there is little to unlearn; certified-removal methods instead add noise to hide what remains \citep{guo2020certified,sekhari2021remember}. Our results say what each costs: the capacity route costs plateau accuracy, while the noise route costs samples, in proportion to the noise-to-signal ratio (Sect.~\ref{sec:res-routes}).
\item \emph{Rare examples set a floor on forgetting.} By Proposition~\ref{prop:single}, a learner that interpolates a rare example changes its prediction on that example with probability $1-1/K_c$ when the example is deleted, whatever unlearning method is used, because the retrained model genuinely differs; $\varepsilon$-DP caps this change at $(e^\varepsilon-1)/K_c$. Our measurements agree: memorised examples are forgotten far more often than random ones.
\item \emph{How noise is injected matters for exact unlearning.} Noise drawn once and independently of the data (output perturbation) makes exact deletion nearly free with a fixed seed, whereas noise consumed example by example (minibatch sampling, per-example label flips) makes exact deletion about as disruptive as re-seeding. A practical consequence is to make per-example randomness \emph{deletion-consistent}, e.g.\ by deriving it from each example's identity rather than its position, so that deleting one example does not re-draw the randomness for the others.
\item \emph{Compression and influence.} If a model can be rebuilt from a small subset of its data, deleting any example outside that subset needs no retraining at all, which is the idea behind support-vector and sharded unlearning \citep{bourtoule2021machine}; and influence-based approximate unlearning \citep{guo2020certified} rests on the same quantities as our drop-robustness proxy. Both are only weakly tied to the stability cluster in our data, suggesting that unlearning difficulty has more than one axis.
\end{enumerate}
Finally, unlearning is usually audited with membership inference, so our finding that privacy audits are only valid with fresh randomness (Sect.~\ref{sec:res-theory}) carries over directly to unlearning audits.

\paragraph{Beyond classification.} The regression study of Sect.~\ref{sec:regression} shows that none of our conclusions about the notions themselves depends on the 0-1 loss: with continuous analogues of every proxy, the same cluster, the same two routes, the same pooling effect and the same unlearning results appear (only the effect of tuning on dependency is weaker). The one notable difference is that, in regression, large gradient noise prevents learning altogether rather than slowing it, which is a reminder that the noise route is only a route to \emph{useful} low-dependency learners at moderate noise-to-signal ratios.

\paragraph{For empirical methodology.} Results of the form ``dependency vs.\ X'' depend on which learners are compared, because of the pooling effect of Corollary~\ref{cor:pooling}. Profiles should therefore be read per learner, and conclusions checked with and without noise-based learners. We also recommend reporting raw values with ranks, as in Table~\ref{tab:headline}, rather than ranks alone.

\paragraph{Scope: deep learning.} Our neural learners are small multi-layer perceptrons---a standard MLP, an SGD-trained MLP with and without clipping and noise, and the width and dropout dials of Sect.~\ref{sec:res-routes}---plus one small convolutional network on CIFAR-10, and our conclusions should be read as conclusions about learning at small to moderate sample sizes, not about deep learning at scale. We deliberately did not add further deep architectures, for three reasons. First, all our main tasks are tabular, with no spatial, sequential or graph structure, so convolutions, recurrence or attention would have nothing to exploit. Second, tabular deep models (residual MLPs, attention-based tabular networks) behave much like a regularised MLP at these sample sizes, and tree ensembles typically match or beat them \citep{grinsztajn2022tree,mcelfresh2023neural}; their profiles would therefore most likely sit next to those of our MLPs, adding rows to the tables without changing any conclusion. Third, and most importantly, our claims concern \emph{why} a learner depends little on its data---capacity or noise---and the strongest evidence for such claims comes from dials within one family, not from adding more families. This is why we added the width and dropout dials instead: they test the two routes inside the neural family, where dropout is the most widely used noise mechanism and very wide networks can fit their training data exactly. For the same reason, our image check turns the same dials inside one convolutional network rather than comparing architectures. That check reproduces the two routes on CIFAR-10, but with at most 2000 training images and about 40\% test accuracy. Whether the same picture holds for deep networks on image, text or other structured data, at sample sizes where they excel, is an open question that needs GPU resources; pretrained in-context learners, which ``learn'' without training and could therefore forget an example simply by dropping it from their context, are a particularly interesting case for future work.

\paragraph{Limitations.} All proxies are Monte Carlo estimates at moderate training sizes ($n_0\le2000$ for tier-2 proxies and $n_0\le1000$ for tier-1 proxies). The membership audit gives lower bounds only. Ranks are relative to the learner set, which we mitigated with effect sizes, raw-scale and leave-one-family-out checks. All main tasks are tabular (one uses image pixels), with at most 6000 training points; the CIFAR-10 check uses one data split, at most 2000 training images and a small network that reaches about 40\% test accuracy, and at that scale the unlearning cost of SGD-trained networks cannot be told apart from re-seeding. The dependency lower bounds (Proposition~\ref{prop:single}) hold only on singleton-type examples; for learnable structure only upper bounds are available. The predicted sample-size inflation works for output perturbation and label randomisation but not yet for gradient noise. For regression, the CMI proxy uses a thresholded loss. The procedural studies (tuning, drift) have their own limitations, discussed in \Sref{sec:limits}. The unlearning cost compares a model with a single exact retrain under the same seed; it does not evaluate approximate unlearning methods or distribution-level (certified) unlearning.

% =====================================================================================================
\section{Conclusion}\label{sec:conclusion}
In this work we asked whether the many theoretical notions of ``not depending much on the training sample'' agree for practical learners, and whether depending little on the data means needing little of it. Measured side by side, for classification and for regression alike, the notions fall into a few practical axes: one stability/information cluster, which the cost of unlearning also joins, plus compression and drop-robustness. And there are two routes to low dependency---less capacity or more noise---with opposite consequences for sample efficiency. The noise route is governed by how much noise a learner receives relative to its signal, not by whether that noise comes with a privacy guarantee. Recognising the two routes explains why dependency and sample efficiency can look unrelated, guides the choice of low-dependency learners---including learners that must be able to forget on request---and suggests separating capacity and noise in theoretical analyses. Natural next steps are to extend the CIFAR-10 check to deep networks trained on full-size image and text datasets, and to find a predictor of the sample cost of gradient noise that is as accurate as the one we found for output perturbation.

\section*{Declarations}
\paragraph{Funding.} No funding was received for this research.
\paragraph{Competing interests.} The author declares no competing interests.
\paragraph{Ethics approval and consent to participate.} Not applicable: only public benchmark data are used.
\paragraph{Data availability.} All datasets are public: PMLB, scikit-learn and scikit-multiflow benchmarks, the UCI bike-sharing and Beijing PM2.5 data, the Elec2 electricity data, the King County house-sales records and CIFAR-10. Loaders are included in the code repository; the PMLB and stream benchmarks are downloaded automatically, and the repository's README explains where to obtain the others.
\paragraph{Code availability.} The complete code (experiments, analysis, tests and LaTeX sources) and all result files are available at \repourl{} under the MIT licence.
\paragraph{Author contributions.} N.\ Nikolaou conceived and directed the study and is responsible for its content.
\paragraph{Use of AI tools.} The author used an AI system (Claude Opus 5.5, Anthropic) under his direction to assist with code, analyses and text editing; all results are generated by the released code. The author conceived and designed the study, specified the experiments, checked the code, proofs and results, and drafted the final text. He takes full responsibility for the content of this paper.

\bibliographystyle{plainnat}
{\small\setlength{\bibsep}{1.5pt plus 0.5pt}\bibliography{refs}}

\appendix
\section{Proofs}\label{app:proof}
In this appendix we prove Proposition~\ref{prop:lower}(ii), a self-contained version of a known lower bound (Sect.~\ref{sec:intro}), and Proposition~\ref{prop:single}.

\paragraph{Proof of Proposition~\ref{prop:lower}(ii).}
Let $P=\mathrm{Bern}(1/2)$ and $Q=\mathrm{Bern}(1/2+20\alpha)$, and let $E=\{|\hat p-1/2|<10\alpha\}$. By Markov's inequality, accuracy $\alpha$ gives $\Pr_{S\sim P^n}[A(S)\in E]\ge0.9$. Under $Q$, $E$ implies $|\hat p-(1/2+20\alpha)|>10\alpha$, so $\Pr_{S'\sim Q^n}[A(S')\in E]\le0.1$. Couple $S$ and $S'$ coordinate-wise with the maximal coupling, so that their Hamming distance is $D\sim\mathrm{Bin}(n,20\alpha)$ and $\Pr[D>40\alpha n]\le1/2$ by Markov. Group privacy gives $\Pr[A(S')\in E]\ge e^{-\varepsilon D}\Pr[A(S)\in E]$ for every coupled pair. Averaging over pairs with $D\le40\alpha n$,
\[
0.1\;\ge\;\Pr_{Q^n}[A\in E]\;\ge\;e^{-40\varepsilon\alpha n}\big(\Pr_{P^n}[A\in E]-\Pr[D>40\alpha n]\big)\;\ge\;0.4\,e^{-40\varepsilon\alpha n},
\]
so $n\ge\ln4/(40\varepsilon\alpha)$. In plain terms: two Bernoulli distributions that an accurate estimator must tell apart produce samples that differ in about $20\alpha n$ coordinates, and DP lets the output change by at most $e^{\varepsilon}$ per changed coordinate, so $n$ must be large enough for $20\alpha n\varepsilon$ to be of order one. \qed

\paragraph{Proof of Proposition~\ref{prop:single}.} Fix a singleton pair and let $U$ select which of its points is in $S$. \emph{(i)} If $z_j\notin S$, then $f_S$ is independent of $y_j$ (the label is independent of $S$, of $x_j$ and of the algorithm's randomness), so $\Pr[f_S(x_j)=y_j]=1/K_c$ and $\mathbb E[\mathrm{mem}_j]=a_j-1/K_c$. Write $\ell_k$ for the 0-1 loss of the pair's point $k$. Given $U=0$, $\ell_0\sim\mathrm{Bern}(1-a_{j_0})$, and $\ell_1$ depends on $y_{j_1}$, which is independent of $(f_S,\ell_0)$, so $\ell_1\sim\mathrm{Bern}(q)$ independently of $\ell_0$; symmetrically for $U=1$. As $U$ is uniform, $I(U;\ell_0,\ell_1\mid\tilde X)=\psi_{K_c}(a_{j_0},a_{j_1})$ when the labels are averaged out. Since $U$ is independent of the labels $\tilde Y$ given the features, $I(U;\ell\mid\tilde X,\tilde Y)=I(U;\ell,\tilde Y\mid\tilde X)\ge I(U;\ell\mid\tilde X)$, which gives the stated bound on the loss-based CMI conditional on the supersample; f-CMI is larger by data processing, since the losses are functions of the predictions and of the (conditioned) labels. \emph{(ii)} Set $a_{j_0}=a_{j_1}=1$: the two distributions then share only the outcome $(0,0)$, of probability $1/K_c$ under both, so $\psi_{K_c}=(1-1/K_c)\ln2$; summing over pairs (mutual information is non-negative) gives the second statement. \emph{(iii)} Replacing $z_j$ by its partner gives a neighbouring sample on which $x_j$ is fitted with probability $1/K_c$ by (i); $\varepsilon$-DP bounds the ratio of the two probabilities by $e^\varepsilon$. \qed

\section{Neural dials in detail}\label{app:neural}
This appendix gives the details of the neural dials summarised in Sect.~\ref{sec:res-routes}: first for a multi-layer perceptron on tabular data, then for a convolutional network on CIFAR-10 images.

\subsection{A multi-layer perceptron on tabular data}\label{app:nn-mlp}
\begin{figure}[!htbp]\centering
\includegraphics[width=0.85\textwidth]{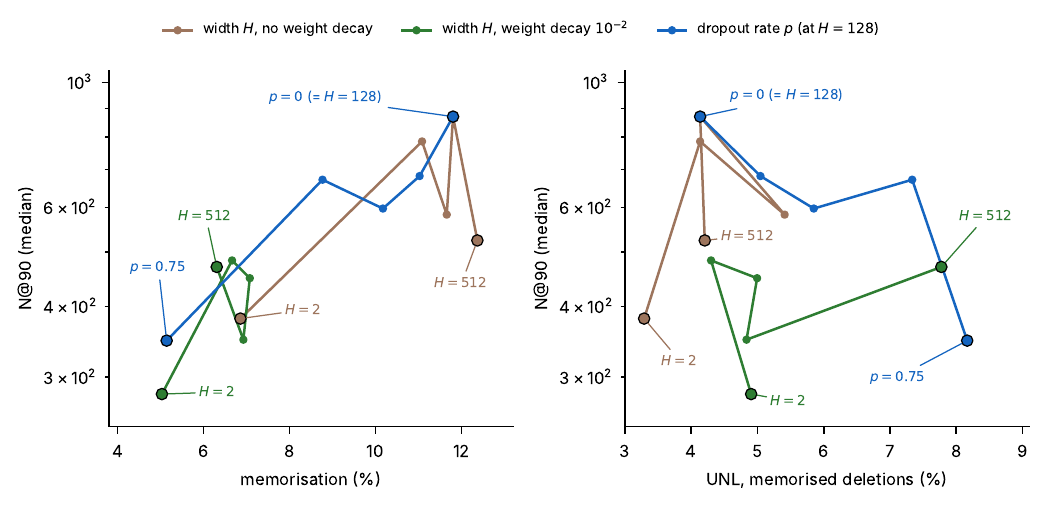}
\caption{Neural dials on \RNNNDatasets{} datasets (medians): memorisation (left) and unlearning cost (right) against N@90. Colours mark the dial: \emph{brown}, width $H\in\{2,8,32,128,512\}$ without weight decay; \emph{green}, the same widths with weight decay $10^{-2}$; \emph{blue}, dropout rate $p\in\{0,0.1,0.25,0.5,0.75\}$ at $H=128$, so that its first point ($p=0$) is the same network as the $H=128$ point of the brown dial. The two ends of each dial are drawn with a black outline and labelled in the dial's colour, with a leader line to the point.}\label{fig:nndials}
\end{figure}

Do the two routes also appear inside a neural family? We turned three further dials on a one-hidden-layer MLP trained by plain SGD, on \RNNNDatasets{} datasets (Fig.~\ref{fig:nndials}; full table in \Sref{sec:nndials}). Let us take them one at a time.
\begin{itemize}
\item \emph{Weight decay} behaves like the capacity route. At every width, adding weight decay lowers memorisation (in \RNNWdMemDown\% of (dataset, width) pairs) and makes learning saturate no later (in \RNNWdNDown\%).
\item \emph{Width} behaves like capacity only on the information axes. Wider networks memorise more and leak more (within-dataset $\rho(H,\text{MEM})=\RNNWidthMem$, $\rho(H,\text{CMI})=\RNNWidthCMI$, $\rho(H,\text{MIA})=\RNNWidthMIA$), as Proposition~\ref{prop:single} predicts for learners that fit rare examples; but they are not slower to saturate ($\rho(H,\text{N@90})=\RNNWidthNninety$), and they are even \emph{more} stable ($\rho(H,\text{flip})=\RNNWidthFlip$). In other words, past a modest width, extra parameters add dependency without adding sample cost---a reminder that the number of parameters is a poor measure of effective capacity.
\item \emph{Dropout} is a noise mechanism, but a gentle one. Raising the dropout rate from 0 to 0.75 lowers memorisation, f-CMI and membership leakage almost perfectly monotonically ($\rho=\RNNDropMem$, \RNNDropCMI{} and \RNNDropMIA), and it does \emph{not} slow learning ($\rho(p,\text{N@90})=\RNNDropNninety$, with a lower plateau). Recall from Sect.~\ref{sec:res-routes} that gradient noise slowed learning only at large noise-to-signal ratios; the NSR of dropout stays small (\RNNDropzeroponeNSR{} at $p=0.1$, \RNNDropzeropsevenfiveNSR{} at $p=0.75$), in the range where the noisy MLP was not slower either. Because its randomness is drawn example by example, however, dropout behaves like the other per-example noise mechanisms on the stability axes: replace-one stability gets worse ($\rho=\RNNDropFlip$) and so does the unlearning cost ($\rho=\RNNDropUnl$; Sect.~\ref{sec:res-unlearning}).
\end{itemize}
Put simply, inside the neural family weight decay is a clean example of the capacity route, width adds information-type dependency at no sample cost, and dropout lowers information-type dependency at little sample cost while making exact unlearning harder.

\subsection{A convolutional network on images (CIFAR-10)}\label{app:nn-cifar}
\begin{figure}[!htbp]\centering
\includegraphics[width=0.95\textwidth]{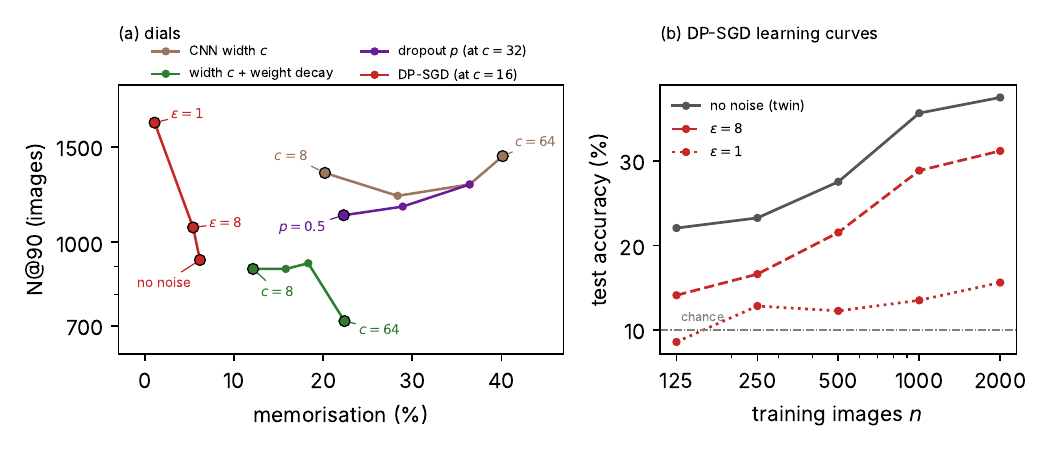}
\caption{CIFAR-10 with a small convolutional network. (a) Memorisation against N@90 along four dials: \emph{brown}, width $c\in\{8,16,32,64\}$; \emph{green}, the same widths with weight decay; \emph{purple}, dropout $p\in\{0,0.25,0.5\}$ at $c=32$ (its first point is the $c=32$ point of the brown dial); \emph{red}, DP-SGD at $c=16$ from the noise-free twin through $\varepsilon=8$ to $\varepsilon=1$. Labelled points are drawn with a black outline. (b) Learning curves (mean of two repetitions) of DP-SGD and its noise-free twin; the horizontal gap between curves is the sample cost of the privacy noise.}\label{fig:cifar}
\end{figure}

The MLP dials above use tabular data, where a network has no spatial structure to exploit. Does the picture survive on the kind of data convolutional networks were made for? As a modest check that still runs on CPUs, we trained a small convolutional network---three $3\times3$ convolutional layers with $c$, $2c$ and $4c$ channels, max-pooling and global average pooling---on CIFAR-10 images \citep{krizhevsky2009learning}, and turned the same dials: the width $c\in\{8,16,32,64\}$ with and without weight decay, the dropout rate $p\in\{0,0.25,0.5\}$ before the output layer at $c=32$, and DP-SGD at $\varepsilon\in\{8,1\}$ next to its clipped, noise-free twin at $c=16$. All tier-2 proxies come from a supersample of $n_0=500$ images with $K=32$ selections, and N@90 from learning curves up to 2000 images (details and the full table in \Sref{sec:cifar}). These are small training sets for CIFAR-10: test accuracy stays between \RCfWidthAccLo\% and \RCfWidthAccHi\% along the width dial. The check therefore concerns the sample-size regime of this paper, not deep learning at scale. Let us again take the dials one at a time (Fig.~\ref{fig:cifar}).
\begin{itemize}
\item \emph{Weight decay} again follows the capacity route. At every width it lowers memorisation (at \RCfWdMemDown{} of \RCfWdPairs{} widths) \emph{and} N@90 (at \RCfWdNDown{} of \RCfWdPairs): the green dial in Fig.~\ref{fig:cifar}a lies below and to the left of the brown one.
\item \emph{Width} again adds information-type dependency. Memorisation, f-CMI and LiRA advantage all rise monotonically with $c$ (memorisation from \RCfWidthMemLo\% to \RCfWidthMemHi\%, LiRA advantage from \RCfWidthMIALo\% to \RCfWidthMIAHi\%), while N@90 shows no consistent trend (\RCfWidthNninetyLo{} to \RCfWidthNninetyHi{} images; $\rho=\RCfWidthNninetyRho$).
\item \emph{Dropout} again lowers dependency without slowing learning: from $p=0$ to $p=0.5$, memorisation falls from \RCfDropMemLo\% to \RCfDropMemHi\% and LiRA advantage from \RCfDropMIALo\% to \RCfDropMIAHi\%, while N@90 does not rise (\RCfDropNninetyLo{} to \RCfDropNninetyHi{} images).
\item \emph{DP-SGD} takes the noise route. Memorisation and LiRA advantage fall almost to zero (memorisation \RCfwonesixdpeightmemmean\% at $\varepsilon=8$ and \RCfwonesixdponememmean\% at $\varepsilon=1$), but learning slows down (Fig.~\ref{fig:cifar}b). The noise-free twin reaches the accuracy that DP-SGD at $\varepsilon=8$ attains with 2000 images using $\RCfInfldpeight\times$ fewer images; at $\varepsilon=1$ the factor exceeds \RCfInfldpone, because the twin is more accurate already at 125 images than DP-SGD at 2000.
\end{itemize}
One proxy does not separate the dials at this scale: the unlearning cost. Deleting one memorised image changes about as many test predictions as merely changing the training seed (median ratio \RCfUnlRatioMed{} over the \RCfNSettings{} settings). The reason is the one we met in Sect.~\ref{sec:res-unlearning} for per-example noise. Even with a fixed seed, removing one image reshuffles every later mini-batch, so mini-batch SGD consumes its randomness example by example, and an exact retrain lands as far from the original model as a re-seeded one. Put simply, on images as on tables, weight decay is a clean capacity dial, width adds dependency without sample cost, dropout is gentle noise, and DP-SGD pays for low dependency with data. Two caveats apply. The twin of DP-SGD (plain SGD with per-example clipping, as privacy accounting requires) is itself a weaker learner than the momentum-trained networks (test accuracy \RCfwonesixcliptestacc\% vs.\ \RCfwonesixtestacc\% at the same width). And all results come from one data split and at most 2000 training images.

\section{Robustness checks in detail}\label{app:robust}
This appendix lists the robustness checks summarised in Sect.~\ref{sec:res-robust}, with their numbers.
\begin{itemize}
\item \emph{Dataset resampling}: \RBSNexcl{} of \RBSNpairs{} headline correlations have bootstrap intervals that exclude zero, and the ``separate axis'' pairs have intervals that contain it (\Sref{sec:rq3}).
\item \emph{Effect sizes}: rank and effect-size profiles agree (median per-axis $\rho=\RRawRankRhoMed$; Sect.~\ref{sec:res-profiles}).
\item \emph{Raw scale}: on within-dataset z-scores the key relations are unchanged (ordinary learners: SE--REP $r=\RRawOrdSEREP$, SE--MEM \RRawOrdSEMEM; all learners: SE--MEM \RRawAllSEMEM).
\item \emph{Leave one family out}: removing any one of \RLOFONFam{} ordinary families keeps SE--REP within [\RLOFOSEREPMin, \RLOFOSEREPMax] and STAB--REP within [\RLOFOSTABREPMin, \RLOFOSTABREPMax].
\item \emph{Supersample reliability}: learner rankings from independent supersamples agree (median Kendall $\tau\ge\RRelMemorisationTau$).
\item \emph{Data splits}: each dataset has one fixed test set and training pool, and all the repetitions above sample within that pool. To check that the conclusions do not hinge on this one split, we reran the main measurements under two further master seeds---that is, with new test sets and training pools---on \RSeedNDatasets{} classification and \RSeedRgNDatasets{} regression datasets. Learner profiles agree across the three splits (Kendall $\tau=\RSeedTauOverall$ for classification and \RSeedRgTauOverall{} for regression; median per axis \RSeedTauAxisMed{} and \RSeedRgTauAxisMed), drop-robustness being the least stable axis ($\tau=\RSeedTauAxisMin$ and \RSeedRgTauAxisMin). The two routes appear on every split: SE--MEM ranges from \RSeedOrdSEMEMMin{} to \RSeedOrdSEMEMMax{} for ordinary learners but from \RSeedAllSEMEMMin{} to \RSeedAllSEMEMMax{} when all learners are pooled (regression: \RSeedRgOrdSEMEMMin{} to \RSeedRgOrdSEMEMMax{} against \RSeedRgAllSEMEMMin{} to \RSeedRgAllSEMEMMax). Overall, \RSeedSignAgree{} of \RSeedNCorr{} classification and \RSeedRgSignAgree{} of \RSeedRgNCorr{} regression correlations keep their sign on all three splits; the one exception is a correlation that rounds to zero on the original split (\Stab{tab:seeds}).
\item \emph{Estimator validity}: in simulations with known mutual information, the binary and the loss-based multi-class estimators are accurate (bias $\le\REMIBiasMax$; \Sref{sec:mival}).
\end{itemize}

% ===================================================================================================== supplementary
\clearpage
\setcounter{section}{0}\setcounter{table}{0}\setcounter{figure}{0}\setcounter{equation}{0}
\renewcommand{\thesection}{S\arabic{section}}\renewcommand{\thetable}{S\arabic{table}}\renewcommand{\thefigure}{S\arabic{figure}}\renewcommand{\theequation}{S\arabic{equation}}
\renewcommand{\theHsection}{supp.\arabic{section}}\renewcommand{\theHtable}{supp.\arabic{table}}\renewcommand{\theHfigure}{supp.\arabic{figure}}\renewcommand{\theHequation}{supp.\arabic{equation}}
\begin{center}{\LARGE Supplementary Material}\\[6pt]{\large Data-dependency profiles of learning algorithms and two ways to forget your training set}\end{center}
\vspace{1em}
\noindent References cited in the Supplementary Material are listed in the reference list of the main paper.

\section{Reading guide}\label{S-sec:guide}
In this supplementary material we provide the full methods and all results behind the main paper. The main paper is self-contained; this document is meant for readers who want to check a particular number, re-run a particular analysis or see results that did not fit in the main text. Every number, table and figure here is generated from the result files in the code repository (\url{https://github.com/nnikolaou/learning_algorithms_data_dependence_profiles}), so each of them can be reproduced with a single command (Sect.~\ref{S-sec:repro}).

The material is organised as follows.
\begin{itemize}
\item Sect.~\ref{S-sec:framework} lists the notions of sample dependency, their theoretical anchors and the proxies we estimate, and Sect.~\ref{S-sec:setup} gives the full experimental setup: datasets, learners, estimators and scenarios.
\item Sect.~\ref{S-sec:results} reports all results of the main analysis, organised by research question: profiles, agreement between proxies, theory in practice, what predicts sample efficiency and robustness, bound tightness, tuning, compute and the multi-class replication.
\item Sect.~\ref{S-sec:v89} contains the analyses behind the two-routes results of the main paper: the sample-size sweep, the noise-scale dial, effect-size profiles, tuning on eight datasets, robustness to the data split, the validation of the CMI estimators and the loss-based CMI estimator.
\item Sect.~\ref{S-sec:regsupp} gives the methods and all results of the regression study, and Sect.~\ref{S-sec:procedure} the full results on the procedure around a learner (tuning, compute, imperfect data and drift), which the main paper only summarises.
\item Sect.~\ref{S-sec:newmethods} gives the derivations and protocols behind the methods proposed in the paper---the predicted sample-size inflation, the numerical check of Proposition~3, the unlearning-cost axis and the neural dials---and Sect.~\ref{S-sec:conventions} the conventions used in the tables.
\item Sect.~\ref{S-sec:limits} discusses limitations in more detail than the main paper, Sect.~\ref{S-sec:repro} explains how to reproduce everything, and the last section (Additional results) contains additional figures and tables.
\end{itemize}
Throughout, a learner group named ``DP learners'' means all \RNDP{} differentially private learners, ``noise learners'' the \RNNoise{} learners that inject noise without a full privacy guarantee, and ``ordinary learners'' the remaining \RNOrd. As in the main paper, every proxy is oriented so that lower values mean less dependence on the training sample, and  marks methods proposed in the paper.

\section{Framework: from notions to proxies}\label{S-sec:framework}
In this section we recall the notions of sample dependency studied in the paper and list, for each, its theoretical anchor and the proxy we estimate. The main paper introduces the same notions informally (Sect.~\ref{sec:notions} of the main paper); here we give the details needed to compute them.
Table~\ref{S-tab:taxonomy} lists the families of notions, their theoretical anchors and the headline proxy we estimate. Every headline is oriented so that \emph{lower = less data-dependent}. Sample efficiency (family 0) is treated as an \emph{outcome} the other notions might explain: in theory, sample complexity is a consequence of stability or compression, not one of them. We still put it on the profile for comparison.

\begin{table}[!htbp]\centering\small
\caption{Families of low-sample-dependency notions and the headline empirical proxy ($n_0=\RNzero$ unless stated).}\label{S-tab:taxonomy}
\begin{tabular}{@{}p{2.6cm}p{3.6cm}p{6.6cm}c@{}}\toprule
Family (key) & Anchor & Headline proxy (lower = less dependent) & Tier\\\midrule
0 Sample efficiency (SE) & learning curves \citep{viering2022shape,mohr2022lcdb} & N@90: smallest $n$ (log-interpolated) at which the monotone envelope of mean test accuracy reaches 90\% of the algorithm's own gain over the majority baseline & 1\\
1 Stability (STAB) & \citep{bousquet2002stability,kutin2002almost,shalev2010learnability} & replace-one hypothesis stability: mean fraction of test predictions that flip when one training point is replaced (30 probes), internal seed fixed & 1\\
2 Replicability (REP) & \citep{impagliazzo2022reproducibility,bun2023stability} & mean pairwise test disagreement of models trained on 10 independent samples with \emph{shared} internal randomness & 1\\
5 Compression (COMP) & \citep{littlestone1986relating,moran2016sample,graepel2005pac} & $k^*/n_0$: size of a greedily grown subset $\mathcal C$ whose retrained model $A(\mathcal C)$ reproduces $\ge95\%$ of the full model's training predictions & 1\\
8 Label-noise robustness (LBLN) & --- & effective sample loss under 20\% symmetric label noise: $1-n_{\text{clean}}/n$, where $n_{\text{clean}}$ gives the same clean accuracy as $n$ noisy examples & 1\\
3 Information (CMI) & \citep{xu2017information,steinke2020cmi,harutyunyan2021fcmi} & per-example functional CMI on a supersample of $2n_0$ points, $K=\RSSDraws$ draws with fresh algorithm randomness & 2\\
4 Privacy (MIA) & DP; \citep{carlini2022lira,jagielski2020auditing} & likelihood-ratio membership-inference advantage (AUC$-0.5$); audited $\hat\varepsilon_{\mathrm{lb}}$ reported too & 2\\
6 Memorisation (MEM) & \citep{feldman2020does,feldman2020neural} & mean memorisation score $\Pr[\text{correct}_j\mid j\in S]-\Pr[\text{correct}_j\mid j\notin S]$ & 2\\
7 Finite-sample robustness (FRAG) & \citep{broderick2020automatic} & mean test-accuracy loss when the top $f\in\{0.5,\dots,32\}\%$ most influential training points are dropped & 2\\\bottomrule
\end{tabular}
\end{table}

\paragraph{Profiles.}
For each dataset and scenario, algorithms are ranked on each headline (1 = least data-dependent, ties averaged). An algorithm's \emph{rank vector} is its mean rank per family across datasets. Its radar score on an axis is $(M-\bar r)/(M-1)\in[0,1]$, with $M=\RNAlgos$, so the outer ring is least data-dependent. Ranks remove scale differences between proxies and datasets; the price is that profiles are relative to the set of algorithms compared. We report an unweighted ``overall'' mean rank with a 95\% bootstrap interval over datasets, but the profile, not the scalar, is the object of interest.

\section{Experimental setup}\label{S-sec:setup}
In the last section, we defined the proxies. We will now describe the data, learners, estimators and scenarios with which we compute them.
\paragraph{Data.} Seventeen binary PMLB tasks \citep{olson2017pmlb} (including adult, kr\_vs\_kp, coil2000, clean2, hypothyroid, dis, tokyo1, mushroom, Hill\_Valley\_without\_noise and MNIST recoded as odd vs.\ even digits; PMLB codes categorical features as ordinals, which we use as numbers), three stream benchmarks from the scikit-multiflow repository (elec, the Australian electricity-price data, and airlines, flight delays; covtype, forest cover type binarised as lodgepole pine vs.\ rest, whose stream order is spatial rather than strictly temporal), the WDBC breast-cancer data and a synthetic long-tailed task (300 Gaussian sub-populations with Zipf(1.3) frequencies and random labels, in the spirit of \citet{feldman2020does}); Table~\ref{S-tab:datasets}. For the profiles, the stream datasets are treated like the others (random split). Each dataset has a fixed stratified test set (1000 points or 30\%); the rest is a training pool (capped at 6000). Training samples are stratified prefixes of random permutations, which guarantees both classes at $n=16$.

\begin{table}[!htbp]\centering\small\caption{Datasets. $n_{\max}$: largest learning-curve size. The tuned scenario uses spambase, phoneme, twonorm, churn and longtail.}\label{S-tab:datasets}
\begin{tabular}{lrrrrrrl}\toprule
Dataset & $N$ & $d$ & minority & pool & test & $n_{\max}$ & tier 2\\\midrule
Hill\_Valley\_without\_noise & 1212 & 100 & 0.49 & 849 & 363 & 512 & yes\\
adult & 48842 & 14 & 0.24 & 6000 & 1000 & 2048 & yes\\
airlines & 539383 & 7 & 0.45 & 6000 & 1000 & 2048 & yes\\
banana & 5300 & 2 & 0.45 & 4300 & 1000 & 2048 & yes\\
churn & 5000 & 20 & 0.14 & 4000 & 1000 & 2048 & yes\\
clean2 & 6598 & 168 & 0.15 & 5598 & 1000 & 2048 & yes\\
coil2000 & 9822 & 85 & 0.06 & 6000 & 1000 & 2048 & yes\\
covtype & 581012 & 54 & 0.49 & 6000 & 1000 & 2048 & yes\\
dis & 3772 & 29 & 0.01 & 2772 & 1000 & 2048 & yes\\
elec & 45312 & 6 & 0.42 & 6000 & 1000 & 2048 & yes\\
hypothyroid & 3163 & 25 & 0.05 & 2215 & 948 & 2048 & yes\\
kr\_vs\_kp & 3196 & 36 & 0.48 & 2238 & 958 & 2048 & yes\\
longtail & 6000 & 10 & 0.43 & 5000 & 1000 & 2048 & yes\\
magic & 19020 & 10 & 0.35 & 6000 & 1000 & 2048 & yes\\
mnist\_oe & 70000 & 784 & 0.49 & 6000 & 1000 & 2048 & yes\\
mushroom & 8124 & 22 & 0.48 & 6000 & 1000 & 2048 & yes\\
phoneme & 5404 & 5 & 0.29 & 4404 & 1000 & 2048 & yes\\
ring & 7400 & 20 & 0.49 & 6000 & 1000 & 2048 & yes\\
spambase & 4601 & 57 & 0.39 & 3601 & 1000 & 2048 & yes\\
tokyo1 & 959 & 44 & 0.36 & 672 & 287 & 512 & yes\\
twonorm & 7400 & 20 & 0.50 & 6000 & 1000 & 2048 & yes\\
wdbc & 569 & 30 & 0.37 & 399 & 170 & 256 & yes\\
\bottomrule\end{tabular}
\end{table}

\paragraph{Algorithms.} Gaussian Naive Bayes (NB); LDA with Ledoit--Wolf shrinkage; L2 logistic regression (LR, $C=1$); $k$NN ($k=5$); Hart's condensed 1-NN (C-1NN) \citep{hart1968condensed}, whose prototype set is a native compression set; RBF-SVM ($C=1$); CART; random forest (RF) and extra trees (ET), 100 trees; gradient-boosted trees (GBT; Friedman GBT, 100 depth-3 trees); AdaBoost with 100 decision stumps \citep{schapire2012boosting}; an MLP (64--64, $\alpha=10^{-3}$); $\varepsilon$-DP logistic regression by output perturbation \citep{chaudhuri2011dperm} at $\varepsilon\in\{1,8\}$ (regularisation $\lambda=0.01$, rows clipped to unit norm after a public standardiser fitted once on the whole pool); and a one-hidden-layer tanh MLP (32 units) trained by DP-SGD \citep{abadi2016dpsgd} at $(\varepsilon,10^{-5})$ with $\varepsilon\in\{1,8\}$ (DP-MLP), plus its noise-free twin (SGD-MLP; same clipping, sampling and schedule). DP-SGD uses Poisson sampling ($q=32/n$), per-example clipping to norm 1, 30 epochs and learning rate 0.5; the noise multiplier is calibrated with the Rényi-DP bound for the sampled Gaussian mechanism \citep{mironov2019sgm}, which reproduces the TF-Privacy reference value ($\varepsilon\approx3.0$ for $q=256/60000$, $\sigma=1.1$, 60 epochs). Scale-sensitive learners standardise on the training sample.

\paragraph{Scenarios.}
\emph{Default}: library defaults, all \RNDatasets{} datasets.
\emph{Tuned} (five datasets): each training run of a learner selects one of four configurations (default first; regularisation strength, neighbourhood size, leaf size, depth, learning rate or number of rounds) by stratified 3-fold cross-validation \emph{on the training sample itself}, then refits. Validation data is therefore counted against $n$, and tuning is part of the algorithm whose dependency we measure. DP-LR is not tuned, because tuning would consume privacy budget, and C-1NN has no hyperparameter. Both are re-run under the tuned settings so that every scenario uses identical estimator settings (learning curves with 3 replicates, $K=\RTunedDraws$ supersample draws).
\emph{Matched compute} (RQ5): for a CPU budget $b$ per training run (tuning included), each learner gets the largest $n$ it can train within $b$, and we rank the resulting accuracies.
\emph{Data conditions} (RQ3): besides 20\% symmetric label noise, the training sample is drawn with a 10\% minority class (\emph{imbalance}); $\max(10,d)$ Gaussian noise features are appended (\emph{irrelevant features}); 20\% of entries are missing completely at random in training and test data and mean-imputed (\emph{missing values}); or training points are drawn with probability $\propto\sigma(-2z)$, where $z$ is the standardised first principal component (\emph{selection bias}, a covariate shift between training and the i.i.d.\ test set). For each condition we compute the effective sample loss $1-n_{\text{clean}}/n$ at $n\in\{128,n_{\text{eval}}\}$ (3 replicates), with $n_{\text{clean}}$ read off the clean learning curve, and average the two sizes.
\emph{Temporal drift} (elec and airlines; the full drift study is in Sect.~\ref{S-sec:procedure}): the first 60\% of the stream is the past window and the last 20\% the future window. Learners are trained on $n\in\{128,1024\}$ points sampled at random from the past (3 replicates) or on the $n$ most recent past points and evaluated on a held-out i.i.d.\ past test set and on the future window; the drift loss is the accuracy difference. For all conditions we also rank learners by raw accuracy loss, which does not depend on the slope of the clean learning curve.
\emph{Budgeted random search} (five tuned datasets): each training run of a learner evaluates the default configuration and then random configurations from continuous search spaces (log-uniform regularisation, depth, leaf size, learning rate, rounds, width, \ldots) by 3-fold CV, and stops starting new configurations once $b\in\{0.3,3\}$ CPU-seconds have been spent. Compute is matched, the number of configurations is not. We record learning curves at $n\in\{128,1024\}$ (clean data, 3 replicates).
\emph{Data dependency of tuned learners} (spambase and churn, $n_0=\RNzero$): replace-one stability, replicability and seed-only disagreement are measured for each tunable learner in four variants: default, grid (4 configurations), random search with exactly 8 configurations (count-based, deterministic given the seed) and random search with a 0.3\,s budget (time-based). We also refit each variant 5 times on the same sample with the same seed (``rerun disagreement''), which is zero for any learner whose output is a function of (data, seed) alone.
\emph{Streaming comparison} (elec, airlines, covtype): warm-up on the last 1024 points of the past window, then a contiguous segment of 5000 future points. Batch learners are either frozen or retrained every 500 points on the last 1024 labelled points; Hoeffding tree (HT), Hoeffding adaptive tree (HAT) and an adaptive random forest (ARF, 10 trees) from River \citep{montiel2021river} learn the warm-up online and then predict-then-learn each point. We report prequential accuracy.
\emph{Multi-class replication}: the learners that support multi-class labels are profiled on four PMLB multi-class tasks (satimage, optdigits, waveform\_40, segmentation; 3--10 classes) with the same estimators. f-CMI then uses the $K_c^2$ joint predictions of each pair, and label noise flips to a uniformly random other class. The DP-SGD MLP and its twin have a softmax output (same clipping, sampling, noise and accounting), so the multi-class replication covers \RMCNLearners{} non-private learners and an anchor test adds DP-MLP and one-vs-rest DP-LR at $\varepsilon\in\{1,8\}$. Because $K_c^2$ joint outcomes per pair make the plug-in MI strongly biased for near-random predictors, multi-class f-CMI subtracts the mean plug-in MI under 20 permutations of the selection bits.
\emph{Learning-curve shape}: we fit $\mathrm{err}(n)=a\,n^{-\alpha}+c$ to each mean clean learning curve by bounded least squares ($\alpha\in[0,2]$).

\paragraph{Estimators.}
\emph{Learning curves}: $n\in\{16,32,\dots,2048\}$ (capped by the pool), 5 nested replicates (3 when tuned), clean and with 20\% symmetric label noise. N@90 uses the clean curve; the secondary N@90$^\ast$ uses 90\% of the \emph{best} algorithm's gain (censored at $2n_{\max}$).
\emph{Stability}: two base samples, 15 replace-one probes each, fixed internal seed.
\emph{Replicability}: 10 independent samples trained with a shared seed (headline), with independent seeds (``churn''), and one sample with 10 seeds (``seed-only'' disagreement).
\emph{Compression}: start from 8 stratified points; each round adds $\max(2,0.05n_0)$ points on which $A(\mathcal C)$ and $A(S)$ disagree. The stopping rule uses training data only, so $(\mathcal C,A(\mathcal C))$ is a valid compression scheme and the agnostic bound $L_{\mathcal D}(h_{\mathcal C})\le\widehat{\mathrm{err}}_{S\setminus\mathcal C}(h_{\mathcal C})+\sqrt{(k\ln(en/k)+\ln(n/\delta))/(2(n-k))}$ applies ($\delta=0.05$).
\emph{Supersample}: $2n_0$ points in $n_0$ pairs. For each of $K=\RSSDraws$ draws $U\in\{0,1\}^{n_0}$ we train on one point per pair with \emph{fresh} internal randomness, recording predictions and true-label confidences on all $2n_0$ points and the test set. f-CMI is $\sum_i I(f(\tilde Z_{i,0}),f(\tilde Z_{i,1});U_i)$, estimated by plug-in with Miller--Madow correction; the bound is $\frac1{n}\sum_i\sqrt{2I_i}$ for the 0--1 loss \citep{harutyunyan2021fcmi}. Memorisation and per-point test influence are in/out differences across draws.
\emph{Membership inference}: the headline attack is a likelihood-ratio test in the style of LiRA \citep{carlini2022lira}. For point $j$ and draw $k$, Gaussians are fitted to the logit confidence of $j$ over the \emph{other} draws in which $j$ was in or out, so no extra shadow training is needed; a global confidence-threshold attack is kept as a baseline. $\hat\varepsilon_{\mathrm{lb}}=\log(\mathrm{TPR}_{lo}/\mathrm{FPR}_{hi})$ uses a threshold chosen on half of the draws and Clopper--Pearson 95\% bounds on the other half \citep{jagielski2020auditing}.
\emph{Drop-robustness}: remove the top-$f$ influential members of one training set and retrain; random removal is the control.
\emph{Scaling}: the supersample is repeated at $n\in\{\RNMinScaling,100,\RNMaxScaling\}$ with $K=64$ on five datasets, for all \RNAlgos{} learners.
\emph{Reliability}: on four datasets, three further independent supersamples ($K=64$) are drawn for all learners; we report Kendall's $\tau$ between the algorithm rankings obtained from different supersamples and the share of variance between algorithms (ICC).
\emph{Margin bounds}: for LR, LDA, DP-LR and AdaBoost, the Rademacher margin bound $\widehat{\mathrm{err}}_\rho+\frac{4}{\rho}\mathfrak R_n+\sqrt{\log\log_2(2/\rho)/n}+\sqrt{\log(2/\delta)/(2n)}$, minimised over $\rho$, for normalised scores. $\mathfrak R_n\le1/\sqrt n$ for unit-norm linear scores; for the convex hull of stumps, $\mathfrak R_n\le\sqrt{2\ln(2d(n+1))/n}$ by Massart's lemma.

\paragraph{Compute.} Everything runs with two worker processes on a 2-core cloud CPU. Default tier 1 takes $\approx$11 min, default tier 2 $\approx$11 min, scaling $\approx$8 min, the tuned scenario $\approx$95 min (tuning multiplies the per-fit cost by a median \RTuneCostRatio$\times$), the data conditions and reliability supersamples $\approx$40 min, the stream datasets and drift $\approx$30 min, and random search and the multi-class replication $\approx$50 min (mostly multi-class GBT). The remaining analyses (dials, sample-size sweep, unlearning cost, regression, robustness to the data split) take a few further hours; Sect.~\ref{S-sec:repro} lists the commands.

\section{Results}\label{S-sec:results}
This section collects all results of the main analysis (library defaults, $n_0=\RNzero$) together with the tuning, compute and multi-class scenarios. Its subsections follow the research questions RQ1--RQ5 of the study; the main paper reports the key numbers from each (Sect.~\ref{sec:results} of the main paper).

\subsection{Data-dependency profiles (default scenario)}\label{S-sec:profiles}
\begin{figure}[!htbp]\centering
\includegraphics[width=\textwidth,height=0.82\textheight,keepaspectratio]{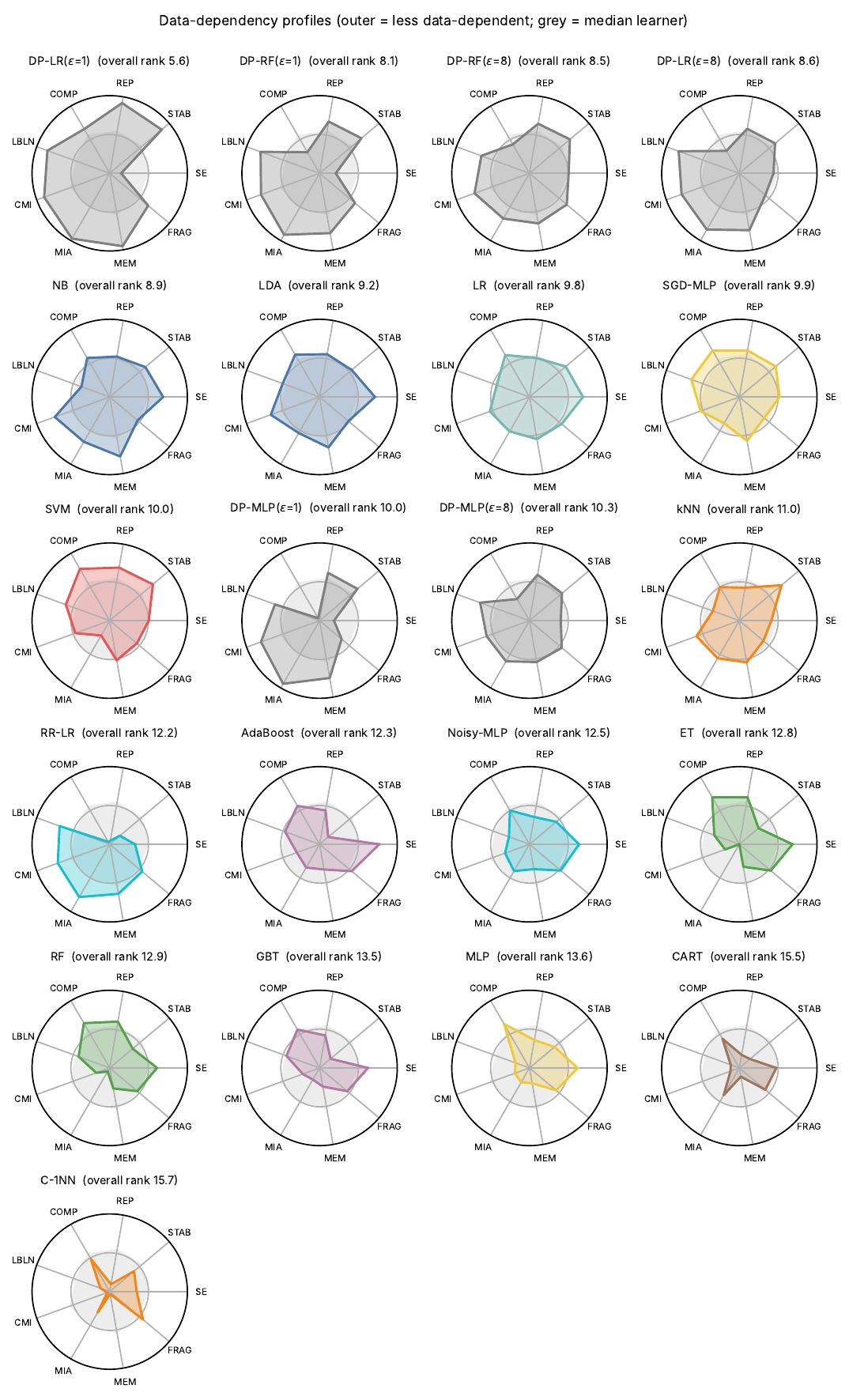}
\caption{Data-dependency profiles (default scenario, \RNDatasets{} datasets, \RNAlgos{} learners). Radar score $=(M-\bar r)/(M-1)$; outer = less data-dependent than the other algorithms. Grey: median algorithm.}\label{S-fig:radar}
\end{figure}

Figure~\ref{S-fig:radar} shows the profiles and Table~\ref{S-tab:ranks} the rank vectors. Excluding the DP anchors, \RBestNonPrivate{} is the least data-dependent learner overall, followed by \RSecondNonPrivate; \RWorstOverall{} is the most data-dependent, then CART. Five patterns stand out.
\emph{Generative models} (NB, LDA) sit in the outer ring on the information-type axes (CMI ranks \RVNBCMI{} and \RVLDACMI, MEM \RVNBMEM{} and \RVLDAMEM) and reach their own plateau quickly (SE ranks \RVNBSE{} and \RVLDASE{} vs.\ LR \RVLRSE), in line with the generative/discriminative contrast of \citet{ng2001discriminative}. They plateau lower (accuracy ranks \RVLDAACC--\RVNBACC).
\emph{SVM} is the compromise: fourth-most accurate (rank \RVSVMACC) yet second-most replace-one stable (\RVSVMSTAB) and the most compressible learner (COMP \RVSVMCOMP); it leaks membership readily (MIA \RVSVMMIA).
\emph{RF, ET, GBT and the MLP} are accurate (accuracy ranks \RVETACC--\RVMLPACC) but carry a lot of information about their sample: high f-CMI, memorisation and membership leakage (ET's LiRA attack reaches a median \RETLiraTPR\% TPR at 1\% FPR). RF lowers CART's dependency on stability (STAB \RVRFSTAB{} vs.\ \RVCARTSTAB), replicability (\RVRFREP{} vs.\ \RVCARTREP), f-CMI and memorisation, consistent with the stability benefit of bagging \citep{breiman1996bagging,elisseeff2005randomized}, but leaks more membership information (MIA \RVRFMIA{} vs.\ \RVCARTMIA) because its averaged confidences stay much higher on training points. AdaBoost (\RVAdaBoostSTAB), CART (\RVCARTSTAB) and GBT (\RVGBTSTAB) are the least replace-one-stable learners.
\emph{A compression scheme is not stability.} C-1NN keeps a median \RCNNnative\% of its training points as prototypes, yet it is the least replicable learner (REP \RVConeNNREP) and the most memorising (MEM \RVConeNNMEM): its prototype set depends on the visiting order and on every misclassified point.
\emph{Neural learners differ more by training procedure than by family.} The small clipped-SGD MLP (SGD-MLP) is far less data-dependent than the scikit-learn MLP (overall \RVSGDMLPoverall{} vs.\ \RVMLPoverall) at a moderate accuracy cost (median plateau \RSGDMLPAcc\% vs.\ \RMLPAcc\%); adding DP noise moves it further out on the privacy and information axes (§\ref{S-sec:rq2}).
Finally, the $\varepsilon=1$ anchors are the two \emph{least} sample-efficient learners (SE ranks \RVDPLRoneSE{} and \RVDPMLPoneSE), and the $\varepsilon=8$ anchors are also below the median (\RVDPMLPeightSE, \RVDPLReightSE), because the noise needed for privacy shrinks only as $1/n$.

\begin{table}[!htbp]\centering\small
\caption{Rank vectors (default scenario): mean within-dataset rank (1 = least data-dependent; Acc.: 1 = most accurate plateau). Bold: best per column. CI: 95\% bootstrap interval of the overall rank over datasets.}\label{S-tab:ranks}
\resizebox{\textwidth}{!}{\begin{tabular}{lrrrrrrrrrrrr}\toprule
Algorithm & SE & STAB & REP & COMP & LBLN & CMI & MIA & MEM & FRAG & Overall & 95\% CI & Acc.\\\midrule
\textbf{DP-LR($\varepsilon{=}1$)}& 18.0 & \textbf{3.5} & \textbf{2.6} & 7.9 & \textbf{3.9} & \textbf{3.0} & \textbf{1.6} & \textbf{2.0} & \textbf{8.1} & \textbf{5.6} & \textbf{[4.9, 6.5]} & 19.3\\
DP-RF($\varepsilon{=}1$) & 16.8 & 7.0 & 7.5 & 14.7 & 4.8 & 5.0 & 2.7 & 5.4 & 9.1 & 8.1 & [7.2, 9.1] & 16.7\\
DP-RF($\varepsilon{=}8$) & 10.9 & 7.4 & 8.0 & 12.4 & 7.8 & 6.0 & 7.5 & 7.9 & 8.5 & 8.5 & [7.5, 9.6] & 14.3\\
DP-LR($\varepsilon{=}8$) & 12.2 & 9.0 & 9.4 & 14.3 & 4.4 & 5.2 & 4.3 & 6.1 & 12.3 & 8.6 & [7.6, 9.5] & 14.2\\
NB & 7.2 & 9.0 & 10.5 & 9.4 & 13.2 & 6.0 & 7.7 & 5.5 & 11.6 & 8.9 & [7.6, 10.1] & 15.6\\
LDA & 6.8 & 10.2 & 9.8 & 8.4 & 10.9 & 7.6 & 10.3 & 7.8 & 11.3 & 9.2 & [8.3, 10.2] & 11.7\\
LR & 7.2 & 8.8 & 10.8 & 8.5 & 12.0 & 10.1 & 10.8 & 10.0 & 10.2 & 9.8 & [9.0, 10.6] & 10.1\\
SGD-MLP & 10.6 & 8.8 & 8.9 & 7.2 & 7.8 & 10.4 & 13.2 & 9.5 & 12.6 & 9.9 & [9.1, 10.7] & 7.1\\
\textbf{SVM}& 11.0 & 6.5 & 7.1 & \textbf{5.6} & 9.0 & 11.6 & 16.6 & 10.6 & 11.9 & 10.0 & [9.0, 10.9] & 6.2\\
DP-MLP($\varepsilon{=}1$) & 17.3 & 8.3 & 8.5 & 20.3 & 8.8 & 5.0 & 2.2 & 6.0 & 13.6 & 10.0 & [9.2, 10.7] & 17.2\\
DP-MLP($\varepsilon{=}8$) & 13.0 & 10.1 & 9.0 & 14.6 & 7.5 & 9.3 & 8.9 & 10.2 & 10.1 & 10.3 & [9.6, 11.0] & 9.2\\
kNN & 12.8 & 6.8 & 12.4 & 11.0 & 13.8 & 9.3 & 9.8 & 10.1 & 12.9 & 11.0 & [9.9, 12.0] & 9.3\\
RR-LR & 14.5 & 17.6 & 20.0 & 20.3 & 7.3 & 6.8 & 5.3 & 8.0 & 10.1 & 12.2 & [11.5, 12.9] & 15.4\\
\textbf{AdaBoost}& \textbf{5.6} & 18.1 & 12.1 & 9.6 & 11.5 & 14.8 & 14.1 & 14.4 & 10.2 & 12.3 & [11.2, 13.2] & 9.1\\
Noisy-MLP & 8.2 & 12.0 & 13.9 & 11.0 & 15.4 & 14.3 & 13.0 & 14.5 & 10.5 & 12.5 & [11.7, 13.3] & 10.0\\
ET & 7.3 & 14.6 & 8.7 & 7.0 & 14.1 & 17.1 & 21.0 & 15.1 & 10.5 & 12.8 & [12.0, 13.6] & 4.1\\
RF & 8.8 & 13.3 & 8.9 & 7.7 & 12.5 & 17.3 & 20.0 & 15.6 & 11.7 & 12.9 & [12.3, 13.4] & 4.5\\
GBT & 8.5 & 17.3 & 12.5 & 9.6 & 11.9 & 16.4 & 17.5 & 16.1 & 11.7 & 13.5 & [12.3, 14.6] & 5.0\\
MLP & 8.6 & 12.6 & 13.7 & 7.9 & 17.2 & 17.0 & 16.8 & 17.0 & 12.0 & 13.6 & [12.9, 14.4] & 5.7\\
CART & 11.5 & 17.4 & 17.6 & 12.3 & 18.6 & 18.6 & 12.9 & 18.7 & 12.3 & 15.5 & [14.2, 16.7] & 11.6\\
C-1NN & 14.1 & 12.8 & 19.1 & 11.2 & 18.4 & 20.4 & 14.8 & 20.4 & 9.8 & 15.7 & [14.7, 16.5] & 14.7\\
\bottomrule\end{tabular}
}
\end{table}

\FloatBarrier
\subsection{RQ1: the proxies measure at least two different things}\label{S-sec:rq1}
\begin{figure}[!htbp]\centering
\includegraphics[width=0.55\textwidth]{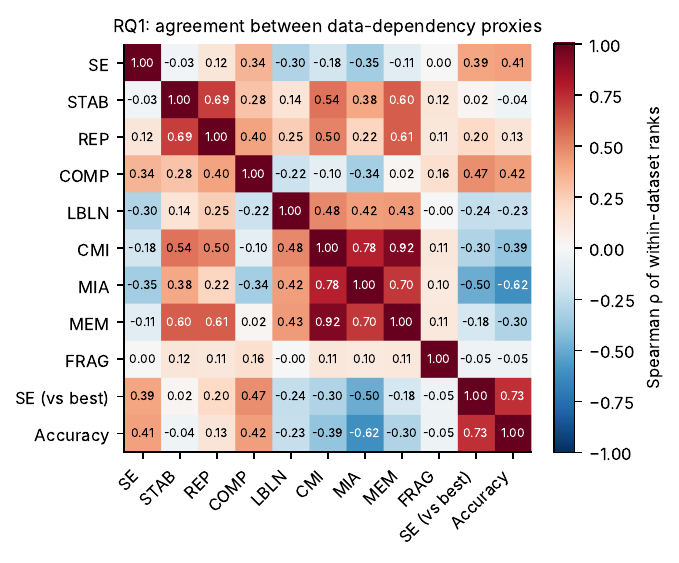}
\caption{RQ1: Spearman correlation of within-dataset ranks between proxies (default scenario; SE (vs best) = N@90$^\ast$).}\label{S-fig:rq1}
\end{figure}

Figure~\ref{S-fig:rq1} shows Spearman correlations between within-dataset ranks over the \RNCellsAll{} (dataset, algorithm) cells. Stability, replicability, f-CMI and memorisation are strongly positively correlated (pairwise $\rho$ \RClusterFourMin--\RClusterFourMax; STAB--REP $\rho=\RRhoStabRep$, STAB--CMI \RRhoSTABCMI, CMI--MEM \RRhoCMIMEM). CMI and MEM are nearly identical partly by construction: both come from the same supersample predictions and both measure how much a point's own prediction depends on its membership. Membership leakage is tied to the information-type proxies (CMI--MIA \RRhoCMIMIA) but only weakly to replicability (\RRhoRepMIA). Label-noise robustness joins the cluster moderately ($\rho(\text{LBLN},\text{MEM})=\RRhoLBLNMEM$): learners that memorise also fit flipped labels. In contrast, compression size is only weakly related to stability ($\rho=\RRhoCOMPSTAB$) and unrelated to CMI (\RRhoCOMPCMI), and drop-robustness is unrelated to everything ($|\rho|\le\RFragMaxAbs$). The proxy correlation matrix has first two eigenvalues \REigOne{} and \REigTwo{} (\REigVarTwo\% of variance), so a single ``data-dependency'' score would hide real differences.

\FloatBarrier
\subsection{RQ2: theory in practice}\label{S-sec:rq2}
\begin{figure}[!htbp]\centering
\includegraphics[width=\textwidth]{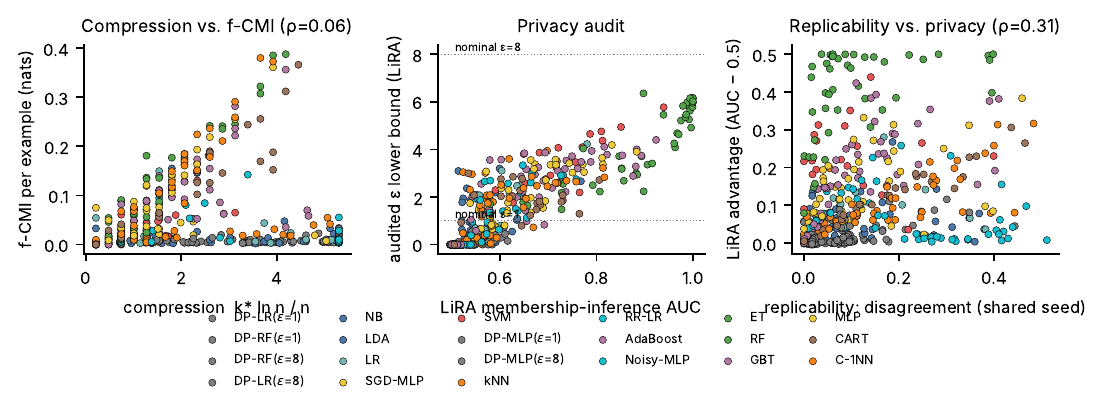}
\caption{RQ2 (default scenario). Left: compression size vs.\ f-CMI. Centre: LiRA privacy audit; dotted lines mark the DP anchors' nominal $\varepsilon$. Right: replicability vs.\ membership-inference advantage. One point per (dataset, algorithm).}\label{S-fig:rq2}
\end{figure}

\begin{figure}[!htbp]\centering
\includegraphics[width=0.45\textwidth]{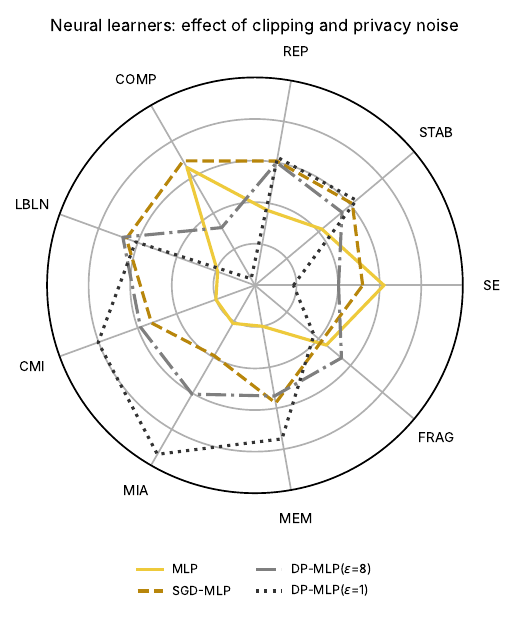}
\caption{Profiles of the neural learners (ranks over all \RNAlgos{} learners).}\label{S-fig:privneural}
\end{figure}

\emph{Privacy audit, and why the randomness must be fresh.} With fresh algorithm randomness in every supersample draw, the LiRA audit respects the guarantees: the largest $\hat\varepsilon_{\mathrm{lb}}$ is \REpsLbDPone{} for $\varepsilon=1$ and \REpsLbDPeight{} for $\varepsilon=8$ (Fig.~\ref{S-fig:rq2}, centre), while non-private ET reaches \REpsLbMaxNonDP. In a control run with a \emph{fixed} internal seed, the same audit found $\hat\varepsilon_{\mathrm{lb}}=1.96$ for the nominal $\varepsilon=1$ learner. This is not a bug in the mechanism. Re-using the noise draw turns output perturbation into a deterministic, non-private algorithm, and the likelihood-ratio attack, which learns each point's in/out distribution from the other draws, exploits it. Membership, information and memorisation measures of randomised learners must therefore use fresh randomness, as their definitions require. The setting is kept as a configuration flag for reproducibility.
LiRA dominates the threshold attack (higher AUC in \RLiraBeatsThr\% of cells, median $+\RLiraOverThrAUC$), but the two rank learners almost identically ($\rho=\RRhoLiraThr$).
The ordering $\varepsilon=1$ before $\varepsilon=8$ is preserved on STAB, REP, CMI, MIA and MEM for both DP-LR and DP-MLP, as DP $\Rightarrow$ stability and bounded CMI predict.
\emph{Private neural learners} (Table~\ref{S-tab:private}, Fig.~\ref{S-fig:privneural}). The audit of DP-SGD also respects the guarantee (max $\hat\varepsilon_{\mathrm{lb}}$ \RDPMLPoneEps{} at $\varepsilon=1$, \RDPMLPeightEps{} at $\varepsilon=8$), whereas the same network without noise is audited at \RSGDMLPEps{} and the scikit-learn MLP at \RMLPEps. At $\varepsilon=8$ privacy costs little plateau accuracy (median \RDPMLPeightAcc\% vs.\ \RSGDMLPAcc\% for the twin) and cuts the LiRA AUC from \RSGDMLPAuc{} to \RDPMLPeightAuc, but it costs sample efficiency (SE rank \RDPMLPeightSE{} vs.\ \RSGDMLPSE). Clipping and short training alone already make the twin much less leaky than the unconstrained MLP (AUC \RSGDMLPAuc{} vs.\ \RMLPAuc).
\emph{Replicability needs shared randomness.} With a shared seed DP-LR($\varepsilon{=}1$) is the most replicable learner (median disagreement \RRepDisDPone). Retrained with different seeds on the \emph{same} sample, its predictions disagree on \RSeedDisDPone{} of test points: its stability comes from the shared noise draw, mirroring the role of shared randomness in the definition of replicability \citep{impagliazzo2022reproducibility}.
\emph{Replicability and privacy} are only weakly related across cells ($\rho=\RRhoRepMIA$; Fig.~\ref{S-fig:rq2}, right). The theoretical equivalence \citep{bun2023stability} concerns the existence of algorithms, not a correspondence between degrees of the two properties for a given learner.
\emph{Compression and CMI.} Compression size bounds CMI ($\mathrm{CMI}\lesssim k\ln(2n)$, \citep{steinke2020cmi}). Our f-CMI estimates sit below $k^*\ln(2n_0)$ in \RFracCMIleqComp\% of cells, but the relation is very loose and the two are essentially uncorrelated ($\rho=\RRhoCompCMI$). Note that $k^*$ is the compression size of $A(\mathcal C)$, a hypothesis that agrees with $A(S)$ on 95\% of training points, not of $A$ itself.
\emph{Memorisation on the long tail.} On the long-tailed task, plateau accuracy and memorisation are positively rank-correlated across learners ($\rho=\RLTRhoAccMem$, $p=\RLTPAccMem$), as \citet{feldman2020does} predicts: the learners that do well there do so by memorising rare sub-populations. Across all datasets, the within-dataset correlation for non-private learners is much weaker (median $\rho=\RMedRhoAccMemNonDP$).

\FloatBarrier
\begin{table}[!htbp]\centering\small
\caption{Private and non-private neural and linear learners (medians over datasets; max $\hat\varepsilon_{\mathrm{lb}}$ over datasets).}\label{S-tab:private}
\begin{tabular}{lrrrrrrr}\toprule
Learner & nominal $\varepsilon$ & max $\hat\varepsilon_{\mathrm{lb}}$ & LiRA AUC & f-CMI & mem & N@90 & acc.\\\midrule
\textbf{MLP}& $\infty$ & 4.19 & 0.692 & 0.082 & 0.089 & 489 & \textbf{0.933} \\
SGD-MLP & $\infty$ & 3.38 & 0.587 & 0.014 & 0.034 & 609 & 0.917\\
DP-MLP($\varepsilon{=}8$) & 8 & 0.55 & 0.562 & 0.010 & 0.036 & 717 & 0.909\\
DP-MLP($\varepsilon{=}1$) & 1 & 0.02 & 0.504 & 0.005 & 0.020 & 1552 & 0.830\\
\textbf{LR}& $\infty$ & 4.23 & 0.570 & 0.014 & 0.032 & \textbf{212} & 0.852\\
DP-LR($\varepsilon{=}8$) & 8 & 0.12 & 0.511 & 0.005 & 0.021 & 527 & 0.812\\
\textbf{DP-LR($\varepsilon{=}1$)}& 1 & \textbf{0.00} & \textbf{0.500} & \textbf{0.004} & \textbf{0.004} & 1686 & 0.774\\
\bottomrule\end{tabular}

\end{table}

\FloatBarrier
\subsection{RQ3: what predicts sample efficiency and robustness?}\label{S-sec:rq3}
\begin{figure}[!htbp]\centering
\includegraphics[width=\textwidth]{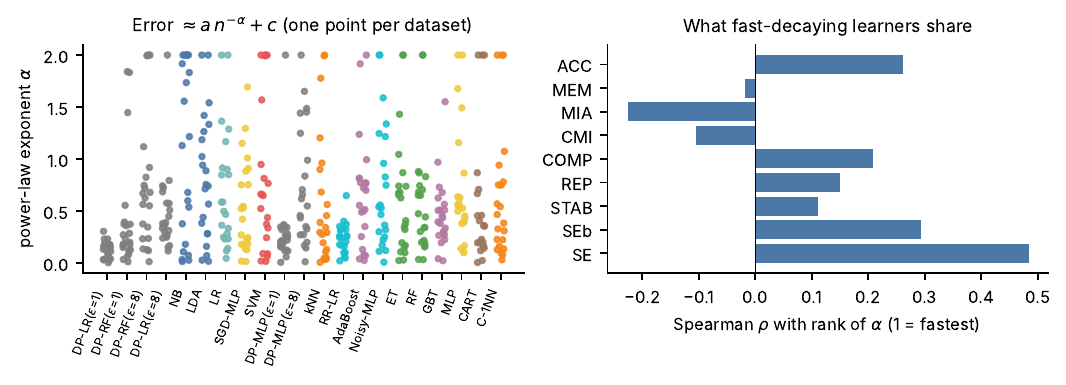}
\caption{Power-law learning curves. Left: fitted exponent $\alpha$ per learner and dataset. Right: Spearman correlation between the rank of $\alpha$ and other within-dataset ranks.}\label{S-fig:powerlaw}
\end{figure}

\paragraph{Sample efficiency.} Over all \RNAlgos{} learners, sample efficiency measured against each algorithm's own plateau (N@90) is essentially uncorrelated with stability and f-CMI (SE--STAB $\rho=\RAncallSESTAB$, SE--CMI \RAncallSECMI; bootstrap intervals contain zero, Table~\ref{S-tab:bootstrap}), and the one dependency proxy that tracks it is compression size ($\rho=\RRhoSECOMP$; \RRhoSEbCOMP{} for N@90$^\ast$). Learners whose hypothesis is pinned down by fewer examples also reach their plateau with fewer examples, as compression-based sample-complexity bounds suggest.
\emph{This null result is driven by the DP anchors} (Table~\ref{S-tab:anchor}). The privacy noise makes them among the most stable, least memorising learners and also among the least sample-efficient, which cancels an otherwise positive relation. Among the \RNOrd{} ordinary learners, learners that reach their plateau quickly are also more replicable (SE--REP $\rho=\RAncnonDPSEREP$, CI [\RAncnonDPSEREPLo, \RAncnonDPSEREPHi]), memorise less (SE--MEM \RAncnonDPSEMEM) and carry less information (SE--CMI \RAncnonDPSECMI, CI [\RAncnonDPSECMILo, \RAncnonDPSECMIHi]). Replace-one stability is only marginally related (\RAncnonDPSESTAB). The multi-class replication without any DP learner shows the same positive pattern (§\ref{S-sec:mc}). The honest summary is therefore: for ordinary learners, low capacity buys both low data dependency and a fast-saturating learning curve; privacy noise is a second, different route to low dependency, which slows learning.
Measured against the best algorithm's plateau (N@90$^\ast$), sample efficiency is dominated by accuracy ($\rho=\RRhoSEbAcc$), unrelated to f-CMI among non-private learners (\RAncnonDPSEbCMI), and negatively related to membership privacy ($\rho=\RRhoSEbMIA$; \RAncnonDPSEbMIA{} without the anchors): the learners that become competitive with the fewest examples tend to be the high-capacity ones that leak the most.
The power-law fits (Fig.~\ref{S-fig:powerlaw}, Table~\ref{S-tab:powerlaw}) are tight (median RMSE \RAlphaRMSEMed{} points; \RAlphaNonMono\% of curves have a non-monotone step and \RAlphaBoundary\% of exponents sit at a bound, in line with the ill-behaved curves reported by \citet{mohr2022lcdb}). The decay exponent $\alpha$ is highest for NB (\RAlphaNB) and LDA (\RAlphaLDA) and lowest for the $\varepsilon=1$ DP learners (\RAlphaMinAlgo: \RAlphaMin). Its rank agrees with N@90 ($\rho=\RAlphaRhoSE$). Over all learners it is unrelated to the stability-like proxies ($|\rho|\le0.08$); among non-private learners it is modestly related to replicability (\RAncAlphaREP) and memorisation (\RAncAlphaMEM).

\begin{table}[!htbp]\centering\small
\caption{Sensitivity of headline correlations to the DP learners (within-dataset rank correlations, 95\% dataset-bootstrap intervals).}\label{S-tab:anchor}
\begin{tabular}{lrrrr}\toprule
 & \multicolumn{2}{c}{all 21 learners} & \multicolumn{2}{c}{13 ordinary learners}\\\cmidrule(lr){2-3}\cmidrule(lr){4-5}
Pair & $\rho$ & 95\% CI & $\rho$ & 95\% CI\\\midrule
STAB--REP & +0.69 & [+0.63, +0.76] & +0.51 & [+0.38, +0.63]\\
STAB--CMI & +0.54 & [+0.42, +0.63] & +0.53 & [+0.38, +0.65]\\
CMI--MEM & +0.92 & [+0.88, +0.96] & +0.93 & [+0.88, +0.96]\\
CMI--MIA & +0.78 & [+0.71, +0.84] & +0.60 & [+0.48, +0.70]\\
REP--MIA & +0.22 & [+0.09, +0.34] & +0.02 & [-0.15, +0.21]\\
COMP--CMI & -0.10 & [-0.21, +0.02] & +0.27 & [+0.08, +0.45]\\
SE--COMP & +0.34 & [+0.20, +0.48] & +0.25 & [+0.07, +0.41]\\
SE--STAB & -0.03 & [-0.17, +0.11] & +0.13 & [-0.03, +0.29]\\
SE--REP & +0.12 & [+0.01, +0.24] & +0.44 & [+0.30, +0.58]\\
SE--CMI & -0.18 & [-0.33, -0.02] & +0.27 & [+0.12, +0.43]\\
SE--MEM & -0.11 & [-0.25, +0.04] & +0.32 & [+0.16, +0.50]\\
SE--MIA & -0.35 & [-0.47, -0.22] & +0.07 & [-0.05, +0.22]\\
SEb--ACC & +0.73 & [+0.62, +0.80] & +0.78 & [+0.70, +0.84]\\
SEb--CMI & -0.30 & [-0.42, -0.17] & +0.00 & [-0.17, +0.18]\\
SEb--MIA & -0.50 & [-0.57, -0.42] & -0.32 & [-0.47, -0.15]\\
ACC--CMI & -0.39 & [-0.54, -0.23] & -0.05 & [-0.22, +0.13]\\
LBLN--MEM & +0.43 & [+0.30, +0.54] & +0.35 & [+0.26, +0.44]\\
\bottomrule\end{tabular}

\end{table}

\begin{figure}[!htbp]\centering
\includegraphics[width=0.7\textwidth]{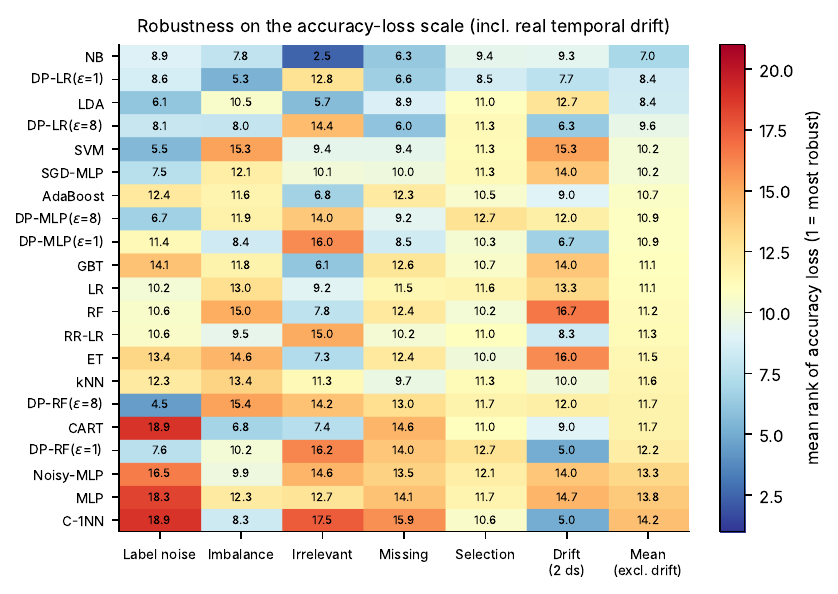}
\caption{Robustness on the accuracy-loss scale (mean within-dataset rank of accuracy loss, 1 = most robust), including drift on three stream-ordered datasets.}\label{S-fig:robustdrop}
\end{figure}

\begin{figure}[!htbp]\centering
\includegraphics[width=0.85\textwidth]{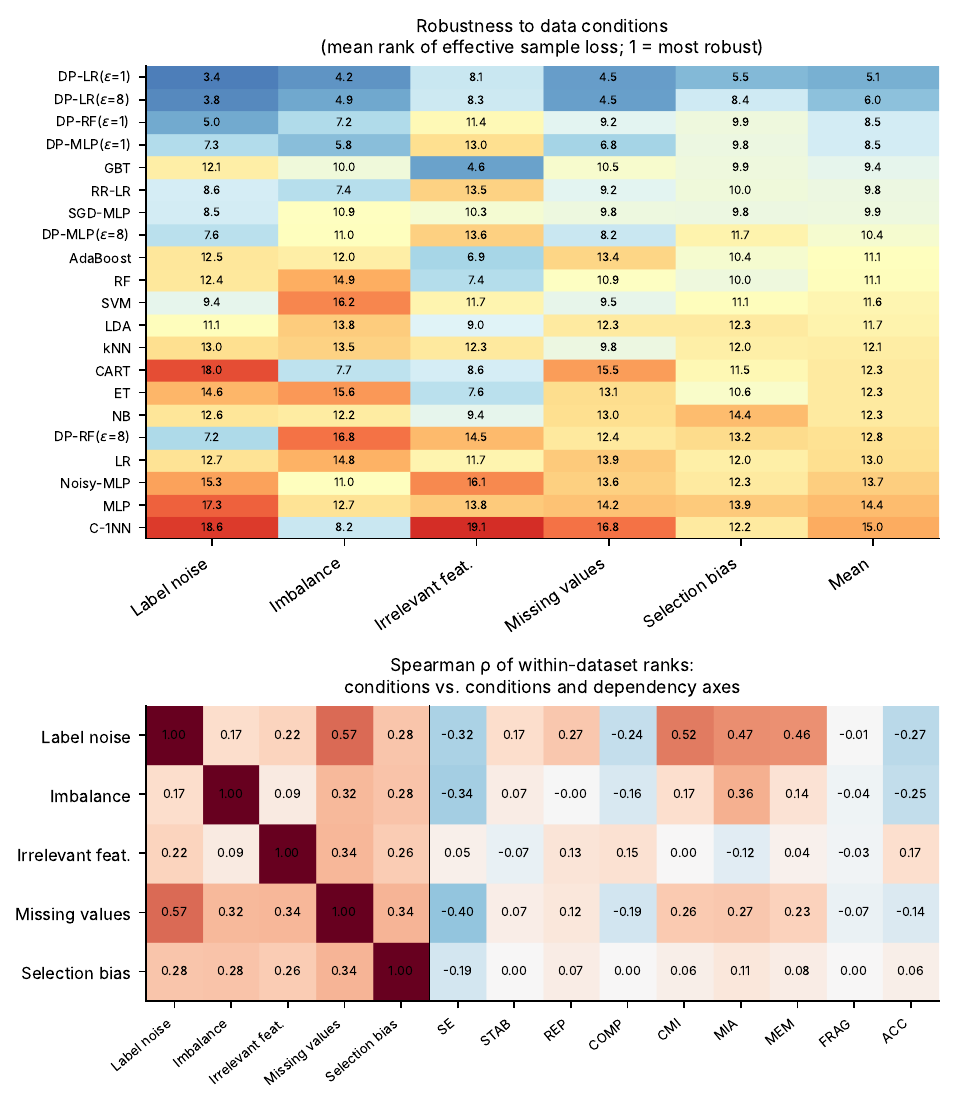}
\caption{RQ3: robustness to data conditions. Top: mean rank of effective sample loss (1 = most robust). Bottom: Spearman correlation of within-dataset ranks between conditions, and between conditions and the dependency axes.}\label{S-fig:conditions}
\end{figure}

\paragraph{Robustness to data conditions.} Figure~\ref{S-fig:conditions} and Table~\ref{S-tab:condranks} give each learner's robustness profile over five conditions (median accuracy losses: label noise \RCondDroplabelnoise, imbalance \RCondDropimbalance, irrelevant features \RCondDropirrelevant, missing values \RCondDropmissing, selection bias \RCondDropselection{} points; Table~\ref{S-tab:conddrops}). Robustness is itself multi-dimensional: the five condition rankings agree only weakly (median pairwise $\rho=\RCondRhoMed$, from \RCondRhoMin{} for \RCondRhoMinPair{} to \RCondRhoMax{} for \RCondRhoMaxPair). The DP anchors are the most robust by this measure, partly mechanically: their learning curves are flat, so an accuracy loss translates into few ``lost'' examples. Among non-private learners \RCondBestNonPriv{} is the most robust overall and the most robust to irrelevant features; \RCondWorst{} is the least robust. The mean condition-robustness rank is moderately related to the information-type proxies (f-CMI $\rho=\RCompRhoCMI$, memorisation \RCompRhoMEM, membership leakage \RCompRhoMIA) but hardly to replace-one stability (\RCompRhoSTAB). It is negatively related to sample efficiency (\RCompRhoSE), but this is an artefact of the effective-sample-loss scale: ranking by raw accuracy loss instead, the link disappears ($\rho=\RDropCompRhoSE$) while the link to f-CMI and memorisation becomes slightly stronger (\RDropCompRhoCMI{} and \RDropCompRhoMEM). The two scales agree moderately per condition (Kendall $\tau$ \RTauESLDropMin--\RTauESLDropMax{} between rank vectors), and on the accuracy-loss scale \RDropBest{} is the most robust learner overall (Fig.~\ref{S-fig:robustdrop}). Per condition, memorisation predicts label-noise robustness best ($\rho=\RCondRhoMEMlabelnoise$) and says little about irrelevant features (\RCondRhoMEMirrelevant) or selection bias (\RCondRhoMEMselection).

\begin{figure}[!htbp]\centering
\includegraphics[width=\textwidth]{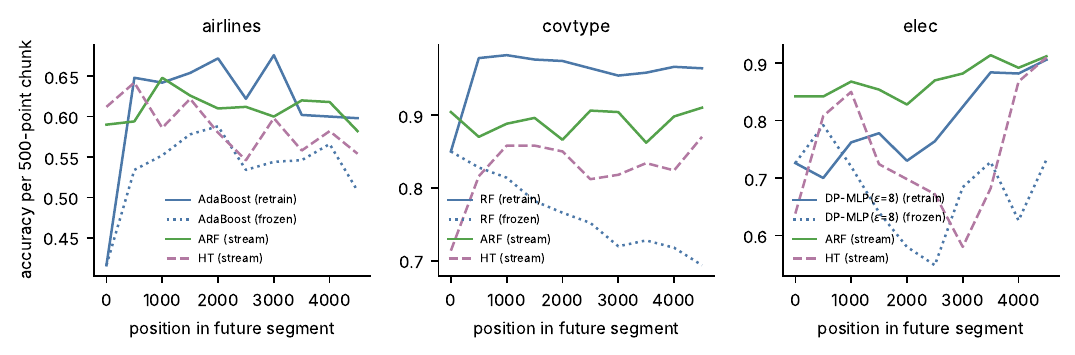}
\caption{Accuracy per 500-point chunk of the future segment for the best retrained batch learner (frozen vs.\ retrained), ARF and HT.}\label{S-fig:stream}
\end{figure}

\paragraph{Real drift.} On the three stream-ordered datasets, models trained on random past samples lose a median \RDriftMed{} accuracy points on future data (elec \RDriftMedelec, airlines \RDriftMedairlines, covtype \RDriftMedcovtype; Table~\ref{S-tab:drift}). The loss is smallest for \RDriftBest{} (\RDriftBestDrop{} at $n=1024$) and largest for \RDriftWorst{} (\RDriftWorstDrop). It grows with the amount of past data for \RDriftGrowsWithN\% of learners: more data from the old regime helps on the old regime more than on the new one. More accurate learners lose more ($\rho=\RDriftRhoACC$ between drift-loss rank and accuracy rank, over \RDriftNcells{} cells). Drift robustness is moderately related to label-noise robustness (\RDriftRholabelnoise), replace-one stability (\RDriftRhoSTAB) and synthetic selection-bias robustness (\RDriftRhoselection).
\emph{Is recency the cure?} Training on the $n$ most recent past points instead of a random past sample changes future accuracy by a median \RRecentairlines{} points on airlines (\RRecentHelpsairlines\% of learner--size combinations helped), but \RRecentelec{} on elec and \RRecentcovtype{} on covtype (\RRecentHelpselec\% and \RRecentHelpscovtype\% helped; Table~\ref{S-tab:recent}). On elec (48 records per day), the most recent window spans only about 3--21 days, presumably far less representative than a random sample from roughly 1.5 years of past data. On covtype, stream order is spatial. ``Use the most recent data'' is thus not a general remedy: the useful notion of recency depends on the drift's time scale. With three datasets these results are indicative only.
\emph{Retraining and streaming learners.} When labels keep arriving, periodic retraining on the last 1024 labelled points beats a frozen model by a median \RRetrainGainMed{} prequential-accuracy points (elec \RRetrainGainelec, airlines \RRetrainGainairlines, covtype \RRetrainGaincovtype; \RRetrainHelps\% of learner--dataset cases helped; Table~\ref{S-tab:stream}, Fig.~\ref{S-fig:stream}). The adaptive random forest updated after every point is the best learner on elec (\RStreamARFAccelec\% vs.\ \RStreamBestRetrainAccelec\% for the best retrained batch learner). It is on par on airlines (\RStreamARFvsRetrainairlines{} points) and clearly worse on covtype (\RStreamARFvsRetraincovtype{} points behind retrained \RStreamBestRetraincovtype). How much a learner gains from retraining is unrelated to its data-dependency profile ($|\rho|\le0.07$ for stability, memorisation, f-CMI and sample efficiency; accuracy \RRetrainRhoACC). Under drift, \emph{whether and how often} a model is refreshed matters far more than which low-dependency properties it has.

\begin{table}[!htbp]\centering\scriptsize
\caption{Prequential accuracy on a 5000-point future segment: batch learners frozen after warm-up or retrained every 500 points, and River streaming learners (test-then-train).}\label{S-tab:stream}
\begin{tabular}{lrrrrrr}\toprule
 & \multicolumn{2}{c}{airlines} & \multicolumn{2}{c}{covtype} & \multicolumn{2}{c}{elec}\\
\cmidrule(lr){2-3}\cmidrule(lr){4-5}\cmidrule(lr){6-7}
Learner & frozen & retrain & frozen & retrain & frozen & retrain\\\midrule
\textbf{RF}& 0.549 & 0.608 & 0.765 & \textbf{0.957} & 0.643 & 0.780\\
\textbf{GBT}& \textbf{0.552} & 0.593 & 0.764 & 0.947 & 0.651 & 0.779\\
\textbf{AdaBoost}& 0.537 & \textbf{0.613} & \textbf{0.808} & 0.937 & 0.629 & 0.766\\
ET & 0.550 & 0.594 & 0.619 & 0.941 & 0.639 & 0.771\\
Noisy-MLP & 0.538 & 0.551 & 0.594 & 0.920 & 0.669 & 0.778\\
\textbf{DP-MLP($\varepsilon{=}8$)}& 0.538 & 0.578 & 0.511 & 0.871 & 0.678 & \textbf{0.796} \\
MLP & 0.534 & 0.538 & 0.651 & 0.923 & 0.677 & 0.782\\
SGD-MLP & 0.549 & 0.569 & 0.546 & 0.879 & 0.659 & 0.782\\
kNN & 0.483 & 0.551 & 0.579 & 0.914 & 0.640 & 0.759\\
LR & 0.538 & 0.564 & 0.579 & 0.876 & 0.652 & 0.778\\
SVM & 0.446 & 0.552 & 0.534 & 0.885 & 0.638 & 0.780\\
CART & 0.537 & 0.554 & 0.741 & 0.919 & 0.532 & 0.729\\
LDA & 0.538 & 0.565 & 0.598 & 0.865 & 0.669 & 0.748\\
DP-LR($\varepsilon{=}8$) & 0.538 & 0.558 & 0.583 & 0.837 & 0.627 & 0.772\\
C-1NN & 0.515 & 0.531 & 0.526 & 0.902 & 0.642 & 0.716\\
RR-LR & 0.462 & 0.549 & 0.457 & 0.816 & 0.654 & 0.732\\
NB & 0.446 & 0.555 & 0.508 & 0.772 & 0.609 & 0.749\\
DP-RF($\varepsilon{=}8$) & 0.496 & 0.576 & 0.707 & 0.692 & 0.657 & 0.792\\
\textbf{DP-MLP($\varepsilon{=}1$)}& 0.475 & 0.524 & 0.474 & 0.760 & \textbf{0.706} & 0.776\\
DP-RF($\varepsilon{=}1$) & 0.530 & 0.557 & 0.665 & 0.670 & 0.659 & 0.784\\
DP-LR($\varepsilon{=}1$) & 0.538 & 0.533 & 0.607 & 0.680 & 0.585 & 0.729\\
\midrule
ARF (test-then-train) & \multicolumn{2}{c}{0.610} & \multicolumn{2}{c}{0.890} & \multicolumn{2}{c}{0.870}\\
HAT (test-then-train) & \multicolumn{2}{c}{0.575} & \multicolumn{2}{c}{0.834} & \multicolumn{2}{c}{0.811}\\
HT (test-then-train) & \multicolumn{2}{c}{0.588} & \multicolumn{2}{c}{0.825} & \multicolumn{2}{c}{0.743}\\
\bottomrule\end{tabular}

\end{table}

\begin{table}[!htbp]\centering\small
\caption{Recent-window vs.\ random-past training: median change in future accuracy and share of learners helped.}\label{S-tab:recent}
\begin{tabular}{lrrr}\toprule
Dataset & $n$ & median gain (points) & learners helped\\\midrule
airlines & 128 & +3.1 & 86\%\\
airlines & 1024 & +1.7 & 81\%\\
covtype & 128 & -2.3 & 38\%\\
covtype & 1024 & -2.6 & 33\%\\
elec & 128 & -12.5 & 5\%\\
elec & 1024 & -10.4 & 0\%\\
\bottomrule\end{tabular}

\end{table}

\begin{table}[!htbp]\centering\small
\caption{Drift: median accuracy loss (points) from the i.i.d.\ past test set to the future window, and median accuracies at $n=1024$ (elec, airlines, covtype; random past samples).}\label{S-tab:drift}
\begin{tabular}{lrrrr}\toprule
Learner & drop ($n{=}128$) & drop ($n{=}1024$) & acc.\ i.i.d. & acc.\ future\\\midrule
DP-LR($\varepsilon{=}1$) & +2.8 & +1.7 & 0.545 & 0.546\\
C-1NN & +2.3 & +3.6 & 0.645 & 0.577\\
RR-LR & +2.9 & +4.1 & 0.644 & 0.551\\
CART & +2.3 & +4.5 & 0.715 & 0.625\\
DP-MLP($\varepsilon{=}1$) & -0.2 & +5.6 & 0.598 & 0.552\\
kNN & +1.7 & +5.7 & 0.713 & 0.579\\
MLP & +4.3 & +5.9 & 0.708 & 0.599\\
DP-RF($\varepsilon{=}1$) & +0.4 & +6.3 & 0.611 & 0.518\\
ET & +7.0 & +6.8 & 0.754 & 0.610\\
Noisy-MLP & +4.4 & +6.8 & 0.733 & 0.610\\
DP-LR($\varepsilon{=}8$) & +0.2 & +7.0 & 0.660 & 0.582\\
AdaBoost & +2.9 & +8.1 & 0.744 & 0.646\\
SGD-MLP & +4.2 & +8.4 & 0.752 & 0.604\\
LDA & +6.9 & +8.5 & 0.734 & 0.580\\
LR & +6.9 & +8.5 & 0.746 & 0.605\\
RF & +6.3 & +8.6 & 0.758 & 0.647\\
GBT & +4.7 & +8.6 & 0.744 & 0.652\\
NB & +5.1 & +8.7 & 0.700 & 0.579\\
DP-MLP($\varepsilon{=}8$) & +2.8 & +8.9 & 0.724 & 0.614\\
SVM & +6.6 & +9.4 & 0.728 & 0.599\\
DP-RF($\varepsilon{=}8$) & +3.6 & +10.7 & 0.621 & 0.538\\
\bottomrule\end{tabular}

\end{table}

\begin{table}[!htbp]\centering\small
\caption{Headline correlations with 95\% dataset-bootstrap intervals (1000 resamples of the \RNDatasets{} datasets) and the share of resamples with the same sign.}\label{S-tab:bootstrap}
\begin{tabular}{lrrr}\toprule
Pair & $\rho$ & 95\% CI (datasets resampled) & same sign\\\midrule
STAB--REP & +0.69 & [+0.62, +0.76] & 100\%\\
STAB--CMI & +0.54 & [+0.42, +0.63] & 100\%\\
CMI--MEM & +0.92 & [+0.88, +0.96] & 100\%\\
CMI--MIA & +0.78 & [+0.71, +0.84] & 100\%\\
REP--MIA & +0.22 & [+0.08, +0.34] & 100\%\\
COMP--CMI & -0.10 & [-0.21, +0.02] & 94\%\\
SE--COMP & +0.34 & [+0.20, +0.47] & 100\%\\
SE--STAB & -0.03 & [-0.17, +0.11] & 65\%\\
SE--CMI & -0.18 & [-0.33, -0.02] & 99\%\\
SE--MIA & -0.35 & [-0.48, -0.20] & 100\%\\
SEb--ACC & +0.73 & [+0.62, +0.81] & 100\%\\
SEb--MIA & -0.50 & [-0.58, -0.41] & 100\%\\
MIA--ACC & -0.62 & [-0.69, -0.53] & 100\%\\
LBLN--MEM & +0.43 & [+0.31, +0.54] & 100\%\\
FRAG--MEM & +0.11 & [-0.01, +0.21] & 96\%\\
\bottomrule\end{tabular}

\end{table}

\begin{table}[!htbp]\centering\small
\caption{Robustness rank vectors over data conditions (mean within-dataset rank of effective sample loss; 1 = most robust; bold = best).}\label{S-tab:condranks}
\begin{tabular}{lrrrrrr}\toprule
Algorithm & Label noise & Imbalance & Irrelevant feat. & Missing values & Selection bias & Mean\\\midrule
\textbf{DP-LR($\varepsilon{=}1$)}& \textbf{3.4} & \textbf{4.2} & 8.1 & \textbf{4.5} & \textbf{5.5} & \textbf{5.1} \\
\textbf{DP-LR($\varepsilon{=}8$)}& 3.8 & 4.9 & 8.3 & \textbf{4.5} & 8.4 & 6.0\\
DP-RF($\varepsilon{=}1$) & 5.0 & 7.2 & 11.4 & 9.2 & 9.9 & 8.5\\
DP-MLP($\varepsilon{=}1$) & 7.3 & 5.8 & 13.0 & 6.8 & 9.8 & 8.5\\
\textbf{GBT}& 12.1 & 10.0 & \textbf{4.6} & 10.5 & 9.9 & 9.4\\
RR-LR & 8.6 & 7.4 & 13.5 & 9.2 & 10.0 & 9.8\\
SGD-MLP & 8.5 & 10.9 & 10.3 & 9.8 & 9.8 & 9.9\\
DP-MLP($\varepsilon{=}8$) & 7.6 & 11.0 & 13.6 & 8.2 & 11.7 & 10.4\\
AdaBoost & 12.5 & 12.0 & 6.9 & 13.4 & 10.4 & 11.1\\
RF & 12.4 & 14.9 & 7.4 & 10.9 & 10.0 & 11.1\\
SVM & 9.4 & 16.2 & 11.7 & 9.5 & 11.1 & 11.6\\
LDA & 11.1 & 13.8 & 9.0 & 12.3 & 12.3 & 11.7\\
kNN & 13.0 & 13.5 & 12.3 & 9.8 & 12.0 & 12.1\\
CART & 18.0 & 7.7 & 8.6 & 15.5 & 11.5 & 12.3\\
ET & 14.6 & 15.6 & 7.6 & 13.1 & 10.6 & 12.3\\
NB & 12.6 & 12.2 & 9.4 & 13.0 & 14.4 & 12.3\\
DP-RF($\varepsilon{=}8$) & 7.2 & 16.8 & 14.5 & 12.4 & 13.2 & 12.8\\
LR & 12.7 & 14.8 & 11.7 & 13.9 & 12.0 & 13.0\\
Noisy-MLP & 15.3 & 11.0 & 16.1 & 13.6 & 12.3 & 13.7\\
MLP & 17.3 & 12.7 & 13.8 & 14.2 & 13.9 & 14.4\\
C-1NN & 18.6 & 8.2 & 19.1 & 16.8 & 12.2 & 15.0\\
\bottomrule\end{tabular}

\end{table}

\FloatBarrier
\subsection{RQ4: bound tightness and its dependence on $n$}\label{S-sec:rq4}
\begin{figure}[!htbp]\centering
\includegraphics[width=\textwidth]{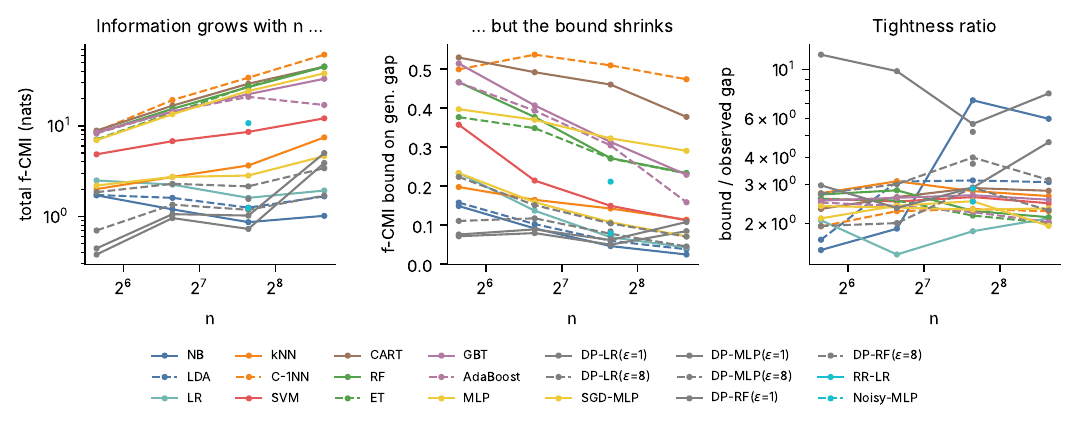}
\caption{RQ4: f-CMI as a function of $n$ (medians over five datasets; $n=200$ from the main run with $K=128$, other sizes $K=64$). Left: total f-CMI. Centre: f-CMI bound on the generalisation gap. Right: bound / observed gap.}\label{S-fig:scaling}
\end{figure}

At $n_0=\RNzero$ the f-CMI bound is non-vacuous ($<0.5$) in \RFracCMINonvacuous\% of cells, is a median \RMedTightness$\times$ the observed train--test gap, and orders the algorithms almost exactly like the gap (Spearman $\rho=\ROrderRhoBound$ across algorithm means; Table~\ref{S-tab:bounds}).
Figure~\ref{S-fig:scaling} shows how the information grows with $n$. Total f-CMI grows sub-linearly (median log--log slope \RSlopeMed). For NB, LDA and LR it is flat or decreasing (slopes between \RSlopeMin{} and $-0.05$), as expected for low-dimensional parametric models, so their per-example f-CMI decays like $1/n$. kNN, C-1NN, CART, RF, ET, GBT and the scikit-learn MLP have slopes of 0.61--0.93; SVM, AdaBoost, SGD-MLP and the $\varepsilon=8$ DP learners 0.25--0.43; and the $\varepsilon=1$ DP learners are steepest (up to \RSlopeMax{} for \RSlopeMaxAlgo), because their privacy noise shrinks as $n$ grows. The fraction of non-vacuous f-CMI bounds rises from \RFracCMINonvacNmin\% at $n=\RNMinScaling$ to \RFracCMINonvacNmax\% at $n=\RNMaxScaling$, while the bound-to-gap ratio stays almost constant (median \RTightNmin{} and \RTightNmax). The f-CMI bound therefore tracks the true gap consistently across a decade of sample sizes.
The other two families are vacuous. The compression bound is non-vacuous in only \RFracCompNonvacuousAll\% of cells (median \RCompBoundMedian), because median $k^*$ is $0.24$--$0.5\,n_0$ for the non-private learners (and between $0.09\,n_0$ and $n_0$ for the DP learners, whose noisy predictions are either trivially or never reproduced), which makes the $k\ln(en/k)$ term dominate. The margin bounds exceed 1 at $n_0$ (minimum \RMarginNzeroMin) and remain above the trivial 0.5 even at $n_{\max}$ (best \RMarginNmaxMin, \RMarginNmaxMinAlgo). For AdaBoost this confirms that the classical margin bound is loose at these sample sizes, while its f-CMI bound is informative.

\paragraph{Reliability of supersample-based estimates.} Repeating the supersample experiment on \RRelNDS{} datasets with \RRelNSS{} independent supersamples per dataset gives very stable algorithm rankings (Table~\ref{S-tab:reliability}): the median Kendall $\tau$ between supersamples is \RRelfCMITau{} for f-CMI, \RRelLiRAadvTau{} for LiRA advantage and \RRelMemorisationTau{} for memorisation (minimum \RRelMemorisationTauMin), and differences between algorithms account for $\ge$\RRelGengapICC{} of the variance (ICC). The f-CMI bound is non-vacuous in \RRelBoundNonvac\% of these runs and at least as large as the observed gap in \RRelBoundCovers\%. The remaining cases are expected, because the bound holds in expectation over supersamples and single-supersample estimates are noisy. The tier-2 axes of the profiles are therefore not artefacts of one particular supersample.

\begin{table}[!htbp]\centering\small
\caption{Reliability of tier-2 rankings across independent supersamples (\RRelNDS{} datasets, \RRelNSS{} supersamples each).}\label{S-tab:reliability}
\begin{tabular}{lrrr}\toprule
Measure & median $\tau$ & min $\tau$ & median ICC\\\midrule
f-CMI & 0.91 & 0.84 & 0.98\\
MIA & 0.94 & 0.84 & 1.00\\
Memorisation & 0.90 & 0.81 & 0.98\\
Gen. gap & 0.90 & 0.81 & 0.96\\
f-CMI bound & 0.91 & 0.82 & 0.98\\
\bottomrule\end{tabular}

\end{table}

\begin{table}[!htbp]\centering\small
\caption{Bound families (medians over datasets). gap: train $-$ test accuracy on the supersample; f-CMI bd.\ bounds the gap; compression and margin bounds bound the test error (values $\ge0.5$ are vacuous for binary classification; margin bounds are shown before clipping at 1).}\label{S-tab:bounds}
\resizebox{\textwidth}{!}{\begin{tabular}{lrrrrrrr}\toprule
 & \multicolumn{5}{c}{$n=200$} & \multicolumn{2}{c}{$n=n_{\max}$}\\\cmidrule(lr){2-6}\cmidrule(lr){7-8}
Learner & gap & f-CMI bd. & test err. & compr. bd. & margin bd. & test err. & margin bd.\\\midrule
NB & 0.014 & 0.060 & 0.275 & 0.917 & -- & 0.253 & --\\
LDA & 0.031 & 0.067 & 0.161 & 0.762 & \textbf{1.38} & 0.142 & 1.12\\
LR & 0.033 & 0.091 & 0.157 & 0.718 & \textbf{1.38} & 0.154 & 1.12\\
kNN & 0.044 & 0.112 & 0.146 & 0.866 & -- & 0.083 & --\\
C-1NN & 0.193 & 0.497 & 0.194 & 0.879 & -- & 0.136 & --\\
SVM & 0.047 & 0.115 & 0.110 & 0.737 & -- & 0.068 & --\\
CART & 0.160 & 0.448 & 0.166 & 0.988 & -- & 0.121 & --\\
RF & 0.094 & 0.271 & 0.100 & 0.723 & -- & \textbf{0.060} & --\\
ET & 0.077 & 0.238 & \textbf{0.087} & \textbf{0.693} & -- & 0.063 & --\\
GBT & 0.113 & 0.308 & 0.112 & 0.836 & -- & 0.071 & --\\
AdaBoost & 0.094 & 0.243 & 0.114 & 0.780 & 2.30 & 0.089 & 1.45\\
MLP & 0.090 & 0.257 & 0.114 & 0.734 & -- & 0.077 & --\\
DP-LR($\varepsilon{=}1$) & \textbf{0.004} & \textbf{0.050} & 0.459 & 0.925 & \textbf{1.38} & 0.238 & 1.07\\
DP-LR($\varepsilon{=}8$) & 0.020 & 0.063 & 0.282 & 1.000 & \textbf{1.38} & 0.189 & \textbf{0.92} \\
SGD-MLP & 0.036 & 0.094 & 0.145 & 0.730 & -- & 0.085 & --\\
DP-MLP($\varepsilon{=}1$) & 0.021 & 0.061 & 0.316 & 1.000 & -- & 0.179 & --\\
DP-MLP($\varepsilon{=}8$) & 0.036 & 0.092 & 0.155 & 0.999 & -- & 0.096 & --\\
DP-RF($\varepsilon{=}1$) & 0.021 & 0.063 & 0.302 & 1.000 & -- & 0.178 & --\\
DP-RF($\varepsilon{=}8$) & 0.031 & 0.087 & 0.216 & 1.000 & -- & 0.161 & --\\
RR-LR & 0.028 & 0.080 & 0.299 & 1.000 & -- & 0.194 & --\\
Noisy-MLP & 0.071 & 0.172 & 0.147 & 0.810 & -- & 0.098 & --\\
\bottomrule\end{tabular}
}
\end{table}

\FloatBarrier
\subsection{RQ5a: are profiles robust to tuning?}\label{S-sec:tuning}
\begin{figure}[!htbp]\centering
\includegraphics[width=\textwidth]{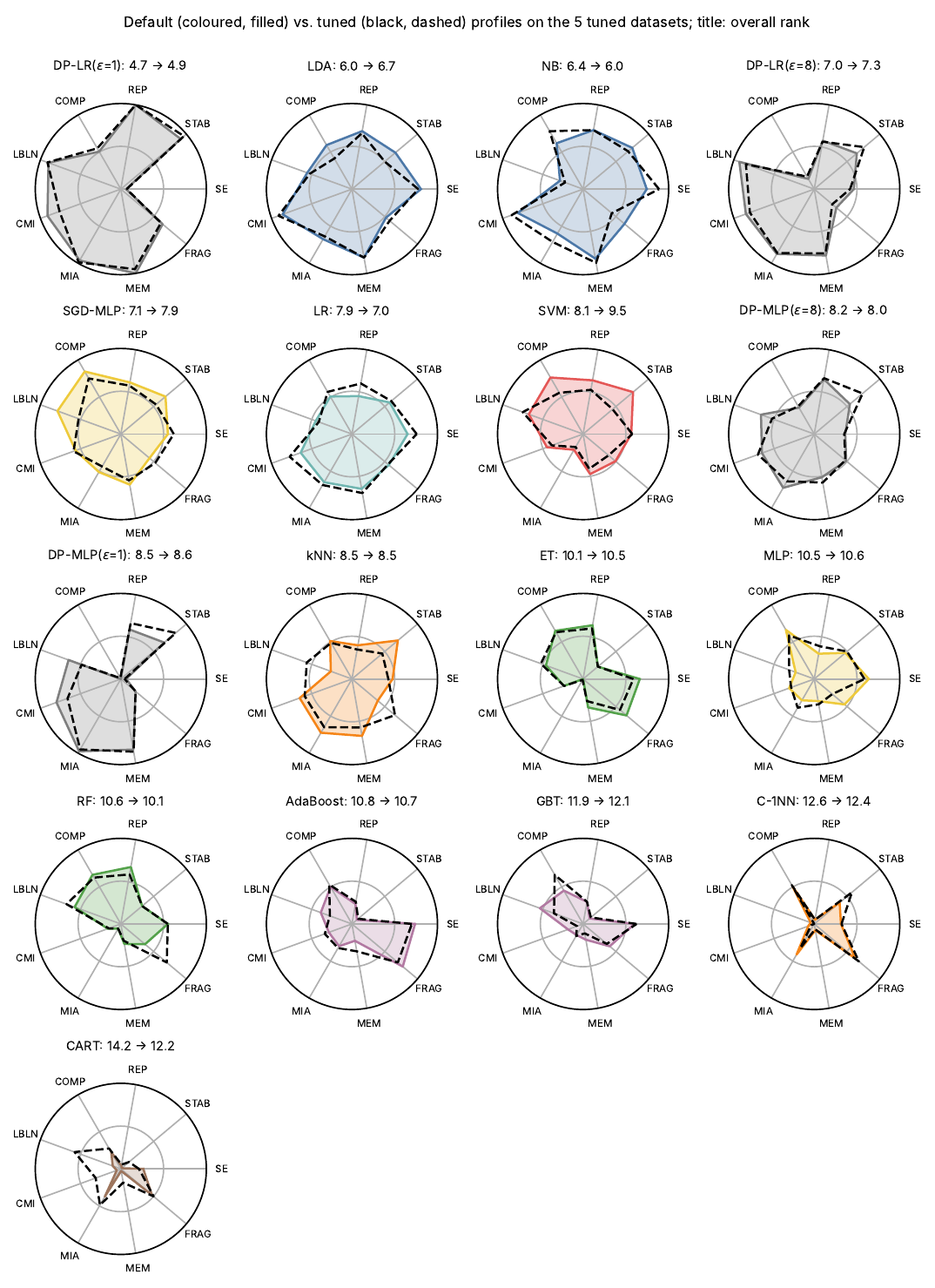}
\caption{Default (coloured, filled) vs.\ tuned (black, dashed) profiles on the five tuned datasets; each scenario is ranked separately. Titles: overall rank default $\to$ tuned.}\label{S-fig:tuned}
\end{figure}

\begin{figure}[h]\centering
\includegraphics[width=0.85\textwidth]{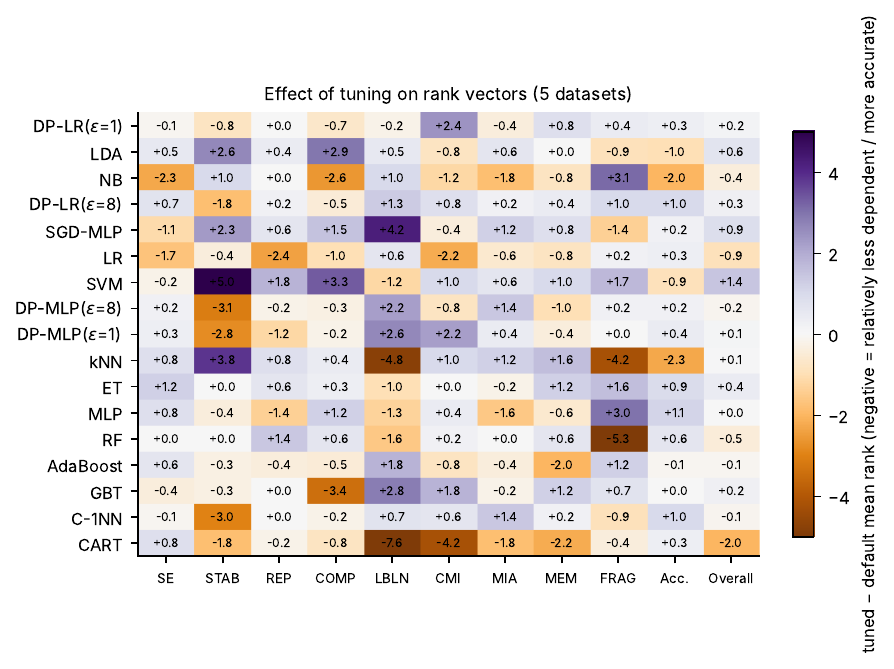}
\caption{Change in mean rank from default to tuned (five datasets).}\label{S-fig:delta}
\end{figure}

Figure~\ref{S-fig:tuned} overlays default and tuned profiles on the five tuned datasets (all \RNAlgos{} learners; both scenarios are ranked over this set), and Fig.~\ref{S-fig:delta} shows the rank changes. Profiles are largely preserved: Kendall's $\tau$ between the default and tuned rank vectors is \RTauoverall{} overall. Per axis, it ranges from \RTauMin{} (\RTauMinAxis) to \RTauMax{} (\RTauMaxAxis), with REP \RTauREP, CMI \RTauCMI, MIA \RTauMIA{} and MEM \RTauMEM. Excluding the DP anchors, \RBestTunedNonPrivate{} remains the least data-dependent learner (then \RSecondTunedNonPrivate), and CART, the largest mover (overall rank \RBiggestMove), becomes relatively less data-dependent, presumably because CV can pick larger leaves or a depth limit (the selected configurations were not recorded).
Tuning has small accuracy gains in this regime (median $+\RTuneAccGain$ points at the plateau and $+\RTuneAccSmallGain$ at $n=16$, over \RNTunePairs{} learner--dataset pairs; Table~\ref{S-tab:tuning}). Its effect on dependency is mixed and informative. Selection makes the learner \emph{less} replace-one stable in \RTuneFlipUp\% of pairs: a discrete choice that can switch when one point changes is a source of instability absent from any fixed configuration. Yet tuning \emph{reduces} membership leakage for every learner (negative median $\Delta$LiRA AUC throughout) and reduces f-CMI and memorisation for all tree-based learners and the MLP, consistent with CV choosing more regularised configurations at small $n$.

\begin{table}[!htbp]\centering\small
\caption{Paired effect of tuning (median over the five datasets; tuned $-$ default). Accuracy in points; N@90 as $\log_2$ ratio.}\label{S-tab:tuning}
\resizebox{\textwidth}{!}{\begin{tabular}{lrrrrrrrr}\toprule
Learner & $\Delta$acc. (pl.) & $\Delta$acc. ($n{=}16$) & $\log_2$ N@90 ratio & $\Delta$flip & $\Delta$disagr. & $\Delta$f-CMI & $\Delta$mem & $\Delta$LiRA AUC\\\midrule
AdaBoost & +0.5 & +3.6 & +0.34 & +0.011 & +0.002 & -0.019 & -0.025 & -0.043\\
CART & +0.1 & +1.6 & -0.08 & +0.012 & -0.001 & -0.094 & -0.062 & -0.056\\
ET & -0.1 & +0.3 & +0.05 & +0.005 & +0.002 & -0.026 & -0.007 & -0.038\\
GBT & +0.0 & +2.7 & -0.18 & +0.012 & -0.006 & -0.010 & -0.006 & -0.052\\
LDA & +1.0 & +0.5 & +0.00 & +0.006 & +0.002 & +0.000 & +0.001 & -0.009\\
LR & +0.2 & +0.5 & -0.63 & +0.001 & -0.009 & -0.002 & -0.006 & -0.021\\
MLP & +0.2 & -0.4 & -0.10 & +0.001 & -0.003 & -0.033 & -0.016 & -0.074\\
NB & +0.1 & -1.8 & -0.25 & +0.002 & +0.001 & +0.001 & +0.001 & -0.017\\
RF & -0.0 & +0.2 & -0.12 & +0.007 & +0.006 & -0.035 & -0.012 & -0.075\\
SGD-MLP & +0.4 & +0.4 & -0.11 & +0.004 & +0.002 & +0.002 & +0.002 & -0.022\\
SVM & +0.2 & +0.0 & +0.06 & +0.007 & +0.008 & +0.011 & +0.019 & -0.028\\
kNN & +0.8 & +1.4 & +0.10 & +0.002 & +0.010 & +0.005 & +0.007 & -0.007\\
\bottomrule\end{tabular}
}
\end{table}

\FloatBarrier
\subsection{RQ5b: matched compute}\label{S-sec:rq5b}
\begin{figure}[!htbp]\centering
\includegraphics[width=\textwidth]{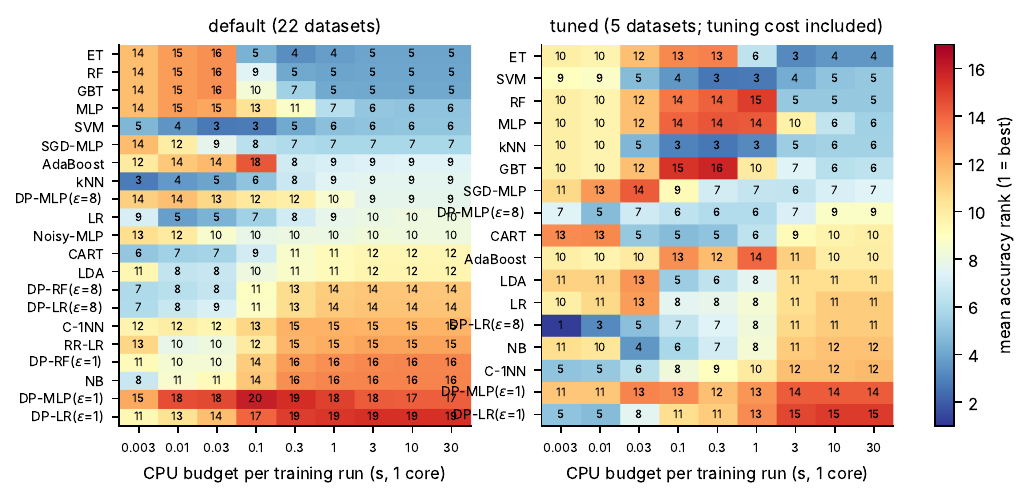}
\caption{RQ5: mean accuracy rank when each training run must fit within a CPU budget (largest affordable $n$; majority baseline if none). Rows sorted by rank at the largest budget.}\label{S-fig:budget}
\end{figure}

Figure~\ref{S-fig:budget} ranks learners by the accuracy they reach when every training run (tuning included) must fit within a CPU budget. In the default scenario, \RBudLoDBest{} and \RBudLoDSecond{} lead at \RBudLo\,s, while \RBudHiDBest{} and \RBudHiDSecond{} lead at \RBudHi\,s. The rank correlation between the two budgets is $\rho=\RBudRhoD$, so the ordering is essentially reshuffled. With tuning cost included, the untuned learners lead at the smallest budget (\RBudLoTBest, \RBudLoTSecond{} at \RBudLo\,s), since tuning multiplies the cost of every fit, and \RBudHiTBest{} leads at the largest. Data-matched comparisons (the accuracy column of Table~\ref{S-tab:ranks}) therefore favour high-capacity ensembles, compute-matched comparisons at small budgets favour SVM and $k$NN, and the dependency profile is a third, separate axis.

\begin{figure}[!htbp]\centering
\includegraphics[width=\textwidth]{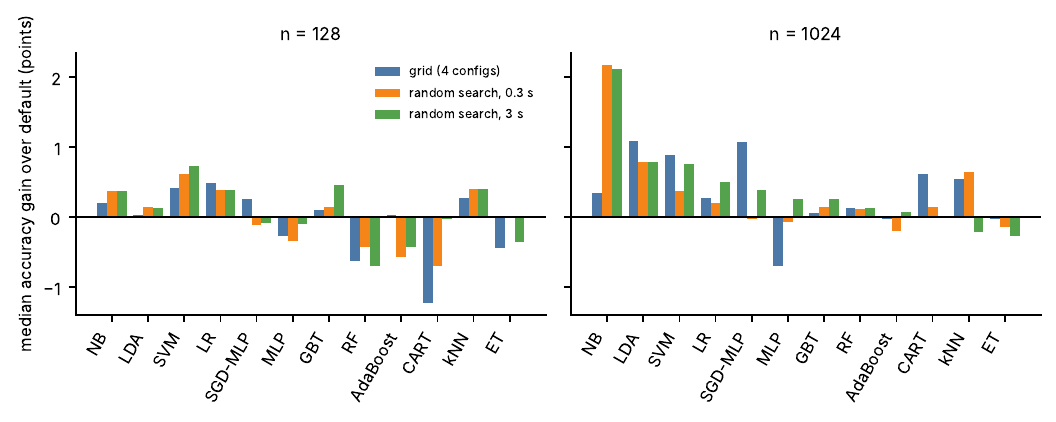}
\caption{Median accuracy gain over the defaults for grid tuning and budgeted random search.}\label{S-fig:rs}
\end{figure}

\paragraph{Budgeted random search.} Table~\ref{S-tab:rs} and Fig.~\ref{S-fig:rs} compare tuning procedures at matched per-run CPU budgets. Random search tries a median of \RRSCfgMin{} (\RRSCfgMinAlgo) to \RRSCfgMax{} (\RRSCfgMaxAlgo, the cap) configurations in 3\,s; at 0.3\,s \RRSNoneLearners{} of 12 learners cannot finish even one CV round beyond the default and fall back to it. Gains over the defaults are tiny. At $n=1024$ the median gain is $\RRSGainHiLarge$ points for 3\,s and $\RRSGainLoLarge$ for 0.3\,s, against $\RGridGainLarge$ for the four-point grid; 3\,s random search beats the grid in only \RRSBeatsGridLarge\% of learner--dataset cases. At $n=128$, the CV estimates are so noisy that random search is worse than the defaults in \RRSWorseDefaultSmall\% of cases (median $\RRSGainHiSmall$). The largest gain is for \RRSTopGainAlgo{} (\RRSTopGain{} points at $n=1024$). Tuning also reshuffles the accuracy ranking of learners: the median Kendall $\tau$ with the default ranking is \RTauAccRShiSmall{} at $n=128$ and \RTauAccRShiLarge{} at $n=1024$ for 3\,s random search. At these sample sizes, then, the choice of learner matters far more than the tuning procedure, and more tuning at small $n$ mainly adds variance. This is consistent with the stability cost of selection found in §\ref{S-sec:tuning}.

\begin{figure}[!htbp]\centering
\includegraphics[width=\textwidth]{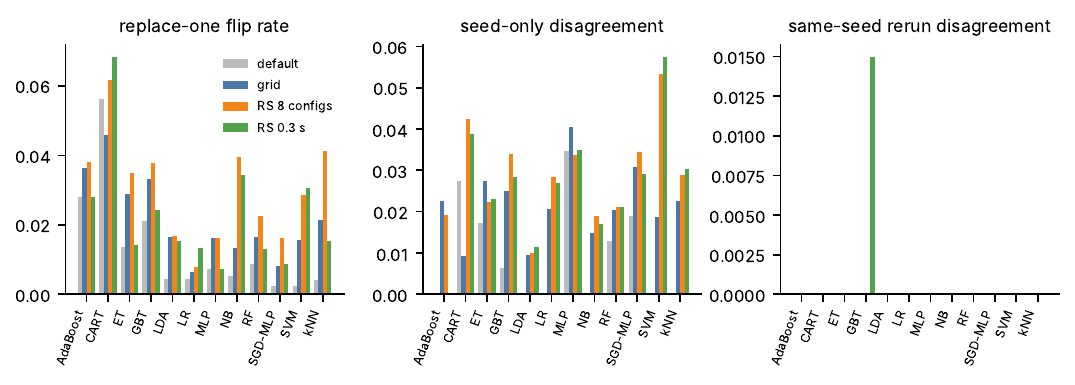}
\caption{Data dependency of default, grid-tuned and random-search-tuned learners.}\label{S-fig:tuneddep}
\end{figure}

\paragraph{How data-dependent is a tuned learner?} Table~\ref{S-tab:tuneddep} and Fig.~\ref{S-fig:tuneddep} answer this directly. Every tuning procedure makes learners less replace-one stable: the median flip rate rises from \RFlipMedDef{} (default) to \RFlipMedGrid{} (grid), \RFlipMedRSn{} (8-configuration random search) and \RFlipMedRSt{} (0.3\,s random search), up in \RFlipUpGrid\%, \RFlipUpRSn\% and \RFlipUpRSt\% of learner--dataset cases. The time-budgeted search is less affected, partly because the expensive learners often cannot try more than the default within 0.3\,s. Tuning also makes otherwise deterministic learners (NB, LDA, LR, SVM, $k$NN) seed-dependent through the randomised CV splits: median seed-only disagreement rises from \RSeedMedDef{} to \RSeedMedGrid--\RSeedMedRSn. Replicability under shared randomness is unchanged (median disagreement \RDisMedDef{} vs.\ \RDisMedGrid--\RDisMedRSn), so the extra instability comes from the selection step reacting to single points and to the split, not from noisier final models. The concern that a wall-clock stopping rule makes runs irreproducible is real but small: with the same data and seed, only \RRerunPosRSt{} of \RRerunN{} time-budgeted cases gave different predictions across refits (at most \RRerunMaxRSt, \RRerunMaxAlgo), and none of the count-based ones did.

\begin{table}[!htbp]\centering\scriptsize
\caption{Data dependency of tuned learners (medians over spambase and churn, $n=\RNzero$).}\label{S-tab:tuneddep}
\resizebox{\textwidth}{!}{\begin{tabular}{lrrrrrrrrrrrr}\toprule
 & \multicolumn{4}{c}{replace-one flip rate} & \multicolumn{4}{c}{seed-only disagreement} & \multicolumn{4}{c}{same-seed rerun disagreement}\\\cmidrule(lr){2-5}\cmidrule(lr){6-9}\cmidrule(lr){10-13}
Learner & def. & grid & RS-8 & RS-0.3s & def. & grid & RS-8 & RS-0.3s & def. & grid & RS-8 & RS-0.3s\\\midrule
AdaBoost & \textbf{0.028} & 0.036 & 0.038 & \textbf{0.028} & \textbf{0.000} & 0.023 & 0.019 & \textbf{0.000} & \textbf{0.000} & \textbf{0.000} & \textbf{0.000} & \textbf{0.000} \\
CART & 0.056 & \textbf{0.046} & 0.062 & 0.068 & 0.028 & \textbf{0.009} & 0.042 & 0.039 & \textbf{0.000} & \textbf{0.000} & \textbf{0.000} & \textbf{0.000} \\
ET & \textbf{0.014} & 0.029 & 0.035 & \textbf{0.014} & \textbf{0.017} & 0.028 & 0.022 & 0.023 & \textbf{0.000} & \textbf{0.000} & \textbf{0.000} & \textbf{0.000} \\
GBT & \textbf{0.021} & 0.033 & 0.038 & 0.024 & \textbf{0.006} & 0.025 & 0.034 & 0.028 & \textbf{0.000} & \textbf{0.000} & \textbf{0.000} & 0.015\\
LDA & \textbf{0.005} & 0.017 & 0.017 & 0.015 & \textbf{0.000} & 0.010 & 0.010 & 0.011 & \textbf{0.000} & \textbf{0.000} & \textbf{0.000} & \textbf{0.000} \\
LR & \textbf{0.004} & 0.006 & 0.008 & 0.013 & \textbf{0.000} & 0.021 & 0.028 & 0.027 & \textbf{0.000} & \textbf{0.000} & \textbf{0.000} & \textbf{0.000} \\
MLP & \textbf{0.007} & 0.016 & 0.016 & \textbf{0.007} & 0.035 & 0.041 & \textbf{0.034} & 0.035 & \textbf{0.000} & \textbf{0.000} & \textbf{0.000} & \textbf{0.000} \\
NB & \textbf{0.005} & 0.013 & 0.039 & 0.034 & \textbf{0.000} & 0.015 & 0.019 & 0.017 & \textbf{0.000} & \textbf{0.000} & \textbf{0.000} & \textbf{0.000} \\
RF & \textbf{0.009} & 0.017 & 0.023 & 0.013 & \textbf{0.013} & 0.020 & 0.021 & 0.021 & \textbf{0.000} & \textbf{0.000} & \textbf{0.000} & \textbf{0.000} \\
SGD-MLP & \textbf{0.002} & 0.008 & 0.016 & 0.009 & \textbf{0.019} & 0.031 & 0.034 & 0.029 & \textbf{0.000} & \textbf{0.000} & \textbf{0.000} & \textbf{0.000} \\
SVM & \textbf{0.002} & 0.016 & 0.029 & 0.031 & \textbf{0.000} & 0.019 & 0.053 & 0.058 & \textbf{0.000} & \textbf{0.000} & \textbf{0.000} & \textbf{0.000} \\
kNN & \textbf{0.004} & 0.022 & 0.041 & 0.015 & \textbf{0.000} & 0.023 & 0.029 & 0.030 & \textbf{0.000} & \textbf{0.000} & \textbf{0.000} & \textbf{0.000} \\
\bottomrule\end{tabular}
}
\end{table}

\begin{table}[!htbp]\centering\small
\caption{Budgeted random search vs.\ grid tuning: median accuracy gain over the defaults (points; five datasets, 3 replicates) and median number of configurations tried.}\label{S-tab:rs}
\begin{tabular}{lrrrrrrrr}\toprule
 & \multicolumn{3}{c}{$n=128$} & \multicolumn{3}{c}{$n=1024$} & \multicolumn{2}{c}{configs tried}\\\cmidrule(lr){2-4}\cmidrule(lr){5-7}\cmidrule(lr){8-9}
Learner & grid & RS 0.3\,s & RS 3\,s & grid & RS 0.3\,s & RS 3\,s & 0.3\,s & 3\,s\\\midrule
NB & +0.2 & \textbf{+0.4} & \textbf{+0.4} & +0.3 & \textbf{+2.2} & +2.1 & 93 & 200\\
LDA & +0.0 & \textbf{+0.1} & \textbf{+0.1} & \textbf{+1.1} & +0.8 & +0.8 & 28 & 200\\
SVM & +0.4 & +0.6 & \textbf{+0.7} & \textbf{+0.9} & +0.4 & +0.8 & 20 & 134\\
LR & \textbf{+0.5} & +0.4 & +0.4 & +0.3 & +0.2 & \textbf{+0.5} & 26 & 200\\
SGD-MLP & \textbf{+0.3} & -0.1 & -0.1 & \textbf{+1.1} & -0.0 & +0.4 & 3 & 22\\
MLP & -0.3 & -0.3 & \textbf{-0.1} & -0.7 & -0.1 & \textbf{+0.3} & 1 & 6\\
GBT & +0.1 & +0.1 & \textbf{+0.5} & +0.1 & +0.1 & \textbf{+0.3} & 1 & 6\\
RF & -0.6 & \textbf{-0.4} & -0.7 & \textbf{+0.1} & \textbf{+0.1} & \textbf{+0.1} & 1 & 8\\
AdaBoost & \textbf{+0.0} & -0.6 & -0.4 & -0.0 & -0.2 & \textbf{+0.1} & 1 & 5\\
CART & -1.2 & -0.7 & \textbf{-0.0} & \textbf{+0.6} & +0.1 & -0.0 & 58 & 200\\
kNN & +0.3 & \textbf{+0.4} & \textbf{+0.4} & +0.5 & \textbf{+0.6} & -0.2 & 34 & 200\\
ET & -0.4 & \textbf{+0.0} & -0.4 & \textbf{-0.0} & -0.1 & -0.3 & 1 & 10\\
\bottomrule\end{tabular}

\end{table}

\FloatBarrier
\subsection{Multi-class replication}\label{S-sec:mc}
\begin{figure}[!htbp]\centering
\includegraphics[width=\textwidth]{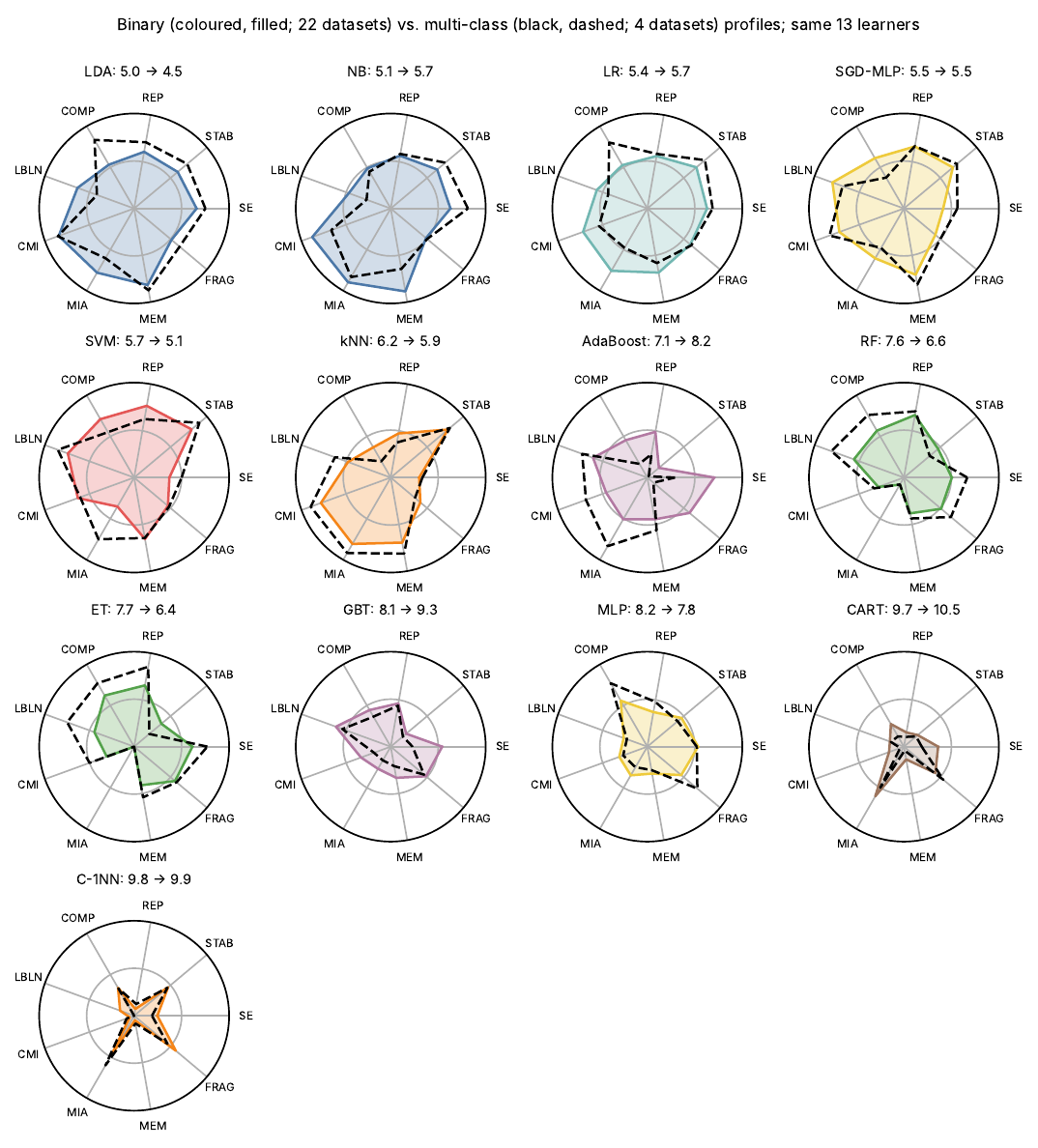}
\caption{Binary (coloured, filled) vs.\ multi-class (black, dashed) profiles for the \RMCNLearners{} non-private learners that support multi-class labels. Titles: overall rank binary $\to$ multi-class.}\label{S-fig:mc}
\end{figure}

Figure~\ref{S-fig:mc} overlays the binary profiles (\RNDatasets{} datasets, ranked over the same \RMCNLearners{} learners) and the multi-class profiles (\RMCNDatasets{} datasets). The profiles replicate moderately well: Kendall $\tau=\RMCTauoverall$ for the overall ranking, from \RMCTauMin{} (\RMCTauMinAxis) to \RMCTauMax{} (\RMCTauMaxAxis) per axis. Replace-one stability is the most transferable axis, and drop-robustness, already the noisiest proxy, the least. \RMCBest{} is the least and \RMCWorst{} the most data-dependent of these learners on multi-class data (binary: \RMCBestBin{} and \RMCWorstBin). All \RMCNPairs{} headline correlations keep their sign (Table~\ref{S-tab:mc}), including the positive link between sample efficiency and low information or memorisation among non-private learners (multi-class SE--REP $\rho=\RMCSEREP$, SE--MEM \RMCSEMEM, SE--CMI \RMCSECMI, SE--STAB \RMCSESTAB, SE--COMP \RMCSECOMP). The f-CMI bound remains informative (non-vacuous in \RMCFracCMINonvac\% of cells, median \RMCMedTight$\times$ the gap).
\emph{Anchor test on multi-class data.} The multi-class DP learners are DP-MLP and a multi-class DP-LR (one-vs-rest output perturbation with $\varepsilon/K_c$ per class, which is $\varepsilon$-DP by basic composition). With the multi-class DP learners (audited $\hat\varepsilon_{\mathrm{lb}}\le\RMCDPMLPeightEps$; noise-free twin \RMCSGDMLPEps) the multi-class picture matches the binary one (Table~\ref{S-tab:mcanchor}). The positive sample-efficiency links of the non-private learners vanish or reverse: SE--REP falls from \RMCAnonDPSEREP{} to \RMCAallSEREP, SE--MEM from \RMCAnonDPSEMEM{} to \RMCAallSEMEM{} and SE--STAB from \RMCAnonDPSESTAB{} to \RMCAallSESTAB. The DP learners are the least sample-efficient (SE ranks \RMCVDPLRoneSE, \RMCVDPLReightSE, \RMCVDPMLPoneSE{} and \RMCVDPMLPeightSE{} of \RMCNAlgosAll) while leaking least (MIA ranks \RMCVDPLRoneMIA--\RMCVDPMLPeightMIA). The anchor effect is thus not specific to binary tasks.

\begin{table}[!htbp]\centering\small
\caption{Multi-class anchor test: within-dataset rank correlations with and without the two DP-MLP learners.}\label{S-tab:mcanchor}
\begin{tabular}{lrr}\toprule
Pair & all learners (21) & ordinary learners (13)\\\midrule
CMI--MEM & +0.91 & +0.95\\
SE--CMI & -0.53 & +0.38\\
SE--COMP & +0.49 & +0.58\\
SE--MEM & -0.35 & +0.50\\
SE--REP & +0.24 & +0.80\\
SE--STAB & +0.04 & +0.40\\
STAB--REP & +0.70 & +0.41\\
\bottomrule\end{tabular}

\end{table}

\begin{table}[!htbp]\centering\small
\caption{Headline correlations on binary vs.\ multi-class datasets (same \RMCNLearners{} learners).}\label{S-tab:mc}
\begin{tabular}{lrr}\toprule
Pair & binary (22 datasets) & multi-class (4 datasets)\\\midrule
STAB--REP & +0.51 & +0.41\\
STAB--CMI & +0.53 & +0.55\\
CMI--MEM & +0.93 & +0.95\\
CMI--MIA & +0.60 & +0.48\\
SE--COMP & +0.25 & +0.58\\
SE--STAB & +0.13 & +0.40\\
SE--CMI & +0.27 & +0.38\\
SE--REP & +0.44 & +0.80\\
SE--MEM & +0.32 & +0.50\\
SEb--ACC & +0.78 & +0.74\\
LBLN--MEM & +0.35 & +0.47\\
COMP--CMI & +0.27 & +0.16\\
\bottomrule\end{tabular}

\end{table}

\FloatBarrier
\section{Sample size, noise scale, estimators and tuning}\label{S-sec:v89}
Let us now turn to the analyses that support the two-routes results of the main paper (Sect.~\ref{sec:res-routes} of the main paper). Recall that the first route to low data dependency is low capacity and the second is injected noise; the subsections below give the full tables behind each test of this picture.
\subsection{Replication at $n_0=1000$}\label{S-sec:n1000}
Tier-1 (STAB, REP, COMP) and tier-2 proxies were recomputed at $n_0=1000$ on \RNkDatasets{} datasets (spambase, magic, ring; 20 replace-one probes, $K=48$). Table~\ref{S-tab:n1000s} compares the key correlations with $n_0=200$ on the same datasets; \RNkSignAgree{} of \RNkNPairs{} keep their sign and the profile ordering is preserved (Kendall $\tau=\RNkTauProfile$).
\begin{table}[!htbp]\centering\small
\caption{Key correlations at $n_0=200$ and $n_0=1000$ on the same \RNkDatasets{} datasets.}\label{S-tab:n1000s}
\begin{tabular}{lrrrr}\toprule
 & \multicolumn{2}{c}{ordinary learners} & \multicolumn{2}{c}{all learners}\\\cmidrule(lr){2-3}\cmidrule(lr){4-5}
Pair & $n_0{=}200$ & $n_0{=}1000$ & $n_0{=}200$ & $n_0{=}1000$\\\midrule
SE--REP & +0.69 & +0.71 & +0.24 & +0.39\\
SE--MEM & +0.64 & +0.69 & -0.04 & +0.19\\
SE--CMI & +0.52 & +0.61 & -0.15 & +0.32\\
SE--STAB & +0.38 & +0.31 & -0.01 & +0.06\\
SE--COMP & +0.69 & +0.55 & +0.60 & +0.65\\
STAB--REP & +0.54 & +0.31 & +0.67 & +0.46\\
CMI--MEM & +0.93 & +0.96 & +0.94 & +0.89\\
CMI--MIA & +0.63 & +0.80 & +0.84 & +0.69\\
\bottomrule\end{tabular}

\end{table}

\subsection{Sample-size sweep of the pooled relation}\label{S-sec:nsweep}
Tier-2 proxies for all learners at $n_0\in\{500,1000,2000\}$ ($K=32$ selections, fresh randomness) on \RNswNDatasets{} datasets whose training pools hold at least $2n_0$ points; $n_0=200$ values are from the main study ($K=128$). SE is the learner's N@90 from its full learning curve and does not depend on $n_0$. Table~\ref{S-tab:nsweep} gives Spearman correlations of within-dataset ranks with 95\% dataset-bootstrap intervals.
\begin{table}[!htbp]\centering\scriptsize
\caption{Sample efficiency vs.\ dependency proxies as $n_0$ grows, for three learner sets.}\label{S-tab:nsweep}
\resizebox{\textwidth}{!}{\begin{tabular}{llrrrr}\toprule
Learner set & Pair & $n_0{=}200$ & $n_0{=}500$ & $n_0{=}1000$ & $n_0{=}2000$\\\midrule
ordinary & SE--MEM & +0.42 [+0.22, +0.61] & +0.47 [+0.26, +0.65] & +0.47 [+0.28, +0.66] & +0.46 [+0.26, +0.67]\\
ordinary & SE--CMI & +0.40 [+0.23, +0.57] & +0.47 [+0.27, +0.65] & +0.49 [+0.29, +0.66] & +0.45 [+0.26, +0.62]\\
ordinary & SE--MIA & +0.16 [-0.05, +0.36] & +0.21 [+0.02, +0.41] & +0.30 [+0.10, +0.49] & +0.33 [+0.13, +0.51]\\
+ DP & SE--MEM & +0.02 [-0.14, +0.17] & +0.07 [-0.10, +0.24] & +0.12 [-0.05, +0.26] & +0.17 [-0.02, +0.33]\\
+ DP & SE--CMI & +0.22 [+0.01, +0.41] & +0.33 [+0.15, +0.49] & +0.38 [+0.19, +0.54] & +0.38 [+0.20, +0.52]\\
+ DP & SE--MIA & -0.28 [-0.44, -0.11] & -0.23 [-0.40, -0.07] & -0.20 [-0.36, -0.05] & -0.18 [-0.34, -0.02]\\
all & SE--MEM & -0.01 [-0.17, +0.14] & +0.03 [-0.14, +0.20] & +0.08 [-0.08, +0.22] & +0.13 [-0.06, +0.30]\\
all & SE--CMI & +0.20 [-0.02, +0.39] & +0.31 [+0.13, +0.47] & +0.35 [+0.15, +0.51] & +0.35 [+0.16, +0.50]\\
all & SE--MIA & -0.29 [-0.45, -0.14] & -0.26 [-0.42, -0.10] & -0.22 [-0.37, -0.07] & -0.20 [-0.35, -0.04]\\
\bottomrule\end{tabular}
}
\end{table}
\begin{figure}[!htbp]\centering
\includegraphics[width=0.85\textwidth]{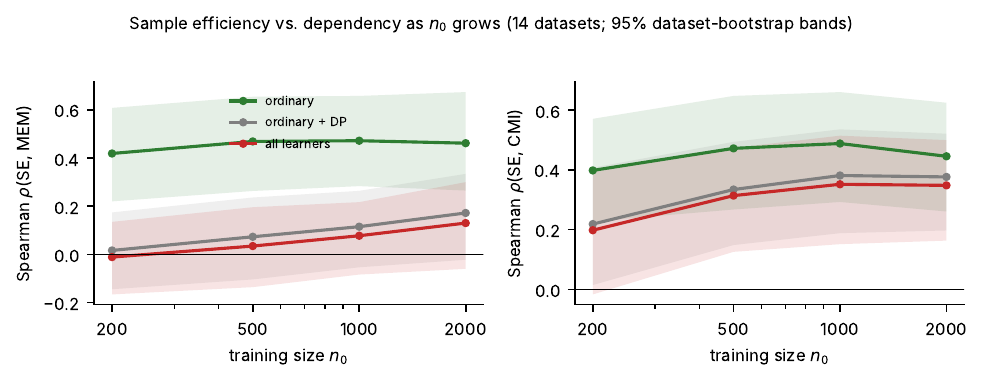}
\caption{Rank correlation between sample efficiency and memorisation (left) or f-CMI (right) as the training size grows ($K=32$ at every size; SE from the full learning curve), for ordinary learners, ordinary plus DP learners, and all learners (\RNswNDatasets{} datasets; 95\% dataset-bootstrap bands). Moved here from the main paper.}\label{S-fig:nsweep}
\end{figure}

The $n_0=200$ point uses the same $K=32$, so all four sizes share one estimator resolution (the main study's $n_0=200$ values use $K=128$). Table~\ref{S-tab:ratios} explains why the pooled relation stays masked: per dataset, the median DP learner's memorisation and LiRA advantage remain a small fraction of the median ordinary learner's at every size. The f-CMI ratio is inflated at $K=32$ by the plug-in floor.
\begin{table}[!htbp]\centering\small
\caption{Median (over datasets) of the ratio between the DP learners' and the ordinary learners' median proxy value, by training size.}\label{S-tab:ratios}
\begin{tabular}{lrrrr}\toprule
Proxy & $n_0{=}200$ & $n_0{=}500$ & $n_0{=}1000$ & $n_0{=}2000$\\\midrule
memorisation & 0.22 & 0.24 & 0.19 & 0.19\\
f-CMI & 0.35 & 0.61 & 0.59 & 0.45\\
MIA (LiRA advantage) & 0.04 & 0.06 & 0.05 & 0.05\\
\bottomrule\end{tabular}

\end{table}

\subsection{Noise-scale dial and noise-to-signal ratio}\label{S-sec:noisedial}
\begin{figure}[!htbp]\centering
\includegraphics[width=0.9\textwidth]{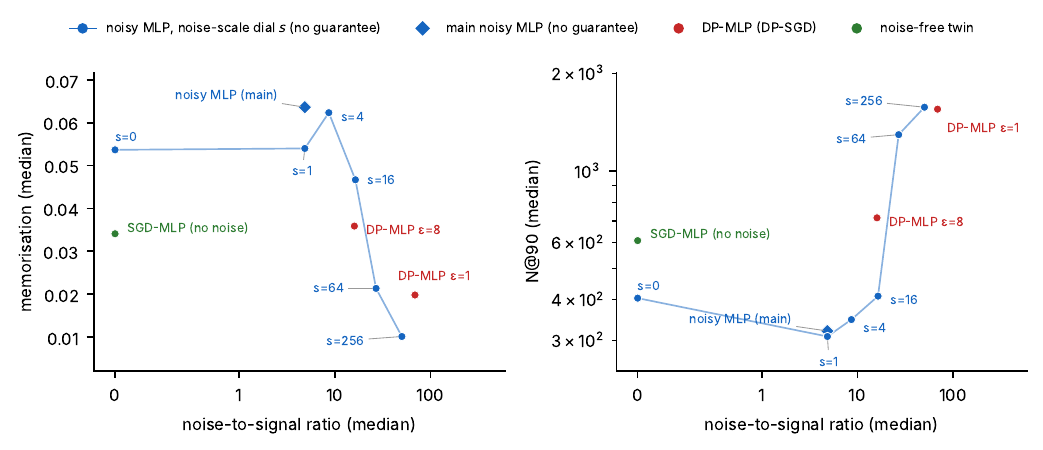}
\caption{Memorisation and N@90 against the noise-to-signal ratio for all SGD-trained MLPs (medians over datasets). Blue: noisy MLP without privacy guarantee (circles and line: noise-scale dial $s$; diamond: main noisy MLP); red: DP-MLP (DP-SGD, $\varepsilon\in\{1,8\}$); green: noise-free twin (SGD-MLP). Learners without noise are plotted at a ratio of 0.}\label{S-fig:noisedial}
\end{figure}

The noisy MLP adds unclipped Gaussian noise of standard deviation $s$ to every summed minibatch gradient (no privacy guarantee). We vary $s\in\{0,1,4,16,64,256\}$ on \RNDialNDatasets{} binary datasets (all except MNIST) and record, for every SGD-trained MLP (this dial, DP-MLP at $\varepsilon\in\{1,8\}$, the clipped noise-free twin and the main noisy MLP), the \emph{noise-to-signal ratio} $\mathbb E\|\xi_t\|/\mathbb E\|g_t\|$ between the injected noise and the summed (clipped) minibatch gradient, at $n_0=\RNzero$ (3 seeds). Figure~\ref{S-fig:noisedial} and Table~\ref{S-tab:noisedial} show the results.
\begin{table}[!htbp]\centering\small
\caption{Noise-scale dial for the non-private noisy MLP (medians over \RNDialNDatasets{} datasets).}\label{S-tab:noisedial}
\begin{tabular}{lrrrrrr}\toprule
Learner & noise/signal & accuracy & N@90 & MEM & f-CMI & MIA\\\midrule
noisy MLP, $s=0$ & 0.0 & 91.6 & 405 & 0.054 & 0.036 & 0.098\\
\textbf{noisy MLP, $s=1$}& 4.8 & \textbf{91.9} & \textbf{308} & 0.054 & 0.033 & 0.097\\
noisy MLP, $s=4$ & 8.6 & 87.6 & 347 & 0.062 & 0.028 & 0.057\\
noisy MLP, $s=16$ & 16.4 & 80.4 & 410 & 0.047 & 0.015 & 0.020\\
\textbf{noisy MLP, $s=64$}& 27.0 & 75.3 & 1295 & 0.021 & 0.011 & \textbf{0.002} \\
\textbf{noisy MLP, $s=256$}& 50.3 & 65.4 & 1574 & \textbf{0.010} & 0.009 & \textbf{0.002} \\
\midrule
SGD-MLP & 0.0 & 91.7 & 609 & 0.034 & 0.014 & 0.087\\
Noisy-MLP & 4.8 & 90.3 & 320 & 0.064 & 0.034 & 0.111\\
DP-MLP($\varepsilon{=}8$) & 16.0 & 90.9 & 717 & 0.036 & 0.010 & 0.062\\
\textbf{DP-MLP($\varepsilon{=}1$)}& 69.0 & 83.0 & 1552 & 0.020 & \textbf{0.005} & 0.004\\
\bottomrule\end{tabular}

\end{table}

\subsection{Tuning on eight datasets}\label{S-sec:tuning10}
The dependency of tuned learners (replace-one stability, replicability with shared and independent seeds, same-seed reruns) was extended from two to \RTuneNDatasets{} datasets, and tuning gains at $n\in\{128,1024\}$ from five to \RGainNDatasets{} datasets. Grid search uses 4 configurations and 3-fold CV inside every training run; random search uses 8 configurations or a CPU budget of 0.3 or 3 s per training run, validation included. Tier-2 proxies of seven tuned learners were computed on \RTTwoNDatasets{} datasets ($K=32$).
\begin{table}[!htbp]\centering\small
\caption{Accuracy gain of tuning over library defaults (points; medians over datasets and learners) and share of cases where tuning is worse.}\label{S-tab:gains8}
\begin{tabular}{lrrrr}\toprule
 & \multicolumn{2}{c}{$n=128$} & \multicolumn{2}{c}{$n=1024$}\\\cmidrule(lr){2-3}\cmidrule(lr){4-5}
Variant & median gain & worse than default & median gain & worse than default\\\midrule
\textbf{grid (4 configs)}& \textbf{-0.0} & 52\% & +0.2 & 37\%\\
\textbf{random search (0.3 s)}& \textbf{+0.0} & \textbf{48\%} & +0.1 & 41\%\\
\textbf{random search (3 s)}& \textbf{-0.0} & 50\% & \textbf{+0.3} & \textbf{30\%} \\
\bottomrule\end{tabular}

\end{table}

\subsection{Effect-size profiles}\label{S-sec:effect}
\begin{figure}[!htbp]\centering
\includegraphics[width=\textwidth]{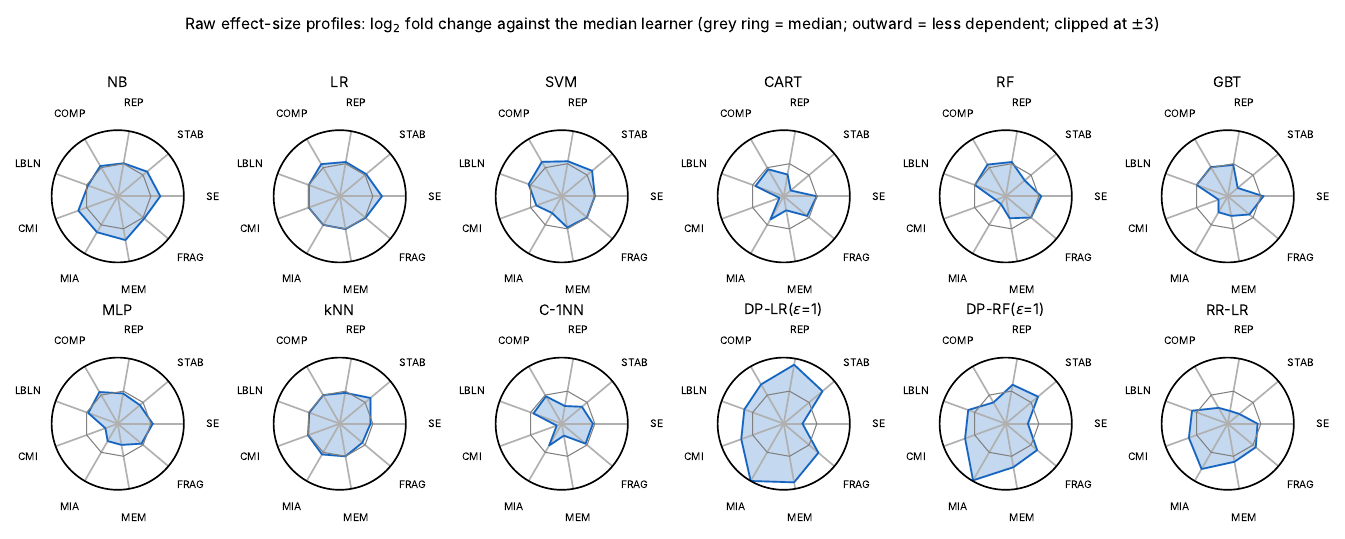}
\caption{Effect-size profiles (grey ring = median learner; outward = less dependent; clipped at a factor of 8 either way).}\label{S-fig:effect}
\end{figure}

For each proxy, a learner's effect size is the median over datasets of $\log_2(v/\tilde v)$, where $\tilde v$ is the value of the dataset's median learner and small resolution floors are added to both (e.g.\ 0.005 for f-CMI, MEM and LiRA advantage). Table~\ref{S-tab:effect} lists all learners; Figure~\ref{S-fig:effect} draws twelve of them. Effect sizes and mean ranks agree closely (per-axis Spearman \RRawRankRhoMin--\RRawRankRhoMed, median \RRawRankRhoMed).
\begin{table}[!htbp]\centering\scriptsize
\caption{Effect-size profiles: median $\log_2$ fold change against the dataset's median learner (+1 = twice as dependent).}\label{S-tab:effect}
\resizebox{\textwidth}{!}{\begin{tabular}{lrrrrrrrrrr}\toprule
Learner (effect size$^\dagger$) & SE & STAB & REP & COMP & LBLN & CMI & MIA & MEM & FRAG & mean\\\midrule
\textbf{DP-LR($\varepsilon{=}1$)}& +1.3 & \textbf{-1.6} & \textbf{-2.4} & \textbf{-1.1} & -0.8 & \textbf{-1.1} & \textbf{-3.8} & \textbf{-2.4} & \textbf{-1.1} & \textbf{-1.45} \\
DP-RF($\varepsilon{=}1$) & +1.0 & -0.8 & -0.6 & +0.8 & -0.6 & -0.9 & -2.9 & -1.0 & -0.7 & -0.65\\
\textbf{DP-LR($\varepsilon{=}8$)}& +0.1 & -0.1 & -0.2 & +0.8 & \textbf{-0.9} & -1.0 & -2.3 & -0.9 & +0.5 & -0.46\\
NB & -0.9 & -0.5 & -0.0 & -0.2 & +0.1 & -0.8 & -0.8 & -1.0 & -0.1 & -0.46\\
DP-RF($\varepsilon{=}8$) & +0.0 & -0.4 & -0.4 & +0.5 & -0.3 & -0.9 & -0.7 & -0.3 & -0.5 & -0.33\\
\textbf{LDA}& \textbf{-1.0} & -0.0 & -0.1 & -0.4 & +0.0 & -0.6 & -0.0 & -0.5 & +0.1 & -0.29\\
DP-MLP($\varepsilon{=}1$) & +1.2 & -0.3 & -0.4 & +1.3 & -0.2 & -0.9 & -3.3 & -1.0 & +1.0 & -0.28\\
LR & -0.8 & -0.1 & -0.2 & -0.4 & +0.0 & +0.0 & +0.0 & -0.0 & -0.1 & -0.17\\
SGD-MLP & -0.1 & -0.2 & -0.2 & -0.4 & -0.2 & +0.0 & +0.2 & -0.1 & +0.0 & -0.12\\
DP-MLP($\varepsilon{=}8$) & +0.1 & -0.1 & -0.2 & +0.3 & -0.2 & -0.3 & -0.5 & -0.1 & -0.0 & -0.11\\
kNN & +0.2 & -0.6 & +0.2 & +0.0 & +0.1 & -0.1 & -0.2 & -0.0 & +0.3 & -0.02\\
SVM & +0.0 & -0.6 & -0.2 & -0.6 & -0.2 & +0.5 & +1.2 & +0.1 & +0.0 & +0.03\\
RR-LR & +0.3 & +1.6 & +1.8 & +1.3 & -0.4 & -0.8 & -1.7 & -0.5 & -0.3 & +0.15\\
Noisy-MLP & -0.2 & +0.2 & +0.2 & +0.0 & +0.1 & +1.0 & +0.5 & +0.6 & -0.2 & +0.25\\
AdaBoost & -0.9 & +2.0 & +0.1 & +0.0 & +0.0 & +1.4 & +0.9 & +0.9 & -0.1 & +0.49\\
MLP & -0.2 & +0.4 & +0.2 & -0.3 & +0.2 & +1.8 & +1.2 & +1.0 & +0.2 & +0.49\\
RF & -0.2 & +0.8 & -0.2 & -0.3 & +0.0 & +2.0 & +2.2 & +1.0 & +0.0 & +0.58\\
ET & -0.3 & +1.0 & -0.3 & -0.3 & +0.1 & +2.0 & +2.6 & +1.0 & -0.0 & +0.64\\
GBT & -0.2 & +1.8 & +0.1 & -0.1 & +0.0 & +2.1 & +1.3 & +1.2 & +0.4 & +0.75\\
C-1NN & +0.2 & +0.6 & +1.4 & +0.1 & +0.3 & +2.5 & +0.7 & +1.9 & +0.2 & +0.87\\
CART & +0.0 & +2.2 & +1.0 & +0.2 & +0.3 & +2.6 & +0.6 & +1.7 & +0.2 & +0.97\\
\bottomrule\end{tabular}
}
\end{table}

\subsection{Robustness to the data split}\label{S-sec:seeds}
Every dataset in the main study has one fixed test set and training pool, drawn with one master seed; all repetitions (learning curves, replicability samples, supersample selections) sample within that pool. In this section we check that the conclusions do not depend on this particular split. We reran the main tier-1 measures (learning curves, stability, replicability, compression) and the tier-2 supersample measures ($K=128$ in classification, $K=64$ in regression) for all default learners under two further master seeds, which draw new test sets and training pools, on \RSeedNDatasets{} classification tasks (spambase, phoneme, magic, twonorm, churn, adult, kr-vs-kp, long-tail) and \RSeedRgNDatasets{} regression tasks (cpu\_act, pol, house\_8L, puma8NH, cpu\_small, houses, fried, long-tail). The unlearning cost and the procedural scenarios were not repeated. In plain terms, we asked: had we drawn different test sets at the start, would any conclusion change?

The answer is no. Learner profiles (mean within-dataset ranks) agree across the three splits: Kendall $\tau=\RSeedTauOverall$ overall for classification and \RSeedRgTauOverall{} for regression, with median per-axis $\tau$ of \RSeedTauAxisMed{} and \RSeedRgTauAxisMed. The least stable axis is drop-robustness ($\tau=\RSeedTauAxisMin$ and \RSeedRgTauAxisMin), in line with its weak relation to every other proxy in the main paper. Table~\ref{S-tab:seeds} gives the headline correlations on each split. \RSeedSignAgree{} of \RSeedNCorr{} classification and \RSeedRgSignAgree{} of \RSeedRgNCorr{} regression correlations keep their sign on all three splits; the exception is the ordinary-plus-DP SE--MEM correlation in classification, which rounds to zero on the original split and is slightly negative on the two new ones. The gap between the ordinary-learner and the pooled SE--MEM correlation---the signature of the two routes---is at least \RSeedRouteGapMin{} (classification) and \RSeedRgRouteGapMin{} (regression) on every split.
\begin{table}[!htbp]\centering\small
\caption{Headline rank correlations on the original split (0) and on two further train/test splits (1, 2), for \RSeedNDatasets{} classification and \RSeedRgNDatasets{} regression datasets.}\label{S-tab:seeds}
\begin{tabular}{lllrrr}\toprule
Task & learners & pair & split 0 & split 1 & split 2\\\midrule
classification & ordinary & SE--MEM & +0.56 & +0.50 & +0.43\\
 & ordinary & SE--REP & +0.61 & +0.47 & +0.44\\
 & ordinary & SE--CMI & +0.46 & +0.42 & +0.36\\
 & ordinary & STAB--REP & +0.58 & +0.59 & +0.60\\
 & ordinary & CMI--MEM & +0.92 & +0.94 & +0.93\\
 & ordinary & CMI--MIA & +0.70 & +0.68 & +0.70\\
 & + DP & SE--MEM & -0.00 & -0.05 & -0.10\\
 & + DP & SE--REP & +0.21 & +0.09 & +0.11\\
 & + DP & SE--CMI & -0.07 & -0.13 & -0.15\\
 & + DP & STAB--REP & +0.67 & +0.69 & +0.69\\
 & + DP & CMI--MEM & +0.92 & +0.93 & +0.94\\
 & + DP & CMI--MIA & +0.84 & +0.83 & +0.83\\
 & all & SE--MEM & -0.03 & -0.07 & -0.12\\
 & all & SE--REP & +0.23 & +0.12 & +0.15\\
 & all & SE--CMI & -0.11 & -0.16 & -0.19\\
 & all & STAB--REP & +0.69 & +0.70 & +0.69\\
 & all & CMI--MEM & +0.92 & +0.92 & +0.94\\
 & all & CMI--MIA & +0.84 & +0.83 & +0.84\\
\midrule
regression & ordinary & SE--MEM & +0.43 & +0.41 & +0.39\\
 & ordinary & SE--REP & +0.31 & +0.37 & +0.35\\
 & ordinary & SE--CMI & +0.39 & +0.26 & +0.31\\
 & ordinary & STAB--REP & +0.45 & +0.44 & +0.45\\
 & ordinary & CMI--MEM & +0.56 & +0.65 & +0.67\\
 & ordinary & CMI--MIA & +0.94 & +0.94 & +0.92\\
 & + DP & SE--MEM & -0.22 & -0.19 & -0.22\\
 & + DP & SE--REP & -0.12 & -0.11 & -0.13\\
 & + DP & SE--CMI & -0.27 & -0.29 & -0.29\\
 & + DP & STAB--REP & +0.69 & +0.70 & +0.71\\
 & + DP & CMI--MEM & +0.67 & +0.69 & +0.69\\
 & + DP & CMI--MIA & +0.90 & +0.88 & +0.87\\
 & all & SE--MEM & -0.27 & -0.21 & -0.23\\
 & all & SE--REP & +0.02 & +0.03 & +0.02\\
 & all & SE--CMI & -0.35 & -0.34 & -0.35\\
 & all & STAB--REP & +0.73 & +0.73 & +0.73\\
 & all & CMI--MEM & +0.68 & +0.67 & +0.67\\
 & all & CMI--MIA & +0.91 & +0.88 & +0.87\\
\bottomrule\end{tabular}

\end{table}

\subsection{Estimator validation}\label{S-sec:mival}
Several conclusions of the main paper rest on estimates of mutual information from a finite number $K$ of selections, so let us check how accurate the estimators are when the true value is known. We simulate supersamples in which members are predicted correctly with probability $a_{\text{in}}$ and non-members with probability $a_{\text{out}}$; the true per-pair mutual information then has a closed form (Table~\ref{S-tab:mival}). With two classes both estimators are accurate, apart from a positive floor that shrinks with $K$ (about \RMIFloorKthirtytwo{} nats at $K=32$ and \RMIBiasNullBin{} at $K\ge64$). With five classes our permutation-corrected f-CMI under-estimates large values, whereas the loss-based estimator remains accurate.
\begin{table}[!htbp]\centering\small
\caption{CMI estimators on simulated supersamples with known per-pair mutual information (5 repetitions; the main study uses $K=128$ at $n_0=200$, the sample-size sweep $K=32$). Errors are uniform over the wrong classes, so f-CMI and loss-based CMI (e-CMI) have the same true value. In each row, the estimate closer to the truth is in bold (both when tied). \ours{} marks the estimator proposed in this paper.}\label{S-tab:mival}
\begin{tabular}{rrrrrrr}\toprule
classes & $a_{\text{in}}$ & $a_{\text{out}}$ & $K$ & true MI & f-CMI est.$^\dagger$ (s.d.) & e-CMI est. (s.d.)\\\midrule
2 & 0.8 & 0.8 & 32 & 0.000 & \textbf{0.030 (0.002)} & \textbf{0.030 (0.002)} \\
2 & 0.8 & 0.8 & 64 & 0.000 & \textbf{0.012 (0.001)} & \textbf{0.012 (0.001)} \\
2 & 0.8 & 0.8 & 128 & 0.000 & \textbf{0.005 (0.000)} & \textbf{0.005 (0.000)} \\
2 & 0.9 & 0.8 & 32 & 0.020 & \textbf{0.049 (0.003)} & \textbf{0.049 (0.003)} \\
2 & 0.9 & 0.8 & 64 & 0.020 & \textbf{0.030 (0.002)} & \textbf{0.030 (0.002)} \\
2 & 0.9 & 0.8 & 128 & 0.020 & \textbf{0.022 (0.001)} & \textbf{0.022 (0.001)} \\
2 & 1.0 & 0.8 & 32 & 0.139 & \textbf{0.137 (0.001)} & \textbf{0.137 (0.001)} \\
2 & 1.0 & 0.8 & 64 & 0.139 & \textbf{0.138 (0.001)} & \textbf{0.138 (0.001)} \\
2 & 1.0 & 0.8 & 128 & 0.139 & \textbf{0.138 (0.002)} & \textbf{0.138 (0.002)} \\
2 & 1.0 & 0.6 & 32 & 0.277 & \textbf{0.277 (0.004)} & \textbf{0.277 (0.004)} \\
2 & 1.0 & 0.6 & 64 & 0.277 & \textbf{0.278 (0.003)} & \textbf{0.278 (0.003)} \\
2 & 1.0 & 0.6 & 128 & 0.277 & \textbf{0.277 (0.001)} & \textbf{0.277 (0.001)} \\
5 & 0.8 & 0.8 & 32 & 0.000 & \textbf{0.001 (0.002)} & 0.030 (0.002)\\
5 & 0.8 & 0.8 & 64 & 0.000 & \textbf{0.002 (0.002)} & 0.012 (0.001)\\
5 & 0.8 & 0.8 & 128 & 0.000 & \textbf{0.001 (0.001)} & 0.005 (0.000)\\
5 & 0.9 & 0.8 & 32 & 0.020 & \textbf{0.009 (0.003)} & 0.049 (0.003)\\
5 & 0.9 & 0.8 & 64 & 0.020 & \textbf{0.016 (0.002)} & 0.030 (0.002)\\
5 & 0.9 & 0.8 & 128 & 0.020 & 0.018 (0.001) & \textbf{0.022 (0.001)} \\
5 & 1.0 & 0.8 & 32 & 0.139 & 0.041 (0.001) & \textbf{0.137 (0.001)} \\
5 & 1.0 & 0.8 & 64 & 0.139 & 0.070 (0.001) & \textbf{0.138 (0.001)} \\
5 & 1.0 & 0.8 & 128 & 0.139 & 0.099 (0.002) & \textbf{0.138 (0.002)} \\
5 & 1.0 & 0.6 & 32 & 0.277 & 0.139 (0.003) & \textbf{0.277 (0.004)} \\
5 & 1.0 & 0.6 & 64 & 0.277 & 0.201 (0.003) & \textbf{0.278 (0.003)} \\
5 & 1.0 & 0.6 & 128 & 0.277 & 0.241 (0.001) & \textbf{0.277 (0.001)} \\
\bottomrule\end{tabular}

\end{table}

\subsection{Loss-based CMI for multi-class tasks}\label{S-sec:ecmi}
The multi-class f-CMI estimator works on $K_c^2$ joint prediction outcomes per pair and under-estimates large values (Sect.~\ref{S-sec:mival}). The loss-based (evaluated) CMI of \citet{hellstrom2022ecmi}, $I(U_i;(\ell(z_{i,0}),\ell(z_{i,1})))$ with 0-1 losses, has only four joint outcomes, lower-bounds f-CMI by data processing and still bounds the 0-1 generalisation gap. On binary tasks the two coincide. On the \RMCecmiNDatasets{} multi-class tasks the two estimates rank learners alike (median within-dataset $\rho=\RMCecmiRho$); the e-CMI bound is non-vacuous in \RMCecmiNonvac\% of cells.

\section{Regression}\label{S-sec:regsupp}
In this section we give the methods and all results of the regression study, which the main paper summarises in Sect.~\ref{sec:regression} of the main paper. Recall that the regression study repeats every part of the classification study, with continuous analogues of the proxies.

\subsection{Methods}
\paragraph{Data.} Twelve PMLB regression tasks (197\_cpu\_act, 201\_pol, 215\_2dplanes, 218\_house\_8L, 225\_puma8NH, 227\_cpu\_small, 294\_satellite\_image, 344\_mv, 503\_wind, 537\_houses, 564\_fried, 529\_pollen) and a synthetic long-tailed task with 300 Zipf-distributed sub-populations, each with its own random target level. Each dataset has a fixed random test set (1000 points or 30\%) and a training pool capped at 6000 points. Targets are standardised with the pool mean and standard deviation (public statistics), so $\sigma_y=1$ and all proxies are in units of $\sigma_y$ or $\sigma_y^2$. Squared errors are capped at $4\sigma_y^2$ everywhere, including in $R^2$.
\paragraph{Learners.} Ordinary: OLS, ridge ($\alpha=1$), Bayesian ridge, $k$NN ($k=5$), RBF SVR, CART, RF and ET (100 trees), GBT, AdaBoost.R2 (50 depth-3 trees), MLP (64--64, as in classification) and a one-hidden-layer SGD-trained MLP. DP: ridge by sufficient-statistics perturbation (rows clipped to unit norm after public standardisation, targets clipped to $[-3\sigma_y,3\sigma_y]$; Gaussian noise on $X^\top X$ and $X^\top y$ with replace-one $L_2$ sensitivity $\sqrt8$, $\delta=10^{-5}$, plus a ridge term that keeps the noisy system well posed), DP-SGD MLP (squared loss, per-example clipping, RDP accountant) and a DP random regression forest (data-independent random trees on public quantile maps; Laplace-noised leaf counts and sums, shrunk towards the public mean), each at $\varepsilon\in\{1,8\}$. Noise: ridge on Laplace-privatised targets (label-DP, $\varepsilon=1$) and the noisy MLP (unclipped gradient noise, $s=1$). For the Gaussian mechanism with $\varepsilon>1$ the classical calibration is used as a heuristic; the resulting guarantee should be read as approximate.
\paragraph{Proxies.} Table~\ref{S-tab:regproxies} lists the regression analogue of every proxy. Tier-2 uses $K=64$ selections at $n_0=200$ with fresh randomness per selection; the CMI proxy is the loss-based CMI of the squared error thresholded at its median in each experiment, whose bound applies to the thresholded loss; LiRA uses $\exp(-\text{squared error})$ as its confidence score. The unlearning cost deletes the 10 most memorised and 10 random examples of the first selection and records the mean absolute change of test predictions; an example counts as forgotten when its own prediction moves by more than $0.1\sigma_y$.
\begin{table}[!htbp]\centering\small
\caption{Regression analogues of the proxies (lower = less data-dependent; $\sigma_y=1$ after public standardisation). \ours{} marks proxies proposed in this paper.}\label{S-tab:regproxies}
\resizebox{\textwidth}{!}{\begin{tabular}{@{}lll@{}}\toprule
Key & Classification & Regression\\\midrule
SE & N@90 on the accuracy curve & N@90 on the $R^2$ curve (gain over the mean predictor)\\
STAB & replace-one flip rate & replace-one mean $|f_S(x)-f_{S'}(x)|$\\
REP & disagreement across independent samples & RMS difference of predictions across independent samples (shared seed)\\
COMP & $k^*/n$ reproducing 95\% of training predictions & $k^*/n$ reproducing 95\% of training predictions within $0.1\sigma_y$\ours\\
LBLN & effective sample loss, 20\% flipped labels & effective sample loss, 20\% targets replaced by permuted targets\ours\\
CMI & f-CMI of predictions & loss-based CMI of the thresholded squared error\\
MIA & LiRA on true-label confidence & LiRA on $\exp(-\text{squared error})$\\
MEM & $\Pr[\text{correct}\mid\text{out}]$ vs.\ $\Pr[\text{correct}\mid\text{in}]$ & $\mathbb E[\text{squared error}\mid\text{out}]-\mathbb E[\text{squared error}\mid\text{in}]$\\
FRAG & accuracy lost dropping influential examples & $R^2$ lost dropping influential examples\ours\\
UNL & test predictions changed by exact deletion & mean $|f_S-f_{S\setminus\{j\}}|$ on test points after exact deletion\ours\\\bottomrule
\end{tabular}}
\end{table}

\paragraph{Scenarios.} Dials on eight datasets (CART depth, DP-SSP $\varepsilon\in[0.25,64]$ and no noise, noisy-MLP noise scale $s\in\{0,\dots,256\}$) and neural dials on six (width $H\in\{2,\dots,512\}$ with and without weight decay, with the learning rate scaled by $\min(1,128/H)$; dropout $p\in\{0,\dots,0.75\}$); sample-size sweep at $n_0\in\{200,500,1000,2000\}$ with $K=32$ on eight datasets; tuning (4-configuration grid and 8-configuration random search, 3-fold CV inside every training run) for eight learners on six datasets, with tier-2 proxies of tuned learners on four; drift on four real time-ordered streams (UCI hourly bike sharing, target $\log(1+\text{rentals})$; Beijing PM2.5, target $\log(1+\text{PM2.5})$, 41{,}757 hours with a measurement; NSW electricity demand, the regression column of Elec2; King County house sales ordered by sale date, target log price; year, running-index, date, identifier, zipcode and coordinate columns removed, while periodic fields such as month and hour are kept), four PC1-ordered covariate-shift streams and two Friedman streams with abrupt or gradual concept drift (feature roles swap), with frozen, retrained (256/1024/4096-point windows) and River streaming regressors (Hoeffding tree, adaptive Hoeffding tree, adaptive random forest); four data conditions (20\% target corruption, irrelevant features, 20\% MCAR missingness, selection bias along the first principal direction); matched compute from recorded fit times; two further independent supersamples on four datasets; and a tier-1 replication at $n_0=1000$ on three datasets.

\subsection{Results}
\begin{figure}[!htbp]\centering
\includegraphics[width=\textwidth]{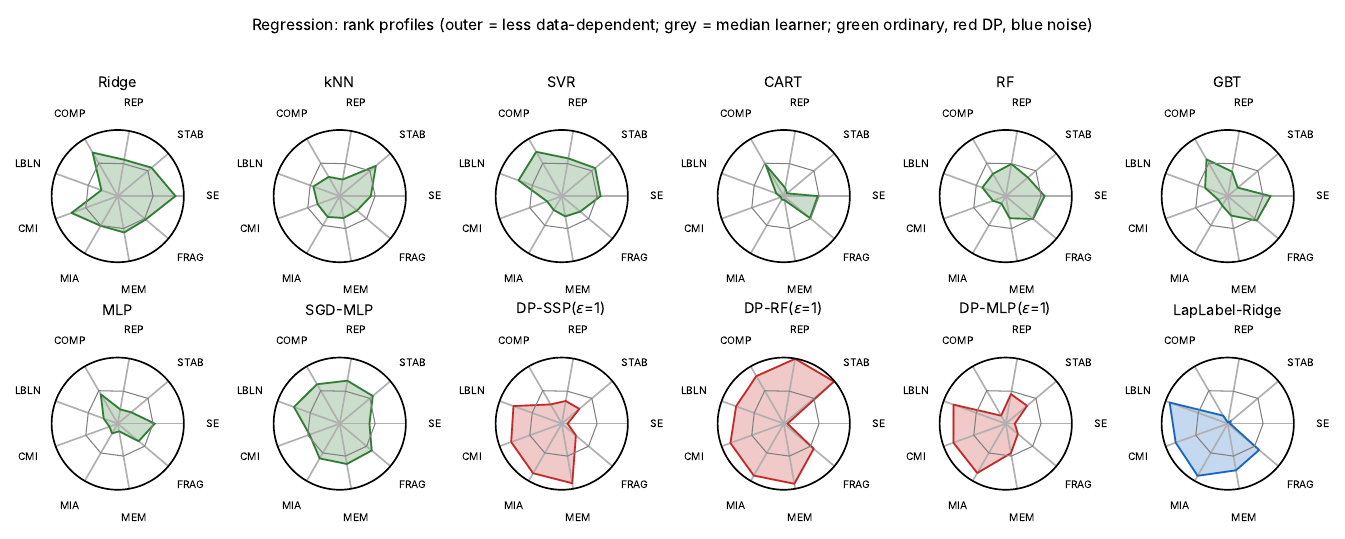}
\caption{Regression rank profiles (outer = less data-dependent).}\label{S-fig:regradar}
\end{figure}
\begin{table}[!htbp]\centering\scriptsize
\caption{Regression headline profile: medians over \RRgNDatasets{} datasets in raw units, with mean within-dataset rank (1 = least dependent of \RRgNAlgos) in brackets; learners ordered by overall mean rank. Best value per column in bold (highest $R^2$; lowest otherwise), together with the corresponding learner.}\label{S-tab:reg-headline}
\resizebox{\textwidth}{!}{\begin{tabular}{lrrrrrrrr}\toprule
Learner & $R^2$ (\%) & N@90 & $|\Delta f|$ ($10^{-2}\sigma_y$) & RMS diff.\ ($10^{-2}\sigma_y$) & e-CMI (mnat) & MEM ($10^{-2}\sigma_y^2$) & MIA (\%) & UNL ($10^{-2}\sigma_y$)\\\midrule
\textbf{DP-RF($\varepsilon{=}1$)}& 29.5 & 1778 (19) & \textbf{0.3 (1)} & \textbf{6.6 (1)} & \textbf{8 (4)} & \textbf{1.4 (2)} & \textbf{-0.0 (3)} & \textbf{0.22 (1)} \\
DP-RF($\varepsilon{=}8$) & 46.0 & 829 (15) & 0.5 (3) & 13.8 (3) & 10 (7) & 4.6 (8) & 0.5 (5) & 0.48 (2)\\
\textbf{BayesRidge}& 71.0 & \textbf{32 (2)} & 0.9 (6) & 19.9 (8) & 9 (5) & 4.4 (7) & 4.9 (9) & 1.69 (7)\\
DP-SSP($\varepsilon{=}8$) & 70.6 & 375 (12) & 0.9 (7) & 18.6 (7) & 10 (6) & 2.8 (5) & 0.3 (4) & 1.10 (6)\\
SGD-MLP & 78.8 & 370 (11) & 0.9 (8) & 17.5 (7) & 17 (11) & 4.5 (8) & 4.2 (8) & 6.49 (12)\\
Ridge & 70.8 & 51 (3) & 1.0 (7) & 26.8 (9) & 10 (6) & 4.4 (9) & 4.9 (10) & 1.86 (8)\\
OLS & 70.8 & 74 (5) & 1.0 (9) & 26.9 (11) & 9 (6) & 5.3 (10) & 5.0 (10) & 1.88 (9)\\
DP-MLP($\varepsilon{=}8$) & 78.7 & 364 (11) & 0.9 (8) & 19.1 (7) & 16 (10) & 4.6 (8) & 3.3 (8) & 13.79 (17)\\
DP-SSP($\varepsilon{=}1$) & 55.8 & 1556 (18) & 2.8 (13) & 40.2 (13) & 9 (5) & 1.8 (3) & 0.4 (4) & 1.63 (8)\\
SVR & 85.7 & 204 (9) & 1.1 (7) & 25.1 (9) & 115 (16) & 10.5 (14) & 24.3 (15) & 1.27 (5)\\
DP-MLP($\varepsilon{=}1$) & 68.7 & 1379 (17) & 1.4 (12) & 28.8 (11) & 9 (4) & 7.1 (11) & 0.3 (4) & 88.83 (19)\\
Noisy-MLP & 84.6 & 216 (9) & 1.1 (9) & 25.3 (10) & 19 (12) & 9.2 (14) & 7.5 (12) & 10.82 (16)\\
\textbf{LapLabel-Ridge}& 29.2 & 1880 (19) & 13.2 (19) & 316.5 (20) & 9 (4) & 2.4 (6) & \textbf{0.0 (3)} & 154.85 (20)\\
kNN & 80.1 & 493 (11) & 0.9 (6) & 42.5 (15) & 29 (13) & 12.5 (14) & 10.8 (13) & 0.80 (3)\\
RF & 87.2 & 181 (9) & 2.5 (12) & 27.3 (11) & 228 (16) & 18.8 (14) & 38.7 (18) & 5.11 (11)\\
\textbf{ET}& \textbf{88.7} & 103 (6) & 4.9 (15) & 27.1 (8) & 693 (20) & 22.1 (14) & 49.9 (20) & 3.98 (9)\\
GBT & 86.1 & 185 (8) & 6.4 (16) & 36.1 (13) & 244 (17) & 23.6 (14) & 36.2 (17) & 6.77 (13)\\
AdaBoost & 77.6 & 61 (4) & 9.4 (18) & 30.7 (11) & 24 (13) & 15.6 (11) & 13.9 (13) & 9.17 (16)\\
MLP & 87.1 & 202 (9) & 3.7 (15) & 40.0 (16) & 292 (17) & 23.3 (18) & 33.9 (17) & 4.95 (12)\\
CART & 70.1 & 429 (10) & 12.7 (19) & 82.8 (18) & 693 (19) & 39.2 (19) & 49.9 (19) & 10.86 (15)\\
\bottomrule\end{tabular}
}
\end{table}
\begin{figure}[!htbp]\centering
\includegraphics[width=0.5\textwidth]{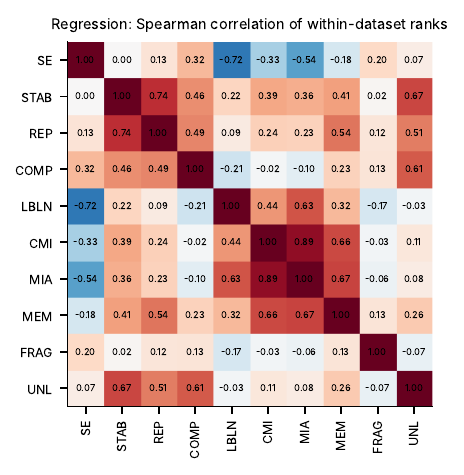}
\caption{Regression: Spearman correlation of within-dataset ranks between proxies.}\label{S-fig:regcorr}
\end{figure}
\begin{table}[!htbp]\centering\scriptsize
\caption{Regression dials (medians over datasets). Best value per column within each dial in bold.}\label{S-tab:regdials}
\resizebox{\textwidth}{!}{\begin{tabular}{llrrrrrr}\toprule
Dial & setting & $R^2$ (\%) & N@90 & MEM ($10^{-2}\sigma_y^2$) & e-CMI & MIA (\%) & UNL ($10^{-2}\sigma_y$)\\\midrule
CART depth & 1 & 41.2 & 60 & \textbf{3.2} & \textbf{0.017} & \textbf{1.6} & \textbf{0.69} \\
CART depth & 2 & 57.2 & \textbf{55} & 6.6 & 0.022 & 2.3 & 1.63\\
CART depth & 3 & 67.7 & 64 & 13.8 & 0.036 & 5.0 & 2.68\\
CART depth & 4 & 75.1 & 257 & 16.7 & 0.055 & 7.4 & 2.90\\
CART depth & 6 & 81.5 & 345 & 22.4 & 0.162 & 20.5 & 4.38\\
CART depth & 8 & \textbf{83.2} & 442 & 25.3 & 0.358 & 33.9 & 6.28\\
CART depth & 12 & 79.5 & 326 & 27.2 & 0.593 & 45.8 & 8.74\\
CART depth & $\infty$ & 79.3 & 294 & 27.4 & 0.690 & 49.7 & 9.21\\
\midrule
DP-SSP $\varepsilon$ & 0.25 & -2.1 & 2044 & \textbf{-2.1} & \textbf{0.009} & \textbf{-0.1} & \textbf{0.51} \\
DP-SSP $\varepsilon$ & 0.5 & 39.4 & 1925 & -1.3 & 0.022 & 0.4 & 2.18\\
DP-SSP $\varepsilon$ & 1 & 56.4 & 1528 & 2.0 & 0.024 & 0.1 & 1.43\\
DP-SSP $\varepsilon$ & 2 & 66.8 & 966 & 4.1 & 0.025 & 0.2 & 4.85\\
DP-SSP $\varepsilon$ & 4 & 68.8 & 545 & 3.2 & 0.024 & 0.0 & 0.94\\
DP-SSP $\varepsilon$ & 8 & 69.6 & 354 & 2.9 & 0.024 & 0.6 & 1.14\\
DP-SSP $\varepsilon$ & 16 & 69.9 & 213 & 2.4 & 0.023 & 0.8 & 1.16\\
DP-SSP $\varepsilon$ & 64 & \textbf{70.1} & 66 & 2.6 & 0.016 & 3.1 & 1.21\\
DP-SSP $\varepsilon$ & $\infty$ & \textbf{70.1} & \textbf{36} & 2.6 & 0.014 & 4.1 & 1.34\\
\midrule
noisy MLP $s$ & 0 & 88.9 & 338 & 9.6 & 0.036 & 6.5 & \textbf{8.96} \\
noisy MLP $s$ & 1 & \textbf{89.9} & 416 & 9.4 & 0.033 & 6.2 & 10.63\\
noisy MLP $s$ & 4 & 80.1 & 370 & 9.3 & 0.032 & 3.8 & 25.41\\
noisy MLP $s$ & 16 & 28.9 & \textbf{31} & 14.4 & 0.025 & 0.7 & 80.93\\
noisy MLP $s$ & 64 & -145.5 & 2048 & 10.0 & 0.022 & \textbf{-0.0} & 317.46\\
noisy MLP $s$ & 256 & -260.0 & 2048 & \textbf{2.2} & \textbf{0.000} & 0.6 & 852.69\\
\midrule
MLP width & 2 & 83.7 & \textbf{129} & \textbf{4.2} & \textbf{0.028} & \textbf{2.0} & \textbf{6.27} \\
MLP width & 8 & \textbf{93.9} & 174 & 7.2 & 0.032 & 5.6 & 6.71\\
MLP width & 32 & 93.5 & 257 & 12.1 & 0.053 & 10.3 & 6.73\\
MLP width & 128 & 93.2 & 382 & 17.5 & 0.080 & 14.2 & 13.89\\
MLP width & 512 & 89.5 & 320 & 17.2 & 0.063 & 13.1 & 13.10\\
\midrule
MLP width + w.d. & 2 & 84.3 & \textbf{124} & \textbf{3.6} & \textbf{0.026} & \textbf{2.8} & 6.41\\
MLP width + w.d. & 8 & 91.1 & 159 & 5.5 & 0.029 & 5.5 & \textbf{6.02} \\
MLP width + w.d. & 32 & 92.6 & 210 & 8.7 & 0.036 & 8.5 & 6.53\\
MLP width + w.d. & 128 & \textbf{93.1} & 256 & 12.2 & 0.054 & 11.0 & 14.49\\
MLP width + w.d. & 512 & 89.3 & 391 & 15.5 & 0.057 & 12.0 & 12.97\\
\midrule
MLP dropout & 0 & \textbf{93.2} & 382 & 17.5 & 0.080 & 14.2 & 13.89\\
MLP dropout & 0.1 & 90.0 & 311 & 12.1 & 0.045 & 8.7 & \textbf{13.55} \\
MLP dropout & 0.25 & 85.3 & 300 & 8.4 & 0.034 & 5.9 & 17.27\\
MLP dropout & 0.5 & 79.1 & \textbf{184} & 5.5 & 0.029 & 2.3 & 20.15\\
MLP dropout & 0.75 & 75.2 & 195 & \textbf{3.9} & \textbf{0.026} & \textbf{0.6} & 25.03\\
\bottomrule\end{tabular}
}
\end{table}
\begin{table}[!htbp]\centering\scriptsize
\caption{Regression sample-size sweep: sample efficiency against dependency proxies as $n_0$ grows ($K=32$ at every size; 95\% dataset-bootstrap intervals).}\label{S-tab:regnsweep}
\resizebox{\textwidth}{!}{\begin{tabular}{llrrrr}\toprule
Learner set & Pair & $n_0{=}200$ & $n_0{=}500$ & $n_0{=}1000$ & $n_0{=}2000$\\\midrule
ordinary & SE--MEM & +0.44 [+0.28, +0.62] & +0.49 [+0.33, +0.66] & +0.52 [+0.39, +0.66] & +0.52 [+0.37, +0.68]\\
ordinary & SE--CMI & +0.32 [+0.12, +0.51] & +0.35 [+0.15, +0.55] & +0.39 [+0.21, +0.56] & +0.39 [+0.21, +0.57]\\
ordinary & SE--MIA & +0.23 [-0.01, +0.46] & +0.28 [+0.07, +0.49] & +0.30 [+0.08, +0.51] & +0.31 [+0.13, +0.51]\\
+ DP & SE--MEM & -0.19 [-0.28, -0.08] & -0.08 [-0.24, +0.12] & -0.07 [-0.21, +0.09] & -0.02 [-0.15, +0.12]\\
+ DP & SE--CMI & -0.13 [-0.33, +0.09] & +0.09 [-0.09, +0.25] & +0.20 [+0.06, +0.34] & +0.19 [+0.06, +0.32]\\
+ DP & SE--MIA & -0.50 [-0.63, -0.37] & -0.46 [-0.59, -0.32] & -0.43 [-0.58, -0.26] & -0.37 [-0.56, -0.13]\\
all & SE--MEM & -0.21 [-0.29, -0.10] & -0.11 [-0.25, +0.07] & -0.15 [-0.27, -0.03] & -0.11 [-0.21, -0.01]\\
all & SE--CMI & -0.18 [-0.38, +0.02] & +0.05 [-0.11, +0.22] & +0.17 [+0.04, +0.31] & +0.16 [+0.04, +0.30]\\
all & SE--MIA & -0.55 [-0.67, -0.44] & -0.52 [-0.64, -0.40] & -0.49 [-0.62, -0.34] & -0.43 [-0.62, -0.22]\\
\bottomrule\end{tabular}
}
\end{table}
\begin{table}[!htbp]\centering\scriptsize
\caption{Regression unlearning cost (medians over datasets). Best value per column in bold, together with the corresponding learner. \ours{} marks the proxy proposed in the paper.}\label{S-tab:regunl}
\begin{tabular}{lrrrr}\toprule
Learner & UNL$^\dagger$, memorised ($10^{-2}\sigma_y$) & UNL, random ($10^{-2}\sigma_y$) & forgotten (\%) & mean rank\\\midrule
\textbf{DP-RF($\varepsilon{=}1$)}& \textbf{0.22} & \textbf{0.16} & 0 & \textbf{1.0} \\
DP-RF($\varepsilon{=}8$) & 0.48 & 0.34 & 0 & 2.2\\
kNN & 0.80 & 0.55 & 70 & 3.3\\
SVR & 1.27 & 0.62 & 100 & 5.5\\
DP-SSP($\varepsilon{=}8$) & 1.10 & 0.69 & 0 & 6.5\\
BayesRidge & 1.69 & 0.44 & 40 & 7.1\\
DP-SSP($\varepsilon{=}1$) & 1.63 & 2.01 & 0 & 7.5\\
Ridge & 1.86 & 0.55 & 60 & 7.8\\
OLS & 1.88 & 0.62 & 60 & 8.8\\
ET & 3.98 & 3.72 & 100 & 9.1\\
RF & 5.11 & 3.89 & 100 & 11.4\\
MLP & 4.95 & 3.10 & 100 & 11.8\\
SGD-MLP & 6.49 & 5.76 & 60 & 12.4\\
GBT & 6.77 & 5.34 & 100 & 13.2\\
CART & 10.86 & 8.88 & 100 & 14.6\\
AdaBoost & 9.17 & 8.25 & 100 & 15.6\\
Noisy-MLP & 10.82 & 10.64 & 80 & 16.3\\
DP-MLP($\varepsilon{=}8$) & 13.79 & 13.42 & 60 & 17.0\\
DP-MLP($\varepsilon{=}1$) & 88.83 & 89.67 & 100 & 19.1\\
LapLabel-Ridge & 154.85 & 133.01 & 100 & 19.9\\
\bottomrule\end{tabular}

\end{table}
\begin{table}[!htbp]\centering\small
\caption{Regression: dependency of tuned learners (medians over datasets and learners). Lowest value per column in bold.}\label{S-tab:regtuning}
\begin{tabular}{lrrr}\toprule
Variant & $|\Delta f|$ ($10^{-2}\sigma_y$) & RMS diff., shared seed ($10^{-2}\sigma_y$) & RMS diff., seed only ($10^{-2}\sigma_y$)\\\midrule
\textbf{default}& \textbf{2.19} & \textbf{30.35} & 3.91\\
\textbf{grid (4 configs)}& 2.82 & 31.15 & \textbf{2.23} \\
random search (8 configs) & 3.65 & 33.47 & 14.98\\
\bottomrule\end{tabular}

\end{table}
\begin{table}[!htbp]\centering\scriptsize
\caption{Regression drift (medians over learners, $R^2$ points) on four real, four covariate-shift (PC1-ordered) and two synthetic streams. Recent$-$random: future $R^2$ of a model trained on the last 1024 past points minus that of one trained on 1024 random past points. Best retraining window per stream in bold.}\label{S-tab:regdrift}
\begin{tabular}{llrrrrrr}\toprule
Stream & kind & drift loss & recent$-$random & \multicolumn{3}{c}{retraining gain, window} & River$-$retrain\\
\cmidrule(lr){5-7} & & & & 256 & 1024 & 4096 & \\\midrule
beijing\_pm25 & real & 2.2 & -84.4 & +60.7 & +74.3 & \textbf{+74.5} & -0.7\\
bike\_hourly & real & 6.8 & -5.9 & +4.8 & +13.1 & \textbf{+22.1} & -11.2\\
elec\_demand & real & -2.7 & -8.5 & +21.3 & +30.5 & \textbf{+32.0} & -8.0\\
kc\_house & real & 4.7 & +0.4 & -4.4 & +0.6 & \textbf{+3.4} & -8.5\\
197\_cpu\_act$\sim$pc1 & shift & 31.4 & +3.1 & +15.7 & +26.2 & \textbf{+30.3} & -19.0\\
225\_puma8NH$\sim$pc1 & shift & 32.0 & -3.4 & +0.3 & +13.1 & \textbf{+16.5} & -11.4\\
537\_houses$\sim$pc1 & shift & 11.1 & -5.5 & +12.3 & +17.5 & \textbf{+27.1} & -8.1\\
564\_fried$\sim$pc1 & shift & 6.0 & -0.4 & -5.2 & +3.6 & \textbf{+9.7} & -17.8\\
friedman\_abrupt & synthetic & 69.6 & +86.9 & -9.6 & -0.1 & \textbf{+5.2} & -19.4\\
friedman\_gradual & synthetic & 66.6 & +84.7 & -7.8 & +0.6 & \textbf{+2.8} & -20.1\\
\bottomrule\end{tabular}

\end{table}
\begin{table}[!htbp]\centering\small
\caption{Regression singleton check: targets $N(0,1)$ independent of the features ($n_0=200$, 64 selections). Out-of-sample (capped) loss is at least $\mathbb E[\min(y^2,4)]\approx\RRgLBFloor$ for every learner, so interpolating learners memorise at least that much.}\label{S-tab:reglb}
\begin{tabular}{lrrrr}\toprule
Learner & in-sample loss & out-of-sample loss & MEM & e-CMI\\\midrule
CART & 0.000 & 1.524 & 1.523 & 0.693\\
ET & 0.000 & 1.021 & 1.018 & 0.693\\
RF & 0.154 & 1.008 & 0.851 & 0.300\\
kNN & 0.776 & 1.083 & 0.297 & 0.029\\
MLP & 0.006 & 1.375 & 1.362 & 0.628\\
GBT & 0.138 & 1.098 & 0.956 & 0.294\\
Ridge & 0.871 & 0.972 & 0.091 & 0.010\\
CART-d3 & 0.763 & 1.067 & 0.298 & 0.035\\
SVR & 0.526 & 1.038 & 0.506 & 0.174\\
DP-SSP($\varepsilon{=}1$) & 2.350 & 2.371 & 0.017 & 0.009\\
DP-SSP($\varepsilon{=}8$) & 0.913 & 0.992 & 0.070 & 0.010\\
DP-RF($\varepsilon{=}1$) & 1.182 & 1.214 & 0.027 & 0.011\\
LapLabel-Ridge & 2.155 & 2.213 & 0.051 & 0.008\\
\bottomrule\end{tabular}

\end{table}

\section{The procedure around a learner}\label{S-sec:procedure}
In the main paper we studied learners with their default settings, trained once on i.i.d.\ data, and only summarised how the procedure around a learner changes the picture (Sect.~\ref{sec:res-procedure} of the main paper). In this section we give the full results, first for classification and then for regression. Recall that, throughout, tuning is \emph{per sample}: the validation data are counted against the training size $n$, as they would be in practice.

\paragraph{Streams.} For the classification drift study we use twelve streams: four real streams (electricity prices, airline delays, forest cover, and weather), four synthetic streams with abrupt or gradual concept drift (SEA and AGRAWAL generators) and four covariate-shift streams built by ordering a PMLB task by its first principal component. For regression we use ten streams: four real time-ordered streams---hourly bike rentals \citep{fanaee2014event}, hourly PM2.5 air pollution in Beijing \citep{liang2015assessing}, half-hourly electricity demand in New South Wales \citep{harries1999splice} and house sales in King County, Washington, in order of sale date\footnote{House Sales in King County, USA (Kaggle dataset): \url{https://www.kaggle.com/datasets/harlfoxem/housesalesprediction}}---four PC1-ordered covariate-shift streams and two Friedman streams with abrupt or gradual concept drift (Sect.~\ref{S-sec:regsupp}). In all cases the first 60\% of a stream is the past, the last 20\% the future, and prequential evaluation starts at 80\%.
\paragraph{Tuning.} On \RTuneNDatasets{} datasets and \RTuneNLearners{} tunable learners, per-sample tuning, with the validation data counted against $n$, makes learners less stable (Table~\ref{S-tab:tuning8}). The median replace-one flip rate rises from \RTuneFlipDef{} with defaults to \RTuneFlipGrid{} with grid search, \RTuneFlipRSn{} with 8-configuration random search and \RTuneFlipRSb{} with a 0.3-second random search; grid search raises it in \RTuneFlipUpGrid\% of \RTuneNPairsGrid{} (dataset, learner) pairs (Wilcoxon $p=\RTuneFlipPGrid$). Tuning also makes learners seed-dependent through their cross-validation splits (seed-only disagreement from \RTuneSeedDisDef{} to \RTuneSeedDisGrid--\RTuneSeedDisRSn), while disagreement across independent samples barely changes. On the information axes, however, tuning works the other way, because it tends to select more regularised configurations: over \RTTwoNPairs{} pairs on \RTTwoNDatasets{} datasets, tuned learners memorise more in only \RTTwoMemUp\% of pairs (median change \RTTwoMemMed) and leak more to the membership attack in only \RTTwoMIAUp\% (median change \RTTwoMIAMed). In other words, tuning trades hypothesis stability for lower information-type dependency. And it buys little accuracy at these sizes: over \RGainNDatasets{} datasets the median gain over defaults is \RGainGridonetwoeight{} (grid) and \RGainRSbigonetwoeight{} (3-second random search) points at $n=128$, and \RGainGridonezerotwofour{} and \RGainRSbigonezerotwofour{} at $n=1024$; at $n=128$ tuning is worse than the defaults in \RWorseGridonetwoeight--\RWorseRSbigonetwoeight\% of cases (Sect.~\ref{S-sec:tuning10}). Rank profiles, finally, are robust to tuning (Kendall $\tau=\RTauoverall$).

\begin{table}[!htbp]\centering\scriptsize
\caption{Dependency of tuned learners: medians over \RTuneNDatasets{} datasets and \RTuneNLearners{} learners. Lowest (least dependent) value per column in bold.}\label{S-tab:tuning8}
\begin{tabular}{lrrrr}\toprule
Variant & flip rate & disagreement (shared seed) & seed-only disagreement & same-seed rerun\\\midrule
\textbf{default}& \textbf{0.008} & 0.105 & \textbf{0.000} & \textbf{0.000} \\
\textbf{grid (4 configs)}& 0.018 & \textbf{0.097} & 0.025 & \textbf{0.000} \\
\textbf{random search (8 configs)}& 0.021 & 0.102 & 0.034 & \textbf{0.000} \\
\textbf{random search (0.3 s)}& 0.018 & 0.105 & 0.030 & \textbf{0.000} \\
\bottomrule\end{tabular}

\end{table}

\begin{figure}[!htbp]\centering
\includegraphics[width=0.85\textwidth]{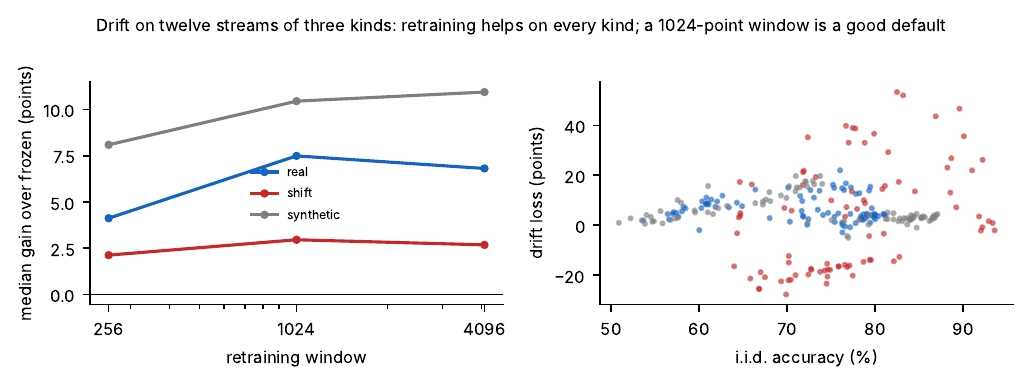}
\caption{Left: median retraining gain by window size and stream kind. Right: drift loss against i.i.d.\ accuracy (one point per stream and learner).}\label{S-fig:drift12}
\end{figure}

\paragraph{Drift.} We use \RDriftNStreams{} streams of three kinds: four real streams, four synthetic streams with abrupt or gradual concept drift, and four covariate-shift streams (Table~\ref{S-tab:drift12}). Models trained on the past lose a median of \RDriftLossreal{} (real), \RDriftLosssynthetic{} (synthetic) and \RDriftLossshift{} (covariate shift) accuracy points on the future, and the more accurate learners lose more on \RDriftRhoAccPos{} of \RDriftNStreams{} streams (median within-stream $\rho=\RDriftRhoAccAll$). Training on the most recent window instead of a random past sample helps only under covariate shift (median \RRecentGainshift{} points, against \RRecentGainreal{} on real and \RRecentGainsynthetic{} on synthetic streams). Periodic retraining helps in \RRetrainAllHelps\% of (stream, learner) cases (median \RRetrainAllGain{} points); a 1024-point window is the best or near-best choice on every kind of stream (Fig.~\ref{S-fig:drift12}); and streaming learners beat the best retrained batch learner on only \RRiverBeatsRetrain{} of \RDriftNStreams{} streams. Neither the drift loss nor the retraining gain is related to a learner's dependency profile (median within-stream $\rho$ \RDepDriftLossRho{} and \RDepRetrainGainRho). Put simply, under drift it matters much more \emph{how often} a model is refreshed than \emph{which} model it is.

\begin{table}[!htbp]\centering\scriptsize
\caption{Drift on twelve streams (medians over learners, accuracy points). Drift loss: i.i.d.\ minus future accuracy ($n=1024$, random past sample); recent$-$random: future accuracy when training on the latest 1024 past points instead; retraining gain: prequential accuracy of periodic retraining on a sliding window minus that of a frozen model; River$-$retrain: best streaming learner minus best retrained batch learner; best: best learner and mode (r = 1024-point window). Best retraining window per stream in bold.}\label{S-tab:drift12}
\resizebox{\textwidth}{!}{\begin{tabular}{llrrrrrrl}\toprule
Stream & kind & drift loss & recent$-$random & \multicolumn{3}{c}{retraining gain, window} & River$-$retrain & best\\
\cmidrule(lr){5-7} & & & & 256 & 1024 & 4096 & & \\\midrule
airlines & real & 7.3 & +1.7 & +1.9 & +4.0 & \textbf{+4.4} & -1.2 & GBT [r4096]\\
covtype & real & 14.0 & -2.6 & +18.4 & \textbf{+27.3} & +23.9 & -6.6 & RF [r]\\
elec & real & 2.1 & -10.4 & +11.2 & \textbf{+12.6} & +10.7 & +7.5 & ARF [stream]\\
weather & real & 3.8 & -1.6 & -2.8 & +1.6 & \textbf{+2.2} & -3.2 & SGD-MLP [r4096]\\
\midrule
agr\_a & synthetic & 8.8 & -10.2 & +22.2 & \textbf{+26.1} & +18.5 & -0.9 & RF [r]\\
agr\_g & synthetic & 9.0 & -9.2 & +21.9 & \textbf{+25.0} & +17.3 & -1.7 & RF [r]\\
sea\_a & synthetic & 2.5 & -2.1 & +4.6 & \textbf{+6.3} & +4.8 & -0.1 & MLP [r]\\
sea\_g & synthetic & 2.9 & -3.7 & +5.0 & \textbf{+7.1} & +5.2 & -0.5 & DP-MLP($\varepsilon{=}8$) [r]\\
\midrule
adult$\sim$pc1 & shift & -17.9 & +0.1 & +0.2 & +1.0 & \textbf{+1.1} & -1.8 & GBT [r4096]\\
magic$\sim$pc1 & shift & 19.3 & +11.0 & +19.7 & \textbf{+19.8} & +18.5 & -0.5 & SGD-MLP [r]\\
phoneme$\sim$pc1 & shift & -14.0 & +7.7 & +1.2 & \textbf{+2.2} & +0.4 & -0.1 & SVM [r]\\
spambase$\sim$pc1 & shift & 13.5 & +0.8 & \textbf{+5.6} & +4.5 & +2.5 & -1.5 & GBT [r]\\
\bottomrule\end{tabular}
}
\end{table}

\paragraph{Compute and imperfect data.} Under matched CPU budgets the accuracy ranking reshuffles ($\rho=\RBudRhoD$ between budgets of \RBudLo\,s and \RBudHi\,s per training run; Sect.~\ref{S-sec:rq5b}). Robustness to label noise, imbalance, irrelevant features, missing values and selection bias is multi-dimensional (median pairwise $\rho=\RCondRhoMed$) and tied to memorisation only for label noise ($\rho=\RCondRhoMEMlabelnoise$).

\paragraph{Regression.} The effects of tuning are weaker in regression than in classification. Random search still makes learners less stable (the replace-one prediction change rises in \RRgTuneFlipUpRSn\% of (dataset, learner) pairs, Wilcoxon $p=\RRgTuneFlipPRSn$) and much more seed-dependent (seed-only RMS difference from \RRgTuneSeedDisDef{} to \RRgTuneSeedDisRSn, $10^{-2}\sigma_y$), but for grid search the increase in instability (\RRgTuneFlipUpGrid\% of pairs, $p=\RRgTuneFlipPGrid$) is not significant, and tuned learners memorise more in \RRgTTwoMemUp\% of pairs and leak more in \RRgTTwoMIAUp\%, so the trade of stability for lower memorisation that we saw in classification is not clear here. The accuracy gains of tuning are again small (median \RRgGainGridonetwoeight{} $R^2$ points at $n=128$ and \RRgGainGridonezerotwofour{} at $n=1024$ for grid search). Under drift (\RRgDriftNStreams{} streams, \RRgDriftNreal{} of them real), periodic retraining helps in \RRgRetrainHelps\% of (stream, learner) cases (median \RRgRetrainGain{} $R^2$ points), and in \RRgRetrainHelpsreal\% on the real streams alone (median \RRgRetrainGainreal{} points); streaming learners never beat the best retrained batch learner (\RRgRiverBeats{} of \RRgDriftNStreams{} streams); and a learner's dependency profile is at most weakly related to its drift loss ($\rho=\RRgDepDriftRho$). The real streams add one lesson that the semi-synthetic ones could not teach. Three of them are hourly or half-hourly and strongly seasonal, so a window of the most recent 1024 points covers only a few weeks: on the real streams, training on the most recent window is \emph{worse} than training on a random past sample (median \RRgRecentGainreal{} points), and the longest retraining window (\RRgBestWinreal{} points) is the best one. In plain terms, on real data ``recent'' must still be long enough to cover the cycles of the process; how often, and on how much data, a model is refreshed matters more than which model it is. Robustness to data conditions is again multi-dimensional (median pairwise $\rho=\RRgCondRhoMed$), and under matched compute the $R^2$ ranking reshuffles ($\rho=\RRgBudRho$ between budgets of 0.01 and 0.3\,s per training run). Full tables are Tables~\ref{S-tab:regtuning} and \ref{S-tab:regdrift}.

\section{Methods proposed in the paper: derivations and protocols}\label{S-sec:newmethods}
In this section we give the details of the methods proposed in the main paper that are not standard: the predicted sample-size inflation of a noise mechanism (Sect.~\ref{sec:res-routes} of the main paper) and the numerical check of the dependency lower bounds (Sect.~\ref{sec:routes-single} of the main paper).

\subsection{Predicted sample-size inflation}\label{S-sec:inflation}
Recall that the noise-to-signal ratio (NSR) of a learner compares the size of the noise injected during training with the size of what is learned, and that NSRs of different mechanisms are not directly comparable. The predicted inflation converts each NSR into a common unit: the factor by which the noise increases the number of training examples needed for a given accuracy. The idea in all three cases is the same: injected noise acts like extra estimation noise, and estimation noise variance falls as $1/n$, so adding a noise variance $V_{\text{inj}}$ to an estimation variance $V_{\text{est}}$ has the same effect as dividing $n$ by $1+V_{\text{inj}}/V_{\text{est}}$.
\begin{itemize}
\item \emph{Output perturbation (DP-LR).} The released weights are $\hat w+b$ with $\|b\|\sim\mathrm{Gamma}(d,2/(n\lambda\varepsilon))$, so $\mathbb E\|b\|^2=d(d+1)(2/(n\lambda\varepsilon))^2$. The estimation covariance of $\hat w$ is estimated by the sandwich formula $\mathrm{Cov}(\hat w)\approx H^{-1}\Sigma H^{-1}/n$, where $H$ is the Hessian of the regularised logistic loss and $\Sigma$ the covariance of per-example gradients. Variance-based inflation: $1+\mathbb E\|b\|^2/\mathrm{tr}\,\mathrm{Cov}(\hat w)$. Risk-weighted inflation compares excess risks instead, $\mathbb E[b^\top H b]=\mathbb E\|b\|^2\,\mathrm{tr}(H)/d$ against $\mathrm{tr}(H\,\mathrm{Cov}(\hat w))=\mathrm{tr}(\Sigma H^{-1})/n$.
\item \emph{Gradient noise (DP-SGD and noisy MLPs).} At every step we record the sampling variance of the summed (clipped) minibatch gradient, $V_{\text{samp}}=\sum_i\|g_i-\bar g\|^2$, and the injected variance $V_{\text{inj}}=P\,s^2$ for $P$ parameters and noise standard deviation $s$. Variance-based inflation: $1+\overline{V_{\text{inj}}}/\overline{V_{\text{samp}}}$, averaged over steps. The risk-weighted version weights both by the empirical Fisher matrix $F=G^\top G/B$ of the minibatch's per-example gradients $G$, which gives $1+s^2\,\mathrm{tr}(GG^\top)/\|GG^\top\|_F^2$ per step.
\item \emph{Label randomised response (RR-LR).} Randomised response keeps each label with probability $\kappa=e^{\varepsilon}/(e^{\varepsilon}+K_c-1)$, which scales the label signal by $\kappa-(1-\kappa)/(K_c-1)$ (for $K_c=2$, by $1-2p$ with $p=1-\kappa$). The inflation is the inverse square of this factor.
\end{itemize}
The \emph{observed} inflation at $n=1024$ is $n/n_{\text{twin}}$, where $n_{\text{twin}}$ is the training size at which the noise-free twin (Noisy-MLP with $s=0$, SGD-MLP, DP-LR without noise, or LR) reaches the noisy learner's accuracy at $n$, read off the twin's monotone learning-curve envelope with log-linear interpolation. Values are censored at $1024/16=64$ when the noisy learner is less accurate than the twin at the smallest training size. Predictions are computed at $n_0=1024$ (\texttt{DDPROF\_N0=1024 python scripts/measure\_nsr.py}).

\begin{figure}[!htbp]\centering
\includegraphics[width=\textwidth]{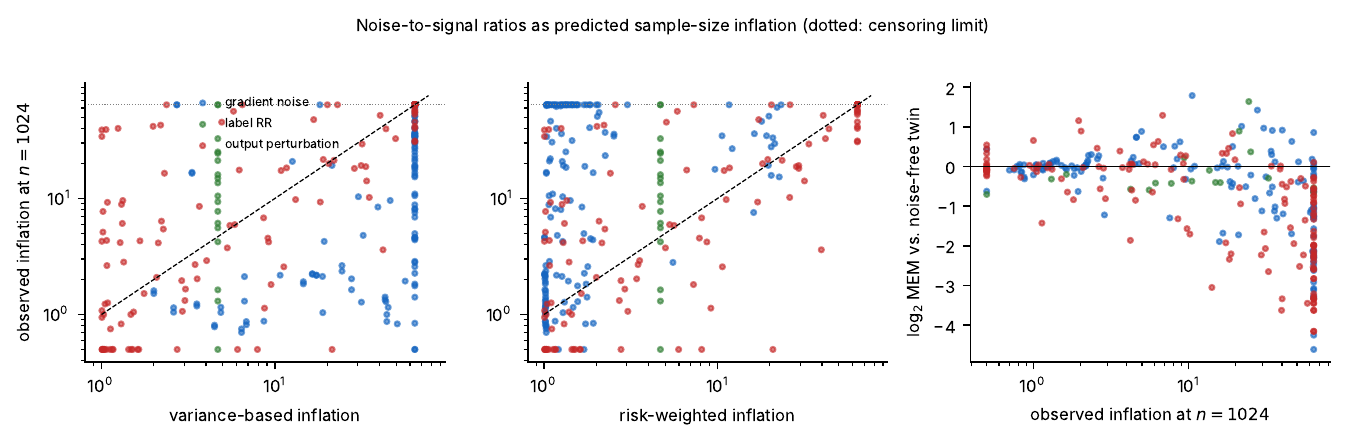}
\caption{Left, middle: observed against predicted sample-size inflation for the three noise mechanisms (dashed: equality; dotted: censoring limit). Right: change in memorisation against observed inflation, relative to each learner's noise-free twin.}\label{S-fig:inflation}
\end{figure}

\subsection{Numerical check of Proposition 3}\label{S-sec:lbcheck}
Recall that Proposition~3 of the main paper gives exact memorisation and a CMI lower bound on \emph{singleton} examples, whose labels are uniform and independent of everything else. To check it, we generate 3000 points with 10 standard Gaussian features and labels drawn uniformly from $K_c\in\{2,5\}$ classes independently of the features, so that every supersample pair is a singleton pair. For each of 13 learners we run the standard supersample experiment ($n_0=200$, 64 selections, fresh randomness) and compare the measured memorisation with $a-1/K_c$, where $a$ is the mean training accuracy, and the measured loss-based CMI with $\psi_{K_c}(a)$ (script \texttt{scripts/lower\_bound\_check.py}; Table~\ref{S-tab:lb} of the main paper lists the results).

\begin{table}[!htbp]\centering\scriptsize
\caption{Numerical check of Proposition~3 of the main paper on singleton data (labels uniform and independent of 10 Gaussian features; $n_0=200$, 64 selections): training accuracy $a$, memorisation against $a-1/K_c$, loss-based CMI against $\psi_{K_c}(a)$, and f-CMI.}\label{S-tab:lb}
\begin{tabular}{lrrrrrrr}\toprule
Learner & classes & train acc.\ $a$ & MEM & $a-1/K_c$ & e-CMI & $\psi_{K_c}(a)$ & f-CMI\\\midrule
CART-dinf & 2 & 1.000 & 0.500 & 0.500 & 0.352 & 0.347 & 0.352\\
ET & 2 & 1.000 & 0.507 & 0.500 & 0.388 & 0.347 & 0.388\\
RF & 2 & 1.000 & 0.507 & 0.500 & 0.384 & 0.347 & 0.384\\
kNN & 2 & 0.696 & 0.185 & 0.196 & 0.061 & 0.039 & 0.061\\
MLP & 2 & 1.000 & 0.483 & 0.500 & 0.370 & 0.347 & 0.370\\
GBT & 2 & 0.999 & 0.508 & 0.499 & 0.375 & 0.342 & 0.375\\
LR & 2 & 0.585 & 0.109 & 0.085 & 0.025 & 0.007 & 0.025\\
CART-d3 & 2 & 0.669 & 0.178 & 0.169 & 0.042 & 0.029 & 0.042\\
DP-LR($\varepsilon{=}1$) & 2 & 0.505 & 0.005 & 0.005 & 0.007 & 0.000 & 0.007\\
DP-LR($\varepsilon{=}8$) & 2 & 0.547 & 0.058 & 0.047 & 0.011 & 0.002 & 0.011\\
DP-RF($\varepsilon{=}1$) & 2 & 0.536 & 0.038 & 0.036 & 0.010 & 0.001 & 0.010\\
DP-RF($\varepsilon{=}8$) & 2 & 0.650 & 0.161 & 0.150 & 0.031 & 0.023 & 0.031\\
RR-LR & 2 & 0.533 & 0.043 & 0.033 & 0.009 & 0.001 & 0.009\\
CART-dinf & 5 & 1.000 & 0.798 & 0.800 & 0.559 & 0.555 & 0.487\\
ET & 5 & 1.000 & 0.799 & 0.800 & 0.592 & 0.555 & 0.526\\
RF & 5 & 1.000 & 0.802 & 0.800 & 0.590 & 0.555 & 0.524\\
kNN & 5 & 0.470 & 0.262 & 0.270 & 0.115 & 0.080 & 0.103\\
MLP & 5 & 1.000 & 0.796 & 0.800 & 0.587 & 0.555 & 0.519\\
GBT & 5 & 1.000 & 0.803 & 0.800 & 0.584 & 0.555 & 0.516\\
LR & 5 & 0.344 & 0.150 & 0.144 & 0.046 & 0.026 & 0.034\\
CART-d3 & 5 & 0.365 & 0.167 & 0.165 & 0.047 & 0.033 & 0.043\\
DP-LR($\varepsilon{=}1$) & 5 & 0.196 & -0.005 & -0.004 & 0.012 & 0.000 & 0.000\\
DP-LR($\varepsilon{=}8$) & 5 & 0.214 & 0.013 & 0.014 & 0.012 & 0.000 & 0.000\\
DP-RF($\varepsilon{=}1$) & 5 & 0.222 & 0.027 & 0.022 & 0.010 & 0.001 & 0.000\\
DP-RF($\varepsilon{=}8$) & 5 & 0.383 & 0.197 & 0.183 & 0.053 & 0.040 & 0.043\\
RR-LR & 5 & 0.240 & 0.044 & 0.040 & 0.015 & 0.002 & 0.002\\
\bottomrule\end{tabular}

\end{table}

\subsection{Unlearning cost}\label{S-sec:unlearning}
Recall from the main paper (Sect.~\ref{sec:res-unlearning} of the main paper) that the unlearning cost UNL measures how much a model would have to change to honour a deletion request, i.e.\ how much its predictions change when it is retrained exactly without the deleted example. The protocol is as follows. For each (dataset, learner), the training set $S$ ($n_0=\RNzero$ examples) is the first selection of the learner's tier-2 supersample experiment, so that the memorisation score of every example in $S$ is known. We train $f_S$ with seed 0. For 10 uniformly chosen examples and for the 10 most memorised examples $j\in S$, we retrain on $S\setminus\{j\}$ with the same seed and record (i) the fraction of test predictions on which $f_S$ and $f_{S\setminus\{j\}}$ disagree, (ii) whether they agree on every test point (a \emph{free} deletion) and (iii) whether the prediction on $x_j$ itself changes (the example is \emph{forgotten}). The headline UNL is (i) averaged over the 10 memorised deletions. The same protocol is applied to the learners of the three dials (CART depth, DP-LR $\varepsilon$, noisy-MLP noise scale) on \RDialNDatasets{} datasets (script \texttt{scripts/run\_v13.sh}; analysis \texttt{scripts/make\_figures\_v13.py}). It costs 21 extra fits per (dataset, learner) and runs in a few minutes for the whole study.

Two remarks help to interpret the numbers. First, with a shared seed, learners whose randomness does not depend on the data (e.g.\ output perturbation, whose single noise draw is fixed by the seed) can have UNL close to zero even though their seed-only disagreement is large (\RUnlDPLRSeedDis\% for DP-LR at $\varepsilon=1$). Second, learners that consume randomness example by example (minibatch sampling, per-example label flips) re-draw it for many examples after a deletion; their UNL is close to their seed-only disagreement (median ratio \RUnlSeedRatio). UNL therefore measures the cost of exact unlearning against \emph{one} retrained model, which is what a practitioner who retrains with a fixed seed experiences; certified unlearning, which is defined in distribution, is a different and weaker requirement for randomised learners.

\subsection{Support vectors, memorisation and unlearning in the SVM}\label{S-sec:svmcheck}
Recall that the decision function of a soft-margin SVM depends only on its support vectors. In this section we check how this shows up in the memorisation and unlearning-cost results. For every dataset we take the SVM's training set $S$ used in the unlearning experiment (the first selection of its supersample, $n_0=200$), fit the SVM and class each example of $S$ as a non-support vector (dual weight $\alpha_j=0$), a margin support vector ($0<\alpha_j<C$), a correctly classified support vector with $\alpha_j=C$, or a misclassified support vector (which always has $\alpha_j=C$). Each example's memorisation score comes from the full supersample experiment. For up to 10 examples per class and dataset we delete the example, retrain with the same seed and record the share of test predictions that change and whether the example's own prediction changes.

Table~\ref{S-tab:svmcheck} gives the results over \RSvmNDatasets{} datasets. Non-support vectors (\RSvmNonShare\% of examples) are hardly memorised and their deletion changes almost nothing; the small residual (\RSvmNonUnl\% of test predictions) comes from re-standardising the features on the training sample. Margin support vectors are not memorised either. Misclassified support vectors are memorised to some extent (mean \RSvmMisMem; above the non-support vectors on 18 of the 21 datasets that have any), because they are fitted in many other training samples that contain them, and deleting one changes \RSvmMisUnl\% of test predictions, but never its own prediction. The correctly classified support vectors with $\alpha_j=C$ are the most memorised (\RSvmBoundedTop\% of the ten most memorised examples) and the most costly to delete, and they are the only class whose own prediction flips on deletion (\RSvmBoundedSelf\%).
\begin{table}[!htbp]\centering\small
\caption{SVM training examples by support-vector class (pooled over \RSvmNDatasets{} datasets): share of examples, mean memorisation, share of the ten most memorised examples, and the effect of exact deletion (test predictions changed and share of deletions that change the example's own prediction).}\label{S-tab:svmcheck}
\begin{tabular}{lrrrrr}\toprule
Class & share (\%) & mean MEM & top-10 (\%) & UNL (\%) & own prediction flips (\%)\\\midrule
non-support vector & \RSvmNonShare & \RSvmNonMem & \RSvmNonTop & \RSvmNonUnl & \RSvmNonSelf\\
margin support vector ($0<\alpha_j<C$) & \RSvmMarginShare & \RSvmMarginMem & \RSvmMarginTop & \RSvmMarginUnl & \RSvmMarginSelf\\
correct support vector, $\alpha_j=C$ & \RSvmBoundedShare & \RSvmBoundedMem & \RSvmBoundedTop & \RSvmBoundedUnl & \RSvmBoundedSelf\\
misclassified support vector & \RSvmMisShare & \RSvmMisMem & \RSvmMisTop & \RSvmMisUnl & \RSvmMisSelf\\\bottomrule
\end{tabular}
\end{table}

\subsection{Neural dials: width, weight decay and dropout}\label{S-sec:nndials}
Recall that a dial is one knob of one learner, turned step by step with everything else fixed. To test the two routes inside a neural family, we use a one-hidden-layer tanh MLP trained by plain minibatch SGD (batch 32, learning rate 0.5, 60 epochs, no clipping, no injected noise) and turn three knobs: the width $H\in\{2,8,32,128,512\}$ without weight decay, the same widths with weight decay $10^{-2}$, and, at width 128, the dropout rate on hidden units $p\in\{0,0.1,0.25,0.5,0.75\}$. All proxies, including the unlearning cost, are computed on \RNNNDatasets{} binary datasets (tier-2 with $K=32$; learning curves with 2 repetitions). For dropout we also record a noise-to-signal ratio: the norm of the difference between the dropout gradient and the gradient of the same minibatch without dropout, relative to the latter. Table~\ref{S-tab:nndials} lists the medians.
\begin{table}[!htbp]\centering\scriptsize
\caption{Neural dials (medians over \RNNNDatasets{} datasets). Best value per column within each dial in bold.}\label{S-tab:nndials}
\resizebox{\textwidth}{!}{\begin{tabular}{llrrrrrrr}\toprule
Dial & setting & acc.\ (\%) & N@90 & flip (\%) & f-CMI & MEM (\%) & MIA (\%) & UNL (\%)\\\midrule
width & $H=2$ & 83.1 & \textbf{381} & 1.2 & \textbf{0.035} & \textbf{6.9} & \textbf{6.4} & \textbf{3.29} \\
width & $H=8$ & 87.3 & 786 & 1.6 & 0.080 & 11.1 & 12.4 & 4.13\\
width & $H=32$ & 87.6 & 583 & 1.0 & 0.090 & 11.7 & 14.4 & 5.41\\
width & $H=128$ & \textbf{87.9} & 870 & \textbf{0.8} & 0.092 & 11.8 & 13.6 & 4.13\\
width & $H=512$ & 87.6 & 524 & 1.1 & 0.094 & 12.4 & 13.5 & 4.21\\
\midrule
width + w.d. & $H=2$ & 81.8 & \textbf{280} & 1.0 & \textbf{0.024} & \textbf{5.0} & \textbf{6.4} & 4.90\\
width + w.d. & $H=8$ & 84.4 & 483 & 0.9 & 0.034 & 6.7 & 8.6 & \textbf{4.30} \\
width + w.d. & $H=32$ & 86.4 & 449 & 0.7 & 0.039 & 7.1 & 9.1 & 4.99\\
width + w.d. & $H=128$ & \textbf{86.9} & 350 & \textbf{0.6} & 0.037 & 6.9 & 8.2 & 4.84\\
width + w.d. & $H=512$ & 85.9 & 470 & \textbf{0.6} & 0.036 & 6.3 & 6.9 & 7.78\\
\midrule
dropout & $p=0$ & 87.9 & 870 & \textbf{0.8} & 0.092 & 11.8 & 13.6 & \textbf{4.13} \\
dropout & $p=0.1$ & \textbf{89.5} & 682 & \textbf{0.8} & 0.085 & 11.0 & 13.5 & 5.04\\
dropout & $p=0.25$ & 87.2 & 597 & \textbf{0.8} & 0.074 & 10.2 & 12.6 & 5.85\\
dropout & $p=0.5$ & 87.1 & 672 & \textbf{0.8} & 0.053 & 8.8 & 10.7 & 7.33\\
dropout & $p=0.75$ & 85.0 & \textbf{348} & 1.1 & \textbf{0.027} & \textbf{5.1} & \textbf{6.9} & 8.16\\
\bottomrule\end{tabular}
}
\end{table}

\section{A convolutional network on CIFAR-10}\label{S-sec:cifar}
This section gives the details of the image check of Sect.~\ref{sec:res-routes} of the main paper. Its purpose is to test whether the dials that separate the two routes on tabular data do the same inside a convolutional network on images, at the sample sizes of the rest of the study and on CPUs only.

\paragraph{Data.} CIFAR-10 \citep{krizhevsky2009learning}: 32$\times$32 colour images in 10 classes. From the 50000 training images we draw a fixed pool of 20000, and from the 10000 test images a fixed test set of 2000. Pixels are scaled to $[0,1]$ and standardised per channel with the pool's mean and standard deviation, which we treat as public (so that DP-SGD does not need to account for them). There is no data augmentation.

\paragraph{Network.} Three $3\times3$ convolutional layers with $c$, $2c$ and $4c$ channels, each followed by a ReLU; max-pooling ($2\times2$) after the first two; global average pooling; optional dropout with rate $p$; and a linear output layer. There is no batch normalisation, so that per-example gradients, and hence DP-SGD, apply unchanged. With $c=16$ the network has about 24\,000 parameters, and with $c=64$ about 370\,000.

\paragraph{Training.} Ordinary settings use mini-batch SGD with momentum 0.9, learning rate 0.05, batch size 64 and 60 epochs, which is long enough for the wider networks to fit most of their training sample. Weight decay, when used, is $5\times10^{-3}$. DP-SGD uses Poisson sampling with rate $q=64/n$, per-example clipping to norm 1, Gaussian noise with multiplier $\sigma$ calibrated by the R\'enyi accountant for $(\varepsilon,10^{-5})$ over 60 epochs ($\sigma=\RCfwonesixdpeightsigma$ at $\varepsilon=8$ and \RCfwonesixdponesigma{} at $\varepsilon=1$ for $n=500$), and plain SGD with learning rate 0.5 and no momentum, as for the tabular DP-MLP. (With momentum 0.9, DP-SGD diverged at the larger training sizes.) Its noise-free twin is the same procedure with $\sigma=0$, so that the difference between the two is due to the privacy noise alone.

\paragraph{Measurements.} The tier-2 proxies (memorisation, f-CMI, loss-based e-CMI, LiRA advantage) come from one supersample per setting with $n_0=500$ pairs and $K=32$ selections, every model trained with fresh randomness. N@90 is read from learning curves at $n\in\{125,250,500,1000,2000\}$ (two repetitions), as the smallest $n$ at which a setting reaches 90\% of its own accuracy gain over chance (10\%). For DP-SGD this own-plateau N@90 is unreliable, because the plateau itself is low, so we also report the \emph{observed inflation}: the factor by which the noise-free twin needs fewer images to reach the accuracy DP-SGD attains at $n=2000$ (log-interpolated on the twin's curve; censored at $2000/125=16$ when the twin is better already at $n=125$). The unlearning cost deletes the 10 most memorised and 5 random training images of one selection and retrains with the same seed. Because mini-batch SGD reshuffles its batches after any deletion, we also report a \emph{seed baseline}: the fraction of test predictions that change when the same sample is trained with a different seed.

\paragraph{Results.} Table~\ref{S-tab:cifar} lists all thirteen settings. Three observations complement the main paper. First, the observed inflation of DP-SGD is $\RCfInfldpeight\times$ at $\varepsilon=8$ and more than $\RCfInfldpone\times$ at $\varepsilon=1$ (Fig.~\ref{fig:cifar}b). Second, clipping alone already lowers memorisation substantially (twin: \RCfwonesixclipmemmean\%, against \RCfwonesixmemmean\% for the momentum-trained network of the same width), but it also lowers accuracy (\RCfwonesixcliptestacc\% vs.\ \RCfwonesixtestacc\%); the twin is therefore the right reference for the privacy noise, and the momentum-trained network is not. Third, the unlearning cost is close to the seed baseline in every setting (ratio from \RCfUnlRatioMin{} to \RCfUnlRatioMax, median \RCfUnlRatioMed), so at this scale it reflects the reshuffling of mini-batches rather than the deleted image; the lowest ratio belongs to DP-SGD at $\varepsilon=1$, whose predictions are close to constant.

\begin{table}[!htbp]\centering\scriptsize
\caption{CIFAR-10 dials (small CNN; tier-2 proxies at $n_0=500$, $K=32$). N@90 is relative to each setting's own plateau. UNL: test predictions changed by deleting one of the 10 most memorised images; seed: test predictions changed by re-seeding instead. Best value per column within each dial in bold.}\label{S-tab:cifar}
\resizebox{\textwidth}{!}{\begin{tabular}{lrrrrrrrrr}\toprule
Setting & test acc.\ (\%) & N@90 & gap (\%) & MEM (\%) & f-CMI & e-CMI & MIA (\%) & UNL (\%) & seed (\%)\\\midrule
width 8 & 36.0 & 1342 & \textbf{21.1} & \textbf{20.2} & \textbf{0.049} & \textbf{0.087} & \textbf{17.2} & 48.9 & 54.2\\
width 16 & 38.1 & \textbf{1217} & 29.4 & 28.3 & 0.091 & 0.141 & 23.9 & 39.0 & 44.5\\
width 32 & 39.8 & 1278 & 36.7 & 36.4 & 0.156 & 0.217 & 29.7 & \textbf{37.7} & 40.0\\
width 64 & \textbf{40.5} & 1442 & 41.3 & 40.2 & 0.186 & 0.255 & 32.1 & 53.3 & 52.2\\
\midrule
width 8 + w.d. & 33.4 & 891 & \textbf{12.9} & \textbf{12.1} & \textbf{0.020} & \textbf{0.048} & \textbf{9.9} & 50.8 & 70.3\\
width 16 + w.d. & 35.9 & 891 & 16.7 & 15.8 & 0.033 & 0.064 & 14.5 & 40.2 & 48.5\\
width 32 + w.d. & 36.5 & 913 & 19.5 & 18.3 & 0.046 & 0.080 & 17.1 & 36.2 & 36.8\\
width 64 + w.d. & \textbf{37.9} & \textbf{714} & 23.0 & 22.4 & 0.066 & 0.101 & 20.4 & \textbf{32.1} & 43.8\\
\midrule
width 32, dropout $p{=}0$ & \textbf{39.8} & 1278 & 36.7 & 36.4 & 0.156 & 0.217 & 29.7 & 37.7 & 40.0\\
width 32, dropout $p{=}0.25$ & 39.0 & 1163 & 29.8 & 28.9 & 0.106 & 0.153 & 25.8 & \textbf{33.9} & 36.9\\
width 32, dropout $p{=}0.5$ & 38.3 & \textbf{1121} & \textbf{23.3} & \textbf{22.3} & \textbf{0.075} & \textbf{0.108} & \textbf{21.9} & 38.9 & 43.2\\
\midrule
DP-SGD twin (no noise) & \textbf{27.7} & \textbf{926} & 5.8 & 6.1 & 0.003 & \textbf{0.030} & 5.1 & 38.2 & 34.2\\
DP-SGD $\varepsilon{=}8$ & 22.8 & 1064 & 4.7 & 5.4 & 0.005 & 0.033 & 1.5 & 51.5 & 80.5\\
DP-SGD $\varepsilon{=}1$ & 12.7 & 1662 & \textbf{0.8} & \textbf{1.1} & \textbf{0.001} & \textbf{0.030} & \textbf{-0.7} & \textbf{13.0} & 82.9\\
\bottomrule\end{tabular}
}
\end{table}

\section{Table conventions}\label{S-sec:conventions}
In all comparison tables of the main paper and of this document, the best value(s) for each metric within each comparison is set in bold, together with the corresponding method where the comparison is across methods. ``Best'' means least data-dependent for dependency proxies, highest for accuracy and accuracy gains, lowest for bounds and error rates, and closest to the target for estimators and predictors compared with a known or observed value. Ties are all set in bold. In tables and figures, methods and quantities proposed in the paper are marked \ours. Bold is assigned automatically from the numbers as printed (\texttt{scripts/format\_tables.py}), so it reflects the rounding shown.

\section{Limitations in more detail}\label{S-sec:limits}
In this section we list the limitations of the study in more detail than space allows in the main paper (Sect.~\ref{sec:discussion} of the main paper), grouped by what they affect.
\paragraph{Estimation.} All proxies are Monte Carlo estimates at moderate training sizes ($n_0\le2000$ for tier-2 and $n_0\le1000$ for tier-1 proxies). Plug-in mutual-information estimators have a positive floor that shrinks with the number of selections $K$ (Table~\ref{S-tab:mival} of the main paper); comparisons across training sizes therefore use the same $K$ at every size. The likelihood-ratio membership audit shares shadow statistics across selections, so $\hat\varepsilon_{\mathrm{lb}}$ is a heuristic audit rather than a formal one; it gives lower bounds only. N@90 relative to a learner's own plateau rewards low, early plateaus, which is why accuracy is always reported alongside it.
\paragraph{Scope.} All tasks are tabular (one uses image pixels), with at most 6000 training points and up to 10 classes. The neural learners are small MLPs; the main paper explains why further deep architectures would be largely redundant on these tasks (Sect.~\ref{sec:discussion} of the main paper) and tests the neural case through width, weight-decay and dropout dials instead (Sect.~\ref{S-sec:nndials}). Deep networks on structured data at scale and pretrained in-context learners are not covered; the latter could not be downloaded in the build environment. Fit times are wall-clock times on one shared two-core machine.
\paragraph{Learner set.} Ranks are relative to the learners compared. We mitigate this with effect-size profiles, raw-scale correlations and leave-one-family-out checks, but the pooling effect of the main paper shows that conclusions of the form ``dependency vs.\ X'' depend on the learner set by construction. The two non-private noise learners and the noise-scale dial cover one label-noise and one gradient-noise mechanism; other noise mechanisms (e.g.\ input noise or dropout) are not covered.
\paragraph{Theory.} The dependency lower bounds hold only on singleton-type examples; for learnable structure only upper bounds are available. The predicted sample-size inflation is accurate for output perturbation and label randomisation but not for gradient noise.
\paragraph{Scenarios.} Tuning uses four-configuration grids and 8-configuration or budgeted random search on eight datasets at $n\le1024$, with tier-2 proxies of tuned learners on eight datasets. The covariate-shift streams are semi-synthetic, and the four real regression streams are seasonal and drift only mildly (King County house prices hardly at all), so the strongest drift in the regression study is still that of the semi-synthetic streams.
\paragraph{Private learners.} Mean imputation under missing values uses the training sample, so the DP learners are not end-to-end private in that data condition. Multi-class DP-LR uses one-vs-rest with a basic-composition budget split, which is not the most accurate private multi-class learner.
\paragraph{Unlearning.} The unlearning-cost axis compares a model with a single exact retrain under the same seed, deletes one example at a time and uses 20 deletions per (dataset, learner). It does not evaluate approximate unlearning methods, batch deletions or distribution-level (certified) unlearning.
\paragraph{References.} References were compiled without database access and are being verified against DBLP.

\section{Reproducing the results}\label{S-sec:repro}
The code repository (\url{https://github.com/nnikolaou/learning_algorithms_data_dependence_profiles}) contains the library (\texttt{ddprof/}), all experiment and analysis scripts (\texttt{scripts/}), unit tests (\texttt{tests/}), all result files and the LaTeX sources of the paper (\texttt{paper/}). Datasets are not redistributed: the PMLB and stream benchmarks are downloaded automatically, and the README lists the sources of the others. With Python~3 and the packages in \texttt{requirements.txt}:
\begin{itemize}
\item \texttt{make test} runs the unit tests (a few seconds);
\item \texttt{make figures} regenerates every table, figure and number from the stored results (a few minutes);
\item \texttt{make paper} formats the tables and builds the main paper and this supplementary material;
\item \texttt{make all} re-runs the classification experiments from scratch (about a day on two CPU cores), and \texttt{make v13 v14 v15 v16 v11seeds} the unlearning-cost, neural-dial, regression, real-stream and data-split runs; the run scripts in \texttt{scripts/} document each stage and its cost.
\item \texttt{make cifar} runs the CIFAR-10 check of Sect.~\ref{S-sec:cifar} (about 9 hours on two CPU cores; it needs \texttt{cifar-10-python.tar.gz} in \texttt{data\_cache/cifar10/}, which is not redistributed) and regenerates its table, figure and numbers.
\end{itemize}
All settings live in \texttt{ddprof/config.py}, and \texttt{DDPROF\_QUICK=1} gives a smoke test in a few minutes.

\section{Additional results}
This appendix collects figures and tables that support the results above but are not needed to follow them.
\begin{figure}[h]\centering
\includegraphics[width=0.85\textwidth]{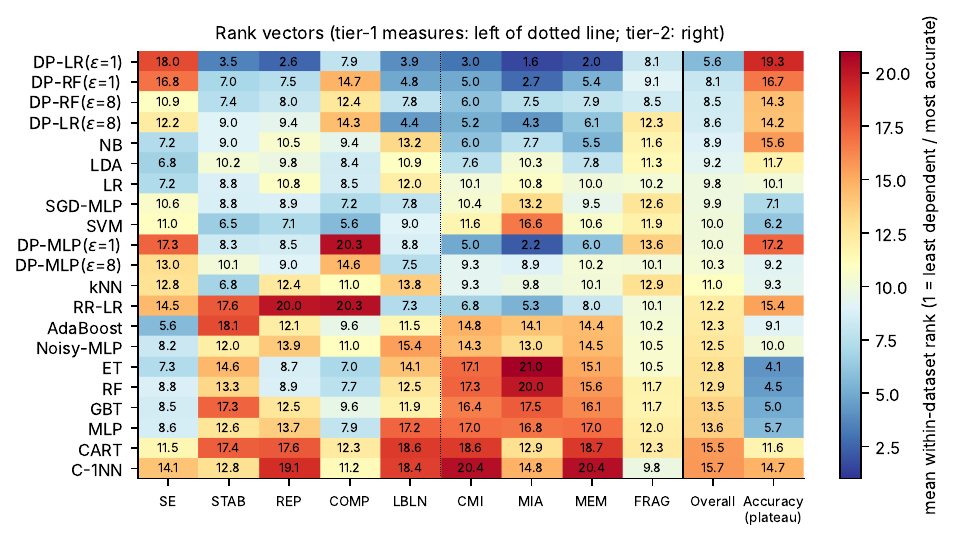}
\caption{Rank vectors (default scenario) as a heatmap.}\label{S-fig:heatmap}
\end{figure}

\begin{table}[h]\centering\small
\caption{Rank vectors in the tuned scenario (five datasets). $^\dagger$: untuned learner re-run under tuned settings.}\label{S-tab:rankstuned}
\resizebox{\textwidth}{!}{\begin{tabular}{lrrrrrrrrrrr}\toprule
Algorithm & SE & STAB & REP & COMP & LBLN & CMI & MIA & MEM & FRAG & Overall & Acc.\\\midrule
DP-LR($\varepsilon{=}1$)$^\dagger$ & 15.9 & \textbf{1.6} & \textbf{1.0} & 8.2 & \textbf{2.4} & 4.8 & \textbf{1.2} & \textbf{1.8} & 7.2 & \textbf{4.9} & 15.1\\
NB & \textbf{2.8} & 6.0 & 5.8 & \textbf{4.5} & 13.4 & 2.8 & 5.6 & 3.0 & 10.0 & 6.0 & 10.4\\
LDA & 4.6 & 9.0 & 6.4 & 10.4 & 8.6 & \textbf{2.4} & 6.8 & 4.0 & 7.8 & 6.7 & 10.6\\
LR & 4.9 & 7.4 & 7.4 & 7.9 & 10.4 & 4.6 & 6.0 & 5.8 & 8.2 & 7.0 & 11.4\\
DP-LR($\varepsilon{=}8$)$^\dagger$ & 10.3 & 4.8 & 8.0 & 14.3 & 3.4 & 4.2 & 3.2 & 4.8 & 12.6 & 7.3 & 11.4\\
SGD-MLP & 7.1 & 8.4 & 7.8 & 5.0 & 8.6 & 7.6 & 10.0 & 8.2 & 8.6 & 7.9 & 7.4\\
DP-MLP($\varepsilon{=}8$)$^\dagger$ & 11.4 & 5.2 & 6.4 & 11.0 & 8.6 & 5.8 & 6.8 & 7.8 & 9.4 & 8.0 & 8.8\\
kNN & 10.2 & 9.6 & 11.4 & 9.2 & 8.0 & 7.6 & 6.6 & 7.8 & 6.5 & 8.5 & 6.1\\
DP-MLP($\varepsilon{=}1$)$^\dagger$ & 16.3 & 3.6 & 6.4 & 16.8 & 9.2 & 6.4 & 1.8 & 3.2 & 13.4 & 8.6 & 14.4\\
SVM & 7.8 & 9.8 & 8.6 & 8.1 & 5.0 & 10.8 & 14.2 & 10.4 & 10.8 & 9.5 & 4.7\\
RF & 8.2 & 11.8 & 7.6 & 7.0 & 6.2 & 14.6 & 16.0 & 13.8 & \textbf{5.8} & 10.1 & 5.2\\
ET & 7.6 & 13.4 & 7.4 & 6.9 & 8.6 & 13.2 & 16.8 & 12.8 & 8.0 & 10.5 & \textbf{3.6}\\
MLP & 7.6 & 9.0 & 10.8 & 7.6 & 12.0 & 12.4 & 10.8 & 12.2 & 12.6 & 10.6 & 5.8\\
AdaBoost & 5.8 & 15.5 & 12.8 & 8.5 & 12.6 & 11.6 & 11.8 & 11.8 & \textbf{5.8} & 10.7 & 9.9\\
GBT & 7.0 & 15.1 & 12.8 & 6.4 & 11.2 & 15.8 & 14.4 & 15.2 & 11.2 & 12.1 & 6.4\\
CART & 13.6 & 15.0 & 16.2 & 12.6 & 7.8 & 12.0 & 9.2 & 14.4 & 9.0 & 12.2 & 10.0\\
C-1NN$^\dagger$ & 11.9 & 7.8 & 16.2 & 8.6 & 17.0 & 16.4 & 11.8 & 16.0 & 6.1 & 12.4 & 11.8\\
\bottomrule\end{tabular}
}
\end{table}

\begin{table}[h]\centering\small
\caption{Median raw values across datasets (default scenario). N@90$^\ast$: w.r.t.\ best algorithm (censored at $2n_{\max}$). flip: replace-one flip rate; disagr.: shared-seed disagreement; seed-only: disagreement across seeds on one sample; ESL: effective sample loss; drop: mean accuracy loss from influential dropping.}\label{S-tab:raw}
\resizebox{\textwidth}{!}{\begin{tabular}{lrrrrrrrrrrrrr}\toprule
Algorithm & N@90 & N@90$^{\ast}$ & flip & disagr. & seed-only & $k^*/n$ & ESL & f-CMI & LiRA AUC & $\hat\varepsilon_{\mathrm{lb}}$ & mem & drop & acc.\\\midrule
\textbf{DP-LR($\varepsilon{=}1$)}& 1686 & 4096 & \textbf{0.001} & \textbf{0.015} & 0.492 & \textbf{0.17} & 0.46 & \textbf{0.004} & \textbf{0.500} & \textbf{0.00} & \textbf{0.004} & \textbf{0.003} & \textbf{0.774} \\
\textbf{DP-RF($\varepsilon{=}1$)}& 1101 & 4096 & 0.004 & 0.080 & 0.274 & 0.74 & 0.51 & 0.005 & 0.506 & \textbf{0.00} & 0.019 & 0.006 & 0.809\\
\textbf{DP-RF($\varepsilon{=}8$)}& 376 & 4096 & 0.005 & 0.077 & 0.109 & 0.66 & 0.65 & 0.008 & 0.546 & \textbf{0.00} & 0.033 & 0.005 & 0.838\\
\textbf{DP-LR($\varepsilon{=}8$)}& 527 & 4096 & 0.005 & 0.077 & 0.172 & 0.52 & \textbf{0.44} & 0.005 & 0.511 & \textbf{0.00} & 0.021 & 0.009 & 0.812\\
\textbf{NB}& 236 & 4096 & 0.004 & 0.093 & \textbf{0.000} & 0.27 & 0.94 & 0.006 & 0.539 & 0.57 & 0.014 & 0.007 & 0.837\\
\textbf{LDA}& \textbf{164} & 4096 & 0.005 & 0.079 & \textbf{0.000} & 0.26 & 0.83 & 0.009 & 0.567 & 0.64 & 0.026 & 0.009 & 0.862\\
\textbf{LR}& 212 & 4096 & 0.004 & 0.084 & \textbf{0.000} & 0.23 & 0.87 & 0.014 & 0.570 & 1.11 & 0.032 & 0.007 & 0.852\\
SGD-MLP & 609 & 1317 & 0.003 & 0.076 & 0.029 & 0.24 & 0.68 & 0.014 & 0.587 & 1.40 & 0.034 & 0.010 & 0.917\\
\textbf{SVM}& 477 & 731 & 0.003 & 0.067 & \textbf{0.000} & 0.24 & 0.67 & 0.021 & 0.717 & 3.36 & 0.041 & 0.009 & 0.938\\
\textbf{DP-MLP($\varepsilon{=}1$)}& 1552 & 4096 & 0.005 & 0.072 & 0.396 & 1.00 & 0.69 & 0.005 & 0.504 & \textbf{0.00} & 0.020 & 0.023 & 0.830\\
DP-MLP($\varepsilon{=}8$) & 717 & 4096 & 0.006 & 0.081 & 0.073 & 0.42 & 0.69 & 0.010 & 0.562 & 0.13 & 0.036 & 0.007 & 0.909\\
\textbf{kNN}& 840 & 4096 & 0.004 & 0.094 & \textbf{0.000} & 0.35 & 0.92 & 0.016 & 0.561 & 0.85 & 0.044 & 0.013 & 0.914\\
\textbf{RR-LR}& 983 & 4096 & 0.020 & 0.318 & 0.257 & 1.00 & 0.60 & 0.007 & 0.514 & \textbf{0.00} & 0.026 & 0.011 & 0.827\\
\textbf{AdaBoost}& 245 & 4096 & 0.027 & 0.115 & \textbf{0.000} & 0.31 & 0.85 & 0.060 & 0.655 & 2.30 & 0.099 & 0.007 & 0.908\\
Noisy-MLP & 320 & 4096 & 0.007 & 0.117 & 0.074 & 0.29 & 0.96 & 0.034 & 0.611 & 1.91 & 0.064 & 0.009 & 0.903\\
ET & 437 & 746 & 0.013 & 0.061 & 0.023 & 0.24 & 0.94 & 0.100 & 0.993 & 5.82 & 0.094 & 0.006 & 0.938\\
\textbf{RF}& 418 & \textbf{691} & 0.012 & 0.066 & 0.023 & 0.27 & 0.87 & 0.102 & 0.869 & 2.97 & 0.105 & 0.011 & 0.942\\
GBT & 370 & 719 & 0.022 & 0.112 & 0.004 & 0.36 & 0.82 & 0.111 & 0.755 & 3.50 & 0.118 & 0.007 & 0.937\\
MLP & 489 & 971 & 0.007 & 0.105 & 0.033 & 0.26 & 0.95 & 0.082 & 0.692 & 3.06 & 0.089 & 0.011 & 0.933\\
CART & 703 & 4096 & 0.030 & 0.203 & 0.042 & 0.49 & 0.98 & 0.148 & 0.643 & 1.92 & 0.172 & 0.008 & 0.884\\
C-1NN & 1159 & 4096 & 0.010 & 0.252 & 0.088 & 0.39 & 0.98 & 0.156 & 0.651 & 2.41 & 0.195 & 0.009 & 0.872\\
\bottomrule\end{tabular}
}
\end{table}

\begin{table}[h]\centering\small
\caption{Power-law fits $\mathrm{err}\approx a\,n^{-\alpha}+c$ (medians over datasets); non-monotone: share of curves with an error increase $>1$ point.}\label{S-tab:powerlaw}
\begin{tabular}{lrrrr}\toprule
Learner & $\alpha$ & $c$ (asympt.\ error) & RMSE & non-monotone\\\midrule
NB & 1.17 & 0.177 & 0.8 & 64\%\\
LDA & 0.75 & 0.074 & 0.4 & 18\%\\
SVM & 0.65 & 0.021 & 0.7 & 5\%\\
DP-RF($\varepsilon{=}8$) & 0.65 & 0.117 & 0.9 & 9\%\\
AdaBoost & 0.63 & 0.033 & 0.5 & 9\%\\
DP-MLP($\varepsilon{=}8$) & 0.58 & 0.033 & 0.7 & 5\%\\
LR & 0.54 & 0.081 & 0.6 & 27\%\\
Noisy-MLP & 0.53 & 0.019 & 0.7 & 14\%\\
MLP & 0.53 & 0.021 & 0.7 & 14\%\\
ET & 0.52 & 0.014 & 0.5 & 5\%\\
SGD-MLP & 0.47 & 0.013 & 0.6 & 0\%\\
RF & 0.46 & 0.017 & 0.5 & 0\%\\
C-1NN & 0.42 & 0.041 & 0.9 & 32\%\\
GBT & 0.41 & 0.005 & 0.7 & 9\%\\
DP-LR($\varepsilon{=}8$) & 0.37 & 0.002 & 2.1 & 5\%\\
CART & 0.36 & 0.008 & 0.9 & 18\%\\
kNN & 0.32 & 0.000 & 0.7 & 5\%\\
RR-LR & 0.25 & 0.000 & 1.4 & 27\%\\
DP-RF($\varepsilon{=}1$) & 0.22 & 0.000 & 2.2 & 32\%\\
DP-MLP($\varepsilon{=}1$) & 0.22 & 0.000 & 2.2 & 36\%\\
DP-LR($\varepsilon{=}1$) & 0.15 & 0.000 & 3.5 & 0\%\\
\bottomrule\end{tabular}

\end{table}

\begin{table}[h]\centering\small
\caption{Median accuracy loss (points) under each data condition relative to clean data at the same $n$.}\label{S-tab:conddrops}
\begin{tabular}{lrrrrr}\toprule
Algorithm & Label noise & Imbalance & Irrelevant feat. & Missing values & Selection bias\\\midrule
DP-LR($\varepsilon{=}1$) & +3.7 & +0.2 & +3.3 & +0.2 & +0.5\\
DP-LR($\varepsilon{=}8$) & +4.2 & +1.4 & +4.3 & +1.2 & +1.1\\
DP-RF($\varepsilon{=}1$) & +3.2 & +6.0 & +6.8 & +3.4 & +1.9\\
DP-MLP($\varepsilon{=}1$) & +5.8 & +3.1 & +5.8 & +1.9 & +0.9\\
GBT & +6.7 & +3.6 & +1.1 & +2.7 & +1.1\\
RR-LR & +5.4 & +2.7 & +5.7 & +2.0 & +0.9\\
SGD-MLP & +3.2 & +3.2 & +2.4 & +1.9 & +1.2\\
DP-MLP($\varepsilon{=}8$) & +3.5 & +3.9 & +3.6 & +1.9 & +1.3\\
AdaBoost & +5.4 & +3.7 & +0.9 & +2.7 & +0.6\\
RF & +4.9 & +5.4 & +1.2 & +2.0 & +0.6\\
SVM & +2.3 & +6.6 & +2.5 & +1.7 & +1.2\\
LDA & +2.1 & +2.8 & +0.6 & +1.7 & +0.7\\
kNN & +5.9 & +6.1 & +2.3 & +1.3 & +1.8\\
CART & +14.0 & +1.0 & +1.7 & +3.6 & +1.3\\
ET & +5.4 & +5.1 & +1.4 & +2.5 & +0.7\\
NB & +2.2 & +1.8 & -0.1 & +0.8 & +0.6\\
DP-RF($\varepsilon{=}8$) & +1.3 & +12.7 & +5.6 & +2.9 & +0.5\\
LR & +3.9 & +3.2 & +1.4 & +2.0 & +0.7\\
Noisy-MLP & +8.5 & +3.5 & +4.3 & +2.3 & +1.5\\
MLP & +12.4 & +4.1 & +3.7 & +2.6 & +1.2\\
C-1NN & +16.3 & +2.3 & +5.9 & +3.5 & +0.9\\
\bottomrule\end{tabular}

\end{table}

\begin{figure}[h]\centering
\includegraphics[width=\textwidth,height=0.85\textheight,keepaspectratio]{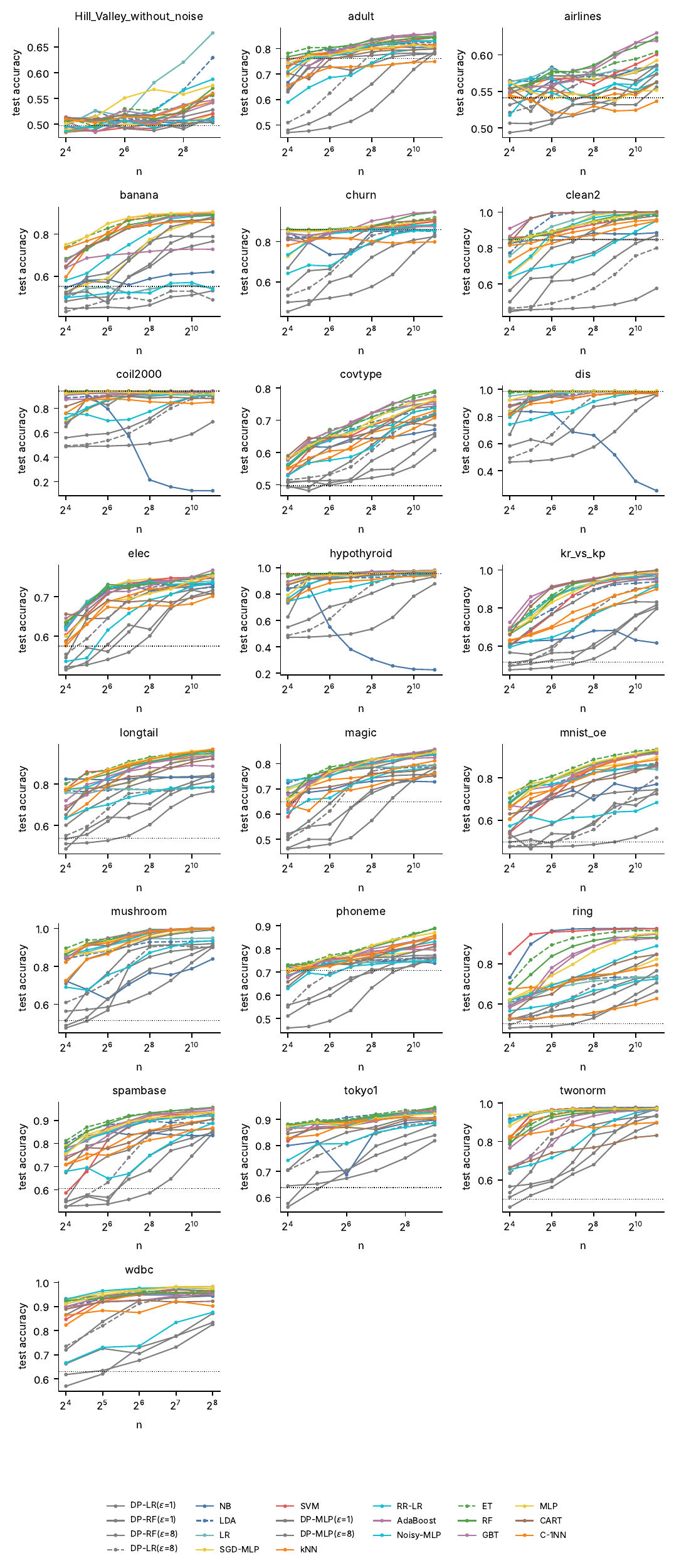}
\caption{Clean learning curves (default scenario, mean of 5 replicates); dotted: majority baseline.}\label{S-fig:lc}
\end{figure}

\begin{figure}[h]\centering
\includegraphics[width=0.5\textwidth]{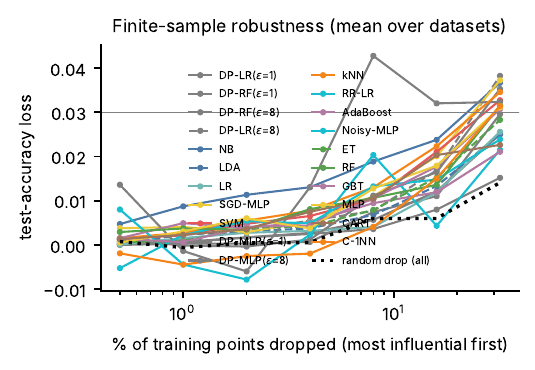}
\caption{Accuracy loss when dropping the most influential training points (coloured) vs.\ random points (black dotted); grey line: $\delta=0.03$. Dropping 16\% costs \RDropInfSixteen{} points vs.\ \RDropRndSixteen{} for random dropping; only \RFragNcellsLeFour{} of \RNCellsTwo{} cells lose 3 points with at most 4\% removed.}\label{S-fig:drop}
\end{figure}

\begin{figure}[h]\centering
\includegraphics[width=\textwidth]{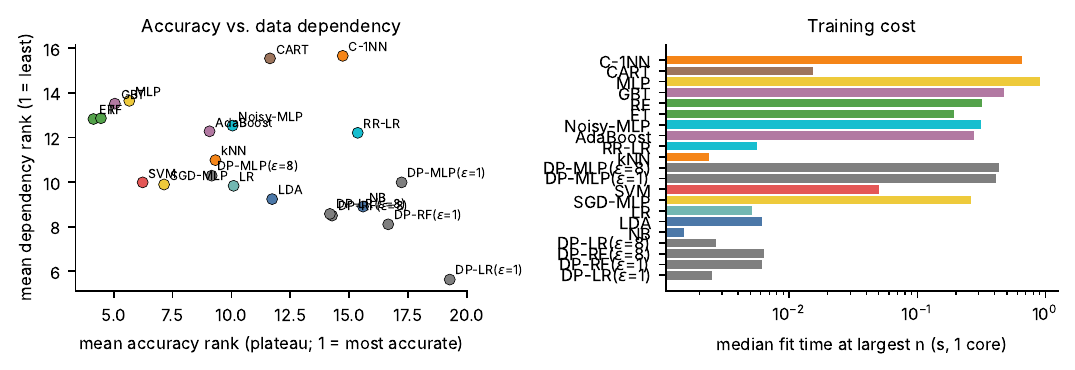}
\caption{Left: accuracy rank vs.\ overall dependency rank. Right: median fit time at the largest $n$ (one core).}\label{S-fig:acc}
\end{figure}

\end{document}